\documentclass[acmsmall,screen,nonacm]{acmart}
\usepackage{bm}
\usepackage{tabularx}
\usepackage[framemethod=default]{mdframed}
\usepackage[export]{adjustbox}
\usepackage{placeins}

\newcommand{\x}{\bm{x}}
\newcommand{\y}{\bm{y}}
\newcommand{\z}{\bm{z}}

\newcommand{\aaa}{\bm{a}}
\newcommand{\ssb}{\bm{s}}
\newcommand{\btheta}{\bm{\theta}}
\newcommand{\bphi}{\bm{\phi}}
\newcommand{\bepsilon}{\bm{\epsilon}}
\newcommand{\beeta}{\bm{\eta}}
\newcommand{\Etheta}{E_{\btheta}}
\newcommand{\Ztheta}{Z(\btheta)}
\newcommand{\ptheta}{p_{\btheta}}
\newcommand{\pdata}{p_{\mathrm{data}}}
\newcommand{\stheta}{s_{\btheta}}

\newcommand{\E}{\mathbb{E}}
\newcommand{\KL}{\mathrm{KL}}
\newcommand{\dd}{\,\mathrm{d}}
\newcommand{\gradtheta}{\nabla_{\btheta}}
\newcommand{\gradx}{\nabla_{\x}}
\newcommand{\Ident}{\bm{I}}
\newcommand{\Wmat}{\bm{W}}

\newcommand{\PRPapers}{130{,}735}

\newcommand{\PRScreenedDB}{2{,}145}

\newcommand{\PRModelPass}{1{,}014}

\newcommand{\PRFlagCited}{74}

\newcommand{\PRFlagSupp}{31}

\newcommand{\PRmodel}{\texttt{claude-\allowbreak opus-\allowbreak 5-\allowbreak 5}}
\newcolumntype{Y}{>{\raggedright\arraybackslash}X}
\newcolumntype{L}[1]{>{\raggedright\arraybackslash}p{#1}}

\definecolor{intuitionbg}{RGB}{243,246,252}
\definecolor{intuitionrule}{RGB}{70,105,170}
\definecolor{pitfallbg}{RGB}{253,246,240}
\definecolor{pitfallrule}{RGB}{190,110,60}
\definecolor{examplebg}{RGB}{242,250,244}
\definecolor{examplerule}{RGB}{60,140,90}
\mdfdefinestyle{teach}{linewidth=0.9pt, topline=false, bottomline=false, rightline=false,
  innerleftmargin=6pt, innerrightmargin=5pt, innertopmargin=4pt, innerbottommargin=4pt,
  skipabove=5pt, skipbelow=5pt, splittopskip=5pt}
\newmdenv[style=teach, backgroundcolor=intuitionbg, linecolor=intuitionrule]{intuitionframe}
\newmdenv[style=teach, backgroundcolor=pitfallbg, linecolor=pitfallrule]{pitfallframe}
\newmdenv[style=teach, backgroundcolor=examplebg, linecolor=examplerule]{exampleframe}
\newcounter{intuitioncnt}
\newenvironment{intuition}
  {\begin{intuitionframe}\refstepcounter{intuitioncnt}%
   \noindent\textcolor{intuitionrule}{\textbf{In plain words \theintuitioncnt.}}\ }
  {\end{intuitionframe}}
\newcounter{pitfallcnt}
\newenvironment{pitfall}
  {\begin{pitfallframe}\refstepcounter{pitfallcnt}%
   \noindent\textcolor{pitfallrule}{\textbf{Pitfall \thepitfallcnt.}}\ }
  {\end{pitfallframe}}
\newcounter{examplecnt}
\newenvironment{example}
  {\begin{exampleframe}\refstepcounter{examplecnt}%
   \noindent\textcolor{examplerule}{\textbf{Example \theexamplecnt.}}\ }
  {\end{exampleframe}}
\definecolor{algobg}{RGB}{246,246,246}
\definecolor{algorule}{RGB}{90,90,90}
\newmdenv[style=teach, backgroundcolor=algobg, linecolor=algorule]{algoframe}
\newcounter{algocnt}
\newenvironment{algo}
  {\begin{algoframe}\refstepcounter{algocnt}%
   \noindent\textcolor{algorule}{\textbf{Algorithm \thealgocnt.}}\ }
  {\end{algoframe}}
\setcopyright{none}
\begin{document}

\title{Energy-Based Models: A Tutorial from Hopfield Networks to Joint-Embedding
Predictive Architectures}

\author{Md Mehedi Hasan}
\email{md-mehedi.hasan3@louisiana.edu}
\orcid{0000-0002-2872-978X}
\affiliation{%
  \institution{University of Louisiana at Lafayette}
  \department{School of Computing and Informatics}
  \city{Lafayette}
  \state{Louisiana}
  \country{USA}}
\author{Mehmet Engin Tozal}
\email{metozal@louisiana.edu}
\orcid{0000-0003-2157-2780}
\affiliation{%
  \institution{University of Louisiana at Lafayette}
  \department{School of Computing and Informatics}
  \city{Lafayette}
  \state{Louisiana}
  \country{USA}}

\renewcommand{\shortauthors}{Hasan and Tozal}

\begin{abstract}
An energy-based model assigns a scalar energy to every configuration, with low energy for
plausible ones. Energies can rank configurations and guide a search, and exponentiating and
normalizing an energy gives probabilities, although the normalizing constant is intractable
for most neural energies. This tutorial is for readers who know calculus and probability but
have not studied these models. We separate four model objects from the methods that train
them and cover four training routes, with worked examples and common pitfalls. We grade each
link to diffusion models and self-supervised learning as an identity, a special case, or an
analogy, so that a reader can tell which results carry over, and we state InfoNCE as ranking
noise-contrastive estimation under explicit conditions. An experiment in two dimensions, where
densities can be computed on a grid, shows that a short sampling chain can match the data while
the density of the same energy does not. The tutorial closes with starting points for practice
and eight open problems.
\end{abstract}



\maketitle
\section{Introduction}
\label{sec:intro}
Most students of machine learning have already trained an energy-based model. An image
classifier with a softmax output layer produces one logit $f(\x)[y]$ per class $y$ for
an input $\x$, and the softmax converts the logits into class probabilities,
$p(y\,|\,\x)=e^{f(\x)[y]}/\sum_{y'}e^{f(\x)[y']}$. The same formula has a second
reading. Call $-f(\x)[y]$ the \emph{energy} of the pair $(\x,y)$. Pairs that the network
favors then have low energy, pairs that it rejects have high energy, and the denominator
sums over every class so that the probabilities add up to one \cite{grathwohl2020jem}. The
mathematics is unchanged, but the question shifts from ``which class?'' to ``how plausible is
this configuration?''

An energy-based model (EBM) assigns a scalar energy $\Etheta(\x)$ to every
configuration $\x$ of its variables, which may be an image, a sentence, a molecule, an input
paired with a label, or a pair of embeddings. Low energy means plausible. The scalar supports
three operations: comparing two energies ranks configurations, following the energy downhill
searches for a good one, and exponentiating and normalizing gives a probability:
\begin{equation}
\ptheta(\x) = \frac{\exp\big(-\Etheta(\x)\big)}{\Ztheta},
\qquad
\Ztheta = \int \exp\big(-\Etheta(\x)\big)\dd\x .
\label{eq:gibbs}
\end{equation}
Physicists call \eqref{eq:gibbs} the Gibbs or Boltzmann distribution
\cite{gibbs1902elementary}. The softmax is the same formula with a finite set of classes
in place of the integral. The denominator $\Ztheta$ is the \emph{partition function}.
For a ten-class softmax it is a sum of ten terms. For a $32\times32$ color image it is an
integral over every possible image, and no practical method computes it exactly for a general
neural network energy. Ranking and search never need $\Ztheta$, and only probabilities do.
Most of this tutorial describes ways to learn, sample, and evaluate without computing it.

\paragraph{Why the energy view attracts interest.}
Other generative models buy a tractable probability with a structural constraint. A
normalizing flow needs an invertible network with a cheap Jacobian determinant
\cite{papamakarios2021}, an autoregressive model needs an ordering of the variables, and a
variational autoencoder (VAE) needs a second network for inference and optimizes a bound on the
likelihood \cite{kingma2014auto}. An EBM needs one network that maps configurations to real
numbers and, for a probabilistic reading, a finite integral of $\exp(-\Etheta)$
\cite{lecun2007tutorial,du2019igebm}, so any architecture with a scalar output qualifies.
Energies also add, so two trained models can be combined by summing their outputs
(Section~\ref{sec:uses}). The cost of this freedom is sampling: training must still find where
the model places probability mass, and the answer depends on the sampler
\cite{nijkamp2020anatomy}.

\paragraph{Why the topic matters now.}
Three active areas of machine learning share central tools with energy-based modeling.
Diffusion models learn the \emph{score}, the gradient of a log-density, at many noise
levels, and the score of an EBM is the negative gradient of its energy
\cite{song2019ncsn,ho2020ddpm,song2021sde}. Contrastive self-supervised learning (SSL)
minimizes the InfoNCE loss, a ranking form of noise-contrastive estimation, which is one of
the classic EBM training methods
\cite{gutmann2010nce,ma2018noise,oord2018cpc,chen2020simclr}. Joint-embedding predictive
architectures (JEPA), proposed as a route to world models, are defined through energy functions \cite{lecun2022path,assran2023ijepa}, and V-JEPA~2 plans by minimizing a goal-conditioned energy on its representations \cite{assran2025vjepa2}. The attention
mechanism of a transformer also matches one update step of a modern Hopfield network, a
descendant of one of the earliest energy models \cite{ramsauer2021hopfield}. The links to
diffusion and to self-supervised learning are not equally strong, so Sections~\ref{sec:diffusion}
and~\ref{sec:ssl} grade each as an
identity, a special case, or an analogy.

\paragraph{Audience and organization.}
We wrote this tutorial for readers who know calculus, basic probability, and
gradient-descent training of neural networks, and who have not studied EBMs.
By the end, a reader should be able to derive the maximum-likelihood gradient and the
score, pick a training route for a given model object, and check what a published
sampler setting implies.
Section~\ref{sec:core} derives the two equations behind most training methods,
Section~\ref{sec:history} traces their history, and Section~\ref{sec:training} covers four
ways to train without $\Ztheta$. Sections~\ref{sec:diffusion} and~\ref{sec:ssl} read
diffusion models and self-supervised learning in energy terms, and Sections~\ref{sec:uses}
to~\ref{sec:open} cover applications, practice, and open problems. The supplement after the references
holds longer derivations, a glossary, extended tables, the search records, ten exercises with
answers (Section~S13), and the code of our experiment.

\subsection{What Counts as an Energy-Based Model}
\label{sec:definition}
We adopt the broad definition of \citet{lecun2007tutorial}.

\begin{definition}[Energy-based model]
\label{def:ebm}
An energy-based model assigns a scalar energy $E(\x)$, or a joint energy $E(\x,\y)$,
to configurations of its variables. The model uses the energy for learning or inference
in one of three ways: seeking low-energy configurations, comparing the energies of
competing configurations, or normalizing energies into probabilities as in
\eqref{eq:gibbs}.
\end{definition}

Nearly any scalar score meets the first sentence, so the second one carries the content.
A logit or a distance becomes an energy once learning or inference minimizes, compares, or
normalizes it over configurations. A regression output read one input at a time is not an energy in this sense.

Two families fit this definition. The \emph{probabilistic} family normalizes: Boltzmann
machines \cite{ackley1985}, deep image EBMs \cite{du2019igebm}, and diffusion models
whose score is the negative gradient of a learned energy \cite{salimans2021should,du2023reduce}. For this family the partition function is
the central obstacle. The \emph{non-probabilistic} family never normalizes over all
inputs. A Hopfield network recalls a memory by lowering an energy \cite{hopfield1982}, a
structured prediction energy network searches for a low-energy output
\cite{belanger2016spen}, and a joint-embedding architecture scores pairs of embeddings
\cite{lecun2022path}. For this family the questions are how to rank, how to search, and
how to keep the energy from becoming flat. We treat the two families together because
methods move between them, as Section~\ref{sec:history} shows.

\begin{figure}[t]
\centering
\includegraphics[max width=\linewidth]{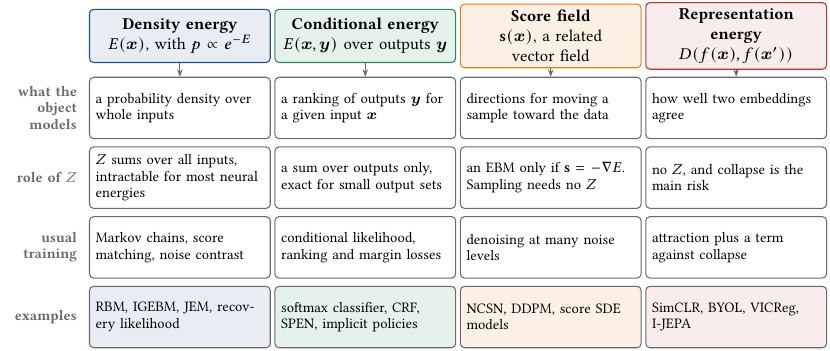}
\caption{Four objects. The first, second, and fourth columns are scalar energies under
Definition~\ref{def:ebm}. The score field is a related vector object and an EBM only when
the field is the negative gradient of an energy. The rows state what the object models, where
normalization enters, how the object is usually trained, and typical methods. Sections~\ref{sec:history} to~\ref{sec:uses} introduce the methods
named in the last row.}
\Description{Table-like diagram with four colored columns: density energy, conditional energy, score field, and representation energy. Rows give what each object models, the role of the partition function Z, the usual training, and examples such as RBM, softmax classifier, DDPM, and SimCLR.}
\label{fig:taxonomy}
\end{figure}

Figure~\ref{fig:taxonomy} separates four objects: three scalar energies satisfying
Definition~\ref{def:ebm} and one related vector object, the score field. Papers
study different objects under the name energy-based model, so the first question for any
paper is which object it trains.
\begin{itemize}
\item A \textbf{density energy} $E(\x)$ defines $p(\x)\propto e^{-E(\x)}$. Reporting a
likelihood needs $Z$ (Sections~\ref{sec:core},~\ref{sec:training}).
\item A \textbf{conditional} or \textbf{compatibility energy} $E(\x,\y)$ ranks outputs
$\y$ for a given input $\x$. Any normalization runs over outputs only, and for a small
output set the sum is exact. The softmax classifier belongs here
(Section~\ref{sec:uses}).
\item A \textbf{score field} $\mathbf{s}(\x)$ is a vector field used to move samples.
The field belongs to an EBM only when $\mathbf{s}=-\gradx E$ for a scalar $E$. A field
built as $-\gradx E$ passes by construction. For a smooth field on a simply connected
domain, the test is a symmetric Jacobian, $\partial s_i/\partial x_j=\partial
s_j/\partial x_i$. A conservative field still need not give a density: $E=0$ on
$\mathbb{R}^d$ has a gradient and no finite $Z$. A free-form network output carries no
such guarantee (Section~\ref{sec:diffusion}).
\item A \textbf{representation energy} $D(f(\x),f(\x'))$ measures disagreement between
two embeddings. The scalar serves ranking or prediction, and no normalized density is
defined. The risk is \emph{collapse}, where every input maps to the same embedding
(Section~\ref{sec:ssl}).
\end{itemize}
For example, a conditional random field \cite{lafferty2001crf} is a
compatibility energy, the noise predictor of DDPM \cite{ho2020ddpm} is a score field outside
Definition~\ref{def:ebm}, and BYOL \cite{grill2020byol} uses a representation energy and
defines no density.

One neighboring problem lies outside our scope. When the energy is already known, as for the
physical energy of a molecule, the task is to learn a sampler for it, as Boltzmann generators
do \cite{noe2019boltzmann}. We cover the case in which the energy itself is learned.

\subsection{What This Tutorial Adds}
\label{sec:scope}
Earlier work covers parts of this subject well. \citet{lecun2007tutorial} set out
energy-based learning before deep generative models became common.
\citet{bondtaylor2021deep} compare EBMs with VAEs, generative adversarial networks (GANs),
flows, and autoregressive models. \citet{song2021how} organize the training methods. \citet{huembeli2022physics}
start from statistical physics, \citet{carbone2025hitchhiker} from sampling, and
\citet{dawid2023introduction} end at JEPA. \citet{ou2024energy} covers speech and language
processing. A concurrent tutorial of \citet{dai2026perspective}, posted in November 2026,
reads likelihood training, GANs, diffusion, representation learning, and planning as
energy-based modeling and joins their losses in one contrastive view.
Table~\ref{tab:surveys} compares coverage. None of the ten works, in the versions we read,
combines the following three elements. \citet{dai2026perspective} come closest and match the
first and the third, and three other works match the third alone
(Table~S7).
\begin{enumerate}
\item \textbf{One map.} We keep the four objects apart from the estimators that fit them, and
Table~\ref{tab:training} describes the training methods for all four on the same axes.
\item \textbf{Graded links.} We grade each link between EBMs and diffusion or
self-supervised learning by one rule. An \emph{identity} (I) holds when both sides are
equal as functions or distributions under the stated condition. A \emph{special case} (S)
holds when one side becomes the other after a named choice. An \emph{analogy} (A) marks a
link where a named equality fails, and the table says which one (Tables~\ref{tab:diffusion}
and~\ref{tab:ssl}). The grade tells a reader what carries over. A result about one side of an
identity holds for the other side. In a special case it holds after the named choice and under
its own assumptions. Across an analogy nothing carries over without a new argument.
\item \textbf{Guidance with conditions.} For each goal we give a starting point, the condition
under which it applies, and the evidence behind it (Table~\ref{tab:decision}), and we separate
what a paper reports from what its released code does (Table~\ref{tab:configs}).
\end{enumerate}
\citet{dai2026perspective} show how far one contrastive view reaches. We ask where such a view
holds as an equation and where it does not, and we add a section on JEPA, sampler settings read
from papers and from code, evaluation without $\Ztheta$, and an experiment with densities on a grid (Figure~\ref{fig:toy}). Their tutorial goes further on GANs, reinforcement learning, and
inference-time compute.

Three points run through the tutorial. First, a model trained with short Markov chains
often generates good images, while long chains on its energy produce samples unlike the
data \cite{nijkamp2020anatomy}. The short chain and the energy are different objects
(Section~\ref{sec:mcmc}). Second, the links between self-supervised losses and EBMs differ
in strength: InfoNCE equals ranking NCE once the proposal enters the logit, while a loss
with a moving teacher has no such counterpart (Section~\ref{sec:ssl}). Third, the drift and
the noise of a Langevin step set a temperature $T$, and at equilibrium the samples follow
$e^{-E/T}$ instead of $e^{-E}$. For three well-known image recipes $T$ comes out between
$10^{-9}$ and $5\times10^{-5}$. A low $T$ is not an error by itself. The error enters when a
reader takes the energy as a density at $T=1$, or when the chains stop far from equilibrium
(Section~\ref{sec:settings}).

\begin{table}[t]
\caption{Coverage of other tutorials and surveys, in the versions read. A filled
circle ($\bullet$) marks a dedicated section explaining the mechanism, an open circle
($\circ$) a paragraph or a mention, and a blank no treatment. $^{v}$ marks a work read in a manuscript, preprint,
or web edition instead of the cited version. Table~S6 gives the version
and a locator for each cell, and Table~S7 codes the three
elements of Section~\ref{sec:scope}. The last row names this tutorial's sections.}
\label{tab:surveys}
\centering
\footnotesize
\setlength{\tabcolsep}{3pt}
\begin{tabular}{lcccccccc}
\toprule
Work & \shortstack{Foun-\\dations} & \shortstack{Training\\methods} &
\shortstack{Diffusion\\link} & \shortstack{SSL and\\JEPA} & \shortstack{Appli-\\cations} &
\shortstack{Open\\problems} & \shortstack{Practical\\guidance} &
\shortstack{Full\\derivations} \\
\midrule
\citet{lecun2007tutorial}$^{v}$ & $\bullet$ & $\bullet$ &  & $\circ$ & $\bullet$ & $\bullet$ & $\bullet$ & $\bullet$ \\
\citet{bengio2009learning}$^{v}$ & $\bullet$ & $\bullet$ &  & $\circ$ & $\circ$ & $\bullet$ & $\bullet$ & $\bullet$ \\
\citet{song2021how} & $\bullet$ & $\bullet$ & $\bullet$ &  & $\circ$ & $\circ$ & $\circ$ & $\bullet$ \\
\citet{bondtaylor2021deep}$^{v}$ & $\bullet$ & $\bullet$ & $\bullet$ & $\circ$ & $\circ$ & $\circ$ & $\circ$ & $\circ$ \\
\citet{huembeli2022physics}$^{v}$ & $\bullet$ & $\bullet$ &  &  & $\circ$ & $\bullet$ & $\circ$ & $\circ$ \\
\citet{lecun2022path} & $\bullet$ & $\bullet$ &  & $\bullet$ & $\circ$ & $\bullet$ & $\circ$ & $\circ$ \\
\citet{dawid2023introduction}$^{v}$ & $\bullet$ & $\bullet$ &  & $\bullet$ & $\circ$ & $\circ$ & $\circ$ & $\circ$ \\
\citet{ou2024energy}$^{v}$ & $\bullet$ & $\bullet$ &  & $\circ$ & $\bullet$ & $\bullet$ & $\circ$ & $\bullet$ \\
\citet{carbone2025hitchhiker}$^{v}$ & $\bullet$ & $\bullet$ & $\bullet$ &  & $\circ$ & $\bullet$ & $\bullet$ & $\bullet$ \\
\citet{dai2026perspective} & $\bullet$ & $\bullet$ & $\bullet$ & $\bullet$ & $\bullet$ & $\circ$ & $\bullet$ & $\bullet$ \\
\textbf{This tutorial} & \ref{sec:core}, \ref{sec:history} & \ref{sec:training} & \ref{sec:diffusion} & \ref{sec:ssl} & \ref{sec:uses} & \ref{sec:open} & \ref{sec:practice} & \ref{sec:core}, suppl. \\
\bottomrule
\end{tabular}
\end{table}
\section{The Core Idea in Two Equations}
\label{sec:core}
Two short calculations support most training methods in this tutorial. The first shows how to
train an energy by maximum likelihood, and the second shows why a derivative with respect to
the input removes the partition function. We begin with a small numeric example.
Table~\ref{tab:notation} lists the notation, and Table~S8 of the supplement
defines the recurring terms.

\begin{table}[t]
\caption{Notation. Bold letters denote vectors.}
\label{tab:notation}
\centering
\small
\begin{tabular}{lL{5.0cm}lL{5.45cm}}
\toprule
Symbol & Meaning & Symbol & Meaning \\
\midrule
$\x$, $\y$ & a configuration, and an output or label & $\gradx$, $\gradtheta$ & gradients in the input and in the parameters \\
$\btheta$, $\bphi$ & parameters of an energy and an encoder & $\stheta(\x)$ & the score $-\gradx\Etheta(\x)$ \\
$\Etheta(\x)$ & the energy of $\x$, a scalar network output & $q_{\btheta,K}$ & distribution of the chain after $K$ steps \\
$\Ztheta$ & the partition function $\int e^{-\Etheta(\x)}\dd\x$ & $q_\sigma$ & data distribution plus noise of scale $\sigma$ \\
$\ptheta(\x)$ & the model density $e^{-\Etheta(\x)}/\Ztheta$ & $T$ & temperature, with $\ptheta^{(T)}\propto e^{-\Etheta/T}$ \\
$\pdata(\x)$ & the unknown distribution of the data & $\epsilon$, $K$ & Langevin step size, steps per update \\
\bottomrule
\end{tabular}
\end{table}

\subsection{From Energies to Probabilities}
\label{sec:byhand}
\begin{figure}[t]
\centering
\includegraphics[max width=\linewidth]{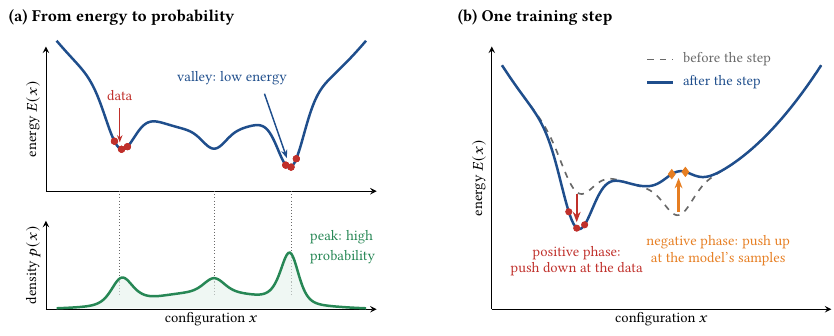}
\caption{(a) An energy over a one-dimensional input and the density defined by
\eqref{eq:gibbs}. The area under $e^{-E}$ is the partition function. (b) One step of
maximum likelihood training by \eqref{eq:mlgrad}. The energy goes down at the data
(dots) and up at model samples (diamonds). Where samples and data agree, the changes
cancel.}
\Description{Two line plots. Panel a shows an energy curve with three valleys above the matching density curve, whose peaks sit at the valleys. Panel b shows an energy curve before and after one training step: the curve drops at the data points and rises at the model samples.}
\label{fig:core}
\end{figure}

Figure~\ref{fig:core}(a) plots an energy over a one-dimensional input together with the
density that \eqref{eq:gibbs} assigns to it. Valleys of the energy become peaks of
the density. The exponential makes the conversion steep. A configuration with energy higher
by $1$ than another is less probable by a factor of $e\approx2.7$, and a gap of $10$ means a
factor of about $22{,}000$.

\begin{example}
\label{ex:threestate}
Consider a model with three configurations $a$, $b$, $c$ and energies $E(a)=0$,
$E(b)=1$, $E(c)=3$. The partition function is
$Z=e^{0}+e^{-1}+e^{-3}=1+0.368+0.050=1.418$. Dividing gives $p(a)=0.705$, $p(b)=0.259$,
and $p(c)=0.035$. Adding $5$ to every energy multiplies each term and $Z$ by $e^{-5}$,
so the three probabilities stay the same. Only energy \emph{differences} matter.
Dividing every energy by a temperature $T$ changes the shape. At $T=2$ the
probabilities become $0.547$, $0.331$, $0.122$, flatter than before. At $T=0.5$ they
become $0.879$, $0.119$, $0.002$, sharper. As $T\to0$ all the mass moves to the
lowest-energy state.
\end{example}

The example shows what survives without $Z$. The ratio
$p(b)/p(c)=e^{-(E(b)-E(c))}=e^{2}$ needs no normalizer, and $a$ is the most plausible
state. The absolute value $p(a)=0.705$ needs the sum. Comparing two different models
also needs the $Z$ of each model.

Two conditions complete the formula. For discrete configurations the integral in
\eqref{eq:gibbs} becomes a sum. The formula also defines a distribution only when
$\Ztheta$ is finite, and a generic network on an unbounded space gives no such
guarantee. Three constructions do: adding a confining term such as $\lambda\|\x\|^2$ to a
network of at most linear growth, writing the energy as a normalizable base energy plus a correction bounded from below,
or restricting the domain, for example to pixel intensities in $[0,1]^d$.

\subsection{Why the Partition Function Is Hard}
\label{sec:whyhard}
For a binary vector $\x\in\{0,1\}^d$ the sum has $2^d$ terms. A small grayscale digit
has $d=784$ pixels, and $2^{784}\approx10^{236}$, so brute force is hopeless. No efficient
exact algorithm is expected either, because computing $Z$ exactly for pairwise binary models of
the Ising type is \#P-hard in the worst case, which is at least as hard as the hardest problems
in NP \cite{jerrum1993}. Some structured models stay tractable, including tree-structured
models and the conditionals of restricted Boltzmann machines (Section~\ref{sec:history}).

Continuous inputs behave the same way. A grid with $100$ points per axis costs $100^d$
energy evaluations, or $10^{1568}$ for the same digit. Importance sampling draws from
an easy distribution and reweights. The number of samples this approach needs grows
with the mismatch between the easy distribution and the target, exponentially in $d$
for simple examples \cite{agapiou2017importance}. The estimators in practical use,
annealed importance sampling and its reverse \cite{neal2001ais,burda2015raise}, move
from an easy distribution to the target through intermediate distributions, an idea related to
the noise schedule of a diffusion model (Section~\ref{sec:diffusion}).

One fact helps. Natural images lie near a set whose estimated intrinsic dimension is
far below the pixel count \cite{pope2021intrinsic}. A method that explores
\emph{locally}, starting from data and moving a short distance, spends its effort where
the probability mass is. Contrastive divergence and score matching
(Section~\ref{sec:training}) are local in this sense. Estimating $Z$ is not, because $Z$
sums $e^{-\Etheta}$ over every region, including regions with no data.

\subsection{Equation One: The Maximum Likelihood Gradient}
\label{sec:mlgrad}
Suppose the goal is a parameter vector $\btheta$ for which $\ptheta$ matches the data.
The standard objective is the average log-likelihood of the data. Taking the logarithm
of \eqref{eq:gibbs} and averaging over data gives
\begin{equation*}
\mathcal{L}(\btheta) = \E_{\pdata}\big[\log\ptheta(\x)\big]
= -\E_{\pdata}\big[\Etheta(\x)\big] - \log\Ztheta .
\end{equation*}
The first term is easy: lower the energy of the data. The second term contains the
intractable integral. Its gradient takes four steps:
\begin{align}
\gradtheta\log\Ztheta
&= \frac{1}{\Ztheta}\,\gradtheta\!\int e^{-\Etheta(\x)}\dd\x
&&\text{(derivative of a logarithm)}\nonumber\\
&= \frac{1}{\Ztheta}\int \gradtheta\, e^{-\Etheta(\x)}\dd\x
&&\text{(gradient moved inside the integral)}\nonumber\\
&= -\int \frac{e^{-\Etheta(\x)}}{\Ztheta}\,\gradtheta\Etheta(\x)\dd\x
&&\text{(chain rule)}\nonumber\\
&= -\,\E_{\ptheta}\big[\gradtheta\Etheta(\x)\big]
&&\text{(the ratio is the model density)}.
\label{eq:logZgrad}
\end{align}
The second step needs mild smoothness conditions (Section~S3.1). The
intractable integral has turned into an \emph{expectation under the model}. Combining the two terms gives the central equation of this tutorial:
\begin{equation}
\boxed{\;
\gradtheta\,\mathcal{L}(\btheta)
= \E_{\ptheta}\big[\gradtheta\Etheta(\x)\big]
- \E_{\pdata}\big[\gradtheta\Etheta(\x)\big].
\;}
\label{eq:mlgrad}
\end{equation}
The same quantity, the parameter gradient of the energy, is averaged under two
distributions, and the two averages are subtracted. The data term is the
\emph{positive phase} and the model term is the \emph{negative phase}, names for the clamped and free-running stages of Boltzmann machine learning \cite{ackley1985}. Gradient ascent on
$\mathcal{L}$ lowers the energy at the data and raises the energy wherever the model
currently places its own probability mass. Figure~\ref{fig:core}(b) shows one step.

\begin{intuition}
Training an energy by maximum likelihood needs two kinds of examples: real ones, whose energy goes down, and
the model's own samples, whose energy goes up. The two pushes balance once the model's
samples resemble real data. The hard part is producing the model's samples, because this
requires sampling from $\ptheta$.
\end{intuition}

\begin{example}
Return to the three-state model of Example~\ref{ex:threestate} and let the energy of
$b$ be a free parameter $\theta$, with $E(a)=0$ and $E(c)=3$ fixed. Then
$\partial E(b)/\partial\theta=1$ and the other two derivatives are $0$, so
\eqref{eq:mlgrad} reads $\partial\mathcal{L}/\partial\theta = \ptheta(b) -
\mathrm{freq}_{\mathrm{data}}(b)$. At $\theta=1$ the model puts $0.259$ on $b$. If $b$
makes up half of the data, the gradient is $0.259-0.5<0$. Gradient ascent lowers
$\theta$, which lowers the energy of $b$ and raises its probability, and stops when
$\ptheta(b)=0.5$. A model this small allows exact sampling. A real model must estimate
$0.259$ from samples, the subject of Section~\ref{sec:training}.
\end{example}

\paragraph{Which distribution supplies the negatives.} The derivation does not remove the
difficulty. It turns an intractable integral into an intractable sampling problem, which helps
because sampling can be approximated locally. Deep learning practice draws negatives from a
Markov chain run for $K$ steps, a form of Markov chain Monte Carlo (MCMC). The distribution
$q_{\btheta,K}$ of these samples differs from $\ptheta$, and training usually ignores how
$q_{\btheta,K}$ depends on $\btheta$. We call $\ptheta$ the \emph{energy model} and the
chain, together with its starting distribution, the \emph{finite-step generator}. Much confusion
in the literature comes from treating the second as the first (Section~\ref{sec:mcmc}).

\paragraph{What a zero gradient certifies.} A zero of \eqref{eq:mlgrad} says only this:
expected energy gradients agree under data and model. The conclusion $\ptheta=\pdata$
needs two more conditions: the model class contains the data distribution, and the
optimizer reached the global optimum. Recovering the true parameters needs a third, a
parameterization identifiable up to an additive constant in the energy. An additive constant $c(\btheta)$ never matters, because
both expectations in \eqref{eq:mlgrad} gain the same term $\gradtheta c$.

\paragraph{Direction of the divergence.} With unlimited data, ascent along
\eqref{eq:mlgrad} minimizes the Kullback--Leibler divergence $\KL(\pdata\,\|\,\ptheta)$.
It charges a large penalty wherever the data have mass and the model has
none, so maximum-likelihood fits tend to cover every mode. The reverse
divergence $\KL(\ptheta\,\|\,\pdata)$ charges only for misplaced model mass, and its fits tend
to settle on a few modes. Learned samplers
(Section~\ref{sec:amortized}) add the reverse type: the generator $p_g$ minimizes
$\KL(p_g\|\ptheta)$ while the energy follows \eqref{eq:mlgrad}
\cite{kim2016deep,han2019divergence}.

\subsection{Equation Two: The Score}
\label{sec:score}
\begin{figure}[t]
\centering
\begin{minipage}[c]{0.55\linewidth}
\centering
\includegraphics[max width=\linewidth]{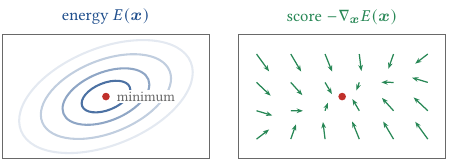}
\end{minipage}\hfill
\begin{minipage}[c]{0.43\linewidth}
\centering
\footnotesize
\setlength{\tabcolsep}{3pt}
\begin{tabular}{L{1.35cm}L{1.75cm}L{2.05cm}}
\toprule
 & $\gradx\Etheta(\x)$ & $\gradtheta\Etheta(\x)$ \\
\midrule
Shape & same as $\x$ & same as $\btheta$ \\
Used for & sampling, score matching & learning \\
Needs $Z$ & no & no, but learning also needs its model average \\
\bottomrule
\end{tabular}
\end{minipage}
\caption{Left: an energy drawn as contours, and its score field. Each arrow points along
$-\gradx\Etheta(\x)$, the direction of steepest energy decrease. One backward pass
computes the score at a point without $Z$. Right: the two gradients of an energy. Backpropagation
computes both.}
\Description{Left panel: tilted elliptical contours of an energy around a marked minimum. Right panel: arrows of the negative gradient pointing toward the minimum.}
\label{fig:scorefield}
\end{figure}

Differentiating with respect to the \emph{input} instead of the parameters gives the
score:
\begin{equation}
\stheta(\x) \;=\; \gradx\log\ptheta(\x) \;=\; -\gradx\Etheta(\x).
\label{eq:score}
\end{equation}
The second equality holds because $\log\ptheta(\x)=-\Etheta(\x)-\log\Ztheta$ and
$\log\Ztheta$ does not depend on $\x$. Any quantity written through the score alone
never involves $Z$. Langevin sampling uses only the score (Section~\ref{sec:mcmc}),
score matching fits a model by matching scores (Section~\ref{sec:sm}), and diffusion
models learn the scores of noised data (Section~\ref{sec:diffusion}).
Figure~\ref{fig:scorefield} draws the score as a vector field pointing toward lower
energy and compares the two gradients of an energy.

\section{Where the Ideas Came From}
\label{sec:history}
\begin{figure}[t]
\centering
\includegraphics[max width=\linewidth]{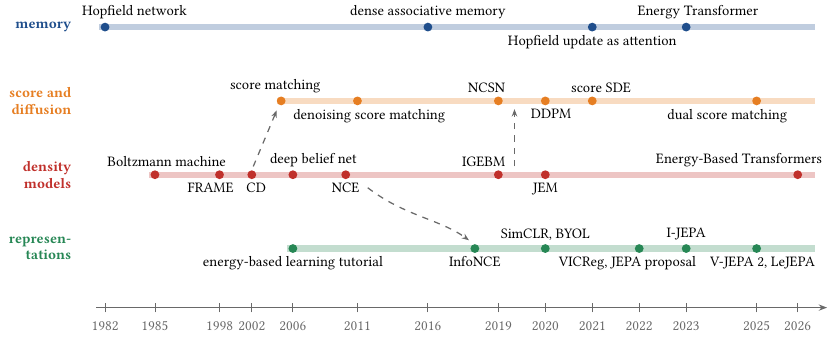}
\caption{Four streams of energy-based modeling. The year axis is compressed before
2016, and positions within a year are approximate. Dashed arrows mark
three links: score matching sidesteps the sampling that contrastive divergence (CD) approximates,
Langevin sampling serves both EBM training and score-based generation, and
noise-contrastive estimation (NCE) returns in ranking form as the InfoNCE loss of
representation learning.}
\Description{Timeline from 1982 to 2026 with four horizontal streams: memory, score and diffusion, density models, and representations. Dots mark methods from the Hopfield network to LeJEPA, and three dashed arrows link the streams.}
\label{fig:timeline}
\end{figure}

Energy-based modeling began as a theory of how networks of simple units compute, and several
of its ideas returned decades later under new names. Figure~\ref{fig:timeline} arranges
the history in four streams, and Table~S10 lists what each model added
and what each left open.

\paragraph{Hopfield networks: computing by lowering an energy.}
\citet{hopfield1982} studied a network of binary units with symmetric weights $\Wmat$
and no self-connections, updated one unit at a time. No update raises the quadratic energy $E(\x)=-\tfrac{1}{2}\x^\top\Wmat\x$ of a network with thresholds at zero, so the network stops at a local minimum. Storing memories at the minima turns recall into energy minimization from a
corrupted input. Capacity is limited. Under the Hebbian storage
rule, which sets the weights to a sum of outer products of the stored patterns, a network of
$d$ units holds about $0.14\,d$ random patterns before the minima near the stored patterns
disappear \cite{amit1985storing}. Dense associative memories raise the capacity with
polynomial or exponential interactions \cite{krotov2016dense,demircigil2017model}. One update step
of a continuous-state version matches the attention operation of a transformer
\cite{ramsauer2021hopfield}, and the attention layers of the Energy Transformer lower one designed
energy \cite{hoover2023energy}.

\paragraph{Boltzmann machines: temperature and the two-phase rule.}
Hopfield dynamics only move downhill, so the network stops in a nearby minimum.
\citet{ackley1985} added a temperature and sampled from $p(\x)\propto e^{-E(\x)/T}$ by
Gibbs sampling, which redraws one unit at a time from its conditional distribution.
\citet{smolensky1986} developed the closely related harmony theory in the same period. Applying
\eqref{eq:mlgrad} to the quadratic energy gives the learning rule for the weight
$W_{ij}$ as a difference of two correlations,
\begin{equation*}
\Delta W_{ij}\;\propto\;\langle x_i x_j\rangle_{\mathrm{data}}
-\langle x_i x_j\rangle_{\mathrm{model}} .
\end{equation*}
The first term strengthens connections between units active together in the data. The
second weakens connections between units active together in the model's own samples.
The rule is simple, but the Gibbs chains needed far too many steps to forget their
starting point. This problem, called slow mixing, is what later methods target.

\paragraph{Restricted Boltzmann machines and contrastive divergence.}
A restricted Boltzmann machine (RBM) has a visible layer and a hidden layer with no
connections inside either layer \cite{smolensky1986,freund1991unsupervised}. The hidden
units are then independent given the visible units, so a whole layer resamples in one
matrix multiplication, and the sum over hidden configurations has a closed form. The
positive phase becomes exact and only the negative phase needs sampling.
\citet{hinton2002cd} supplied the shortcut used for the next decade. Contrastive
divergence (CD) starts the Gibbs chain at a data point, runs one full step in the original paper
($k$ steps in the later CD-$k$), and uses the result as the negative sample. The estimate is
biased, although the bias is usually small \cite{carreira2005}, and for binary RBMs the CD-1
update is not the gradient of any fixed objective \cite{sutskever2010convergence}. Later work
reduced the bias with chains kept alive across parameter updates (persistent CD)
\cite{tieleman2008pcd} and with parallel tempering \cite{desjardins2010tempered}.
Pseudolikelihood avoids sampling by replacing the joint density with a product of
one-dimensional conditionals \cite{besag1975}. \citet{hinton2012practical} collects
practical advice.

\paragraph{Images: from FRAME to deep EBMs.}
Computer vision reached the same training rule by another path. The FRAME model of
\citet{zhu1998frame} is the maximum-entropy density over images whose filter responses have the
same histograms as a given texture. It has the Gibbs form \eqref{eq:gibbs}, and maximum
likelihood adjusts its energy until histograms of images synthesized by Gibbs sampling match
the observed ones. In deep learning, stacking RBMs one layer at a time produced the deep belief
network \cite{hinton2006dbn}, an early success \cite{bengio2009learning} that was followed by
fully undirected variants \cite{salakhutdinov2009dbm}. Inference stayed costly, and
much research moved to directed models such as VAEs. Interest returned with the generative
ConvNet \cite{xie2016generative}, a deep successor of FRAME that uses a convolutional network
directly as the energy, a design that later image EBMs follow (Section~\ref{sec:training}).

\paragraph{Temperature under several names.}
Simulated annealing lowers $T$ toward $0$ to find minima \cite{kirkpatrick1983annealing}, with
a convergence guarantee only under a cooling schedule too slow for practice
\cite{geman1984gibbs}. Parallel tempering runs chains at several temperatures and swaps their
states \cite{hukushima1996exchange}. The noise levels of diffusion models \cite{song2019ncsn}
are a different device. Raising a density to the power $1/T$ keeps its peaks in place and
changes the mass under each, while adding Gaussian noise moves and merges the peaks.

\section{Training Without the Partition Function}
\label{sec:training}
\begin{figure}[t]
\centering
\includegraphics[max width=\linewidth]{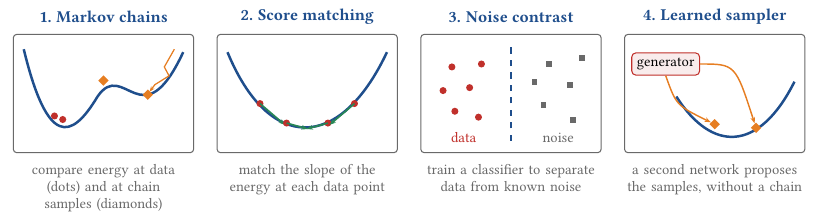}
\caption{Four routes around the partition function. Routes 1 and 4 keep the
maximum likelihood gradient \eqref{eq:mlgrad} and differ in the source of the
negative samples. Routes 2 and 3 replace the objective.}
\Description{Four small panels. Markov chains compare energies at data and at chain samples. Score matching matches slopes at data points. Noise contrast separates data from noise with a dashed boundary. A learned sampler shows a generator placing samples on an energy curve.}
\label{fig:objectives}
\end{figure}

Maximum likelihood needs the model average $\E_{\ptheta}[\gradtheta\Etheta]$. Each
method in this section replaces this average with a quantity that a computer can evaluate
directly. Figure~\ref{fig:objectives} shows four routes.
\begin{enumerate}
\item \textbf{Markov chains.} Keep \eqref{eq:mlgrad} and produce negatives with a
short chain (Section~\ref{sec:mcmc}).
\item \textbf{Score matching.} Replace the likelihood with a loss on the score, free of
$Z$ (Section~\ref{sec:sm}).
\item \textbf{Noise contrast.} Turn density estimation into a classification problem
whose solution recovers the energy and $\log Z$ (Section~\ref{sec:nce}).
\item \textbf{Learned samplers.} Keep the two phases and replace the chain with a
generator (Section~\ref{sec:amortized}).
\end{enumerate}
The first three routes are \emph{estimation principles}: each defines the quantity the
model is fitted to. The fourth is a \emph{mechanism} for producing negatives and serves
more than one principle. Table~\ref{tab:training} compares the methods on shared axes.

\subsection{Route One: Markov Chains}
\label{sec:mcmc}
The direct approach keeps \eqref{eq:mlgrad} and estimates the negative phase from
approximate samples. A Markov chain repeatedly applies a random change to its
current state. A well-designed chain visits configurations with frequencies matching a
target distribution once enough steps have passed, and MCMC methods use such chains as
samplers. For continuous inputs the standard chain is unadjusted Langevin dynamics,
which needs only the score:
\begin{equation}
\x_{t+1} = \x_t - \frac{\epsilon}{2}\,\gradx\Etheta(\x_t) + \sqrt{\epsilon}\;\beeta_t,
\qquad \beeta_t\sim\mathcal{N}(\bm{0},\Ident).
\label{eq:langevin}
\end{equation}
The update is gradient descent on the input plus Gaussian noise. The gradient term
moves the sample toward low energy. The noise lets it leave small basins and,
over many steps, visit regions in proportion to their probability. With small steps and
long runs, the distribution of the chain approaches $\ptheta$. A finite step size
leaves a small error. A Metropolis accept-reject test removes the error
\cite{roberts1996langevin}, but image EBM recipes usually omit the test.
Hamiltonian Monte Carlo takes long simulated moves and keeps the Metropolis
test, so its step size adds no bias \cite{duane1987hybrid,neal2011mcmc}.

\begin{example}
\label{ex:langevin}
Consider the one-dimensional energy $E(x)=x^2/2$, whose Gibbs density is a standard
Gaussian with variance $1$. Write a general step as $x'=(1-a)x+b\eta$, with drift $a$
and noise scale $b$. The stationary variance $v$ of this linear recursion solves
$v=(1-a)^2v+b^2$, so $v=b^2/(2a-a^2)$. The Langevin choice $a=\epsilon/2$,
$b=\sqrt{\epsilon}$ gives $v=1/(1-\epsilon/4)$. At $\epsilon=0.1$ the chain settles at
variance $1.026$, close to the correct value $1$. Now replace the noise
$\sqrt{\epsilon}\,\eta$ with $\epsilon\,\eta$ at $\epsilon=0.01$, an easy coding
error. Then $a=0.005$, $b=0.01$, and the stationary variance is $0.010$, one hundred
times too small. The chain then acts as a noisy optimizer.
\end{example}

\begin{algo}
\label{alg:train}
\textbf{Training a density energy with Langevin negatives.} Choose a noise scale $b$, a
temperature $T$, a chain length $K$, a batch size $n$, and a learning rate $\lambda$.\par
\textbf{1.} Set the drift $a=b^2/(2T)$. The Langevin update \eqref{eq:langevin} has $T=1$.\par
\textbf{2.} Draw $n$ data points $\x^+_i$ and $n$ starting points $\x^-_i$: fresh noise for
\emph{short-run} training, or the final states of the last update for \emph{persistent}
training.\par
\textbf{3.} Repeat $K$ times, with fresh Gaussian $\beeta_i$:
$\x^-_i\leftarrow\x^-_i-a\,\gradx\Etheta(\x^-_i)+b\,\beeta_i$.\par
\textbf{4.} Update $\btheta\leftarrow\btheta+\lambda\,\frac1n\sum_i
\big[\gradtheta\Etheta(\x^-_i)-\gradtheta\Etheta(\x^+_i)\big]$ and return to step 2.\par
\textbf{5.} Report which object was tested: the $K$-step chain, or the density
$\propto e^{-\Etheta/T}$.
\end{algo}

\paragraph{The deep image recipe.} \citet{xie2016generative} trained a convolutional
network (ConvNet) as an energy on images with Langevin negatives. The implicit
generation EBM (IGEBM) of \citet{du2019igebm} scaled this recipe
with three stabilizers: a replay buffer that stores past negatives and restarts a
small fraction of them from noise, spectral normalization of the network
\cite{miyato2018spectral}, and an $L_2$ penalty on energy values. Improved contrastive
divergence \cite{du2021improved} restored a gradient term earlier work had treated as
negligible. The joint energy-based model (JEM) \cite{grathwohl2020jem} built on the
softmax reading of
Section~\ref{sec:intro}. A $C$-class classifier defines a joint energy over inputs and
labels, and summing out the label gives an energy over inputs alone:
\begin{equation}
\Etheta(\x) = -\log\!\sum\nolimits_{y=1}^{C} e^{f_{\btheta}(\x)[y]} .
\label{eq:jem}
\end{equation}
Training this energy with \eqref{eq:mlgrad} next to the usual cross-entropy gives one
network that classifies, generates, and detects unusual inputs, with better calibration but
less stable training. JEM++ improves
stability with a better chain initialization and proximal updates
\cite{yang2021jempp}. 
\paragraph{What short chains learn.} Practical recipes run $20$ to $100$ Langevin steps
per parameter update, far too few to reach equilibrium on image energies.
\citet{nijkamp2019learning,nijkamp2020anatomy} showed what such training produces. The
chain, started from its initial distribution, acts as a generator, and training fits
this generator to the data. On their image benchmarks, short chains give realistic samples and
an energy whose long-run samples look nothing like data. Careful tuning can also yield energies
with realistic long-run samples, but such training is much harder.
\citet{agoritsas2023explaining} explain the first regime. Suppose that training with a fixed
chain, meaning one starting distribution, one update rule, and one number of steps, reaches a
zero gradient. The average energy gradients then agree between the data and the states of this
chain, so \eqref{eq:mlgrad} vanishes with $q_{\btheta,K}$ in place of $\ptheta$. Nothing in
this condition involves the equilibrium density, which in general has different averages. A
chain of twenty steps thus acts as a twenty-layer generator, and training makes \emph{this
generator} good. Whether the energy is also good is a separate question.

\begin{figure}[t]
\centering
\includegraphics[width=\linewidth]{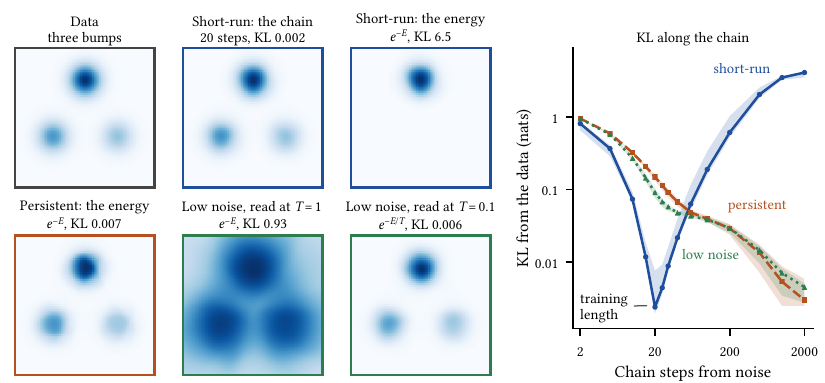}
\caption{One network, one data set, and Algorithm~\ref{alg:train} with $K=20$ in three
settings. Every density is computed on a grid, for the first of five seeds. The number in
each panel is the median KL divergence from the data over the seeds. Short-run training
starts every chain from uniform noise, and persistent training continues the chains. Low
noise is persistent training at $T=0.1$, whose energy is wrong when read at $T=1$ and
right when read at the temperature of the sampler. Colors are scaled to the maximum of each
panel. Last panel: the divergence of the chain
after a given number of steps from noise, with the median and the range over seeds.}
\Description{Six heat maps of densities over a square and one line plot. The data have three bumps. The short-run chain after 20 steps shows the same three bumps, while the density of the short-run energy is one spot. The persistent energy and the low-noise energy at its own temperature match the data. The low-noise energy read at temperature one is blurred. In the line plot the short-run curve falls until step 20 and then rises, and the other two curves keep falling.}
\label{fig:toy}
\end{figure}

\paragraph{An experiment with a known normalizer.} In two dimensions a grid gives
$\Ztheta$, the density, and the exact distribution of the chain after any number of steps.
We train a small network energy by Algorithm~\ref{alg:train} on three Gaussian bumps with
weights $0.5$, $0.3$, and $0.2$, always with $K=20$, over five random seeds
(Figure~\ref{fig:toy}, details in Section~S12). We measure the KL divergence
from the data. Short-run training gives a near-perfect generator: after $20$ steps from
noise, the median divergence of the chain is $0.002$. The density of the same energy has a
median divergence of $6.5$ and puts all but a negligible part of its mass on one bump, and
the chain drifts toward this density once the chain runs past step $20$. Persistent
training spends the same number of steps per update and learns the density, at $0.007$. The
two settings differ only in the starting points of the chains. With three times more updates, all
five seeds repeat the pattern, while the seed we had used to choose the settings becomes unstable (Table~S31).

\paragraph{Getting closer to equilibrium.} Several methods change the problem instead
of running longer chains. Neural transport MCMC samples in the latent space of a
pretrained normalizing flow, where the target is smoother and chains mix faster
\cite{nijkamp2022mcmc}. Jarzynski-weighted sampling attaches a weight to each Langevin
sample, so the weighted population estimates the gradient at the current parameters
despite slow mixing \cite{carbone2023jarzynski}. Diffusion recovery likelihood samples
only from conditional distributions close to unimodal \cite{gao2021recovery}
(Section~\ref{sec:diffusion}). For RBMs on discrete data, parallel trajectory tempering
exchanges states between models saved at different stages of training \cite{bereux2025fast}, and a later study keeps sampling close to equilibrium throughout training \cite{bereux2026equilibrium}.

\begin{pitfall}
\label{pit:noise}
\textbf{Mismatched noise.} For an unclipped update on an unbounded domain, a step
$\x'=\x-a\,\gradx\Etheta+b\,\beeta$ samples, in the small-step limit, at temperature
$T=b^2/(2a)$. The Langevin pair $a=\epsilon/2$,
$b=\sqrt{\epsilon}$ gives $T=1$. Drift $\epsilon$ with noise $\sqrt{\epsilon}$ gives
$T=1/2$. A value $T\ne1$ is not an error by itself. At equilibrium the negatives follow
$p_T\propto e^{-\Etheta/T}$, and the gradient of $\E_{\pdata}[\log p_T]$ is \eqref{eq:mlgrad}
with $p_T$ as the model, divided by $T$. Training then fits the density of $\Etheta/T$, as the low-noise runs of
Figure~\ref{fig:toy} do. Three things break this reading: chains far from equilibrium, a
loss term tying the scale of $\Etheta$ to $T=1$, and a later use of $\Etheta$ at $T=1$ in a
likelihood or a composition. The first is a real danger at low $T$, where a chain
behaves like gradient descent and rarely crosses between modes
(Section~\ref{sec:settings}).
\end{pitfall}

\subsection{Route Two: Score Matching}
\label{sec:sm}
\citet{hyvarinen2005} started from a simple fact. Two smooth positive densities on a
connected domain are equal exactly when their scores are equal, because equal scores
fix each log-density up to one constant and normalization removes the constant. Score
matching therefore fits $\btheta$ by matching the score of the model to the score of
the data. The natural loss is the \emph{Fisher divergence}, the mean squared difference
between the two score vectors at data points,
\begin{equation*}
J(\btheta)=\tfrac12\,\E_{\pdata}\big[\|\stheta(\x)-\gradx\log\pdata(\x)\|^2\big].
\end{equation*}
The data score is unknown, so $J$ looks impossible to evaluate. Integration by parts
moves the derivative from the unknown density onto the model. In one dimension the
calculation takes one line. Expanding the square leaves the cross term
$-\E_{\pdata}[\stheta\,(\log\pdata)']$, and
\begin{equation*}
\int \pdata(x)\,\stheta(x)\,\big(\log\pdata(x)\big)'\dd x
=\int \stheta(x)\,\pdata'(x)\dd x
=-\int \pdata(x)\,\stheta'(x)\dd x ,
\end{equation*}
because $p\,(\log p)'=p'$ and the boundary term $\stheta\,\pdata$ vanishes at infinity.
The unknown data score has disappeared. In $d$ dimensions the same step gives
\begin{equation}
J_{\mathrm{ISM}}(\btheta) = \E_{\pdata}\Big[ \tfrac{1}{2}\|\stheta(\x)\|^2
+ \operatorname{tr}\!\big(\gradx \stheta(\x)\big)\Big] + \text{const}.
\label{eq:ism}
\end{equation}
The first term asks for a small score at data points, which places data near stationary
points of the energy. The second term asks for a negative divergence of the score around the
data, which makes the energy curve upward there, so data end up near minima and not near
peaks. Training needs neither $Z$ nor any model
sample. The derivation requires $\pdata\,\stheta\to0$ at infinity
\cite{hyvarinen2005}, and bounded domains need boundary corrections.

Three practical problems shaped later work. The trace in \eqref{eq:ism} costs $d$
backward passes for a $d$-dimensional input, and sliced score matching replaces the
trace with random projections \cite{song2020sliced}. The loss also leaves the score
unconstrained where the data density is zero, so the energy far from data is whatever
the network extrapolates. Most important, data concentrated near a low-dimensional set
have no well-defined score in the full space \cite{song2019ncsn}.

\paragraph{Denoising score matching.} \citet{vincent2011connection} showed how added noise turns score matching into a regression with no second derivatives. The noised density also has a score everywhere, which repairs the third problem. Corrupt each data point as
$\tilde{\x}=\x+\sigma\beeta$ with $\beeta\sim\mathcal{N}(\bm{0},\Ident)$. Fitting the
score of the noised data is equivalent to the regression
\begin{equation}
J_{\mathrm{DSM}}
= \tfrac{1}{2}\E_{\x,\tilde{\x}}
\Big[\big\| \stheta(\tilde{\x}) - \tfrac{\x - \tilde{\x}}{\sigma^{2}} \big\|^{2}\Big],
\label{eq:dsm}
\end{equation}
where the target points from the noisy sample back toward its clean source. Each step
is ordinary supervised learning: sample data, add noise, regress. The minimizer is the
score of the noised density $q_\sigma$, not of $\pdata$. The noised density is positive
everywhere, so its score exists everywhere, and the loss provides a learning signal
within a few $\sigma$ of the data. Tweedie's formula links this score to the best
denoiser, $\E[\x\,|\,\tilde{\x}]=\tilde{\x}+\sigma^2\nabla_{\tilde{\x}}\log
q_\sigma(\tilde{\x})$ \cite{efron2011tweedie}. A denoiser trained with
squared error on Gaussian noise therefore estimates a score.

\begin{example}
\label{ex:sm}
Fit the energy $E_\theta(x)=\theta x^2/2$ to data with mean $0$ and variance $4$. The
score is $-\theta x$ and its derivative is $-\theta$, so \eqref{eq:ism} becomes
$J(\theta)=\tfrac12\theta^2\cdot4-\theta=2\theta^2-\theta$. The minimum sits at
$\theta=1/4$, and the fitted density is a Gaussian with the correct variance
$1/\theta=4$. No step used $Z$ or a model sample. Denoising score matching with $\sigma=1$
fits the noised data instead, whose variance is $4+1=5$, and returns $\theta=1/5$.
\end{example}

\begin{pitfall}
\label{pit:modes}
\textbf{Score matching sees mode weights poorly.} Take two densities that place
$90\%$ and $10\%$, or $10\%$ and $90\%$, of their mass on the same two well-separated
bumps. Their scores differ only in the gap between the bumps, where data are rare, so the
Fisher divergence between them is close to zero. With finite data and compute, a score-matched model often learns the
shape of each mode and the wrong balance between modes. \citet{koehler2023statistical} tie
the loss in statistical efficiency against maximum likelihood to the isoperimetric constant
of the data, a number that grows when little probability lies between large parts of the
mass, as between distant modes. Training over several noise scales widens the region where
the weights matter \cite{song2019ncsn}, and Section~\ref{sec:diffusion} builds on this
remedy.
\end{pitfall}

\subsection{Route Three: Noise Contrast}
\label{sec:nce}
Noise-contrastive estimation (NCE) turns density estimation into binary classification
\cite{gutmann2010nce,gutmann2012nce}. Choose a noise distribution $p_n$ that is easy
to sample and to evaluate, such as a Gaussian, and draw $\nu$ noise samples for every
data sample. Train a logistic classifier to separate data from noise, with its logit
restricted to the form
\begin{equation*}
G(\x)=-\Etheta(\x) - c - \log\nu - \log p_n(\x),
\end{equation*}
where $c$ is one extra learned scalar. The best classifier has logit
$\log\pdata(\x)-\log(\nu p_n(\x))$, the log-odds of the two classes. Equating the two
expressions gives $e^{-\Etheta(\x)-c}=\pdata(\x)$. When the model class contains the
data density and the noise is positive wherever the data are, the optimum recovers the
data density, and the learned scalar equals $c=\log\Ztheta$. Under these assumptions and two regularity conditions, uniform convergence of the sample objective and a full-rank Fisher-type matrix, NCE is consistent \cite{gutmann2012nce}.

\begin{intuition}
A network has no direct way to report the density of the data at a point. It can, however,
learn to tell whether a point looks real or drawn from a Gaussian, and its
answer, written as log-odds, equals the log-ratio of the data density to the Gaussian
density. The Gaussian density is known, so the data density follows.
\end{intuition}

\begin{example}
\label{ex:nce}
Take the three states of Example~\ref{ex:threestate}, data frequencies $0.5$, $0.3$, and
$0.2$, uniform noise $p_n=1/3$, and $\nu=1$. The best classifier reports odds of data
against noise of $0.5/(1/3)=1.5$ in the first state and $0.9$ and $0.6$ in the other two.
Multiplying each odds by the known $1/3$ returns the data frequencies. Fixing the first
energy at $0$ makes the learned scalar $-\log0.5=0.693$ and the other energies
$-\log0.3-0.693=0.511$ and $-\log0.2-0.693=0.916$. The scalar is $\log Z$, since
$1+e^{-0.511}+e^{-0.916}=2$ and $\log2=0.693$.
\end{example}

\paragraph{Where NCE struggles.} Poor overlap between noise and data leaves the estimate
consistent but costs efficiency. When the two barely overlap, classification becomes too
easy, as for digit images against Gaussian noise. Matching the mean and the covariance of the
data with one Gaussian is not enough. Even for a simple product distribution the loss can be nearly flat around its
optimum, and the error at a given sample size then grows exponentially with the dimension \cite{lee2023pitfalls}. A near-perfect
classifier still gives a poor ratio estimate, the error falls only slowly as samples grow
\cite{rhodes2020telescoping}, and the energy receives little gradient while the loss looks
healthy. Three remedies followed: noise built by perturbing real data \cite{ceylan2018conditional},
noise learned by a normalizing flow \cite{gao2020flowcontrastive}, and intermediate
distributions whose easier ratios multiply to the target ratio
\cite{rhodes2020telescoping}. On the Penn Treebank, binary NCE trained a neural language model more than ten times faster than
maximum likelihood without loss of quality \cite{mnih2012fast}.

\paragraph{Ranking NCE\@.} A ranking variant replaces the binary question with a
multiple-choice one: among one data point and $N-1$ noise points, which is real?
\citet{ma2018noise} proved this variant consistent for conditional models over finite
label sets. The variant also equals contrastive divergence with a particular kernel, or
maximum likelihood with conditional importance sampling \cite{olmin2024connection}, so
Routes One and Three meet here. Section~\ref{sec:infonce} shows that
InfoNCE \cite{oord2018cpc}, the loss behind contrastive representation learning, is
ranking NCE with the batch as the noise, once the noise density enters the score.

\subsection{Route Four: Learned Samplers}
\label{sec:amortized}
The fourth route keeps the two phases of \eqref{eq:mlgrad} and replaces the Markov
chain with a trained generator. \citet{kim2016deep} train a generator $p_g$ to
minimize $\KL(p_g\|\ptheta)$ with an entropy term against collapse of the generator,
and later work made the recipe faster and more stable \cite{grathwohl2021nomcmc}. For
discrete data, a generative flow network builds each sample step by step
and supplies negatives for the energy update \cite{zhang2022ebgfn}. Training then avoids long
chains, and the generator later samples without one, but any mismatch between the generator and
the current model biases the gradient, as a finite chain does. A trained GAN allows a similar
reading: its discriminator scores configurations \cite{zhao2017ebgan}, and Langevin sampling in the
latent space improves generation \cite{che2020residual}.

One pattern recurs: an easy base distribution multiplied by a learned energy term. The
base is an autoregressive language model for text \cite{deng2020residual}, a VAE for
images \cite{xiao2021vaebm}, and a simple prior in a latent space
\cite{pang2020latent}. In cooperative networks a generator proposes, a few Langevin steps on
the energy refine the proposal, and the generator learns to reproduce the result
\cite{xie2018cooperative}.

\subsection{Other Objectives and a Comparison}
\label{sec:otherobj}
Two further objectives avoid sampling. Learned Stein discrepancies train a critic
network that compares model and data through the score of the model and needs no
negatives \cite{grathwohl2020lsd}. Energy discrepancy perturbs each data point with a
noise kernel and compares the energy there with a smoothed energy at the
perturbed point \cite{schroder2023energy}. The normalizer cancels in the difference,
and the loss approaches score matching for small noise and maximum likelihood for
large noise. Its guarantee needs exact expectations, a positive data density, and noise
that connects all inputs, as Gaussian noise does. With finitely many perturbed points the loss is biased.

\paragraph{Limits of the guarantees.} Table~\ref{tab:training} places the methods side by
side, grouped by the object they train. Its guarantee column refers to an idealized setting:
the model class contains the target, every expectation is exact, and the optimizer finds the
global optimum. Score matching then recovers the mode masses in the limit
\cite{hyvarinen2005}, but finite data show a shift of mass between separated modes only
weakly (Pitfall~\ref{pit:modes}). NCE stays consistent for any noise that is positive wherever
the data density is positive \cite{gutmann2012nce}, but poor overlap raises its variance. The
table does not rank methods across data sets or compute budgets.

\begin{table}[p]
\caption{Training methods across objects on shared axes. Italic rows name the object
and its normalization status. A guarantee refers to the estimator with exact
expectations in a model class containing the target. Energies are identified only up to a constant. Costs are per
update, with $K$ chain steps and input dimension $d$.}
\label{tab:training}
\centering
\footnotesize
\setlength{\tabcolsep}{3pt}
\begin{tabularx}{\textwidth}{L{2.55cm}L{2.0cm}L{1.9cm}L{2.25cm}L{1.55cm}Y}
\toprule
Method & What the loss fits & Negatives or corruption & Guarantee & Cost & Typical failure and remedy \\
\midrule
\multicolumn{6}{@{}l}{\textit{Density energies: $p\propto e^{-E}$, with $Z$ intractable for most neural energies}} \\
Maximum likelihood with chains \cite{hinton2002cd,du2019igebm} & $\KL(\pdata\|\ptheta)$ & chain samples from data, a buffer, or noise & consistent with exact model samples & $K$ input gradients & good short-run samples do not show that the chain targets $\ptheta$ \cite{nijkamp2020anatomy} \\\addlinespace[2pt]
Score matching \cite{hyvarinen2005,song2020sliced} & Fisher divergence to $\pdata$ & data only & consistent for a positive, identifiable model & $d$ backward passes, fewer if sliced & weak finite-sample signal for mode weights. Several noise scales \\\addlinespace[2pt]
Denoising score matching \cite{vincent2011connection} & Fisher divergence to $q_\sigma$ & noise on data & score of $q_\sigma$, not of $\pdata$ & one backward pass & bias from $\sigma>0$. Several noise scales \\\addlinespace[2pt]
NCE \cite{gutmann2010nce,gutmann2012nce} & a classifier of data against $p_n$ & samples from a known $p_n$ & consistent, and estimates $\log Z$ & noise sampling & high error with easily separated noise. Better noise (Section~\ref{sec:nce}) \\\addlinespace[2pt]
Energy discrepancy \cite{schroder2023energy} & energy at data against smoothed energy & perturbed data & unique minimizer, $-\log\pdata$ plus a constant & several energy evaluations & high variance, or data on a low-dimensional set \\\addlinespace[2pt]
Recovery likelihood \cite{gao2021recovery} & conditional likelihood per noise level & short conditional chains & consistent per level with exact samples & short chains per level & poorly chosen noise schedule \\\addlinespace[2pt]
Learned sampler \cite{kim2016deep,grathwohl2021nomcmc} & $\KL(\pdata\|\ptheta)$ with generated negatives & a trained generator & none if the generator differs from $\ptheta$ & generator pass & generator and energy drift apart \\\addlinespace[2pt]
\multicolumn{6}{@{}l}{\textit{Conditional energies: $e^{-E(\x,\y)}$ normalized over the outputs $\y$ only, or not at all}} \\
Conditional likelihood \cite{lafferty2001crf} & $\KL$ between conditionals & all outputs, in an exact sum & consistent for an identifiable model & a sum over outputs & sum infeasible for large or loopy output sets \\\addlinespace[2pt]
Margin and inference losses \cite{tsochantaridis2005,belanger2016spen} & correct output below competitors & inferred outputs & none for a density & inference per update & outputs never found stay unconstrained \\\addlinespace[2pt]
\multicolumn{6}{@{}l}{\textit{Score field: no $Z$, and an energy only for a gradient field}} \\
Noise-level denoising \cite{song2021sde} & weighted Fisher divergence to every $q_\sigma$ & noise at every level & each noisy score, not an energy & one backward pass & energy and samples disagree at small noise \cite{plainer2025consistent} \\\addlinespace[2pt]
\multicolumn{6}{@{}l}{\textit{Representation energies: no normalized density}} \\
InfoNCE \cite{oord2018cpc} & log ratio of $p(\y|\x)$ to $q(\y)$, up to $c(\x)$ & batch or queue & this ratio, for unrestricted logits (Prop.~\ref{prop:infonce}(b)) & $N$ scores per anchor & dependent or stale negatives \\\addlinespace[2pt]
Joint embedding \cite{grill2020byol} & agreement between views & views only & none for a density & two passes per view & collapse (Table~\ref{tab:ssl}) \\
\bottomrule
\end{tabularx}
\end{table}
\section{Diffusion Models in Energy Terms}
\label{sec:diffusion}
Diffusion models share the score with EBMs but change the learned object: a score at many
noise levels replaces one energy. A single score learned at small noise fails for
three reasons \cite{song2019ncsn}. Real data concentrate near low-dimensional sets, so
a chain started from random noise begins where the learned score was never trained.
Langevin chains move slowly between distant modes, and score matching weighs distant
modes poorly (Section~\ref{sec:sm}).

\begin{figure}[t]
\centering
\includegraphics[max width=\linewidth]{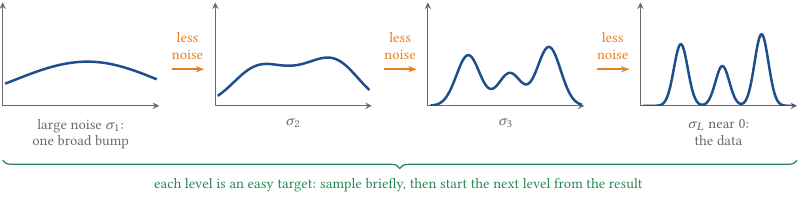}
\caption{A sequence of noise levels. At a large noise scale the noised data density is
one broad bump. Each smaller scale sharpens the target, and the samples of one level
start the chain of the next. At the smallest scale the target is close to the data
density.}
\Description{Four density curves from left to right as the noise scale shrinks: one broad bump, a flat curve with two humps, three overlapping bumps, and three sharp peaks.}
\label{fig:bridge}
\end{figure}

\paragraph{Many noise levels.} \citet{song2019ncsn} train a noise-conditional score
network (NCSN) $\mathbf{s}_{\btheta}(\x,\sigma)$ at a geometric sequence of noise scales
and sample by
\emph{annealed} Langevin dynamics. Sampling starts at the largest scale, where the
noised density is close to one Gaussian bump. The chain then moves to smaller scales, where
the target sharpens toward the data (Figure~\ref{fig:bridge}). Each level is easy to sample,
because the samples of one level start the chain of the next. The
hard sampling problem thus becomes a sequence of easy ones, as in annealed importance
sampling (Section~\ref{sec:whyhard}).

\paragraph{Discrete time.} Diffusion probabilistic models \cite{sohl2015} and denoising diffusion probabilistic models (DDPM) \cite{ho2020ddpm} corrupt data by a Gaussian forward chain and learn a reverse process. DDPM fixes the schedule and writes the corruption in closed form as $\x_t = \sqrt{\bar\alpha_t}\,\x_0 + \sqrt{1-\bar\alpha_t}\,\bepsilon$ with Gaussian $\bepsilon$. After simplification the training loss is
a regression on the added noise,
\begin{equation}
J_{\mathrm{DDPM}} = \E_{t,\x_0,\bepsilon}
\big[ w_t\,\| \bepsilon_{\btheta}(\x_t, t) - \bepsilon \|^2 \big].
\label{eq:ddpm}
\end{equation}
The score of the noised density at level $t$ equals
$-\E[\bepsilon\,|\,\x_t]/\sqrt{1-\bar\alpha_t}$, so the best noise predictor is a
rescaled score. Summed over the noise levels with weights $w_t$, \eqref{eq:dsm} becomes \eqref{eq:ddpm}.

\begin{intuition}
A diffusion model is a set of denoisers, one per noise level, and the output of each
denoiser, after rescaling, gives a score. Generation starts from pure noise and takes small
steps along the score toward cleaner images. No step needs the partition function.
\end{intuition}

\paragraph{Continuous time.} With infinitely many noise levels the corruption runs in continuous
time \cite{song2021sde}. A \emph{stochastic differential equation} (SDE) describes such a motion:
in each short interval the sample moves by a small drift plus fresh Gaussian noise, as in one
Langevin step \eqref{eq:langevin}. Run backward, the process turns noise into data, and the
score is the only unknown part of its drift. The score also gives an \emph{ordinary differential
equation} (ODE), a motion with a drift and no noise. With the exact score this
\emph{probability flow ODE} produces the same distribution as the SDE at every time. It moves
each point along one fixed path, so it is an invertible map from noise to data, a normalizing
flow in continuous time, and its change of volume gives a likelihood
\cite{chen2018neural}.

\paragraph{Conservative fields.} One point separates diffusion models from EBMs in the strict
sense. A learned score is a vector field, and a vector field need not be the gradient
of any scalar function. Building the field as $-\gradx\Etheta$ guarantees a gradient
field, also called a conservative field. This property is neither necessary nor sufficient
for exact sampling. What matters is that the field has, in a suitable decomposition, a
conservative component equal to the true score \cite{horvat2024gauge}. Both choices have a price: the
constraint restricts the architecture, and free fields far from conservative sometimes lose
performance \cite{chao2023investigating}. Four questions therefore stay separate:
whether a potential exists, whether it is accessible, whether its normalizer
is finite, and whether its density matches the output of the sampler.

\paragraph{Flow matching.} Flow matching regresses a velocity instead of a score
\cite{lipman2023flow}. In the simplest case, draw Gaussian noise
$\x_0\sim\mathcal{N}(\bm{0},\Ident)$ and an independent data point $\x_1$, set
$\x_t=(1-t)\x_0+t\,\x_1$, and predict $\x_1-\x_0$ from $\x_t$ with squared error. The best
predictor $\bm{u}_t$ defines an ordinary differential equation carrying noise at $t=0$ to
data at $t=1$. For this path the velocity and the score $\nabla\log p_t$ of the density of
$\x_t$ carry the same information: Tweedie's formula turns the average of $\x_0$ given
$\x_t$ into a score, and substitution (Section~S3.7) gives
\begin{equation}
\bm{u}_t(\x)=\frac{\x+(1-t)\,\nabla\log p_t(\x)}{t},\qquad 0<t<1 .
\label{eq:flow}
\end{equation}
A flow-matching model with Gaussian noise is therefore a score model in other coordinates.
The four questions above apply unchanged.

\begin{example}
\label{ex:flow}
Let the data be $x_1\sim\mathcal{N}(0,4)$ and take $t=\tfrac12$. Then $x=(x_0+x_1)/2$ has
variance $(1+4)/4=1.25$, and its score is $-x/1.25=-0.8x$. Regression predicts $x_1-x_0$ from
$x$. The two have covariance $(4-1)/2=1.5$, so the best prediction is $(1.5/1.25)\,x=1.2x$.
Equation \eqref{eq:flow} gives the same velocity from the score: $(x-\tfrac12\cdot0.8x)/\tfrac12=1.2x$.
At $x=1$ the score points toward the peak of $p_t$ at $0$ and the velocity points outward,
since the data are wider than the noise.
\end{example}

\paragraph{Guidance adds energies.} Classifier guidance adds
$\gamma\gradx\log p(y|\x_t)$ to the score \cite{dhariwal2021diffusion}, and
classifier-free guidance extrapolates from an unconditional score through a conditional one
\cite{ho2022classifier}. In energy terms both methods add scaled energies. At $\gamma=1$ with
exact components, the guided field is the score of the conditional density by Bayes'
rule. For other values of $\gamma$, and for any sum of scores at nonzero noise, the
field is the score of a product of noised densities. This product generally differs
from the noised version of the intended product (Example~\ref{ex:compose}), so reaching the
intended target needs a correction such as MCMC \cite{du2023reduce}.

\paragraph{Explicit energies return.} Diffusion recovery likelihood learns an energy
at each noise level by maximizing the conditional likelihood of a cleaner sample given
its noisier version \cite{gao2021recovery}. By Bayes' rule the Gaussian corruption adds a quadratic
term to the energy of the cleaner sample, which makes the target close to unimodal for small
noise steps, so short chains suffice. A cooperative version learns a starting point for the chain
of each level and lowers the Fr\'echet inception distance (FID, lower is better) on CIFAR-10
from $9.58$ to $4.31$ \cite{zhu2024cooperative}. An energy costs little quality when its network
is chosen well: \citet{salimans2021should} report on CIFAR-10 an FID
of $6.5$ for an unconstrained score U-Net and $6.8$ for an energy built from the same
network. Dual score matching trains an energy
network on two scores, one in the input and one in the noise level, and reaches a
negative log-likelihood on ImageNet $64\times64$ comparable to the state of the art
\cite{guth2025learning}. These
methods give access to an energy for particular models. None makes an arbitrary score network
conservative. Table~\ref{tab:diffusion} grades each link.

\begin{table}[t]
\caption{Links between diffusion models and energies, graded by the rule of
Section~\ref{sec:scope}: I identity, S special case, A analogy.}
\label{tab:diffusion}
\centering
\footnotesize
\setlength{\tabcolsep}{4pt}
\begin{tabularx}{\textwidth}{L{5.0cm}L{0.75cm}Y}
\toprule
Link & Grade & Condition, or where the equality fails \\
\midrule
Score of an explicit energy, $\gradx\log p=-\gradx E$ & I & $E$ differentiable and $Z$ finite \\\addlinespace[2pt]
Best noise predictor and $-\sqrt{1-\bar\alpha_t}$ times the score of the noised density & I & Gaussian corruption and the exact conditional mean \cite{vincent2011connection,efron2011tweedie} \\\addlinespace[2pt]
DDPM loss \eqref{eq:ddpm} and denoising score matching \eqref{eq:dsm} & S & after summing \eqref{eq:dsm} over the schedule with the weights $w_t$ \cite{ho2020ddpm,song2021sde} \\\addlinespace[2pt]
Flow-matching velocity and the right side of \eqref{eq:flow} & I & Gaussian $\x_0$ independent of $\x_1$, the linear path, and $0<t<1$ \cite{lipman2023flow} \\\addlinespace[2pt]
Score learned by a free network and the gradient of an energy & A & a free vector field need not be conservative. Building it as $-\gradx\Etheta$ removes this failure, yet the field can still miss the true score \cite{salimans2021should} \\\addlinespace[2pt]
Probability flow ODE likelihood and the density of the learned flow & I & exact integration. The stochastic sampler driven by the same field can have another density \cite{song2021sde} \\\addlinespace[2pt]
Recovery likelihood and the exact reverse step & S & after the choice of Gaussian corruption and one energy per noise level. Both are then the energy of the cleaner sample plus a quadratic term \cite{gao2021recovery} \\\addlinespace[2pt]
Annealed Langevin and annealed importance sampling & A & both pass through intermediate distributions, but annealed Langevin carries no weights and estimates no $Z$ \cite{song2019ncsn,neal2001ais} \\\addlinespace[2pt]
Classifier-guided field at $\gamma=1$ and the score of the class-conditional density & I & exact score and exact noise-level classifier of the same joint distribution \cite{dhariwal2021diffusion} \\\addlinespace[2pt]
Guided field at $\gamma\ne1$, or a sum of scores at nonzero noise, and the score of the noised product & A & the field is the score of the product of the noised densities, which generally differs \cite{ho2022classifier,du2023reduce} \\
\bottomrule
\end{tabularx}
\end{table}

\section{Self-Supervised Learning in Energy Terms}
\label{sec:ssl}
The joint-embedding methods of self-supervised learning fit no density over inputs, yet
read naturally in energy terms \cite{lecun2022path}. A joint-embedding architecture encodes
two related inputs with encoders $f_{\bphi}$ and $f_{\bphi'}$ and defines the energy as
a distance between the embeddings,
\begin{equation}
E(\x, \x') \;=\; D\big(f_{\bphi}(\x),\, f_{\bphi'}(\x')\big),
\label{eq:jea}
\end{equation}
low for compatible pairs, such as two crops of one image, and high otherwise. Training
on compatible pairs alone lowers \eqref{eq:jea} on positives and has a trivial optimum:
map every input to the same point \cite{lecun2007tutorial}. The distance is then zero
everywhere and the representation is useless, a failure known as
\emph{collapse}. Each family of self-supervised methods adds its own mechanism
against collapse, and these mechanisms play a role analogous to the negative phase in
\eqref{eq:mlgrad}.

Collapse has two forms (Figure~S8). In complete collapse every
embedding is the same vector, and the variance of each embedding dimension reveals the
problem. In dimensional collapse the embeddings occupy a low-dimensional subspace, a
failure observed even in training with explicit negatives \cite{jing2022dimensional}. The effective rank of the embeddings detects it \cite{garrido2023rankme}.

\paragraph{Four mechanisms against collapse.} \emph{Contrastive} methods supply
explicit negatives through the InfoNCE loss of contrastive predictive coding (CPC)
\cite{oord2018cpc}, a softmax classification of the true partner among other
candidates. SimCLR draws the negatives
from a large batch \cite{chen2020simclr} and MoCo from a queue of past
embeddings \cite{he2020moco}. \citet{wang2020understanding} show that the loss splits, for
many negatives, into an alignment term and a uniformity term, close analogues of the
positive and negative phases. \emph{Distillation} methods drop negatives and rely on a
predictor network and a stop-gradient, which treats the target embedding as a constant during
backpropagation \cite{grill2020byol,chen2021simsiam}, with theory
for simplified settings explaining why collapse is avoided \cite{tian2021understanding}.
\emph{Regularization} methods constrain statistics of the embeddings directly, through
cross-correlation \cite{zbontar2021barlow} or through variance and covariance terms
\cite{bardes2022vicreg}. Clustering \cite{caron2020unsupervised} and self-distillation
with centering \cite{caron2021dino,oquab2023dinov2} are related. \emph{Masked} modeling
predicts hidden parts of the input. The targets are pixels \cite{he2022mae,xie2022simmim},
tokens from a frozen tokenizer \cite{bao2022beit}, or features from a slowly updated
teacher network \cite{zhou2022image,baevski2022data2vec}. Fixed pixel or token targets rule
out a constant solution and give the loss a plain energy reading, in which the energy scores a
hidden part $\y$ against the visible part $\x$. Squared or absolute error is the negative
log-density of a Gaussian or Laplace model with fixed scale around the prediction, and token
prediction is a softmax over a finite vocabulary. Both are conditional maximum likelihood with a known normalizer.

\subsection{InfoNCE as Ranking NCE}
\label{sec:infonce}
Here a self-supervised loss equals an EBM estimator in a precise sense. Take an anchor
$\x$, its positive partner $\y_0$, and $N-1$ candidates $\y_1,\dots,\y_{N-1}$ drawn
independently from a proposal distribution $q$. For a similarity $s$ and a temperature
$\tau$, define the logit $\ell(\x,\y)=s(\x,\y)/\tau=-E(\x,\y)$. The probability of
picking the right partner is a softmax over the candidates,
\begin{equation}
p(0\,|\,\x,\y_{0:N-1})=\frac{e^{\ell(\x,\y_0)}}{\sum_{j=0}^{N-1}e^{\ell(\x,\y_j)}} ,
\label{eq:infonce}
\end{equation}
and its negative logarithm is the InfoNCE loss \cite{oord2018cpc}. Ranking NCE
\cite{ma2018noise} applies the same softmax to a corrected logit
$g(\x,\y)-\log q(\y)$, for a model score $g$. The correction accounts for how often the
proposal produces each candidate.

\begin{example}
Take one anchor, one positive, two negatives, and $\tau=0.1$. With cosine similarities
$0.8$ for the positive and $0.2$ and $0.1$ for the negatives, the logits are $8$, $2$,
and $1$. The softmax puts $0.997$ on the positive and the loss is $0.003$. These
negatives are too easy to teach much. If a hard negative at similarity $0.75$ replaces the
first one, the logits become $8$, $7.5$, and $1$, the probability
of the positive drops to $0.62$, and the loss rises to $0.47$. Hard negatives carry most of
the learning signal, one reason large batches and queues help.
\end{example}

\begin{proposition}[InfoNCE and ranking NCE]
\label{prop:infonce}
Fix an anchor $\x$. Draw the positive $\y_0\sim p(\y\,|\,\x)$, and draw
$\y_1,\dots,\y_{N-1}$ independently from a fixed proposal $q$, independent of $\y_0$,
with $q>0$ wherever $p(\cdot\,|\,\x)>0$. InfoNCE uses the logit $\ell$ in
\eqref{eq:infonce}, and ranking NCE uses $g-\log q$.\par
\textup{(a)} \emph{Algebra.} For any $q$, InfoNCE with logit $\ell$ equals ranking NCE
with score $g=\ell+\log q$. The correction cancels only when $\log q$ takes one value on
every candidate, a condition on the density $q$ and not on the random position of the
positive.\par
\textup{(b)} \emph{Population optimum.} Over unrestricted logits, and where
$p(\y\,|\,\x)>0$, the expected InfoNCE loss is minimized by $\ell^*(\x,\y)=\log\big(p(\y\,|\,\x)/q(\y)\big)+c(\x)$, for any
function $c$. Where $p(\y\,|\,\x)=0<q(\y)$, the optimal logit is $-\infty$, approached
by finite logits and never attained.\par
\textup{(c)} \emph{Consistency.} With finite input and label sets, independent training
pairs, noise probabilities above zero, a realizable and identifiable model continuous in
its parameters, and maximizers inside a compact parameter set, ranking NCE gives
consistent parameter estimates for each fixed $N\ge2$ \cite{ma2018noise}. More
negatives narrow the asymptotic efficiency gap only under further conditions, with no
guarantee at every finite budget.
The theorem does not cover continuous embeddings or dependent in-batch negatives. Adding
$\log q$ to a restricted class of logits need not stay inside the class, so (a)
transfers no guarantee between the two parameterizations.\par
\textup{(d)} \emph{Practice.} In-batch negatives in SimCLR make $q$ close to the
marginal $p(\y)$, so $\ell^*$ estimates the pointwise mutual information, but the two
views of each image make the candidates dependent \cite{chen2020simclr}. A MoCo queue
holds keys from older encoders \cite{he2020moco}. Let the stored key vector itself be the
candidate $\y$. One function then scores all candidates, the inner product with the query, and $q$ is
the distribution of the stored keys. The learned ratio mixes in the drift between the current
and the older encoders. Hard-negative mining makes $q$ depend on $\x$ and shifts
the learned ratio to $\log p(\y\,|\,\x)/q(\y\,|\,\x)$.
\end{proposition}
\noindent\emph{Proof sketch.} For (a), substitute $g=\ell+\log q$ term by term. For
(b), given the unordered candidate set, the positive sits at position $k$ with
probability proportional to $p(\y_k\,|\,\x)/q(\y_k)$, and the cross-entropy is minimal
when the softmax matches this posterior \cite{oord2018cpc}. Part (c) restates Theorem 4.2 of \citet{ma2018noise} under their Assumptions 2.1 and 4.1--4.3, and (d) applies (b) to each sampling scheme. The S label
in Table~\ref{tab:ssl} records (a), the form of the loss, and not a consistency
guarantee for SimCLR or MoCo.

The rows of Table~\ref{tab:ssl} marked A fail on one side of \eqref{eq:mlgrad}. In the first
group the target comes from the network itself, behind a stop-gradient, so no average over
fixed data appears. BYOL, for example, reaches zero loss with a constant encoder, and because of
its stop-gradient, training does not descend one fixed objective in all parameters. In the
second group one fixed loss trains all parameters, but it contains no normalized model, so the
second average in \eqref{eq:mlgrad} has no counterpart. VICReg and LeJEPA belong here.

\begin{table}[t]
\caption{Self-supervised methods read as energy shaping. Attraction plays the role of a
positive phase. Link grades the relation of the loss to an EBM estimator by the rule of
Section~\ref{sec:scope}. S$^{r}$: ranking NCE (Section~\ref{sec:infonce}), a statement about
the form of the loss only. S$^{k}$: conditional maximum likelihood with a known normalizer.
A$^{t}$: the target comes from the network itself, behind a stop-gradient. A$^{n}$: one fixed loss
without a normalized model.}
\label{tab:ssl}
\centering
\footnotesize
\setlength{\tabcolsep}{3.5pt}
\begin{tabularx}{\textwidth}{L{3.9cm}L{1.75cm}L{2.7cm}YL{0.6cm}}
\toprule
Method & Family & Attraction & Mechanism against collapse & Link \\
\midrule
CPC and InfoNCE \cite{oord2018cpc} & contrastive & positive pairs & softmax over in-batch negatives & S$^{r}$ \\
SimCLR \cite{chen2020simclr} & contrastive & two augmented views & negatives from a large batch & S$^{r}$ \\
MoCo \cite{he2020moco} & contrastive & two augmented views & negatives from a queue of past embeddings & S$^{r}$ \\
BYOL, SimSiam \cite{grill2020byol,chen2021simsiam} & distillation & predict the other view & predictor network, stop-gradient, slow teacher (BYOL) & A$^{t}$ \\
SwAV \cite{caron2020unsupervised} & clustering & shared cluster assignments & equal use of all clusters & A$^{t}$ \\
DINO, DINOv2 \cite{caron2021dino,oquab2023dinov2} & distillation & match the teacher output & centering and sharpening of the teacher output (DINOv2: Sinkhorn-Knopp normalization and a KoLeo term) & A$^{t}$ \\
Barlow Twins \cite{zbontar2021barlow} & regularization & diagonal of the cross-correlation to one & off-diagonal entries to zero & A$^{n}$ \\
VICReg \cite{bardes2022vicreg} & regularization & invariance between views & variance and covariance terms & A$^{n}$ \\
MAE, SimMIM, BEiT \cite{he2022mae,xie2022simmim,bao2022beit} & masked & reconstruct hidden patches & fixed pixel or token targets & S$^{k}$ \\
iBOT, data2vec \cite{zhou2022image,baevski2022data2vec} & masked distillation & predict teacher features & slowly updated teacher & A$^{t}$ \\
I-JEPA, V-JEPA~2 \cite{assran2023ijepa,assran2025vjepa2} & JEPA & predict target representations & slowly updated target encoder, stop-gradient & A$^{t}$ \\
LeJEPA \cite{balestriero2025lejepa} & JEPA & predict the mean embedding of the global views & regularizer toward an isotropic Gaussian & A$^{n}$ \\
\bottomrule
\end{tabularx}
\end{table}

\subsection{JEPA: Predicting Representations}
\label{sec:jepa}
Pixel-level targets ask a model to predict detail that no context determines. The joint-embedding
predictive architecture (JEPA) predicts the \emph{representation} of the target
instead of its pixels \cite{lecun2022path}. With a context encoder $f_{\bphi}$, a
target encoder $f_{\bar{\bphi}}$, and a predictor $g$, a representative JEPA energy is
\begin{equation}
E(\x,\y)=D\big(g(f_{\bphi}(\x),\z),\ \mathrm{sg}[f_{\bar{\bphi}}(\y)]\big),
\label{eq:jepa}
\end{equation}
where $\z$ is an optional latent variable carrying information about $\y$ absent from $\x$ \cite{lecun2022path,dawid2023introduction}. In image JEPAs, $\mathrm{sg}$ is the stop-gradient and $\bar{\bphi}$ is an exponential moving average of $\bphi$ \cite{assran2023ijepa}. Two cautions apply.
An unrestricted $\z$ lets the predictor copy the target and flatten the energy, so the
information in $\z$ must stay limited. Avoiding collapse also does not guarantee useful
features, since the encoder can still discard useful information.

\begin{example}
\label{ex:jepa}
Let $x$ be standard Gaussian and $y=0.8x+0.6\varepsilon$ with independent standard Gaussian
$\varepsilon$, so $y$ also has variance $1$. Take one encoder $f(u)=wu$ on both sides, a
predictor $g(h)=ah$, and gradients through both sides. The loss is
$\E[(awx-wy)^2]=w^2(a^2-1.6a+1)$. The best predictor $a=0.8$ leaves $0.36\,w^2$: a loss of
$0.36$ at $w=1$, $0.0036$ at $w=0.1$, and $0$ at $w=0$. Shrinking the encoder lowers the
loss and improves nothing, because the loss divided by the variance $w^2$ of the target
stays at $0.36$. Adding the penalty $(1-w^2)^2$ removes the shortcut. The minimum of
$0.36w^2+(1-w^2)^2$ sits at $w^2=0.82$. The remaining error comes from $\varepsilon$, which
no predictor recovers from $x$.
\end{example}

\paragraph{Systems.} I-JEPA applies the design to images \cite{assran2023ijepa} and V-JEPA to
video \cite{bardes2024vjepa}. V-JEPA~2 pretrains on more than one million hours of internet
video, then trains an action-conditioned predictor on less than $62$ hours of robot video
\cite{assran2025vjepa2}. At planning time the energy becomes a function of the actions, namely
the distance between the predicted representation after a sequence of actions and the
representation of a goal image, and a sampling-based optimizer searches for actions of low
energy. LeJEPA removes the stop-gradient and the teacher. Its regularizer pushes embeddings
toward an isotropic Gaussian, the distribution that its authors identify as optimal for the
downstream probes they study \cite{balestriero2025lejepa}.

\paragraph{What the energy reading gives.} Three things follow from reading a JEPA as an
energy. First, the form of the loss shows the risk of collapse before any experiment, as in
Example~\ref{ex:jepa}. Second, the trained energy serves planning directly, as in V-JEPA~2,
because ranking actions needs no normalizer. Third, the A grades in Table~\ref{tab:ssl} warn
against borrowed tools. A JEPA loss is not a negative log-likelihood and by itself defines no
density to sample from. Its raw value does not even compare two encoders, since shrinking $w$ in
Example~\ref{ex:jepa} lowers the loss a hundredfold and improves nothing.

\paragraph{What it leaves open.} The reading does not say which mechanism prevents collapse or
which features are learned. The usual explanation of the first credits the moving-average
teacher, but the evidence is mixed. \citet{mo2024connecting} report that the moving average alone
fails to prevent complete collapse in I-JEPA, and they add the variance and covariance terms of
VICReg. A frozen teacher trained by pixel reconstruction can replace the moving average in video
JEPA \cite{li2026rethinking}, and Var-JEPA derives a JEPA-like model from a single variational
bound without added terms against collapse \cite{gogl2026varjepa}. On the second question,
\citet{littwin2024jepa} analyze deep linear networks and find a bias of latent prediction toward
features with high regression coefficients between the inputs.
\section{What Energies Are Used For}
\label{sec:uses}
A trained energy is a general-purpose score. We treat three uses in some detail, because each
one also shows a limit of the energy reading, and list others briefly.

\begin{figure}[t]
\centering
\begin{minipage}[c]{0.585\linewidth}
\centering
\includegraphics[max width=\linewidth]{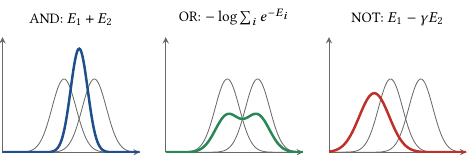}
\end{minipage}\hfill
\begin{minipage}[c]{0.40\linewidth}
\centering
\footnotesize
\setlength{\tabcolsep}{3pt}
\begin{tabular}{L{1.35cm}L{1.25cm}L{2.3cm}}
\toprule
Meaning & Density & Energy \\
\midrule
AND & $\prod_i p_i$ & $\sum_i E_i$ \\
OR & $\sum_i w_i\,p_i$ & $-\log \sum_i \tfrac{w_i}{Z_i} e^{-E_i}$ \\
NOT & $p_1/p_2^{\gamma}$ & $E_1 - \gamma E_2$ \\
Tempering & $p^{1/T}$ & $E/T$ \\
\bottomrule
\end{tabular}
\end{minipage}
\caption{Energy algebra on two one-dimensional components (gray). Adding energies
(AND) keeps mass where both components have mass. The log-sum-exp (OR) keeps mass where
either does. Subtracting a scaled energy (NOT) moves mass away from the second
component. Each form in the table \cite{du2020compositional,du2023reduce} assumes a finite
normalizer for the result.}
\Description{Three plots, each with two gray bell curves. AND shows a single bump in the overlap. OR shows a two-humped curve over both bumps. NOT shows a peak pushed away from the second bump.}
\label{fig:composition}
\end{figure}

\paragraph{Composition.} Energies add where densities multiply, so separately trained
models can be combined by arithmetic. The product of experts \cite{hinton2002cd} rests on one
line:
\begin{equation}
p_{\wedge}(\x) \propto e^{-E_1(\x)}\, e^{-E_2(\x)} = e^{-(E_1(\x)+E_2(\x))} .
\label{eq:product}
\end{equation}
The product concentrates mass where both experts agree, provided its integral is
finite and nonzero. \citet{du2020compositional} added a log-sum-exp for disjunction and
a scaled difference of energies for negation, and they sample the composed energy by
Langevin dynamics (Figure~\ref{fig:composition}). Two cautions apply. A mixture of
normalized components needs the $Z$ of each component, while a product does not.
Negation written as $E_1-\gamma E_2$ is a density ratio, not a logical complement, and sometimes fails to normalize.

Composition becomes harder when the components are diffusion models \cite{liu2022compositional},
because adding their scores at one noise level does not give the score of the noised product.
\begin{example}
\label{ex:compose}
Let $p_1=\mathcal{N}(-1,1)$ and $p_2=\mathcal{N}(1,1)$. The energies $(x+1)^2/2$ and $(x-1)^2/2$
add up to $x^2+1$, so the product is $\mathcal{N}(0,\tfrac12)$. With added noise of variance $1$,
as in a diffusion model, this product becomes $\mathcal{N}(0,1.5)$. The noised components are
$\mathcal{N}(-1,2)$ and $\mathcal{N}(1,2)$, and their scores $-(x+1)/2$ and $-(x-1)/2$ add up to
$-x$, the score of $\mathcal{N}(0,1)$. A sampler that adds the scores thus aims at variance $1$ at
this noise level, while the intended composition has variance $1.5$.
\end{example}
The remedy is to correct the sampler at every noise level, by MCMC steps \cite{du2023reduce} or by
sequential Monte Carlo \cite{thornton2025composition}. An explicit energy helps here, because a
Metropolis test compares energy values, which a free score field does not supply
\cite{du2023reduce}.

\paragraph{Inference by minimization.} When the output is a sequence, a graph, or a set of
constraints, a compatibility energy $E(\x,\y)$ scores whole outputs, and inference searches for an
output of low energy. Conditional random fields (CRFs) compute an exact normalizer over outputs on
chains \cite{lafferty2001crf}. Margin methods train the energy to separate the correct output from
its competitors \cite{tsochantaridis2005}. Structured prediction energy networks
(SPENs) run gradient descent on the output \cite{belanger2016spen,belanger2017end}, and
input-convex networks make this descent a convex problem \cite{amos2017icnn}.

Control follows the same pattern with actions as outputs. Maximum-entropy reinforcement learning
defines the policy as a Boltzmann distribution over actions, with the negative soft Q-function as
the energy \cite{haarnoja2017energy}. Implicit behavioral cloning learns an energy
$E(\ssb,\aaa)$ over states and actions and acts by minimization. This handles demonstrations with
several good actions, where an explicit regressor interpolates between them
\cite{florence2021implicit}. Its loss is InfoNCE over actions, so
Proposition~\ref{prop:infonce} applies: with non-uniform negative actions the loss recovers a
ratio and not the policy, even with unlimited data, while ranking NCE with the correction recovers
the policy \cite{singh2024revisiting}.

Minimization also gives an adjustable compute budget, since more descent steps give the model more
time on a hard input \cite{du2022reasoning,gladstone2025ebt}. \citet{du2024iterative} learn a
sequence of energies, from smooth to sharp, and by adding steps they solve Sudoku puzzles harder
than those seen in training. The limit is that such an energy ranks and refines answers but is not
a calibrated probability of correctness, so a lower energy does not show that an answer is right.

\paragraph{Detecting unusual inputs.} \citet{nalisnick2019deep} found that deep likelihood models
can assign higher likelihood to out-of-distribution data than to their own training data. A flow
trained on CIFAR-10, for example, rates house-number images from SVHN as more probable than
CIFAR-10 images. \citet{liu2020energy} show
that the energy \eqref{eq:jem} of an ordinary pretrained classifier beats the maximum softmax
probability \cite{hendrycks2017baseline}, with an average false positive rate $18$ points lower over
six test sets, and that an energy-based training loss helps further. The algebra explains the gain and its limit. The softmax depends only on
differences between logits, while the energy also depends on their common level. With two classes,
the logits $(10,0)$ and $(3,-7)$ give the same class probabilities, but \eqref{eq:jem} gives
energies near $-10$ and $-3$. Classification training never fixes this level: adding any
input-dependent shift $a(\x)$ to every logit leaves all class probabilities unchanged and moves the
energy by $-a(\x)$. An energy score is therefore reliable only where training shaped the energy
(Section~\ref{sec:eval}), and it needs a test under each kind of shift that matters.

\paragraph{Other uses.} Discrete inputs have no input gradient, so samplers use energy differences between nearby states or
gradients of a continuous extension
\cite{grathwohl2021oops}. For text, autoregressive models map one-to-one to energies over whole sequences in function space
\cite{blondel2026autoregressive}, and residual EBMs multiply a strong autoregressive model by
an energy term trained with NCE, with that model as the noise \cite{deng2020residual}.
In science, an energy that is unchanged by rotations has a gradient
that rotates with the molecule, as a force does, and equivariant networks supply such energies
\cite{satorras2021en}. Section~S9 covers these uses in more detail.
\section{Evaluation and Practice}
\label{sec:practice}
\subsection{Evaluation Without the Normalizer}
\label{sec:eval}
Evaluation brings the partition function back, because reporting a likelihood needs
$Z$ or an estimate with known error. Annealed importance sampling (AIS) estimates $Z$
by moving from a tractable distribution to the model through intermediate
distributions \cite{neal2001ais}. The path pays off, since on a geometric path the error grows
polynomially instead of exponentially in the parameter distance between the two ends
\cite{chehab2023provable}. A valid AIS estimate $\widehat{Z}$ is unbiased, so
$\E\log\widehat{Z}\le\log Z$ by Jensen's inequality. Test log-likelihood subtracts
$\log Z$, so AIS tends to \emph{overestimate} the test log-likelihood, the unfavorable
direction. The reverse procedure, RAISE, gives a lower bound for a related annealing
model instead of the model itself \cite{burda2015raise}. Bidirectional Monte Carlo
brackets the answer but needs an exact posterior sample, which is available for data simulated
from the model \cite{grosse2015sandwiching}. None of these methods certifies a neural EBM
routinely.

Most papers therefore report sample quality, mainly the Fr\'echet inception distance
\cite{heusel2017gans}. \citet{theis2016note} warn that in high dimensions, good samples and good likelihoods are largely
independent, and training with short chains is a case in point (Section~\ref{sec:mcmc}). Some criteria need no $Z$. A
held-out score matching loss ranks models by Fisher divergence, and a learned Stein
discrepancy measures mismatch through the model score \cite{grathwohl2020lsd}. Both
inherit the weak sensitivity of the Fisher divergence to mode weights. Kernel Stein
discrepancies measure how well a set of samples matches an unnormalized target.
Common kernels miss some failures of convergence that kernels with slowly decaying tails
detect \cite{gorham2017measuring}. Representation models are
evaluated with linear probes and with collapse measures such as effective rank
\cite{garrido2023rankme}.

Anomaly scores (Section~\ref{sec:uses}) need a separate check, because each objective shapes the
energy only in a region: near the data and along the chains
for MCMC training, within a few noise scales of the data for denoising, and where the
noise samples land for NCE. Elsewhere the network extrapolates.

\subsection{What Published Langevin Settings Sample}
\label{sec:settings}
Table~\ref{tab:configs} lists the drift and noise of three published CIFAR-10 recipes,
as stated in the papers and as set in the released code. Under the ideal Langevin model
of Pitfall~\ref{pit:noise}, these settings give drift-noise temperature proxies between $10^{-9}$ and $5\times10^{-5}$. None of the three update rules matches the
unit-temperature Langevin rule for the energy its paper writes down. The
JEM authors call their sampler improper, with noise far below the Langevin
value, and name earlier recipes with the same property \cite{grathwohl2020jem}, and
\citet{nijkamp2020anatomy} study the role of the noise scale.

A low proxy does not prove a wrong density. At equilibrium, training would fit the density
of $\Etheta/T$, and dividing by $T$ would repair the energy (Pitfall~\ref{pit:noise}). Three
features of these recipes block the repair. First, chains of $20$ to $60$ steps at such a
temperature stay close to gradient descent, even when a replay buffer continues them, so
equilibrium is an unlikely description.
Second, the cross-entropy loss of JEM and the $L_2$ penalty of IGEBM tie the scale of the
energy. Third, the codes
change the kernel. IGEBM clips each component of the input
gradient, so its drift differs from the gradient of the declared energy. IGEBM and
improved CD clamp samples to $[0,1]$, which adds a boundary, and improved CD augments its
replay buffer. We measured none of the three stationary distributions, and these recipes
do work as generators. The consequence concerns reporting: a paper should state the
temperature of its sampler, name the object behind its samples, and evaluate the
finite-step generator separately from the density of $\Etheta/T$. Table~S24
gives full records.

\begin{table}[t]
\caption{Langevin settings of three CIFAR-10 recipes. An update
$\x'=\x-a\,\gradx\Etheta(\x)+b\,\beeta$ has the drift-noise temperature proxy
$T=b^2/(2a)$ under the ideal Langevin model, with no clipping and no boundary. Unit
temperature needs $b^2=2a$. We read each stated step size as the full multiplier $a$, as the
three codebases apply the value. The IGEBM paper writes its update with drift $\lambda/2$,
and reading its $10$ as $\lambda$ would halve $a$ and double $T$. P marks a value stated in
the paper and C a value in the official code: openai/ebm\_code\_release at commit 051850e, wgrathwohl/JEM at 3d01161,
and yilundu/improved\_contrastive\_divergence at 7d3d4ee.}
\label{tab:configs}
\centering
\footnotesize
\begin{tabularx}{\textwidth}{L{2.1cm}YYY}
\toprule
Setting & IGEBM \cite{du2019igebm} & JEM \cite{grathwohl2020jem} & Improved CD \cite{du2021improved} \\
\midrule
Drift $a$ & 10, each gradient element clipped to $\pm0.01$ (P and C) & 1 (P and C) & 500 (P), 100 (C) \\
Noise scale $b$ & 0.005 (P and C) & 0.01 (P and C) & 0.001 (P and C) \\
Proxy $T$ & $1.25\times10^{-6}$ & $5\times10^{-5}$ & $10^{-9}$ (P), $5\times10^{-9}$ (C) \\
Steps per update & 60 (P and C) & 20 (P and C) & 40 (P and C) \\
\bottomrule
\end{tabularx}
\end{table}

\subsection{Practical Guidance}
\label{sec:guidance}
\paragraph{Start from the deliverable.} A common mistake is choosing MCMC-based
maximum likelihood when the goal needs no equilibrium density.
Table~\ref{tab:decision} lists a starting point for each goal and the condition under which it
applies. The condition often decides. With a frozen ViT-H encoder, I-JEPA beats masked modeling on ImageNet
by $79.3\%$ to $77.2\%$, and after full fine-tuning the order reverses, $87.1\%$ to $87.8\%$
\cite{assran2023ijepa}.

\begin{table}[!t]
\caption{Starting points by goal, with the condition under which each one applies. The table does
not rank methods. Basis: S names a structural property that makes the method applicable, and E a
published comparison, listed with its numbers and limits in Table~S25. E11 to E13 compare
the two approaches of their row. The other comparisons set one method of the row against a third
method, so there the choice between the two columns is our reading, as are all conditions.}
\label{tab:decision}
\centering
\footnotesize
\setlength{\tabcolsep}{4pt}
\begin{tabularx}{\textwidth}{L{1.88cm}L{3.1cm}YL{3.5cm}L{0.72cm}}
\toprule
Goal & Starting point & Applies when & Alternative, and when & Basis \\
\midrule
High-quality samples & diffusion or flow matching \cite{ho2020ddpm,lipman2023flow} & sampling can take many network passes and the task needs no energy & cooperative recovery likelihood, if the task also needs an energy \cite{zhu2024cooperative} & E10, E11 \\\addlinespace[2pt]
Composable energy & recovery likelihood or energy-parameterized diffusion, with an MCMC correction \cite{gao2021recovery,du2023reduce} & the components share one data space and one noise schedule & maximum likelihood in the IGEBM style, if one energy without noise levels is enough \cite{du2019igebm,du2021improved} & S \\\addlinespace[2pt]
Density ratio or ranking & NCE \cite{gutmann2010nce,deng2020residual} & the noise density is known and overlaps the data & telescoping ratio estimation, if the overlap is poor \cite{rhodes2020telescoping} & S, E3 \\\addlinespace[2pt]
Anomaly score & classifier energy \cite{liu2020energy} & a classifier exists and the expected shift resembles a tested one & JEM++, if one model must also generate \cite{yang2021jempp} & E1 \\\addlinespace[2pt]
Representations & joint embedding \cite{chen2020simclr,assran2023ijepa} & the encoder stays frozen, and neither samples nor likelihoods are needed & masked modeling, if the encoder will be fine-tuned \cite{he2022mae} & E12, E13 \\\addlinespace[2pt]
Structured outputs & energy networks with gradient inference \cite{belanger2016spen,amos2017icnn} & outputs interact and can be relaxed to continuous values & conditional random field, if the outputs form a chain or a tree \cite{lafferty2001crf} & S \\\addlinespace[2pt]
Discrete data & discrete diffusion \cite{lou2024discrete} & text or symbols are generated or filled in at any position, and a bound on the likelihood is enough & gradient-informed Gibbs sampling, if the model is an explicit energy \cite{grathwohl2021oops} & E14, E15 \\\addlinespace[2pt]
Refinement at inference time & energy minimization as in Energy-Based Transformers \cite{gladstone2025ebt} & inputs differ in difficulty and extra computation per input is acceptable & energy networks trained through their inference steps, if the output is structured \cite{belanger2017end} & E16 \\
\bottomrule
\end{tabularx}
\end{table}

\paragraph{Settings and symptoms.} For Langevin training, the drift, noise, chain
length, buffer restart rate, and regularization interact, so they should be varied
together (Table~S26 lists symptoms and remedies).
Four quantities deserve logging from the first run: the energies of positive
and negative samples, the norm of the input gradient on negatives, the movement of
chains compared with a longer chain on a small test problem, and, for self-supervised
runs, the effective rank of the embeddings. A shrinking gap between positive and
negative energies is consistent with progress but proves nothing, because the
negatives move with the model \cite{nijkamp2020anatomy}.

\paragraph{Five questions for reading an EBM paper.} The distinctions of this tutorial
reduce to a short checklist. (1) Which of the four objects does the paper train: a
density energy, a conditional energy, a score field, or a representation energy?
(2) Which quantity does the loss match, and under which assumptions does its guarantee
hold? (3) Where do the negatives come from, and how many sampler steps produce them?
(4) Does the evaluation test the finite-step generator, the energy, or both? (5) Does a
reported likelihood come with an estimate of $Z$ and the error of this estimate?

\paragraph{When another model is the better choice.} A flow or an autoregressive model
is preferable when the task needs exact likelihoods or exact sampling and such a
model reaches the required accuracy. Uncalibrated energy scores should not drive high-stakes
decisions without validation under the shifts expected in deployment.
\section{Recent Results and Open Problems}
\label{sec:open}
\begin{table}[!t]
\caption{Eight open problems. Each row states the nearest established result, the
gap, and a test for success. B marks a missing benchmark and Q an open scientific
question. Tables~S28 and~S29 align studies behind P1
and P8. Their settings differ, so they show limits on transfer, not a ranking.}
\label{tab:open}
\centering
\footnotesize
\setlength{\tabcolsep}{4pt}
\begin{tabularx}{\textwidth}{L{2.75cm}Y}
\toprule
Problem & Known, missing, and a test for success \\
\midrule
P1. Sampling with measurable fidelity (B) & \textit{Known.} Short chains generate well while long-run samples of the same energy differ from the data \cite{nijkamp2020anatomy,agoritsas2023explaining}, and equilibrium training exists for RBMs \cite{bereux2026equilibrium}. \textit{Missing.} An adopted test of sample fidelity for continuous, high-dimensional neural EBMs. \textit{Test.} Reports of mode-weight error and effective sample size on targets with known $Z$. \\\addlinespace[2pt]
P2. Reliability under distribution shift (Q) & \textit{Known.} Training with outlier data improves benchmark detection \cite{liu2020energy}, and selective classifiers trade risk against coverage \cite{geifman2019selectivenet}. \textit{Missing.} A guarantee for energies of trained neural networks under a stated kind of shift. \textit{Test.} A bound for one stated shift, with risk-coverage curves per kind of shift. \\\addlinespace[2pt]
P3. Convergence theory (Q) & \textit{Known.} The CD-1 update for binary RBMs follows no fixed objective \cite{sutskever2010convergence}, yet CD with enough sampler steps per update reaches the parametric rate in exponential families \cite{glaser2024near}. Bounds exist for persistent chains and particle methods under smoothness assumptions, with strong convexity assumed for the particle method \cite{valsecchi2025uniform,marks2026learning}. \textit{Missing.} Results for nonconvex neural energies trained with short or restarted chains. \textit{Test.} A bound for a restricted but useful model class, plus experiments showing where its assumptions fail. \\\addlinespace[2pt]
P4. An evaluation protocol (B) & \textit{Known.} AIS and bidirectional Monte Carlo work under stated conditions \cite{neal2001ais,grosse2015sandwiching}. Likelihood, sample, and Stein criteria each have known failures \cite{theis2016note,gorham2017measuring}. \textit{Missing.} A practical protocol that tests mode weights, missing modes, and sampler-model disagreement together. \textit{Test.} A benchmark with known normalizers showing how each metric reacts to each failure. \\\addlinespace[2pt]
P5. Density information in representations (Q) & \textit{Known.} Under strong assumptions a JEPA optimum encodes the data density \cite{balestriero2025gaussian}, and Var-JEPA bounds a likelihood \cite{gogl2026varjepa}. \textit{Missing.} What survives once the encoder discards information. \textit{Test.} Measurements with the encoder class, its invariances, and the target quantity stated. \\\addlinespace[2pt]
P6. Long-horizon control (Q) & \textit{Known.} V-JEPA~2 plans short manipulation tasks by minimizing a distance to a goal embedding \cite{assran2025vjepa2}. \textit{Missing.} Conditions under which representation, predictor uncertainty, and cost support long plans. \textit{Test.} Studies varying one component at a time with matched data and planner budgets. \\\addlinespace[2pt]
P7. Faithful composition (Q) & \textit{Known.} Energy addition composes concepts \cite{du2020compositional}, and diffusion composition needs a correction \cite{du2023reduce,thornton2025composition}. \textit{Missing.} Conditions under which a composed sampler matches a stated target. \textit{Test.} Controlled comparisons against products, mixtures, and tempered targets. \\\addlinespace[2pt]
P8. Finite-sample behavior (Q) & \textit{Known.} For Gaussian mixtures with shared known covariance, the asymptotic variance of annealed score matching is at most the squared MLE variance times a polynomial in the dimension, the spread of the means, and the covariance eigenvalues \cite{qin2024fit}, and regularized NCE reaches the $n^{-1/2}$ rate in bounded exponential families \cite{ryu2025unified}. \textit{Missing.} Results for neural energies, where these assumptions fail. \textit{Test.} Bounds or controlled measurements relating mode separation, noise overlap, and capacity to error. \\
\bottomrule
\end{tabularx}
\end{table}
This section reads the recent results together and states eight open problems
(Table~\ref{tab:open}). The conclusions are provisional, since the search ended on 14 October 2026, CVPR 2026 and JMLR 2026 received spot searches
only, the indexed TMLR data end before June 2026, and the NeurIPS 2026 proceedings were
unpublished (Section~S1.4).

\paragraph{What the results of 2025 and 2026 change.} Table~S30 lists the recent results
one by one, with the kind of evidence and the venue of each. Four lines of work stand out.

\emph{Chains now have rates, but not for networks.} With enough sampler steps per update, contrastive
divergence reaches the parametric $n^{-1/2}$ rate in exponential families with fast-mixing chains \cite{glaser2024near}. Chains started at
data provably sample some multimodal targets \cite{koehler2025efficiently}, and a
continuous-time form of persistent training has error bounds uniform in time
\cite{valsecchi2025uniform}. None of these results covers a nonconvex energy trained with
restarted chains, the case where Figure~\ref{fig:toy} shows the largest error.

\emph{Objectives are being combined.} Finite-sample bounds now cover several NCE-type
estimators \cite{ryu2025unified} and score matching on mixtures \cite{chen2025learning}. A
classification term added to denoising repairs the weak signal for mode weights, on small
systems \cite{aggarwal2025boltznce} and across the noise levels of a diffusion model
\cite{ouyang2026diffclf}.

\emph{Explicit energies now give good images.} Section~\ref{sec:diffusion} lists an energy
with an FID of $4.31$ on CIFAR-10 and a normalized energy for ImageNet $64\times64$. What remains open is agreement: at
small noise the learned energy and the sampler of the same model still differ, and a
Fokker--Planck penalty narrows the gap \cite{plainer2025consistent}.

\emph{JEPA theory reaches the data density}, but under idealized assumptions
\cite{balestriero2025gaussian,klindt2026lejepa} not tested for trained encoders (P5).

Three problems come first. Claims about density quality stay hard to compare without measurable
sampling fidelity (P1) and an agreed evaluation protocol (P4), and energies used as anomaly scores
stay heuristic without reliability results under stated shifts (P2).
\FloatBarrier

\section{How We Chose the Sources, and Their Limits}
\label{sec:search}
The tutorial began as our reading of the field, and a search then widened
it. Three public metadata indexes, each fixed at a specific commit, supplied
titles and abstracts for \PRPapers{} papers of twelve machine learning venues, from 1987 to
mid-2026. A language model (Claude, Anthropic, model \PRmodel) read the \PRScreenedDB{}
records matched by one search expression and flagged \PRModelPass{} as possibly in scope. We
used the flags to find reading and not as evidence. A second model read $150$ of the records without
the flags and agreed on $92\%$ of those it could decide ($\kappa=0.83$), a sign of stability and not of
correctness (Section~S1.2). This article cites \PRFlagCited{} flagged records, and the supplement
cites \PRFlagSupp{} more. The ancillary files list the others, for
which we recorded no individual reason.
Backward citation and web queries, the last on 14 October 2026, added journals, books, and
preprints, and a check for new tutorials on 23 December 2026 added \citet{dai2026perspective}. A study
entered Tables~\ref{tab:training} to~\ref{tab:open} as the primary source of an entry or
because it changes a claim, guarantee, failure regime, or open problem. Claude also
compared bibliographic fields and cited claims with source pages (Section~S1), and
Table~S4 gives a locator for each decisive claim.

\label{sec:limits}
Three limits apply. The indexes miss early years of several venues and all journals
except JMLR and TMLR. A paper that avoids the search terms in its title and abstract never
reached the model. The grades in
Tables~\ref{tab:diffusion} and~\ref{tab:ssl} and the starting points and conditions in
Table~\ref{tab:decision} are our reading.

\section{Conclusion}
\label{sec:conclusion}
The energy view asks one question of a model: which configurations does it prefer, and by how
much? A single scalar function answers this question and brings freedom in architecture,
composition by addition, and inference by minimization. The four objects of
Figure~\ref{fig:taxonomy} pay for this freedom in different ways. Maximum likelihood needs samples
from chains or learned samplers. Score matching and noise contrast change the objective and need no
model samples, and diffusion turns one hard sampling problem into many easier ones. Conditional
energies normalize over outputs or not at all, and representation energies give up normalization
and guard against collapse instead.

The links between these objects carry as much as their grades allow. The score of an explicit energy
is an identity, so results transfer freely. InfoNCE as ranking NCE is a special case, whose
guarantees hold only under the stated conditions. A slowly updated teacher as a negative phase is an
analogy, which can suggest ideas but proves nothing. Readers who borrow EBM tools should check the
grade first, and then ask which object each sampler samples and at which temperature.

\begin{acks}
The work received no specific grant. The University of Louisiana at Lafayette supported it
through the authors' positions and had no role in its content. We declare no competing interests.

Claude (Anthropic) helped with the literature search, the checks of references and claims, the
code, the figures, the experiment, and the writing (Section~S1.2). We take
responsibility for the content.
\end{acks}

\FloatBarrier
\bibliographystyle{ACM-Reference-Format}
\bibliography{references}


\begin{thebibliography}{164}


\ifx \showCODEN    \undefined \def \showCODEN     #1{\unskip}     \fi
\ifx \showDOI      \undefined \def \showDOI       #1{#1}\fi
\ifx \showISBNx    \undefined \def \showISBNx     #1{\unskip}     \fi
\ifx \showISBNxiii \undefined \def \showISBNxiii  #1{\unskip}     \fi
\ifx \showISSN     \undefined \def \showISSN      #1{\unskip}     \fi
\ifx \showLCCN     \undefined \def \showLCCN      #1{\unskip}     \fi
\ifx \shownote     \undefined \def \shownote      #1{#1}          \fi
\ifx \showarticletitle \undefined \def \showarticletitle #1{#1}   \fi
\ifx \showURL      \undefined \def \showURL       {\relax}        \fi
\providecommand\bibfield[2]{#2}
\providecommand\bibinfo[2]{#2}
\providecommand\natexlab[1]{#1}
\providecommand\showeprint[2][]{arXiv:#2}

\bibitem[Ackley et~al\mbox{.}(1985)]%
        {ackley1985}
\bibfield{author}{\bibinfo{person}{David~H. Ackley},
  \bibinfo{person}{Geoffrey~E. Hinton}, {and} \bibinfo{person}{Terrence~J.
  Sejnowski}.} \bibinfo{year}{1985}\natexlab{}.
\newblock \showarticletitle{A Learning Algorithm for {Boltzmann} Machines}.
\newblock \bibinfo{journal}{\emph{Cogn. Sci.}} \bibinfo{volume}{9},
  \bibinfo{number}{1} (\bibinfo{year}{1985}), \bibinfo{pages}{147--169}.
\newblock


\bibitem[Agapiou et~al\mbox{.}(2017)]%
        {agapiou2017importance}
\bibfield{author}{\bibinfo{person}{Sergios Agapiou}, \bibinfo{person}{Omiros
  Papaspiliopoulos}, \bibinfo{person}{Daniel Sanz-Alonso}, {and}
  \bibinfo{person}{Andrew~M. Stuart}.} \bibinfo{year}{2017}\natexlab{}.
\newblock \showarticletitle{Importance Sampling: Intrinsic Dimension and
  Computational Cost}.
\newblock \bibinfo{journal}{\emph{Statist. Sci.}} \bibinfo{volume}{32},
  \bibinfo{number}{3} (\bibinfo{year}{2017}), \bibinfo{pages}{405--431}.
\newblock
\urldef\tempurl%
\url{https://doi.org/10.1214/17-STS611}
\showDOI{\tempurl}


\bibitem[Aggarwal et~al\mbox{.}(2025)]%
        {aggarwal2025boltznce}
\bibfield{author}{\bibinfo{person}{Rishal Aggarwal}, \bibinfo{person}{Jacky
  Chen}, \bibinfo{person}{Nicholas~Matthew Boffi}, {and} \bibinfo{person}{David
  Koes}.} \bibinfo{year}{2025}\natexlab{}.
\newblock \showarticletitle{{BoltzNCE}: Learning likelihoods for {Boltzmann}
  Generation with Stochastic Interpolants and Noise Contrastive Estimation}. In
  \bibinfo{booktitle}{\emph{Proc. NeurIPS}}.
\newblock
\urldef\tempurl%
\url{https://openreview.net/forum?id=FXTg2P8OQz}
\showURL{%
\tempurl}


\bibitem[Agoritsas et~al\mbox{.}(2023)]%
        {agoritsas2023explaining}
\bibfield{author}{\bibinfo{person}{Elisabeth Agoritsas},
  \bibinfo{person}{Giovanni Catania}, \bibinfo{person}{Aur{\'e}lien Decelle},
  {and} \bibinfo{person}{Beatriz Seoane}.} \bibinfo{year}{2023}\natexlab{}.
\newblock \showarticletitle{Explaining the effects of non-convergent {MCMC} in
  the training of Energy-Based Models}. In \bibinfo{booktitle}{\emph{Proc.
  ICML}}, Vol.~\bibinfo{volume}{202}. \bibinfo{pages}{322--336}.
\newblock


\bibitem[Amit et~al\mbox{.}(1985)]%
        {amit1985storing}
\bibfield{author}{\bibinfo{person}{Daniel~J. Amit}, \bibinfo{person}{Hanoch
  Gutfreund}, {and} \bibinfo{person}{Haim Sompolinsky}.}
  \bibinfo{year}{1985}\natexlab{}.
\newblock \showarticletitle{Storing Infinite Numbers of Patterns in a
  Spin-Glass Model of Neural Networks}.
\newblock \bibinfo{journal}{\emph{Phys. Rev. Lett.}} \bibinfo{volume}{55},
  \bibinfo{number}{14} (\bibinfo{year}{1985}), \bibinfo{pages}{1530--1533}.
\newblock
\urldef\tempurl%
\url{https://doi.org/10.1103/PhysRevLett.55.1530}
\showDOI{\tempurl}


\bibitem[Amos et~al\mbox{.}(2017)]%
        {amos2017icnn}
\bibfield{author}{\bibinfo{person}{Brandon Amos}, \bibinfo{person}{Lei Xu},
  {and} \bibinfo{person}{J.~Zico Kolter}.} \bibinfo{year}{2017}\natexlab{}.
\newblock \showarticletitle{Input Convex Neural Networks}. In
  \bibinfo{booktitle}{\emph{Proc. ICML}}, Vol.~\bibinfo{volume}{70}.
  \bibinfo{pages}{146--155}.
\newblock


\bibitem[Assran et~al\mbox{.}(2025)]%
        {assran2025vjepa2}
\bibfield{author}{\bibinfo{person}{Mido Assran}, \bibinfo{person}{Adrien
  Bardes}, \bibinfo{person}{David Fan}, \bibinfo{person}{Quentin Garrido},
  \bibinfo{person}{Russell Howes}, \bibinfo{person}{Mojtaba Komeili},
  \bibinfo{person}{Matthew Muckley}, \bibinfo{person}{Ammar Rizvi},
  \bibinfo{person}{Claire Roberts}, \bibinfo{person}{Koustuv Sinha},
  \bibinfo{person}{Artem Zholus}, {et~al\mbox{.}}}
  \bibinfo{year}{2025}\natexlab{}.
\newblock \showarticletitle{{V-JEPA 2}: Self-Supervised Video Models Enable
  Understanding, Prediction and Planning}.
\newblock \bibinfo{journal}{\emph{arXiv preprint arXiv:2506.09985}}
  (\bibinfo{year}{2025}).
\newblock


\bibitem[Assran et~al\mbox{.}(2023)]%
        {assran2023ijepa}
\bibfield{author}{\bibinfo{person}{Mahmoud Assran}, \bibinfo{person}{Quentin
  Duval}, \bibinfo{person}{Ishan Misra}, \bibinfo{person}{Piotr Bojanowski},
  \bibinfo{person}{Pascal Vincent}, \bibinfo{person}{Michael Rabbat},
  \bibinfo{person}{Yann LeCun}, {and} \bibinfo{person}{Nicolas Ballas}.}
  \bibinfo{year}{2023}\natexlab{}.
\newblock \showarticletitle{Self-Supervised Learning from Images with a
  Joint-Embedding Predictive Architecture}. In \bibinfo{booktitle}{\emph{Proc.
  CVPR}}. \bibinfo{pages}{15619--15629}.
\newblock
\urldef\tempurl%
\url{https://doi.org/10.1109/CVPR52729.2023.01499}
\showDOI{\tempurl}


\bibitem[Baevski et~al\mbox{.}(2022)]%
        {baevski2022data2vec}
\bibfield{author}{\bibinfo{person}{Alexei Baevski}, \bibinfo{person}{Wei-Ning
  Hsu}, \bibinfo{person}{Qiantong Xu}, \bibinfo{person}{Arun Babu},
  \bibinfo{person}{Jiatao Gu}, {and} \bibinfo{person}{Michael Auli}.}
  \bibinfo{year}{2022}\natexlab{}.
\newblock \showarticletitle{data2vec: A general framework for self-supervised
  learning in speech, vision and language}. In \bibinfo{booktitle}{\emph{Proc.
  ICML}}, Vol.~\bibinfo{volume}{162}. \bibinfo{pages}{1298--1312}.
\newblock


\bibitem[Balestriero et~al\mbox{.}(2025)]%
        {balestriero2025gaussian}
\bibfield{author}{\bibinfo{person}{Randall Balestriero},
  \bibinfo{person}{Nicolas Ballas}, \bibinfo{person}{Mike Rabbat}, {and}
  \bibinfo{person}{Yann LeCun}.} \bibinfo{year}{2025}\natexlab{}.
\newblock \showarticletitle{{Gaussian} Embeddings: How {JEPAs} Secretly Learn
  Your Data Density}.
\newblock \bibinfo{journal}{\emph{arXiv preprint arXiv:2510.05949}}
  (\bibinfo{year}{2025}).
\newblock


\bibitem[Balestriero and LeCun(2025)]%
        {balestriero2025lejepa}
\bibfield{author}{\bibinfo{person}{Randall Balestriero} {and}
  \bibinfo{person}{Yann LeCun}.} \bibinfo{year}{2025}\natexlab{}.
\newblock \showarticletitle{{LeJEPA}: Provable and Scalable Self-Supervised
  Learning Without the Heuristics}.
\newblock \bibinfo{journal}{\emph{arXiv preprint arXiv:2511.08544}}
  (\bibinfo{year}{2025}).
\newblock


\bibitem[Bao et~al\mbox{.}(2022)]%
        {bao2022beit}
\bibfield{author}{\bibinfo{person}{Hangbo Bao}, \bibinfo{person}{Li Dong},
  \bibinfo{person}{Songhao Piao}, {and} \bibinfo{person}{Furu Wei}.}
  \bibinfo{year}{2022}\natexlab{}.
\newblock \showarticletitle{{BEiT}: {BERT} Pre-Training of Image Transformers}.
  In \bibinfo{booktitle}{\emph{Proc. ICLR}}.
\newblock
\urldef\tempurl%
\url{https://openreview.net/forum?id=p-BhZSz59o4}
\showURL{%
\tempurl}


\bibitem[Bardes et~al\mbox{.}(2024)]%
        {bardes2024vjepa}
\bibfield{author}{\bibinfo{person}{Adrien Bardes}, \bibinfo{person}{Quentin
  Garrido}, \bibinfo{person}{Jean Ponce}, \bibinfo{person}{Xinlei Chen},
  \bibinfo{person}{Michael Rabbat}, \bibinfo{person}{Yann LeCun},
  \bibinfo{person}{Mahmoud Assran}, {and} \bibinfo{person}{Nicolas Ballas}.}
  \bibinfo{year}{2024}\natexlab{}.
\newblock \showarticletitle{Revisiting Feature Prediction for Learning Visual
  Representations from Video}.
\newblock \bibinfo{journal}{\emph{Trans. Mach. Learn. Res.}}
  (\bibinfo{year}{2024}).
\newblock
\urldef\tempurl%
\url{https://openreview.net/forum?id=QaCCuDfBk2}
\showURL{%
\tempurl}


\bibitem[Bardes et~al\mbox{.}(2022)]%
        {bardes2022vicreg}
\bibfield{author}{\bibinfo{person}{Adrien Bardes}, \bibinfo{person}{Jean
  Ponce}, {and} \bibinfo{person}{Yann LeCun}.} \bibinfo{year}{2022}\natexlab{}.
\newblock \showarticletitle{{VICReg}: Variance-Invariance-Covariance
  Regularization for Self-Supervised Learning}. In
  \bibinfo{booktitle}{\emph{Proc. ICLR}}.
\newblock
\urldef\tempurl%
\url{https://openreview.net/forum?id=xm6YD62D1Ub}
\showURL{%
\tempurl}


\bibitem[Belanger and McCallum(2016)]%
        {belanger2016spen}
\bibfield{author}{\bibinfo{person}{David Belanger} {and}
  \bibinfo{person}{Andrew McCallum}.} \bibinfo{year}{2016}\natexlab{}.
\newblock \showarticletitle{Structured Prediction Energy Networks}. In
  \bibinfo{booktitle}{\emph{Proc. ICML}}, Vol.~\bibinfo{volume}{48}.
  \bibinfo{pages}{983--992}.
\newblock


\bibitem[Belanger et~al\mbox{.}(2017)]%
        {belanger2017end}
\bibfield{author}{\bibinfo{person}{David Belanger}, \bibinfo{person}{Bishan
  Yang}, {and} \bibinfo{person}{Andrew McCallum}.}
  \bibinfo{year}{2017}\natexlab{}.
\newblock \showarticletitle{End-to-end learning for structured prediction
  energy networks}. In \bibinfo{booktitle}{\emph{Proc. ICML}},
  Vol.~\bibinfo{volume}{70}. \bibinfo{pages}{429--439}.
\newblock


\bibitem[Bengio(2009)]%
        {bengio2009learning}
\bibfield{author}{\bibinfo{person}{Yoshua Bengio}.}
  \bibinfo{year}{2009}\natexlab{}.
\newblock \showarticletitle{Learning deep architectures for {AI}}.
\newblock \bibinfo{journal}{\emph{Found. Trends Mach. Learn.}}
  \bibinfo{volume}{2}, \bibinfo{number}{1} (\bibinfo{year}{2009}),
  \bibinfo{pages}{1--127}.
\newblock
\urldef\tempurl%
\url{https://doi.org/10.1561/2200000006}
\showDOI{\tempurl}


\bibitem[B{\'e}reux et~al\mbox{.}(2025)]%
        {bereux2025fast}
\bibfield{author}{\bibinfo{person}{Nicolas B{\'e}reux},
  \bibinfo{person}{Aur{\'e}lien Decelle}, \bibinfo{person}{Cyril Furtlehner},
  \bibinfo{person}{Lorenzo Rosset}, {and} \bibinfo{person}{Beatriz Seoane}.}
  \bibinfo{year}{2025}\natexlab{}.
\newblock \showarticletitle{Fast training and sampling of Restricted
  {Boltzmann} Machines}. In \bibinfo{booktitle}{\emph{Proc. ICLR}}.
\newblock
\urldef\tempurl%
\url{https://openreview.net/forum?id=3fGtV4Zfgq}
\showURL{%
\tempurl}


\bibitem[B{\'e}reux et~al\mbox{.}(2026)]%
        {bereux2026equilibrium}
\bibfield{author}{\bibinfo{person}{Nicolas B{\'e}reux},
  \bibinfo{person}{Aur{\'e}lien Decelle}, \bibinfo{person}{Cyril Furtlehner},
  {and} \bibinfo{person}{Beatriz Seoane}.} \bibinfo{year}{2026}\natexlab{}.
\newblock \showarticletitle{Equilibrium Training of Energy-Based Models with
  Parallel Trajectory Tempering}.
\newblock \bibinfo{journal}{\emph{arXiv preprint arXiv:2607.27077}}
  (\bibinfo{year}{2026}).
\newblock


\bibitem[Besag(1975)]%
        {besag1975}
\bibfield{author}{\bibinfo{person}{Julian Besag}.}
  \bibinfo{year}{1975}\natexlab{}.
\newblock \showarticletitle{Statistical Analysis of Non-Lattice Data}.
\newblock \bibinfo{journal}{\emph{J. Roy. Statist. Soc. D}}
  \bibinfo{volume}{24}, \bibinfo{number}{3} (\bibinfo{year}{1975}),
  \bibinfo{pages}{179--195}.
\newblock


\bibitem[Blondel et~al\mbox{.}(2026)]%
        {blondel2026autoregressive}
\bibfield{author}{\bibinfo{person}{Mathieu Blondel},
  \bibinfo{person}{Michael~Eli Sander}, \bibinfo{person}{Germain
  Vivier-Ardisson}, \bibinfo{person}{Tianlin Liu}, {and}
  \bibinfo{person}{Vincent Roulet}.} \bibinfo{year}{2026}\natexlab{}.
\newblock \showarticletitle{Autoregressive Language Models are Secretly
  Energy-Based Models: Insights into the Lookahead Capabilities of Next-Token
  Prediction}. In \bibinfo{booktitle}{\emph{Proc. ICML}},
  Vol.~\bibinfo{volume}{306}. \bibinfo{pages}{8644--8675}.
\newblock


\bibitem[Bond-Taylor et~al\mbox{.}(2022)]%
        {bondtaylor2021deep}
\bibfield{author}{\bibinfo{person}{Sam Bond-Taylor}, \bibinfo{person}{Adam
  Leach}, \bibinfo{person}{Yang Long}, {and} \bibinfo{person}{Chris~G.
  Willcocks}.} \bibinfo{year}{2022}\natexlab{}.
\newblock \showarticletitle{Deep Generative Modelling: A Comparative Review of
  {VAE}s, {GAN}s, Normalizing Flows, Energy-Based and Autoregressive Models}.
\newblock \bibinfo{journal}{\emph{IEEE Trans. Pattern Anal. Mach. Intell.}}
  \bibinfo{volume}{44}, \bibinfo{number}{11} (\bibinfo{year}{2022}),
  \bibinfo{pages}{7327--7347}.
\newblock
\urldef\tempurl%
\url{https://doi.org/10.1109/TPAMI.2021.3116668}
\showDOI{\tempurl}


\bibitem[Burda et~al\mbox{.}(2015)]%
        {burda2015raise}
\bibfield{author}{\bibinfo{person}{Yuri Burda}, \bibinfo{person}{Roger Grosse},
  {and} \bibinfo{person}{Ruslan Salakhutdinov}.}
  \bibinfo{year}{2015}\natexlab{}.
\newblock \showarticletitle{Accurate and Conservative Estimates of {MRF}
  Log-Likelihood Using Reverse Annealing}. In \bibinfo{booktitle}{\emph{Proc.
  AISTATS}}, Vol.~\bibinfo{volume}{38}. \bibinfo{pages}{102--110}.
\newblock


\bibitem[Carbone(2025)]%
        {carbone2025hitchhiker}
\bibfield{author}{\bibinfo{person}{Davide Carbone}.}
  \bibinfo{year}{2025}\natexlab{}.
\newblock \showarticletitle{Hitchhiker's Guide on the Relation of Energy-Based
  Models with Other Generative Models, Sampling and Statistical Physics: A
  Comprehensive Review}.
\newblock \bibinfo{journal}{\emph{Trans. Mach. Learn. Res.}}
  (\bibinfo{year}{2025}).
\newblock
\urldef\tempurl%
\url{https://openreview.net/forum?id=VTgixSbrJI}
\showURL{%
\tempurl}


\bibitem[Carbone et~al\mbox{.}(2023)]%
        {carbone2023jarzynski}
\bibfield{author}{\bibinfo{person}{Davide Carbone}, \bibinfo{person}{Mengjian
  Hua}, \bibinfo{person}{Simon Coste}, {and} \bibinfo{person}{Eric
  Vanden-Eijnden}.} \bibinfo{year}{2023}\natexlab{}.
\newblock \showarticletitle{Efficient Training of Energy-Based Models Using
  {Jarzynski} Equality}. In \bibinfo{booktitle}{\emph{Proc. NeurIPS}},
  Vol.~\bibinfo{volume}{36}. \bibinfo{pages}{52583--52614}.
\newblock


\bibitem[Caron et~al\mbox{.}(2020)]%
        {caron2020unsupervised}
\bibfield{author}{\bibinfo{person}{Mathilde Caron}, \bibinfo{person}{Ishan
  Misra}, \bibinfo{person}{Julien Mairal}, \bibinfo{person}{Priya Goyal},
  \bibinfo{person}{Piotr Bojanowski}, {and} \bibinfo{person}{Armand Joulin}.}
  \bibinfo{year}{2020}\natexlab{}.
\newblock \showarticletitle{Unsupervised learning of visual features by
  contrasting cluster assignments}. In \bibinfo{booktitle}{\emph{Proc.
  NeurIPS}}, Vol.~\bibinfo{volume}{33}. \bibinfo{pages}{9912--9924}.
\newblock


\bibitem[Caron et~al\mbox{.}(2021)]%
        {caron2021dino}
\bibfield{author}{\bibinfo{person}{Mathilde Caron}, \bibinfo{person}{Hugo
  Touvron}, \bibinfo{person}{Ishan Misra}, \bibinfo{person}{Herv{\'e}
  J{\'e}gou}, \bibinfo{person}{Julien Mairal}, \bibinfo{person}{Piotr
  Bojanowski}, {and} \bibinfo{person}{Armand Joulin}.}
  \bibinfo{year}{2021}\natexlab{}.
\newblock \showarticletitle{Emerging Properties in Self-Supervised Vision
  Transformers}. In \bibinfo{booktitle}{\emph{Proc. ICCV}}.
  \bibinfo{pages}{9650--9660}.
\newblock
\urldef\tempurl%
\url{https://doi.org/10.1109/ICCV48922.2021.00951}
\showDOI{\tempurl}


\bibitem[Carreira-Perpi{\~n}{\'a}n and Hinton(2005)]%
        {carreira2005}
\bibfield{author}{\bibinfo{person}{Miguel~{\'A}. Carreira-Perpi{\~n}{\'a}n}
  {and} \bibinfo{person}{Geoffrey~E. Hinton}.} \bibinfo{year}{2005}\natexlab{}.
\newblock \showarticletitle{On Contrastive Divergence Learning}. In
  \bibinfo{booktitle}{\emph{Proc. AISTATS}}, Vol.~\bibinfo{volume}{R5}.
  \bibinfo{pages}{33--40}.
\newblock


\bibitem[Ceylan and Gutmann(2018)]%
        {ceylan2018conditional}
\bibfield{author}{\bibinfo{person}{Ciwan Ceylan} {and}
  \bibinfo{person}{Michael~U. Gutmann}.} \bibinfo{year}{2018}\natexlab{}.
\newblock \showarticletitle{Conditional noise-contrastive estimation of
  unnormalised models}. In \bibinfo{booktitle}{\emph{Proc. ICML}},
  Vol.~\bibinfo{volume}{80}. \bibinfo{pages}{726--734}.
\newblock


\bibitem[Chao et~al\mbox{.}(2023)]%
        {chao2023investigating}
\bibfield{author}{\bibinfo{person}{Chen-Hao Chao}, \bibinfo{person}{Wei-Fang
  Sun}, \bibinfo{person}{Bo-Wun Cheng}, {and} \bibinfo{person}{Chun-Yi Lee}.}
  \bibinfo{year}{2023}\natexlab{}.
\newblock \showarticletitle{On Investigating the Conservative Property of
  Score-Based Generative Models}. In \bibinfo{booktitle}{\emph{Proc. ICML}},
  Vol.~\bibinfo{volume}{202}. \bibinfo{pages}{4076--4095}.
\newblock


\bibitem[Che et~al\mbox{.}(2020)]%
        {che2020residual}
\bibfield{author}{\bibinfo{person}{Tong Che}, \bibinfo{person}{Ruixiang Zhang},
  \bibinfo{person}{Jascha Sohl-Dickstein}, \bibinfo{person}{Hugo Larochelle},
  \bibinfo{person}{Liam Paull}, \bibinfo{person}{Yuan Cao}, {and}
  \bibinfo{person}{Yoshua Bengio}.} \bibinfo{year}{2020}\natexlab{}.
\newblock \showarticletitle{Your {GAN} is Secretly an Energy-Based Model and
  You Should Use Discriminator Driven Latent Sampling}. In
  \bibinfo{booktitle}{\emph{Proc. NeurIPS}}, Vol.~\bibinfo{volume}{33}.
  \bibinfo{pages}{12275--12287}.
\newblock


\bibitem[Chehab et~al\mbox{.}(2023)]%
        {chehab2023provable}
\bibfield{author}{\bibinfo{person}{Omar Chehab}, \bibinfo{person}{Aapo
  Hyv{\"a}rinen}, {and} \bibinfo{person}{Andrej Risteski}.}
  \bibinfo{year}{2023}\natexlab{}.
\newblock \showarticletitle{Provable benefits of annealing for estimating
  normalizing constants: Importance Sampling, Noise-Contrastive Estimation, and
  beyond}. In \bibinfo{booktitle}{\emph{Proc. NeurIPS}}.
\newblock
\urldef\tempurl%
\url{https://openreview.net/forum?id=iWGC0Nsq9i}
\showURL{%
\tempurl}


\bibitem[Chen et~al\mbox{.}(2018)]%
        {chen2018neural}
\bibfield{author}{\bibinfo{person}{Ricky T.~Q. Chen}, \bibinfo{person}{Yulia
  Rubanova}, \bibinfo{person}{Jesse Bettencourt}, {and} \bibinfo{person}{David
  Duvenaud}.} \bibinfo{year}{2018}\natexlab{}.
\newblock \showarticletitle{Neural ordinary differential equations}. In
  \bibinfo{booktitle}{\emph{Proc. NeurIPS}}, Vol.~\bibinfo{volume}{31}.
  \bibinfo{pages}{6571--6583}.
\newblock


\bibitem[Chen et~al\mbox{.}(2025)]%
        {chen2025learning}
\bibfield{author}{\bibinfo{person}{Sitan Chen}, \bibinfo{person}{Vasilis
  Kontonis}, {and} \bibinfo{person}{Kulin Shah}.}
  \bibinfo{year}{2025}\natexlab{}.
\newblock \showarticletitle{Learning General {G}aussian Mixtures with Efficient
  Score Matching}. In \bibinfo{booktitle}{\emph{Proc. COLT}},
  Vol.~\bibinfo{volume}{291}. \bibinfo{pages}{1029--1090}.
\newblock


\bibitem[Chen et~al\mbox{.}(2020)]%
        {chen2020simclr}
\bibfield{author}{\bibinfo{person}{Ting Chen}, \bibinfo{person}{Simon
  Kornblith}, \bibinfo{person}{Mohammad Norouzi}, {and}
  \bibinfo{person}{Geoffrey Hinton}.} \bibinfo{year}{2020}\natexlab{}.
\newblock \showarticletitle{A Simple Framework for Contrastive Learning of
  Visual Representations}. In \bibinfo{booktitle}{\emph{Proc. ICML}},
  Vol.~\bibinfo{volume}{119}. \bibinfo{pages}{1597--1607}.
\newblock


\bibitem[Chen and He(2021)]%
        {chen2021simsiam}
\bibfield{author}{\bibinfo{person}{Xinlei Chen} {and} \bibinfo{person}{Kaiming
  He}.} \bibinfo{year}{2021}\natexlab{}.
\newblock \showarticletitle{Exploring Simple Siamese Representation Learning}.
  In \bibinfo{booktitle}{\emph{Proc. CVPR}}. \bibinfo{pages}{15750--15758}.
\newblock
\urldef\tempurl%
\url{https://doi.org/10.1109/CVPR46437.2021.01549}
\showDOI{\tempurl}


\bibitem[Dai and Du(2026)]%
        {dai2026perspective}
\bibfield{author}{\bibinfo{person}{Bo Dai} {and} \bibinfo{person}{Yilun Du}.}
  \bibinfo{year}{2026}\natexlab{}.
\newblock \showarticletitle{An Energy-Based Perspective on Machine Learning}.
\newblock \bibinfo{journal}{\emph{arXiv preprint arXiv:2611.14383}}
  (\bibinfo{year}{2026}).
\newblock


\bibitem[Dawid and LeCun(2024)]%
        {dawid2023introduction}
\bibfield{author}{\bibinfo{person}{Anna Dawid} {and} \bibinfo{person}{Yann
  LeCun}.} \bibinfo{year}{2024}\natexlab{}.
\newblock \showarticletitle{Introduction to Latent Variable Energy-Based
  Models: A Path Toward Autonomous Machine Intelligence}.
\newblock \bibinfo{journal}{\emph{J. Stat. Mech.: Theory Exp.}}
  \bibinfo{volume}{2024}, \bibinfo{number}{10} (\bibinfo{year}{2024}),
  \bibinfo{pages}{104011}.
\newblock
\urldef\tempurl%
\url{https://doi.org/10.1088/1742-5468/ad292b}
\showDOI{\tempurl}


\bibitem[Demircigil et~al\mbox{.}(2017)]%
        {demircigil2017model}
\bibfield{author}{\bibinfo{person}{Mete Demircigil}, \bibinfo{person}{Judith
  Heusel}, \bibinfo{person}{Matthias L{\"o}we}, \bibinfo{person}{Sven Upgang},
  {and} \bibinfo{person}{Franck Vermet}.} \bibinfo{year}{2017}\natexlab{}.
\newblock \showarticletitle{On a model of associative memory with huge storage
  capacity}.
\newblock \bibinfo{journal}{\emph{J. Stat. Phys.}} \bibinfo{volume}{168},
  \bibinfo{number}{2} (\bibinfo{year}{2017}), \bibinfo{pages}{288--299}.
\newblock


\bibitem[Deng et~al\mbox{.}(2020)]%
        {deng2020residual}
\bibfield{author}{\bibinfo{person}{Yuntian Deng}, \bibinfo{person}{Anton
  Bakhtin}, \bibinfo{person}{Myle Ott}, \bibinfo{person}{Arthur Szlam}, {and}
  \bibinfo{person}{Marc'Aurelio Ranzato}.} \bibinfo{year}{2020}\natexlab{}.
\newblock \showarticletitle{Residual Energy-Based Models for Text Generation}.
  In \bibinfo{booktitle}{\emph{Proc. ICLR}}.
\newblock
\urldef\tempurl%
\url{https://openreview.net/forum?id=B1l4SgHKDH}
\showURL{%
\tempurl}


\bibitem[Desjardins et~al\mbox{.}(2010)]%
        {desjardins2010tempered}
\bibfield{author}{\bibinfo{person}{G. Desjardins}, \bibinfo{person}{A.
  Courville}, \bibinfo{person}{Y. Bengio}, \bibinfo{person}{P. Vincent}, {and}
  \bibinfo{person}{O. Delalleau}.} \bibinfo{year}{2010}\natexlab{}.
\newblock \showarticletitle{Tempered {M}arkov Chain {M}onte {C}arlo for
  Training of Restricted {B}oltzmann Machines}. In
  \bibinfo{booktitle}{\emph{Proc. AISTATS}}, Vol.~\bibinfo{volume}{9}.
  \bibinfo{pages}{145--152}.
\newblock


\bibitem[Dhariwal and Nichol(2021)]%
        {dhariwal2021diffusion}
\bibfield{author}{\bibinfo{person}{Prafulla Dhariwal} {and}
  \bibinfo{person}{Alexander~Quinn Nichol}.} \bibinfo{year}{2021}\natexlab{}.
\newblock \showarticletitle{Diffusion models beat {GANs} on image synthesis}.
  In \bibinfo{booktitle}{\emph{Proc. NeurIPS}}.
\newblock
\urldef\tempurl%
\url{https://papers.nips.cc/paper/2021/hash/49ad23d1ec9fa4bd8d77d02681df5cfa-Abstract.html}
\showURL{%
\tempurl}


\bibitem[Du et~al\mbox{.}(2023)]%
        {du2023reduce}
\bibfield{author}{\bibinfo{person}{Yilun Du}, \bibinfo{person}{Conor Durkan},
  \bibinfo{person}{Robin Strudel}, \bibinfo{person}{Joshua~B. Tenenbaum},
  \bibinfo{person}{Sander Dieleman}, \bibinfo{person}{Rob Fergus},
  \bibinfo{person}{Jascha Sohl-Dickstein}, \bibinfo{person}{Arnaud Doucet},
  {and} \bibinfo{person}{Will Grathwohl}.} \bibinfo{year}{2023}\natexlab{}.
\newblock \showarticletitle{Reduce, Reuse, Recycle: Compositional Generation
  with Energy-Based Diffusion Models and {MCMC}}. In
  \bibinfo{booktitle}{\emph{Proc. ICML}}, Vol.~\bibinfo{volume}{202}.
  \bibinfo{pages}{8489--8510}.
\newblock


\bibitem[Du et~al\mbox{.}(2020)]%
        {du2020compositional}
\bibfield{author}{\bibinfo{person}{Yilun Du}, \bibinfo{person}{Shuang Li},
  {and} \bibinfo{person}{Igor Mordatch}.} \bibinfo{year}{2020}\natexlab{}.
\newblock \showarticletitle{Compositional Visual Generation with Energy Based
  Models}. In \bibinfo{booktitle}{\emph{Proc. NeurIPS}},
  Vol.~\bibinfo{volume}{33}. \bibinfo{pages}{6637--6647}.
\newblock


\bibitem[Du et~al\mbox{.}(2021)]%
        {du2021improved}
\bibfield{author}{\bibinfo{person}{Yilun Du}, \bibinfo{person}{Shuang Li},
  \bibinfo{person}{Joshua Tenenbaum}, {and} \bibinfo{person}{Igor Mordatch}.}
  \bibinfo{year}{2021}\natexlab{}.
\newblock \showarticletitle{Improved Contrastive Divergence Training of
  Energy-Based Models}. In \bibinfo{booktitle}{\emph{Proc. ICML}},
  Vol.~\bibinfo{volume}{139}. \bibinfo{pages}{2837--2848}.
\newblock


\bibitem[Du et~al\mbox{.}(2022)]%
        {du2022reasoning}
\bibfield{author}{\bibinfo{person}{Yilun Du}, \bibinfo{person}{Shuang Li},
  \bibinfo{person}{Joshua~B. Tenenbaum}, {and} \bibinfo{person}{Igor
  Mordatch}.} \bibinfo{year}{2022}\natexlab{}.
\newblock \showarticletitle{Learning Iterative Reasoning through Energy
  Minimization}. In \bibinfo{booktitle}{\emph{Proc. ICML}},
  Vol.~\bibinfo{volume}{162}. \bibinfo{pages}{5570--5582}.
\newblock


\bibitem[Du et~al\mbox{.}(2024)]%
        {du2024iterative}
\bibfield{author}{\bibinfo{person}{Yilun Du}, \bibinfo{person}{Jiayuan Mao},
  {and} \bibinfo{person}{Joshua~B. Tenenbaum}.}
  \bibinfo{year}{2024}\natexlab{}.
\newblock \showarticletitle{Learning Iterative Reasoning through Energy
  Diffusion}. In \bibinfo{booktitle}{\emph{Proc. ICML}},
  Vol.~\bibinfo{volume}{235}. \bibinfo{pages}{11764--11776}.
\newblock


\bibitem[Du and Mordatch(2019)]%
        {du2019igebm}
\bibfield{author}{\bibinfo{person}{Yilun Du} {and} \bibinfo{person}{Igor
  Mordatch}.} \bibinfo{year}{2019}\natexlab{}.
\newblock \showarticletitle{Implicit Generation and Modeling with Energy-Based
  Models}. In \bibinfo{booktitle}{\emph{Proc. NeurIPS}},
  Vol.~\bibinfo{volume}{32}. \bibinfo{pages}{3608--3618}.
\newblock


\bibitem[Duane et~al\mbox{.}(1987)]%
        {duane1987hybrid}
\bibfield{author}{\bibinfo{person}{Simon Duane}, \bibinfo{person}{Anthony~D.
  Kennedy}, \bibinfo{person}{Brian~J. Pendleton}, {and} \bibinfo{person}{Duncan
  Roweth}.} \bibinfo{year}{1987}\natexlab{}.
\newblock \showarticletitle{Hybrid {Monte Carlo}}.
\newblock \bibinfo{journal}{\emph{Phys. Lett. B}} \bibinfo{volume}{195},
  \bibinfo{number}{2} (\bibinfo{year}{1987}), \bibinfo{pages}{216--222}.
\newblock
\urldef\tempurl%
\url{https://doi.org/10.1016/0370-2693(87)91197-X}
\showDOI{\tempurl}


\bibitem[Efron(2011)]%
        {efron2011tweedie}
\bibfield{author}{\bibinfo{person}{Bradley Efron}.}
  \bibinfo{year}{2011}\natexlab{}.
\newblock \showarticletitle{{Tweedie's} Formula and Selection Bias}.
\newblock \bibinfo{journal}{\emph{J. Amer. Statist. Assoc.}}
  \bibinfo{volume}{106}, \bibinfo{number}{496} (\bibinfo{year}{2011}),
  \bibinfo{pages}{1602--1614}.
\newblock
\urldef\tempurl%
\url{https://doi.org/10.1198/jasa.2011.tm11181}
\showDOI{\tempurl}


\bibitem[Florence et~al\mbox{.}(2021)]%
        {florence2021implicit}
\bibfield{author}{\bibinfo{person}{Pete Florence}, \bibinfo{person}{Corey
  Lynch}, \bibinfo{person}{Andy Zeng}, \bibinfo{person}{Oscar~A. Ramirez},
  \bibinfo{person}{Ayzaan Wahid}, \bibinfo{person}{Laura Downs},
  \bibinfo{person}{Adrian Wong}, \bibinfo{person}{Johnny Lee},
  \bibinfo{person}{Igor Mordatch}, {and} \bibinfo{person}{Jonathan Tompson}.}
  \bibinfo{year}{2021}\natexlab{}.
\newblock \showarticletitle{Implicit Behavioral Cloning}. In
  \bibinfo{booktitle}{\emph{Proc. CoRL}}, Vol.~\bibinfo{volume}{164}.
  \bibinfo{pages}{158--168}.
\newblock


\bibitem[Freund and Haussler(1991)]%
        {freund1991unsupervised}
\bibfield{author}{\bibinfo{person}{Yoav Freund} {and} \bibinfo{person}{David
  Haussler}.} \bibinfo{year}{1991}\natexlab{}.
\newblock \showarticletitle{Unsupervised learning of distributions on binary
  vectors using two layer networks}. In \bibinfo{booktitle}{\emph{Proc.
  NeurIPS}}, Vol.~\bibinfo{volume}{4}. \bibinfo{pages}{912--919}.
\newblock


\bibitem[Gao et~al\mbox{.}(2020)]%
        {gao2020flowcontrastive}
\bibfield{author}{\bibinfo{person}{Ruiqi Gao}, \bibinfo{person}{Erik Nijkamp},
  \bibinfo{person}{Diederik~P. Kingma}, \bibinfo{person}{Zhen Xu},
  \bibinfo{person}{Andrew~M. Dai}, {and} \bibinfo{person}{Ying~Nian Wu}.}
  \bibinfo{year}{2020}\natexlab{}.
\newblock \showarticletitle{Flow contrastive estimation of energy-based
  models}. In \bibinfo{booktitle}{\emph{Proc. CVPR}}.
  \bibinfo{pages}{7518--7528}.
\newblock
\urldef\tempurl%
\url{https://doi.org/10.1109/CVPR42600.2020.00754}
\showDOI{\tempurl}


\bibitem[Gao et~al\mbox{.}(2021)]%
        {gao2021recovery}
\bibfield{author}{\bibinfo{person}{Ruiqi Gao}, \bibinfo{person}{Yang Song},
  \bibinfo{person}{Ben Poole}, \bibinfo{person}{Ying~Nian Wu}, {and}
  \bibinfo{person}{Diederik~P. Kingma}.} \bibinfo{year}{2021}\natexlab{}.
\newblock \showarticletitle{Learning Energy-Based Models by Diffusion Recovery
  Likelihood}. In \bibinfo{booktitle}{\emph{Proc. ICLR}}.
\newblock
\urldef\tempurl%
\url{https://openreview.net/forum?id=v_1Soh8QUNc}
\showURL{%
\tempurl}


\bibitem[Garrido et~al\mbox{.}(2023)]%
        {garrido2023rankme}
\bibfield{author}{\bibinfo{person}{Quentin Garrido}, \bibinfo{person}{Randall
  Balestriero}, \bibinfo{person}{Laurent Najman}, {and} \bibinfo{person}{Yann
  LeCun}.} \bibinfo{year}{2023}\natexlab{}.
\newblock \showarticletitle{{RankMe}: Assessing the downstream performance of
  pretrained self-supervised representations by their rank}. In
  \bibinfo{booktitle}{\emph{Proc. ICML}}, Vol.~\bibinfo{volume}{202}.
  \bibinfo{pages}{10929--10974}.
\newblock


\bibitem[Geifman and El-Yaniv(2019)]%
        {geifman2019selectivenet}
\bibfield{author}{\bibinfo{person}{Yonatan Geifman} {and} \bibinfo{person}{Ran
  El-Yaniv}.} \bibinfo{year}{2019}\natexlab{}.
\newblock \showarticletitle{{SelectiveNet}: A Deep Neural Network with an
  Integrated Reject Option}. In \bibinfo{booktitle}{\emph{Proc. ICML}},
  Vol.~\bibinfo{volume}{97}. \bibinfo{pages}{2151--2159}.
\newblock


\bibitem[Geman and Geman(1984)]%
        {geman1984gibbs}
\bibfield{author}{\bibinfo{person}{S. Geman} {and} \bibinfo{person}{D. Geman}.}
  \bibinfo{year}{1984}\natexlab{}.
\newblock \showarticletitle{Stochastic Relaxation, {G}ibbs Distributions, and
  the {B}ayesian Restoration of Images}.
\newblock \bibinfo{journal}{\emph{IEEE Trans. Pattern Anal. Mach. Intell.}}
  \bibinfo{volume}{PAMI-6}, \bibinfo{number}{6} (\bibinfo{year}{1984}),
  \bibinfo{pages}{721--741}.
\newblock
\urldef\tempurl%
\url{https://doi.org/10.1109/TPAMI.1984.4767596}
\showDOI{\tempurl}


\bibitem[Gibbs(1902)]%
        {gibbs1902elementary}
\bibfield{author}{\bibinfo{person}{J.~Willard Gibbs}.}
  \bibinfo{year}{1902}\natexlab{}.
\newblock \bibinfo{booktitle}{\emph{Elementary Principles in Statistical
  Mechanics, Developed with Especial Reference to the Rational Foundation of
  Thermodynamics}}.
\newblock \bibinfo{publisher}{Charles Scribner's Sons}, \bibinfo{address}{New
  York}.
\newblock


\bibitem[Gladstone et~al\mbox{.}(2026)]%
        {gladstone2025ebt}
\bibfield{author}{\bibinfo{person}{Alexi Gladstone}, \bibinfo{person}{Ganesh
  Nanduru}, \bibinfo{person}{Md~Mofijul Islam}, \bibinfo{person}{Peixuan Han},
  \bibinfo{person}{Hyeonjeong Ha}, \bibinfo{person}{Aman Chadha},
  \bibinfo{person}{Yilun Du}, \bibinfo{person}{Heng Ji},
  \bibinfo{person}{Jundong Li}, {and} \bibinfo{person}{Tariq Iqbal}.}
  \bibinfo{year}{2026}\natexlab{}.
\newblock \showarticletitle{Energy-Based Transformers Are Scalable Learners and
  Thinkers}. In \bibinfo{booktitle}{\emph{Proc. ICLR}}.
\newblock
\urldef\tempurl%
\url{https://openreview.net/forum?id=ZBj3Qp1bYg}
\showURL{%
\tempurl}


\bibitem[Glaser et~al\mbox{.}(2024)]%
        {glaser2024near}
\bibfield{author}{\bibinfo{person}{Pierre Glaser}, \bibinfo{person}{Kevin~Han
  Huang}, {and} \bibinfo{person}{Arthur Gretton}.}
  \bibinfo{year}{2024}\natexlab{}.
\newblock \showarticletitle{Near-Optimality of Contrastive Divergence
  Algorithms}. In \bibinfo{booktitle}{\emph{Proc. NeurIPS}}.
\newblock
\urldef\tempurl%
\url{https://openreview.net/forum?id=Q74JVgKCP6}
\showURL{%
\tempurl}


\bibitem[G{\"o}gl and Yau(2026)]%
        {gogl2026varjepa}
\bibfield{author}{\bibinfo{person}{Moritz G{\"o}gl} {and}
  \bibinfo{person}{Christopher Yau}.} \bibinfo{year}{2026}\natexlab{}.
\newblock \showarticletitle{{Var-JEPA}: A Variational Formulation of the
  Joint-Embedding Predictive Architecture -- Bridging Predictive and Generative
  Self-Supervised Learning}. In \bibinfo{booktitle}{\emph{Proc. ICML}},
  Vol.~\bibinfo{volume}{306}. \bibinfo{pages}{35490--35513}.
\newblock


\bibitem[Gorham and Mackey(2017)]%
        {gorham2017measuring}
\bibfield{author}{\bibinfo{person}{Jackson Gorham} {and}
  \bibinfo{person}{Lester Mackey}.} \bibinfo{year}{2017}\natexlab{}.
\newblock \showarticletitle{Measuring Sample Quality with Kernels}. In
  \bibinfo{booktitle}{\emph{Proc. ICML}}, Vol.~\bibinfo{volume}{70}.
  \bibinfo{pages}{1292--1301}.
\newblock


\bibitem[Grathwohl et~al\mbox{.}(2021a)]%
        {grathwohl2021nomcmc}
\bibfield{author}{\bibinfo{person}{Will Grathwohl}, \bibinfo{person}{Jacob
  Kelly}, \bibinfo{person}{Milad Hashemi}, \bibinfo{person}{Mohammad Norouzi},
  \bibinfo{person}{Kevin Swersky}, {and} \bibinfo{person}{David Duvenaud}.}
  \bibinfo{year}{2021}\natexlab{a}.
\newblock \showarticletitle{No {MCMC} for me: Amortized sampling for fast and
  stable training of energy-based models}. In \bibinfo{booktitle}{\emph{Proc.
  ICLR}}.
\newblock
\urldef\tempurl%
\url{https://openreview.net/forum?id=ixpSxO9flk3}
\showURL{%
\tempurl}


\bibitem[Grathwohl et~al\mbox{.}(2021b)]%
        {grathwohl2021oops}
\bibfield{author}{\bibinfo{person}{Will Grathwohl}, \bibinfo{person}{Kevin
  Swersky}, \bibinfo{person}{Milad Hashemi}, \bibinfo{person}{David Duvenaud},
  {and} \bibinfo{person}{Chris~J. Maddison}.} \bibinfo{year}{2021}\natexlab{b}.
\newblock \showarticletitle{Oops {I} Took a Gradient: Scalable Sampling for
  Discrete Distributions}. In \bibinfo{booktitle}{\emph{Proc. ICML}},
  Vol.~\bibinfo{volume}{139}. \bibinfo{pages}{3831--3841}.
\newblock


\bibitem[Grathwohl et~al\mbox{.}(2020b)]%
        {grathwohl2020jem}
\bibfield{author}{\bibinfo{person}{Will Grathwohl}, \bibinfo{person}{Kuan-Chieh
  Wang}, \bibinfo{person}{J{\"o}rn-Henrik Jacobsen}, \bibinfo{person}{David
  Duvenaud}, \bibinfo{person}{Mohammad Norouzi}, {and} \bibinfo{person}{Kevin
  Swersky}.} \bibinfo{year}{2020}\natexlab{b}.
\newblock \showarticletitle{Your Classifier is Secretly an Energy Based Model
  and You Should Treat it Like One}. In \bibinfo{booktitle}{\emph{Proc. ICLR}}.
\newblock
\urldef\tempurl%
\url{https://openreview.net/forum?id=Hkxzx0NtDB}
\showURL{%
\tempurl}


\bibitem[Grathwohl et~al\mbox{.}(2020a)]%
        {grathwohl2020lsd}
\bibfield{author}{\bibinfo{person}{Will Grathwohl}, \bibinfo{person}{Kuan-Chieh
  Wang}, \bibinfo{person}{J{\"o}rn-Henrik Jacobsen}, \bibinfo{person}{David
  Duvenaud}, {and} \bibinfo{person}{Richard Zemel}.}
  \bibinfo{year}{2020}\natexlab{a}.
\newblock \showarticletitle{Learning the {Stein} Discrepancy for Training and
  Evaluating Energy-Based Models without Sampling}. In
  \bibinfo{booktitle}{\emph{Proc. ICML}}, Vol.~\bibinfo{volume}{119}.
  \bibinfo{pages}{3732--3747}.
\newblock


\bibitem[Grill et~al\mbox{.}(2020)]%
        {grill2020byol}
\bibfield{author}{\bibinfo{person}{Jean-Bastien Grill},
  \bibinfo{person}{Florian Strub}, \bibinfo{person}{Florent Altch{\'e}},
  \bibinfo{person}{Corentin Tallec}, \bibinfo{person}{Pierre~H. Richemond},
  \bibinfo{person}{Elena Buchatskaya}, \bibinfo{person}{Carl Doersch},
  \bibinfo{person}{Bernardo~Avila Pires}, \bibinfo{person}{Zhaohan~Daniel Guo},
  \bibinfo{person}{Mohammad~Gheshlaghi Azar}, {et~al\mbox{.}}}
  \bibinfo{year}{2020}\natexlab{}.
\newblock \showarticletitle{Bootstrap Your Own Latent: A New Approach to
  Self-Supervised Learning}. In \bibinfo{booktitle}{\emph{Proc. NeurIPS}},
  Vol.~\bibinfo{volume}{33}. \bibinfo{pages}{21271--21284}.
\newblock


\bibitem[Grosse et~al\mbox{.}(2015)]%
        {grosse2015sandwiching}
\bibfield{author}{\bibinfo{person}{Roger~B. Grosse}, \bibinfo{person}{Zoubin
  Ghahramani}, {and} \bibinfo{person}{Ryan~P. Adams}.}
  \bibinfo{year}{2015}\natexlab{}.
\newblock \showarticletitle{Sandwiching the marginal likelihood using
  bidirectional {Monte Carlo}}.
\newblock \bibinfo{journal}{\emph{arXiv preprint arXiv:1511.02543}}
  (\bibinfo{year}{2015}).
\newblock


\bibitem[Guth et~al\mbox{.}(2025)]%
        {guth2025learning}
\bibfield{author}{\bibinfo{person}{Florentin Guth}, \bibinfo{person}{Zahra
  Kadkhodaie}, {and} \bibinfo{person}{Eero~P. Simoncelli}.}
  \bibinfo{year}{2025}\natexlab{}.
\newblock \showarticletitle{Learning normalized image densities via dual score
  matching}. In \bibinfo{booktitle}{\emph{Proc. NeurIPS}}.
\newblock
\urldef\tempurl%
\url{https://openreview.net/forum?id=wtYcS4kxpF}
\showURL{%
\tempurl}


\bibitem[Gutmann and Hyv{\"a}rinen(2010)]%
        {gutmann2010nce}
\bibfield{author}{\bibinfo{person}{Michael Gutmann} {and} \bibinfo{person}{Aapo
  Hyv{\"a}rinen}.} \bibinfo{year}{2010}\natexlab{}.
\newblock \showarticletitle{Noise-Contrastive Estimation: A New Estimation
  Principle for Unnormalized Statistical Models}. In
  \bibinfo{booktitle}{\emph{Proc. AISTATS}}, Vol.~\bibinfo{volume}{9}.
  \bibinfo{pages}{297--304}.
\newblock


\bibitem[Gutmann and Hyv{\"a}rinen(2012)]%
        {gutmann2012nce}
\bibfield{author}{\bibinfo{person}{Michael~U. Gutmann} {and}
  \bibinfo{person}{Aapo Hyv{\"a}rinen}.} \bibinfo{year}{2012}\natexlab{}.
\newblock \showarticletitle{Noise-Contrastive Estimation of Unnormalized
  Statistical Models, with Applications to Natural Image Statistics}.
\newblock \bibinfo{journal}{\emph{J. Mach. Learn. Res.}} \bibinfo{volume}{13},
  \bibinfo{number}{11} (\bibinfo{year}{2012}), \bibinfo{pages}{307--361}.
\newblock


\bibitem[Haarnoja et~al\mbox{.}(2017)]%
        {haarnoja2017energy}
\bibfield{author}{\bibinfo{person}{Tuomas Haarnoja}, \bibinfo{person}{Haoran
  Tang}, \bibinfo{person}{Pieter Abbeel}, {and} \bibinfo{person}{Sergey
  Levine}.} \bibinfo{year}{2017}\natexlab{}.
\newblock \showarticletitle{Reinforcement Learning with Deep Energy-Based
  Policies}. In \bibinfo{booktitle}{\emph{Proc. ICML}},
  Vol.~\bibinfo{volume}{70}. \bibinfo{pages}{1352--1361}.
\newblock


\bibitem[Han et~al\mbox{.}(2019)]%
        {han2019divergence}
\bibfield{author}{\bibinfo{person}{Tian Han}, \bibinfo{person}{Erik Nijkamp},
  \bibinfo{person}{Xiaolin Fang}, \bibinfo{person}{Mitch Hill},
  \bibinfo{person}{Song-Chun Zhu}, {and} \bibinfo{person}{Ying~Nian Wu}.}
  \bibinfo{year}{2019}\natexlab{}.
\newblock \showarticletitle{Divergence Triangle for Joint Training of Generator
  Model, Energy-Based Model, and Inferential Model}. In
  \bibinfo{booktitle}{\emph{Proc. CVPR}}. \bibinfo{pages}{8670--8679}.
\newblock
\urldef\tempurl%
\url{https://doi.org/10.1109/CVPR.2019.00887}
\showDOI{\tempurl}


\bibitem[He et~al\mbox{.}(2022)]%
        {he2022mae}
\bibfield{author}{\bibinfo{person}{Kaiming He}, \bibinfo{person}{Xinlei Chen},
  \bibinfo{person}{Saining Xie}, \bibinfo{person}{Yanghao Li},
  \bibinfo{person}{Piotr Doll{\'a}r}, {and} \bibinfo{person}{Ross Girshick}.}
  \bibinfo{year}{2022}\natexlab{}.
\newblock \showarticletitle{Masked Autoencoders Are Scalable Vision Learners}.
  In \bibinfo{booktitle}{\emph{Proc. CVPR}}. \bibinfo{pages}{16000--16009}.
\newblock
\urldef\tempurl%
\url{https://doi.org/10.1109/CVPR52688.2022.01553}
\showDOI{\tempurl}


\bibitem[He et~al\mbox{.}(2020)]%
        {he2020moco}
\bibfield{author}{\bibinfo{person}{Kaiming He}, \bibinfo{person}{Haoqi Fan},
  \bibinfo{person}{Yuxin Wu}, \bibinfo{person}{Saining Xie}, {and}
  \bibinfo{person}{Ross Girshick}.} \bibinfo{year}{2020}\natexlab{}.
\newblock \showarticletitle{Momentum Contrast for Unsupervised Visual
  Representation Learning}. In \bibinfo{booktitle}{\emph{Proc. CVPR}}.
  \bibinfo{pages}{9729--9738}.
\newblock
\urldef\tempurl%
\url{https://doi.org/10.1109/CVPR42600.2020.00975}
\showDOI{\tempurl}


\bibitem[Hendrycks and Gimpel(2017)]%
        {hendrycks2017baseline}
\bibfield{author}{\bibinfo{person}{Dan Hendrycks} {and} \bibinfo{person}{Kevin
  Gimpel}.} \bibinfo{year}{2017}\natexlab{}.
\newblock \showarticletitle{A baseline for detecting misclassified and
  out-of-distribution examples in neural networks}. In
  \bibinfo{booktitle}{\emph{Proc. ICLR}}.
\newblock
\urldef\tempurl%
\url{https://openreview.net/forum?id=Hkg4TI9xl}
\showURL{%
\tempurl}


\bibitem[Heusel et~al\mbox{.}(2017)]%
        {heusel2017gans}
\bibfield{author}{\bibinfo{person}{Martin Heusel}, \bibinfo{person}{Hubert
  Ramsauer}, \bibinfo{person}{Thomas Unterthiner}, \bibinfo{person}{Bernhard
  Nessler}, {and} \bibinfo{person}{Sepp Hochreiter}.}
  \bibinfo{year}{2017}\natexlab{}.
\newblock \showarticletitle{{GANs} trained by a two time-scale update rule
  converge to a local {Nash} equilibrium}. In \bibinfo{booktitle}{\emph{Proc.
  NeurIPS}}, Vol.~\bibinfo{volume}{30}. \bibinfo{pages}{6626--6637}.
\newblock


\bibitem[Hinton(2002)]%
        {hinton2002cd}
\bibfield{author}{\bibinfo{person}{Geoffrey~E. Hinton}.}
  \bibinfo{year}{2002}\natexlab{}.
\newblock \showarticletitle{Training Products of Experts by Minimizing
  Contrastive Divergence}.
\newblock \bibinfo{journal}{\emph{Neural Comput.}} \bibinfo{volume}{14},
  \bibinfo{number}{8} (\bibinfo{year}{2002}), \bibinfo{pages}{1771--1800}.
\newblock


\bibitem[Hinton(2012)]%
        {hinton2012practical}
\bibfield{author}{\bibinfo{person}{Geoffrey~E. Hinton}.}
  \bibinfo{year}{2012}\natexlab{}.
\newblock \showarticletitle{A practical guide to training restricted
  {Boltzmann} machines}.
\newblock In \bibinfo{booktitle}{\emph{Neural Networks: Tricks of the Trade}}.
  \bibinfo{publisher}{Springer}, \bibinfo{pages}{599--619}.
\newblock


\bibitem[Hinton et~al\mbox{.}(2006)]%
        {hinton2006dbn}
\bibfield{author}{\bibinfo{person}{Geoffrey~E. Hinton}, \bibinfo{person}{Simon
  Osindero}, {and} \bibinfo{person}{Yee-Whye Teh}.}
  \bibinfo{year}{2006}\natexlab{}.
\newblock \showarticletitle{A Fast Learning Algorithm for Deep Belief Nets}.
\newblock \bibinfo{journal}{\emph{Neural Comput.}} \bibinfo{volume}{18},
  \bibinfo{number}{7} (\bibinfo{year}{2006}), \bibinfo{pages}{1527--1554}.
\newblock
\urldef\tempurl%
\url{https://doi.org/10.1162/neco.2006.18.7.1527}
\showDOI{\tempurl}


\bibitem[Ho et~al\mbox{.}(2020)]%
        {ho2020ddpm}
\bibfield{author}{\bibinfo{person}{Jonathan Ho}, \bibinfo{person}{Ajay Jain},
  {and} \bibinfo{person}{Pieter Abbeel}.} \bibinfo{year}{2020}\natexlab{}.
\newblock \showarticletitle{Denoising Diffusion Probabilistic Models}. In
  \bibinfo{booktitle}{\emph{Proc. NeurIPS}}, Vol.~\bibinfo{volume}{33}.
  \bibinfo{pages}{6840--6851}.
\newblock


\bibitem[Ho and Salimans(2022)]%
        {ho2022classifier}
\bibfield{author}{\bibinfo{person}{Jonathan Ho} {and} \bibinfo{person}{Tim
  Salimans}.} \bibinfo{year}{2022}\natexlab{}.
\newblock \showarticletitle{Classifier-free diffusion guidance}.
\newblock \bibinfo{journal}{\emph{arXiv preprint arXiv:2207.12598}}
  (\bibinfo{year}{2022}).
\newblock
\newblock
\shownote{Short version in the NeurIPS 2021 Workshop on Deep Generative Models
  and Downstream Applications}.


\bibitem[Hoover et~al\mbox{.}(2023)]%
        {hoover2023energy}
\bibfield{author}{\bibinfo{person}{Benjamin Hoover}, \bibinfo{person}{Yuchen
  Liang}, \bibinfo{person}{Bao Pham}, \bibinfo{person}{Rameswar Panda},
  \bibinfo{person}{Hendrik Strobelt}, \bibinfo{person}{Duen~Horng Chau},
  \bibinfo{person}{Mohammed~J. Zaki}, {and} \bibinfo{person}{Dmitry Krotov}.}
  \bibinfo{year}{2023}\natexlab{}.
\newblock \showarticletitle{Energy Transformer}. In
  \bibinfo{booktitle}{\emph{Proc. NeurIPS}}.
\newblock
\urldef\tempurl%
\url{https://openreview.net/forum?id=MbwVNEx9KS}
\showURL{%
\tempurl}


\bibitem[Hopfield(1982)]%
        {hopfield1982}
\bibfield{author}{\bibinfo{person}{John~J. Hopfield}.}
  \bibinfo{year}{1982}\natexlab{}.
\newblock \showarticletitle{Neural Networks and Physical Systems with Emergent
  Collective Computational Abilities}.
\newblock \bibinfo{journal}{\emph{Proc. Nat. Acad. Sci.}} \bibinfo{volume}{79},
  \bibinfo{number}{8} (\bibinfo{year}{1982}), \bibinfo{pages}{2554--2558}.
\newblock
\urldef\tempurl%
\url{https://doi.org/10.1073/pnas.79.8.2554}
\showDOI{\tempurl}


\bibitem[Horvat and Pfister(2024)]%
        {horvat2024gauge}
\bibfield{author}{\bibinfo{person}{Christian Horvat} {and}
  \bibinfo{person}{Jean-Pascal Pfister}.} \bibinfo{year}{2024}\natexlab{}.
\newblock \showarticletitle{On gauge freedom, conservativity and intrinsic
  dimensionality estimation in diffusion models}. In
  \bibinfo{booktitle}{\emph{Proc. ICLR}}.
\newblock
\urldef\tempurl%
\url{https://openreview.net/forum?id=92KV9xAMhF}
\showURL{%
\tempurl}


\bibitem[Huembeli et~al\mbox{.}(2022)]%
        {huembeli2022physics}
\bibfield{author}{\bibinfo{person}{Patrick Huembeli},
  \bibinfo{person}{Juan~Miguel Arrazola}, \bibinfo{person}{Nathan Killoran},
  \bibinfo{person}{Masoud Mohseni}, {and} \bibinfo{person}{Peter Wittek}.}
  \bibinfo{year}{2022}\natexlab{}.
\newblock \showarticletitle{The Physics of Energy-Based Models}.
\newblock \bibinfo{journal}{\emph{Quantum Mach. Intell.}} \bibinfo{volume}{4},
  \bibinfo{number}{1} (\bibinfo{year}{2022}), \bibinfo{pages}{1}.
\newblock
\urldef\tempurl%
\url{https://doi.org/10.1007/s42484-021-00057-7}
\showDOI{\tempurl}


\bibitem[Hukushima and Nemoto(1996)]%
        {hukushima1996exchange}
\bibfield{author}{\bibinfo{person}{Koji Hukushima} {and} \bibinfo{person}{Koji
  Nemoto}.} \bibinfo{year}{1996}\natexlab{}.
\newblock \showarticletitle{Exchange {M}onte {C}arlo Method and Application to
  Spin Glass Simulations}.
\newblock \bibinfo{journal}{\emph{J. Phys. Soc. Jpn.}} \bibinfo{volume}{65},
  \bibinfo{number}{6} (\bibinfo{year}{1996}), \bibinfo{pages}{1604--1608}.
\newblock
\urldef\tempurl%
\url{https://doi.org/10.1143/JPSJ.65.1604}
\showDOI{\tempurl}


\bibitem[Hyv{\"a}rinen(2005)]%
        {hyvarinen2005}
\bibfield{author}{\bibinfo{person}{Aapo Hyv{\"a}rinen}.}
  \bibinfo{year}{2005}\natexlab{}.
\newblock \showarticletitle{Estimation of Non-Normalized Statistical Models by
  Score Matching}.
\newblock \bibinfo{journal}{\emph{J. Mach. Learn. Res.}} \bibinfo{volume}{6},
  \bibinfo{number}{24} (\bibinfo{year}{2005}), \bibinfo{pages}{695--709}.
\newblock


\bibitem[Jerrum and Sinclair(1993)]%
        {jerrum1993}
\bibfield{author}{\bibinfo{person}{Mark Jerrum} {and} \bibinfo{person}{Alistair
  Sinclair}.} \bibinfo{year}{1993}\natexlab{}.
\newblock \showarticletitle{Polynomial-Time Approximation Algorithms for the
  {I}sing Model}.
\newblock \bibinfo{journal}{\emph{SIAM J. Comput.}} \bibinfo{volume}{22},
  \bibinfo{number}{5} (\bibinfo{year}{1993}), \bibinfo{pages}{1087--1116}.
\newblock
\urldef\tempurl%
\url{https://doi.org/10.1137/0222066}
\showDOI{\tempurl}


\bibitem[Jing et~al\mbox{.}(2022)]%
        {jing2022dimensional}
\bibfield{author}{\bibinfo{person}{Li Jing}, \bibinfo{person}{Pascal Vincent},
  \bibinfo{person}{Yann LeCun}, {and} \bibinfo{person}{Yuandong Tian}.}
  \bibinfo{year}{2022}\natexlab{}.
\newblock \showarticletitle{Understanding Dimensional Collapse in Contrastive
  Self-Supervised Learning}. In \bibinfo{booktitle}{\emph{Proc. ICLR}}.
\newblock
\urldef\tempurl%
\url{https://openreview.net/forum?id=YevsQ05DEN7}
\showURL{%
\tempurl}


\bibitem[Kim and Bengio(2016)]%
        {kim2016deep}
\bibfield{author}{\bibinfo{person}{Taesup Kim} {and} \bibinfo{person}{Yoshua
  Bengio}.} \bibinfo{year}{2016}\natexlab{}.
\newblock \showarticletitle{Deep Directed Generative Models with Energy-Based
  Probability Estimation}. In \bibinfo{booktitle}{\emph{Proc. ICLR Workshop}}.
\newblock
\urldef\tempurl%
\url{https://arxiv.org/abs/1606.03439}
\showURL{%
\tempurl}


\bibitem[Kingma and Welling(2014)]%
        {kingma2014auto}
\bibfield{author}{\bibinfo{person}{Diederik~P. Kingma} {and}
  \bibinfo{person}{Max Welling}.} \bibinfo{year}{2014}\natexlab{}.
\newblock \showarticletitle{Auto-encoding variational {Bayes}}. In
  \bibinfo{booktitle}{\emph{Proc. ICLR}}.
\newblock
\urldef\tempurl%
\url{https://openreview.net/forum?id=33X9fd2-9FyZd}
\showURL{%
\tempurl}


\bibitem[Kirkpatrick et~al\mbox{.}(1983)]%
        {kirkpatrick1983annealing}
\bibfield{author}{\bibinfo{person}{S. Kirkpatrick}, \bibinfo{person}{C.~D.
  Gelatt}, {and} \bibinfo{person}{M.~P. Vecchi}.}
  \bibinfo{year}{1983}\natexlab{}.
\newblock \showarticletitle{Optimization by Simulated Annealing}.
\newblock \bibinfo{journal}{\emph{Science}} \bibinfo{volume}{220},
  \bibinfo{number}{4598} (\bibinfo{year}{1983}), \bibinfo{pages}{671--680}.
\newblock


\bibitem[Klindt et~al\mbox{.}(2026)]%
        {klindt2026lejepa}
\bibfield{author}{\bibinfo{person}{David Klindt}, \bibinfo{person}{Yann LeCun},
  {and} \bibinfo{person}{Randall Balestriero}.}
  \bibinfo{year}{2026}\natexlab{}.
\newblock \showarticletitle{When Does {LeJEPA} Learn a World Model?}. In
  \bibinfo{booktitle}{\emph{Proc. NeurIPS}}.
\newblock
\urldef\tempurl%
\url{https://openreview.net/forum?id=UmYyYHEj9P}
\showURL{%
\tempurl}


\bibitem[Koehler et~al\mbox{.}(2023)]%
        {koehler2023statistical}
\bibfield{author}{\bibinfo{person}{Frederic Koehler},
  \bibinfo{person}{Alexander Heckett}, {and} \bibinfo{person}{Andrej
  Risteski}.} \bibinfo{year}{2023}\natexlab{}.
\newblock \showarticletitle{Statistical Efficiency of Score Matching: The View
  from Isoperimetry}. In \bibinfo{booktitle}{\emph{Proc. ICLR}}.
\newblock
\urldef\tempurl%
\url{https://openreview.net/forum?id=TD7AnQjNzR6}
\showURL{%
\tempurl}


\bibitem[Koehler et~al\mbox{.}(2025)]%
        {koehler2025efficiently}
\bibfield{author}{\bibinfo{person}{Frederic Koehler}, \bibinfo{person}{Holden
  Lee}, {and} \bibinfo{person}{Thuy-Duong Vuong}.}
  \bibinfo{year}{2025}\natexlab{}.
\newblock \showarticletitle{Efficiently learning and sampling multimodal
  distributions with data-based initialization}. In
  \bibinfo{booktitle}{\emph{Proc. COLT}}, Vol.~\bibinfo{volume}{291}.
  \bibinfo{pages}{3264--3326}.
\newblock


\bibitem[Krotov and Hopfield(2016)]%
        {krotov2016dense}
\bibfield{author}{\bibinfo{person}{Dmitry Krotov} {and}
  \bibinfo{person}{John~J. Hopfield}.} \bibinfo{year}{2016}\natexlab{}.
\newblock \showarticletitle{Dense Associative Memory for Pattern Recognition}.
  In \bibinfo{booktitle}{\emph{Proc. NeurIPS}}, Vol.~\bibinfo{volume}{29}.
  \bibinfo{pages}{1172--1180}.
\newblock


\bibitem[Lafferty et~al\mbox{.}(2001)]%
        {lafferty2001crf}
\bibfield{author}{\bibinfo{person}{John Lafferty}, \bibinfo{person}{Andrew
  McCallum}, {and} \bibinfo{person}{Fernando C.~N. Pereira}.}
  \bibinfo{year}{2001}\natexlab{}.
\newblock \showarticletitle{Conditional Random Fields: Probabilistic Models for
  Segmenting and Labeling Sequence Data}. In \bibinfo{booktitle}{\emph{Proc.
  ICML}}. \bibinfo{pages}{282--289}.
\newblock


\bibitem[LeCun(2022)]%
        {lecun2022path}
\bibfield{author}{\bibinfo{person}{Yann LeCun}.}
  \bibinfo{year}{2022}\natexlab{}.
\newblock \showarticletitle{A Path Towards Autonomous Machine Intelligence}.
\newblock \bibinfo{journal}{\emph{OpenReview (Version 0.9.2)}}
  (\bibinfo{year}{2022}).
\newblock


\bibitem[LeCun et~al\mbox{.}(2007)]%
        {lecun2007tutorial}
\bibfield{author}{\bibinfo{person}{Yann LeCun}, \bibinfo{person}{Sumit Chopra},
  \bibinfo{person}{Raia Hadsell}, \bibinfo{person}{Marc'Aurelio Ranzato}, {and}
  \bibinfo{person}{Fu~Jie Huang}.} \bibinfo{year}{2007}\natexlab{}.
\newblock \showarticletitle{Energy-Based Models}.
\newblock In \bibinfo{booktitle}{\emph{Predicting Structured Data}},
  \bibfield{editor}{\bibinfo{person}{G.~Bakir}, \bibinfo{person}{T.~Hofmann},
  \bibinfo{person}{B.~Sch{\"o}lkopf}, \bibinfo{person}{A.~Smola},
  \bibinfo{person}{B.~Taskar}, {and} \bibinfo{person}{S.V.N. Vishwanathan}}
  (Eds.). \bibinfo{publisher}{MIT Press}, \bibinfo{address}{Cambridge, MA},
  \bibinfo{pages}{191--246}.
\newblock
\urldef\tempurl%
\url{https://doi.org/10.7551/mitpress/7443.003.0014}
\showDOI{\tempurl}


\bibitem[Lee et~al\mbox{.}(2023)]%
        {lee2023pitfalls}
\bibfield{author}{\bibinfo{person}{Holden Lee}, \bibinfo{person}{Chirag
  Pabbaraju}, \bibinfo{person}{Anish~Prasad Sevekari}, {and}
  \bibinfo{person}{Andrej Risteski}.} \bibinfo{year}{2023}\natexlab{}.
\newblock \showarticletitle{Pitfalls of {Gaussians} as a noise distribution in
  {NCE}}. In \bibinfo{booktitle}{\emph{Proc. ICLR}}.
\newblock
\urldef\tempurl%
\url{https://openreview.net/forum?id=ovZE0KsbM3S}
\showURL{%
\tempurl}


\bibitem[Li et~al\mbox{.}(2026)]%
        {li2026rethinking}
\bibfield{author}{\bibinfo{person}{Xianhang Li}, \bibinfo{person}{Chen Huang},
  \bibinfo{person}{Chun-Liang Li}, \bibinfo{person}{Eran Malach},
  \bibinfo{person}{Joshua~M. Susskind}, \bibinfo{person}{Vimal Thilak}, {and}
  \bibinfo{person}{Etai Littwin}.} \bibinfo{year}{2026}\natexlab{}.
\newblock \showarticletitle{Rethinking {JEPA}: Compute-Efficient Video
  Self-Supervised Learning with Frozen Teachers}. In
  \bibinfo{booktitle}{\emph{Proc. ICLR}}.
\newblock
\urldef\tempurl%
\url{https://openreview.net/forum?id=3cB9243E9i}
\showURL{%
\tempurl}


\bibitem[Lipman et~al\mbox{.}(2023)]%
        {lipman2023flow}
\bibfield{author}{\bibinfo{person}{Yaron Lipman}, \bibinfo{person}{Ricky T.~Q.
  Chen}, \bibinfo{person}{Heli Ben-Hamu}, \bibinfo{person}{Maximilian Nickel},
  {and} \bibinfo{person}{Matt Le}.} \bibinfo{year}{2023}\natexlab{}.
\newblock \showarticletitle{Flow Matching for Generative Modeling}. In
  \bibinfo{booktitle}{\emph{Proc. ICLR}}.
\newblock
\urldef\tempurl%
\url{https://openreview.net/forum?id=PqvMRDCJT9t}
\showURL{%
\tempurl}


\bibitem[Littwin et~al\mbox{.}(2024)]%
        {littwin2024jepa}
\bibfield{author}{\bibinfo{person}{Etai Littwin}, \bibinfo{person}{Omid
  Saremi}, \bibinfo{person}{Madhu Advani}, \bibinfo{person}{Vimal Thilak},
  \bibinfo{person}{Preetum Nakkiran}, \bibinfo{person}{Chen Huang}, {and}
  \bibinfo{person}{Joshua~M. Susskind}.} \bibinfo{year}{2024}\natexlab{}.
\newblock \showarticletitle{How {JEPA} Avoids Noisy Features: The Implicit Bias
  of Deep Linear Self Distillation Networks}. In
  \bibinfo{booktitle}{\emph{Proc. NeurIPS}}.
\newblock
\urldef\tempurl%
\url{https://openreview.net/forum?id=ez7w0Ss4g9}
\showURL{%
\tempurl}


\bibitem[Liu et~al\mbox{.}(2022)]%
        {liu2022compositional}
\bibfield{author}{\bibinfo{person}{Nan Liu}, \bibinfo{person}{Shuang Li},
  \bibinfo{person}{Yilun Du}, \bibinfo{person}{Antonio Torralba}, {and}
  \bibinfo{person}{Joshua~B. Tenenbaum}.} \bibinfo{year}{2022}\natexlab{}.
\newblock \showarticletitle{Compositional visual generation with composable
  diffusion models}. In \bibinfo{booktitle}{\emph{Proc. ECCV}}.
\newblock
\urldef\tempurl%
\url{https://doi.org/10.1007/978-3-031-19790-1_26}
\showDOI{\tempurl}


\bibitem[Liu et~al\mbox{.}(2020)]%
        {liu2020energy}
\bibfield{author}{\bibinfo{person}{Weitang Liu}, \bibinfo{person}{Xiaoyun
  Wang}, \bibinfo{person}{John Owens}, {and} \bibinfo{person}{Yixuan Li}.}
  \bibinfo{year}{2020}\natexlab{}.
\newblock \showarticletitle{Energy-based out-of-distribution detection}. In
  \bibinfo{booktitle}{\emph{Proc. NeurIPS}}, Vol.~\bibinfo{volume}{33}.
  \bibinfo{pages}{21464--21475}.
\newblock


\bibitem[Lou et~al\mbox{.}(2024)]%
        {lou2024discrete}
\bibfield{author}{\bibinfo{person}{Aaron Lou}, \bibinfo{person}{Chenlin Meng},
  {and} \bibinfo{person}{Stefano Ermon}.} \bibinfo{year}{2024}\natexlab{}.
\newblock \showarticletitle{Discrete diffusion modeling by estimating the
  ratios of the data distribution}. In \bibinfo{booktitle}{\emph{Proc. ICML}},
  Vol.~\bibinfo{volume}{235}. \bibinfo{pages}{32819--32848}.
\newblock


\bibitem[Ma and Collins(2018)]%
        {ma2018noise}
\bibfield{author}{\bibinfo{person}{Zhuang Ma} {and} \bibinfo{person}{Michael
  Collins}.} \bibinfo{year}{2018}\natexlab{}.
\newblock \showarticletitle{Noise Contrastive Estimation and Negative Sampling
  for Conditional Models: Consistency and Statistical Efficiency}. In
  \bibinfo{booktitle}{\emph{Proc. EMNLP}}. \bibinfo{pages}{3698--3707}.
\newblock
\urldef\tempurl%
\url{https://doi.org/10.18653/v1/D18-1405}
\showDOI{\tempurl}


\bibitem[Marks et~al\mbox{.}(2026)]%
        {marks2026learning}
\bibfield{author}{\bibinfo{person}{Joanna Marks}, \bibinfo{person}{Tim Y.~J.
  Wang}, {and} \bibinfo{person}{Omer~Deniz Akyildiz}.}
  \bibinfo{year}{2026}\natexlab{}.
\newblock \showarticletitle{Learning Latent Energy-Based Models via Interacting
  Particle {Langevin} Dynamics}. In \bibinfo{booktitle}{\emph{Proc. UAI}},
  Vol.~\bibinfo{volume}{337}. \bibinfo{pages}{4299--4322}.
\newblock


\bibitem[Miyato et~al\mbox{.}(2018)]%
        {miyato2018spectral}
\bibfield{author}{\bibinfo{person}{Takeru Miyato}, \bibinfo{person}{Toshiki
  Kataoka}, \bibinfo{person}{Masanori Koyama}, {and} \bibinfo{person}{Yuichi
  Yoshida}.} \bibinfo{year}{2018}\natexlab{}.
\newblock \showarticletitle{Spectral normalization for generative adversarial
  networks}. In \bibinfo{booktitle}{\emph{Proc. ICLR}}.
\newblock
\urldef\tempurl%
\url{https://openreview.net/forum?id=B1QRgziT-}
\showURL{%
\tempurl}


\bibitem[Mnih and Teh(2012)]%
        {mnih2012fast}
\bibfield{author}{\bibinfo{person}{Andriy Mnih} {and} \bibinfo{person}{Yee~Whye
  Teh}.} \bibinfo{year}{2012}\natexlab{}.
\newblock \showarticletitle{A fast and simple algorithm for training neural
  probabilistic language models}. In \bibinfo{booktitle}{\emph{Proc. ICML}}.
  \bibinfo{pages}{1751--1758}.
\newblock


\bibitem[Mo and Tong(2024)]%
        {mo2024connecting}
\bibfield{author}{\bibinfo{person}{Shentong Mo} {and}
  \bibinfo{person}{Shengbang Tong}.} \bibinfo{year}{2024}\natexlab{}.
\newblock \showarticletitle{Connecting Joint-Embedding Predictive Architecture
  with Contrastive Self-supervised Learning}. In
  \bibinfo{booktitle}{\emph{Proc. NeurIPS}}.
\newblock
\urldef\tempurl%
\url{https://openreview.net/forum?id=JvQnJWIj6m}
\showURL{%
\tempurl}


\bibitem[Nalisnick et~al\mbox{.}(2019)]%
        {nalisnick2019deep}
\bibfield{author}{\bibinfo{person}{Eric Nalisnick}, \bibinfo{person}{Akihiro
  Matsukawa}, \bibinfo{person}{Yee~Whye Teh}, \bibinfo{person}{Dilan Gorur},
  {and} \bibinfo{person}{Balaji Lakshminarayanan}.}
  \bibinfo{year}{2019}\natexlab{}.
\newblock \showarticletitle{Do deep generative models know what they don't
  know?}. In \bibinfo{booktitle}{\emph{Proc. ICLR}}.
\newblock
\urldef\tempurl%
\url{https://openreview.net/forum?id=H1xwNhCcYm}
\showURL{%
\tempurl}


\bibitem[Neal(2001)]%
        {neal2001ais}
\bibfield{author}{\bibinfo{person}{Radford~M. Neal}.}
  \bibinfo{year}{2001}\natexlab{}.
\newblock \showarticletitle{Annealed Importance Sampling}.
\newblock \bibinfo{journal}{\emph{Statist. Comput.}} \bibinfo{volume}{11},
  \bibinfo{number}{2} (\bibinfo{year}{2001}), \bibinfo{pages}{125--139}.
\newblock
\urldef\tempurl%
\url{https://doi.org/10.1023/A:1008923215028}
\showDOI{\tempurl}


\bibitem[Neal(2011)]%
        {neal2011mcmc}
\bibfield{author}{\bibinfo{person}{Radford~M. Neal}.}
  \bibinfo{year}{2011}\natexlab{}.
\newblock \showarticletitle{{MCMC} Using {Hamiltonian} Dynamics}.
\newblock In \bibinfo{booktitle}{\emph{Handbook of {Markov} Chain {Monte
  Carlo}}}, \bibfield{editor}{\bibinfo{person}{Steve Brooks},
  \bibinfo{person}{Andrew Gelman}, \bibinfo{person}{Galin~L. Jones}, {and}
  \bibinfo{person}{Xiao-Li Meng}} (Eds.). \bibinfo{publisher}{Chapman and
  Hall/CRC}, \bibinfo{address}{New York}, \bibinfo{pages}{113--162}.
\newblock
\urldef\tempurl%
\url{https://doi.org/10.1201/b10905-6}
\showDOI{\tempurl}


\bibitem[Nijkamp et~al\mbox{.}(2022)]%
        {nijkamp2022mcmc}
\bibfield{author}{\bibinfo{person}{Erik Nijkamp}, \bibinfo{person}{Ruiqi Gao},
  \bibinfo{person}{Pavel Sountsov}, \bibinfo{person}{Srinivas Vasudevan},
  \bibinfo{person}{Bo Pang}, \bibinfo{person}{Song-Chun Zhu}, {and}
  \bibinfo{person}{Ying~Nian Wu}.} \bibinfo{year}{2022}\natexlab{}.
\newblock \showarticletitle{{MCMC} Should Mix: Learning Energy-Based Model with
  Neural Transport Latent Space {MCMC}}. In \bibinfo{booktitle}{\emph{Proc.
  ICLR}}.
\newblock
\urldef\tempurl%
\url{https://openreview.net/forum?id=4C93Qvn-tz}
\showURL{%
\tempurl}


\bibitem[Nijkamp et~al\mbox{.}(2020)]%
        {nijkamp2020anatomy}
\bibfield{author}{\bibinfo{person}{Erik Nijkamp}, \bibinfo{person}{Mitch Hill},
  \bibinfo{person}{Tian Han}, \bibinfo{person}{Song-Chun Zhu}, {and}
  \bibinfo{person}{Ying~Nian Wu}.} \bibinfo{year}{2020}\natexlab{}.
\newblock \showarticletitle{On the Anatomy of {MCMC}-Based Maximum Likelihood
  Learning of Energy-Based Models}. In \bibinfo{booktitle}{\emph{Proc. AAAI}},
  Vol.~\bibinfo{volume}{34}. \bibinfo{pages}{5272--5280}.
\newblock


\bibitem[Nijkamp et~al\mbox{.}(2019)]%
        {nijkamp2019learning}
\bibfield{author}{\bibinfo{person}{Erik Nijkamp}, \bibinfo{person}{Mitch Hill},
  \bibinfo{person}{Song-Chun Zhu}, {and} \bibinfo{person}{Ying~Nian Wu}.}
  \bibinfo{year}{2019}\natexlab{}.
\newblock \showarticletitle{Learning Non-Convergent Non-Persistent Short-Run
  {MCMC} Toward Energy-Based Model}. In \bibinfo{booktitle}{\emph{Proc.
  NeurIPS}}. \bibinfo{pages}{5232--5242}.
\newblock


\bibitem[No{\'e} et~al\mbox{.}(2019)]%
        {noe2019boltzmann}
\bibfield{author}{\bibinfo{person}{Frank No{\'e}}, \bibinfo{person}{Simon
  Olsson}, \bibinfo{person}{Jonas K{\"o}hler}, {and} \bibinfo{person}{Hao Wu}.}
  \bibinfo{year}{2019}\natexlab{}.
\newblock \showarticletitle{{Boltzmann} Generators: Sampling Equilibrium States
  of Many-Body Systems with Deep Learning}.
\newblock \bibinfo{journal}{\emph{Science}} \bibinfo{volume}{365},
  \bibinfo{number}{6457} (\bibinfo{year}{2019}), \bibinfo{pages}{eaaw1147}.
\newblock
\urldef\tempurl%
\url{https://doi.org/10.1126/science.aaw1147}
\showDOI{\tempurl}


\bibitem[Olmin et~al\mbox{.}(2024)]%
        {olmin2024connection}
\bibfield{author}{\bibinfo{person}{Amanda Olmin}, \bibinfo{person}{Jakob
  Lindqvist}, \bibinfo{person}{Lennart Svensson}, {and}
  \bibinfo{person}{Fredrik Lindsten}.} \bibinfo{year}{2024}\natexlab{}.
\newblock \showarticletitle{On the connection between Noise-Contrastive
  Estimation and Contrastive Divergence}. In \bibinfo{booktitle}{\emph{Proc.
  AISTATS}}, Vol.~\bibinfo{volume}{238}. \bibinfo{pages}{3016--3024}.
\newblock


\bibitem[Oquab et~al\mbox{.}(2024)]%
        {oquab2023dinov2}
\bibfield{author}{\bibinfo{person}{Maxime Oquab}, \bibinfo{person}{Timoth{\'e}e
  Darcet}, \bibinfo{person}{Th{\'e}o Moutakanni}, \bibinfo{person}{Huy Vo},
  \bibinfo{person}{Marc Szafraniec}, \bibinfo{person}{Vasil Khalidov},
  \bibinfo{person}{Pierre Fernandez}, \bibinfo{person}{Daniel Haziza},
  \bibinfo{person}{Francisco Massa}, \bibinfo{person}{Alaaeldin El-Nouby},
  {et~al\mbox{.}}} \bibinfo{year}{2024}\natexlab{}.
\newblock \showarticletitle{{DINOv2}: Learning Robust Visual Features without
  Supervision}.
\newblock \bibinfo{journal}{\emph{Trans. Mach. Learn. Res.}}
  (\bibinfo{year}{2024}).
\newblock
\urldef\tempurl%
\url{https://openreview.net/forum?id=a68SUt6zFt}
\showURL{%
\tempurl}


\bibitem[Ou(2024)]%
        {ou2024energy}
\bibfield{author}{\bibinfo{person}{Zhijian Ou}.}
  \bibinfo{year}{2024}\natexlab{}.
\newblock \showarticletitle{Energy-Based Models with Applications to Speech and
  Language Processing}.
\newblock \bibinfo{journal}{\emph{Found. Trends Signal Process.}}
  \bibinfo{volume}{18}, \bibinfo{number}{1--2} (\bibinfo{year}{2024}),
  \bibinfo{pages}{1--199}.
\newblock
\urldef\tempurl%
\url{https://doi.org/10.1561/2000000117}
\showDOI{\tempurl}


\bibitem[Ouyang et~al\mbox{.}(2026)]%
        {ouyang2026diffclf}
\bibfield{author}{\bibinfo{person}{Ruikang Ouyang}, \bibinfo{person}{Louis
  Grenioux}, {and} \bibinfo{person}{Jos{\'e}~Miguel Hern{\'a}ndez-Lobato}.}
  \bibinfo{year}{2026}\natexlab{}.
\newblock \showarticletitle{A Diffusive Classification Loss for Learning
  Energy-based Generative Models}. In \bibinfo{booktitle}{\emph{Proc. ICML}},
  Vol.~\bibinfo{volume}{306}. \bibinfo{pages}{95197--95252}.
\newblock


\bibitem[Pang et~al\mbox{.}(2020)]%
        {pang2020latent}
\bibfield{author}{\bibinfo{person}{Bo Pang}, \bibinfo{person}{Tian Han},
  \bibinfo{person}{Erik Nijkamp}, \bibinfo{person}{Song-Chun Zhu}, {and}
  \bibinfo{person}{Ying~Nian Wu}.} \bibinfo{year}{2020}\natexlab{}.
\newblock \showarticletitle{Learning Latent Space Energy-Based Prior Model}. In
  \bibinfo{booktitle}{\emph{Proc. NeurIPS}}, Vol.~\bibinfo{volume}{33}.
  \bibinfo{pages}{21994--22008}.
\newblock


\bibitem[Papamakarios et~al\mbox{.}(2021)]%
        {papamakarios2021}
\bibfield{author}{\bibinfo{person}{George Papamakarios}, \bibinfo{person}{Eric
  Nalisnick}, \bibinfo{person}{Danilo~Jimenez Rezende}, \bibinfo{person}{Shakir
  Mohamed}, {and} \bibinfo{person}{Balaji Lakshminarayanan}.}
  \bibinfo{year}{2021}\natexlab{}.
\newblock \showarticletitle{Normalizing Flows for Probabilistic Modeling and
  Inference}.
\newblock \bibinfo{journal}{\emph{J. Mach. Learn. Res.}} \bibinfo{volume}{22},
  \bibinfo{number}{57} (\bibinfo{year}{2021}), \bibinfo{pages}{1--64}.
\newblock


\bibitem[Plainer et~al\mbox{.}(2025)]%
        {plainer2025consistent}
\bibfield{author}{\bibinfo{person}{Michael Plainer}, \bibinfo{person}{Hao Wu},
  \bibinfo{person}{Leon Klein}, \bibinfo{person}{Stephan G{\"u}nnemann}, {and}
  \bibinfo{person}{Frank No{\'e}}.} \bibinfo{year}{2025}\natexlab{}.
\newblock \showarticletitle{Consistent Sampling and Simulation: Molecular
  Dynamics with Energy-Based Diffusion Models}. In
  \bibinfo{booktitle}{\emph{Proc. NeurIPS}}, Vol.~\bibinfo{volume}{38}.
  \bibinfo{pages}{24460--24505}.
\newblock


\bibitem[Pope et~al\mbox{.}(2021)]%
        {pope2021intrinsic}
\bibfield{author}{\bibinfo{person}{Phillip Pope}, \bibinfo{person}{Chen Zhu},
  \bibinfo{person}{Ahmed Abdelkader}, \bibinfo{person}{Micah Goldblum}, {and}
  \bibinfo{person}{Tom Goldstein}.} \bibinfo{year}{2021}\natexlab{}.
\newblock \showarticletitle{The Intrinsic Dimension of Images and Its Impact on
  Learning}. In \bibinfo{booktitle}{\emph{Proc. ICLR}}.
\newblock
\urldef\tempurl%
\url{https://openreview.net/forum?id=XJk19XzGq2J}
\showURL{%
\tempurl}


\bibitem[Qin and Risteski(2024)]%
        {qin2024fit}
\bibfield{author}{\bibinfo{person}{Yilong Qin} {and} \bibinfo{person}{Andrej
  Risteski}.} \bibinfo{year}{2024}\natexlab{}.
\newblock \showarticletitle{Fit Like You Sample: Sample-Efficient Generalized
  Score Matching from Fast Mixing Diffusions}. In
  \bibinfo{booktitle}{\emph{Proc. COLT}}, Vol.~\bibinfo{volume}{247}.
  \bibinfo{pages}{4413--4457}.
\newblock


\bibitem[Ramsauer et~al\mbox{.}(2021)]%
        {ramsauer2021hopfield}
\bibfield{author}{\bibinfo{person}{Hubert Ramsauer}, \bibinfo{person}{Bernhard
  Sch{\"a}fl}, \bibinfo{person}{Johannes Lehner}, \bibinfo{person}{Philipp
  Seidl}, \bibinfo{person}{Michael Widrich}, \bibinfo{person}{Lukas Gruber},
  \bibinfo{person}{Markus Holzleitner}, \bibinfo{person}{Thomas Adler},
  \bibinfo{person}{David Kreil}, \bibinfo{person}{Michael Kopp},
  \bibinfo{person}{G{\"u}nter Klambauer}, \bibinfo{person}{Johannes
  Brandstetter}, {and} \bibinfo{person}{Sepp Hochreiter}.}
  \bibinfo{year}{2021}\natexlab{}.
\newblock \showarticletitle{{Hopfield} Networks is All You Need}. In
  \bibinfo{booktitle}{\emph{Proc. ICLR}}.
\newblock
\urldef\tempurl%
\url{https://openreview.net/forum?id=tL89RnzIiCd}
\showURL{%
\tempurl}


\bibitem[Rhodes et~al\mbox{.}(2020)]%
        {rhodes2020telescoping}
\bibfield{author}{\bibinfo{person}{Benjamin Rhodes}, \bibinfo{person}{Kai Xu},
  {and} \bibinfo{person}{Michael~U. Gutmann}.} \bibinfo{year}{2020}\natexlab{}.
\newblock \showarticletitle{Telescoping Density-Ratio Estimation}. In
  \bibinfo{booktitle}{\emph{Proc. NeurIPS}}, Vol.~\bibinfo{volume}{33}.
  \bibinfo{pages}{4905--4916}.
\newblock


\bibitem[Roberts and Tweedie(1996)]%
        {roberts1996langevin}
\bibfield{author}{\bibinfo{person}{Gareth~O. Roberts} {and}
  \bibinfo{person}{Richard~L. Tweedie}.} \bibinfo{year}{1996}\natexlab{}.
\newblock \showarticletitle{Exponential Convergence of {Langevin} Distributions
  and Their Discrete Approximations}.
\newblock \bibinfo{journal}{\emph{Bernoulli}} \bibinfo{volume}{2},
  \bibinfo{number}{4} (\bibinfo{year}{1996}), \bibinfo{pages}{341--363}.
\newblock
\urldef\tempurl%
\url{https://doi.org/10.2307/3318418}
\showDOI{\tempurl}


\bibitem[Ryu et~al\mbox{.}(2025)]%
        {ryu2025unified}
\bibfield{author}{\bibinfo{person}{Jongha~Jon Ryu}, \bibinfo{person}{Abhin
  Shah}, {and} \bibinfo{person}{Gregory~W. Wornell}.}
  \bibinfo{year}{2025}\natexlab{}.
\newblock \showarticletitle{A Unified View on Learning Unnormalized
  Distributions via Noise-Contrastive Estimation}. In
  \bibinfo{booktitle}{\emph{Proc. ICML}}, Vol.~\bibinfo{volume}{267}.
  \bibinfo{pages}{52444--52474}.
\newblock


\bibitem[Salakhutdinov and Hinton(2009)]%
        {salakhutdinov2009dbm}
\bibfield{author}{\bibinfo{person}{Ruslan Salakhutdinov} {and}
  \bibinfo{person}{Geoffrey Hinton}.} \bibinfo{year}{2009}\natexlab{}.
\newblock \showarticletitle{Deep {Boltzmann} Machines}. In
  \bibinfo{booktitle}{\emph{Proc. AISTATS}}, Vol.~\bibinfo{volume}{5}.
  \bibinfo{pages}{448--455}.
\newblock


\bibitem[Salimans and Ho(2021)]%
        {salimans2021should}
\bibfield{author}{\bibinfo{person}{Tim Salimans} {and}
  \bibinfo{person}{Jonathan Ho}.} \bibinfo{year}{2021}\natexlab{}.
\newblock \showarticletitle{Should {EBM}s Model the Energy or the Score?}. In
  \bibinfo{booktitle}{\emph{Proc. ICLR Workshop on Energy Based Models}}.
\newblock
\urldef\tempurl%
\url{https://openreview.net/forum?id=9AS-TF2jRNb}
\showURL{%
\tempurl}


\bibitem[Satorras et~al\mbox{.}(2021)]%
        {satorras2021en}
\bibfield{author}{\bibinfo{person}{V{\'i}ctor~Garcia Satorras},
  \bibinfo{person}{Emiel Hoogeboom}, {and} \bibinfo{person}{Max Welling}.}
  \bibinfo{year}{2021}\natexlab{}.
\newblock \showarticletitle{{E(n)} equivariant graph neural networks}. In
  \bibinfo{booktitle}{\emph{Proc. ICML}}, Vol.~\bibinfo{volume}{139}.
  \bibinfo{pages}{9323--9332}.
\newblock


\bibitem[Schr{\"o}der et~al\mbox{.}(2023)]%
        {schroder2023energy}
\bibfield{author}{\bibinfo{person}{Tobias Schr{\"o}der},
  \bibinfo{person}{Zijing Ou}, \bibinfo{person}{Jen~Ning Lim},
  \bibinfo{person}{Yingzhen Li}, \bibinfo{person}{Sebastian~J. Vollmer}, {and}
  \bibinfo{person}{Andrew~B. Duncan}.} \bibinfo{year}{2023}\natexlab{}.
\newblock \showarticletitle{Energy Discrepancies: A Score-Independent Loss for
  Energy-Based Models}. In \bibinfo{booktitle}{\emph{Proc. NeurIPS}},
  Vol.~\bibinfo{volume}{36}. \bibinfo{pages}{45300--45338}.
\newblock


\bibitem[Singh et~al\mbox{.}(2024)]%
        {singh2024revisiting}
\bibfield{author}{\bibinfo{person}{Sumeet Singh}, \bibinfo{person}{Stephen Tu},
  {and} \bibinfo{person}{Vikas Sindhwani}.} \bibinfo{year}{2024}\natexlab{}.
\newblock \showarticletitle{Revisiting Energy Based Models as Policies: Ranking
  Noise Contrastive Estimation and Interpolating Energy Models}.
\newblock \bibinfo{journal}{\emph{Trans. Mach. Learn. Res.}}
  (\bibinfo{year}{2024}).
\newblock
\urldef\tempurl%
\url{https://openreview.net/forum?id=JmKAYb7I00}
\showURL{%
\tempurl}


\bibitem[Smolensky(1986)]%
        {smolensky1986}
\bibfield{author}{\bibinfo{person}{Paul Smolensky}.}
  \bibinfo{year}{1986}\natexlab{}.
\newblock \showarticletitle{Information Processing in Dynamical Systems:
  Foundations of Harmony Theory}.
\newblock In \bibinfo{booktitle}{\emph{Parallel Distributed Processing:
  Explorations in the Microstructure of Cognition}}. Vol.~\bibinfo{volume}{1}.
  \bibinfo{publisher}{MIT Press}, \bibinfo{pages}{194--281}.
\newblock


\bibitem[Sohl-Dickstein et~al\mbox{.}(2015)]%
        {sohl2015}
\bibfield{author}{\bibinfo{person}{Jascha Sohl-Dickstein},
  \bibinfo{person}{Eric Weiss}, \bibinfo{person}{Niru Maheswaranathan}, {and}
  \bibinfo{person}{Surya Ganguli}.} \bibinfo{year}{2015}\natexlab{}.
\newblock \showarticletitle{Deep Unsupervised Learning Using Nonequilibrium
  Thermodynamics}. In \bibinfo{booktitle}{\emph{Proc. ICML}},
  Vol.~\bibinfo{volume}{37}. \bibinfo{pages}{2256--2265}.
\newblock


\bibitem[Song and Ermon(2019)]%
        {song2019ncsn}
\bibfield{author}{\bibinfo{person}{Yang Song} {and} \bibinfo{person}{Stefano
  Ermon}.} \bibinfo{year}{2019}\natexlab{}.
\newblock \showarticletitle{Generative Modeling by Estimating Gradients of the
  Data Distribution}. In \bibinfo{booktitle}{\emph{Proc. NeurIPS}},
  Vol.~\bibinfo{volume}{32}. \bibinfo{pages}{11918--11930}.
\newblock


\bibitem[Song et~al\mbox{.}(2020)]%
        {song2020sliced}
\bibfield{author}{\bibinfo{person}{Yang Song}, \bibinfo{person}{Sahaj Garg},
  \bibinfo{person}{Jiaxin Shi}, {and} \bibinfo{person}{Stefano Ermon}.}
  \bibinfo{year}{2020}\natexlab{}.
\newblock \showarticletitle{Sliced Score Matching: A Scalable Approach to
  Density and Score Estimation}. In \bibinfo{booktitle}{\emph{Proc. UAI}},
  Vol.~\bibinfo{volume}{115}. \bibinfo{pages}{574--584}.
\newblock


\bibitem[Song and Kingma(2021)]%
        {song2021how}
\bibfield{author}{\bibinfo{person}{Yang Song} {and}
  \bibinfo{person}{Diederik~P. Kingma}.} \bibinfo{year}{2021}\natexlab{}.
\newblock \showarticletitle{How to Train Your Energy-Based Models}.
\newblock \bibinfo{journal}{\emph{arXiv preprint arXiv:2101.03288}}
  (\bibinfo{year}{2021}).
\newblock


\bibitem[Song et~al\mbox{.}(2021)]%
        {song2021sde}
\bibfield{author}{\bibinfo{person}{Yang Song}, \bibinfo{person}{Jascha
  Sohl-Dickstein}, \bibinfo{person}{Diederik~P. Kingma},
  \bibinfo{person}{Abhishek Kumar}, \bibinfo{person}{Stefano Ermon}, {and}
  \bibinfo{person}{Ben Poole}.} \bibinfo{year}{2021}\natexlab{}.
\newblock \showarticletitle{Score-Based Generative Modeling through Stochastic
  Differential Equations}. In \bibinfo{booktitle}{\emph{Proc. ICLR}}.
\newblock
\urldef\tempurl%
\url{https://openreview.net/forum?id=PxTIG12RRHS}
\showURL{%
\tempurl}


\bibitem[Sutskever and Tieleman(2010)]%
        {sutskever2010convergence}
\bibfield{author}{\bibinfo{person}{Ilya Sutskever} {and}
  \bibinfo{person}{Tijmen Tieleman}.} \bibinfo{year}{2010}\natexlab{}.
\newblock \showarticletitle{On the Convergence Properties of Contrastive
  Divergence}. In \bibinfo{booktitle}{\emph{Proc. AISTATS}},
  Vol.~\bibinfo{volume}{9}. \bibinfo{pages}{789--795}.
\newblock


\bibitem[Theis et~al\mbox{.}(2016)]%
        {theis2016note}
\bibfield{author}{\bibinfo{person}{Lucas Theis}, \bibinfo{person}{A{\"a}ron
  van~den Oord}, {and} \bibinfo{person}{Matthias Bethge}.}
  \bibinfo{year}{2016}\natexlab{}.
\newblock \showarticletitle{A note on the evaluation of generative models}. In
  \bibinfo{booktitle}{\emph{Proc. ICLR}}.
\newblock
\urldef\tempurl%
\url{https://arxiv.org/abs/1511.01844}
\showURL{%
\tempurl}


\bibitem[Thornton et~al\mbox{.}(2025)]%
        {thornton2025composition}
\bibfield{author}{\bibinfo{person}{James Thornton}, \bibinfo{person}{Louis
  B{\'e}thune}, \bibinfo{person}{Ruixiang Zhang}, \bibinfo{person}{Arwen
  Bradley}, \bibinfo{person}{Preetum Nakkiran}, {and}
  \bibinfo{person}{Shuangfei Zhai}.} \bibinfo{year}{2025}\natexlab{}.
\newblock \showarticletitle{Composition and Control with Distilled Energy
  Diffusion Models and Sequential {Monte Carlo}}. In
  \bibinfo{booktitle}{\emph{Proc. AISTATS}}, Vol.~\bibinfo{volume}{258}.
  \bibinfo{pages}{3259--3267}.
\newblock


\bibitem[Tian et~al\mbox{.}(2021)]%
        {tian2021understanding}
\bibfield{author}{\bibinfo{person}{Yuandong Tian}, \bibinfo{person}{Xinlei
  Chen}, {and} \bibinfo{person}{Surya Ganguli}.}
  \bibinfo{year}{2021}\natexlab{}.
\newblock \showarticletitle{Understanding self-supervised learning dynamics
  without contrastive pairs}. In \bibinfo{booktitle}{\emph{Proc. ICML}},
  Vol.~\bibinfo{volume}{139}. \bibinfo{pages}{10268--10278}.
\newblock


\bibitem[Tieleman(2008)]%
        {tieleman2008pcd}
\bibfield{author}{\bibinfo{person}{Tijmen Tieleman}.}
  \bibinfo{year}{2008}\natexlab{}.
\newblock \showarticletitle{Training Restricted {Boltzmann} Machines Using
  Approximations to the Likelihood Gradient}. In
  \bibinfo{booktitle}{\emph{Proc. ICML}}. \bibinfo{pages}{1064--1071}.
\newblock


\bibitem[Tsochantaridis et~al\mbox{.}(2005)]%
        {tsochantaridis2005}
\bibfield{author}{\bibinfo{person}{Ioannis Tsochantaridis},
  \bibinfo{person}{Thorsten Joachims}, \bibinfo{person}{Thomas Hofmann}, {and}
  \bibinfo{person}{Yasemin Altun}.} \bibinfo{year}{2005}\natexlab{}.
\newblock \showarticletitle{Large Margin Methods for Structured and
  Interdependent Output Variables}.
\newblock \bibinfo{journal}{\emph{J. Mach. Learn. Res.}} \bibinfo{volume}{6},
  \bibinfo{number}{50} (\bibinfo{year}{2005}), \bibinfo{pages}{1453--1484}.
\newblock


\bibitem[Valsecchi~Oliva et~al\mbox{.}(2025)]%
        {valsecchi2025uniform}
\bibfield{author}{\bibinfo{person}{Paul~Felix Valsecchi~Oliva},
  \bibinfo{person}{{\"O}.~Deniz Akyildiz}, {and} \bibinfo{person}{Andrew
  Duncan}.} \bibinfo{year}{2025}\natexlab{}.
\newblock \showarticletitle{Uniform-in-time convergence bounds for Persistent
  Contrastive Divergence Algorithms}.
\newblock \bibinfo{journal}{\emph{arXiv preprint arXiv:2510.01944}}
  (\bibinfo{year}{2025}).
\newblock


\bibitem[van~den Oord et~al\mbox{.}(2018)]%
        {oord2018cpc}
\bibfield{author}{\bibinfo{person}{Aaron van~den Oord}, \bibinfo{person}{Yazhe
  Li}, {and} \bibinfo{person}{Oriol Vinyals}.} \bibinfo{year}{2018}\natexlab{}.
\newblock \showarticletitle{Representation Learning with Contrastive Predictive
  Coding}.
\newblock \bibinfo{journal}{\emph{arXiv preprint arXiv:1807.03748}}
  (\bibinfo{year}{2018}).
\newblock


\bibitem[Vincent(2011)]%
        {vincent2011connection}
\bibfield{author}{\bibinfo{person}{Pascal Vincent}.}
  \bibinfo{year}{2011}\natexlab{}.
\newblock \showarticletitle{A Connection Between Score Matching and Denoising
  Autoencoders}.
\newblock \bibinfo{journal}{\emph{Neural Comput.}} \bibinfo{volume}{23},
  \bibinfo{number}{7} (\bibinfo{year}{2011}), \bibinfo{pages}{1661--1674}.
\newblock
\urldef\tempurl%
\url{https://doi.org/10.1162/neco_a_00142}
\showDOI{\tempurl}


\bibitem[Wang and Isola(2020)]%
        {wang2020understanding}
\bibfield{author}{\bibinfo{person}{Tongzhou Wang} {and}
  \bibinfo{person}{Phillip Isola}.} \bibinfo{year}{2020}\natexlab{}.
\newblock \showarticletitle{Understanding contrastive representation learning
  through alignment and uniformity on the hypersphere}. In
  \bibinfo{booktitle}{\emph{Proc. ICML}}, Vol.~\bibinfo{volume}{119}.
  \bibinfo{pages}{9929--9939}.
\newblock


\bibitem[Xiao et~al\mbox{.}(2021)]%
        {xiao2021vaebm}
\bibfield{author}{\bibinfo{person}{Zhisheng Xiao}, \bibinfo{person}{Karsten
  Kreis}, \bibinfo{person}{Jan Kautz}, {and} \bibinfo{person}{Arash Vahdat}.}
  \bibinfo{year}{2021}\natexlab{}.
\newblock \showarticletitle{{VAEBM}: A Symbiosis between Variational
  Autoencoders and Energy-Based Models}. In \bibinfo{booktitle}{\emph{Proc.
  ICLR}}.
\newblock
\urldef\tempurl%
\url{https://openreview.net/forum?id=5m3SEczOV8L}
\showURL{%
\tempurl}


\bibitem[Xie et~al\mbox{.}(2018)]%
        {xie2018cooperative}
\bibfield{author}{\bibinfo{person}{Jianwen Xie}, \bibinfo{person}{Yang Lu},
  \bibinfo{person}{Ruiqi Gao}, {and} \bibinfo{person}{Ying~Nian Wu}.}
  \bibinfo{year}{2018}\natexlab{}.
\newblock \showarticletitle{Cooperative Learning of Energy-Based Model and
  Latent Variable Model via {MCMC} Teaching}. In
  \bibinfo{booktitle}{\emph{Proc. AAAI}}, Vol.~\bibinfo{volume}{32}.
  \bibinfo{pages}{4292--4301}.
\newblock
\urldef\tempurl%
\url{https://doi.org/10.1609/aaai.v32i1.11834}
\showDOI{\tempurl}


\bibitem[Xie et~al\mbox{.}(2016)]%
        {xie2016generative}
\bibfield{author}{\bibinfo{person}{Jianwen Xie}, \bibinfo{person}{Yang Lu},
  \bibinfo{person}{Song-Chun Zhu}, {and} \bibinfo{person}{Ying~Nian Wu}.}
  \bibinfo{year}{2016}\natexlab{}.
\newblock \showarticletitle{A Theory of Generative {ConvNet}}. In
  \bibinfo{booktitle}{\emph{Proc. ICML}}, Vol.~\bibinfo{volume}{48}.
  \bibinfo{pages}{2635--2644}.
\newblock


\bibitem[Xie et~al\mbox{.}(2022)]%
        {xie2022simmim}
\bibfield{author}{\bibinfo{person}{Zhenda Xie}, \bibinfo{person}{Zheng Zhang},
  \bibinfo{person}{Yue Cao}, \bibinfo{person}{Yutong Lin},
  \bibinfo{person}{Jianmin Bao}, \bibinfo{person}{Zhuliang Yao},
  \bibinfo{person}{Qi Dai}, {and} \bibinfo{person}{Han Hu}.}
  \bibinfo{year}{2022}\natexlab{}.
\newblock \showarticletitle{{SimMIM}: A simple framework for masked image
  modeling}. In \bibinfo{booktitle}{\emph{Proc. CVPR}}.
  \bibinfo{pages}{9653--9663}.
\newblock
\urldef\tempurl%
\url{https://doi.org/10.1109/CVPR52688.2022.00943}
\showDOI{\tempurl}


\bibitem[Yang and Ji(2021)]%
        {yang2021jempp}
\bibfield{author}{\bibinfo{person}{Xiulong Yang} {and} \bibinfo{person}{Shihao
  Ji}.} \bibinfo{year}{2021}\natexlab{}.
\newblock \showarticletitle{{JEM++}: Improved techniques for training {JEM}}.
  In \bibinfo{booktitle}{\emph{Proc. ICCV}}. \bibinfo{pages}{6494--6503}.
\newblock


\bibitem[Zbontar et~al\mbox{.}(2021)]%
        {zbontar2021barlow}
\bibfield{author}{\bibinfo{person}{Jure Zbontar}, \bibinfo{person}{Li Jing},
  \bibinfo{person}{Ishan Misra}, \bibinfo{person}{Yann LeCun}, {and}
  \bibinfo{person}{St{\'e}phane Deny}.} \bibinfo{year}{2021}\natexlab{}.
\newblock \showarticletitle{Barlow Twins: Self-Supervised Learning via
  Redundancy Reduction}. In \bibinfo{booktitle}{\emph{Proc. ICML}},
  Vol.~\bibinfo{volume}{139}. \bibinfo{pages}{12310--12320}.
\newblock


\bibitem[Zhang et~al\mbox{.}(2022)]%
        {zhang2022ebgfn}
\bibfield{author}{\bibinfo{person}{Dinghuai Zhang}, \bibinfo{person}{Nikolay
  Malkin}, \bibinfo{person}{Zhen Liu}, \bibinfo{person}{Alexandra Volokhova},
  \bibinfo{person}{Aaron Courville}, {and} \bibinfo{person}{Yoshua Bengio}.}
  \bibinfo{year}{2022}\natexlab{}.
\newblock \showarticletitle{Generative Flow Networks for Discrete Probabilistic
  Modeling}. In \bibinfo{booktitle}{\emph{Proc. ICML}},
  Vol.~\bibinfo{volume}{162}. \bibinfo{pages}{26412--26428}.
\newblock


\bibitem[Zhao et~al\mbox{.}(2017)]%
        {zhao2017ebgan}
\bibfield{author}{\bibinfo{person}{Junbo Zhao}, \bibinfo{person}{Michael
  Mathieu}, {and} \bibinfo{person}{Yann LeCun}.}
  \bibinfo{year}{2017}\natexlab{}.
\newblock \showarticletitle{Energy-Based Generative Adversarial Networks}. In
  \bibinfo{booktitle}{\emph{Proc. ICLR}}.
\newblock
\urldef\tempurl%
\url{https://openreview.net/forum?id=ryh9pmcee}
\showURL{%
\tempurl}


\bibitem[Zhou et~al\mbox{.}(2022)]%
        {zhou2022image}
\bibfield{author}{\bibinfo{person}{Jinghao Zhou}, \bibinfo{person}{Chen Wei},
  \bibinfo{person}{Huiyu Wang}, \bibinfo{person}{Wei Shen},
  \bibinfo{person}{Cihang Xie}, \bibinfo{person}{Alan Yuille}, {and}
  \bibinfo{person}{Tao Kong}.} \bibinfo{year}{2022}\natexlab{}.
\newblock \showarticletitle{{iBOT}: Image {BERT} pre-training with online
  tokenizer}. In \bibinfo{booktitle}{\emph{Proc. ICLR}}.
\newblock
\urldef\tempurl%
\url{https://openreview.net/forum?id=ydopy-e6Dg}
\showURL{%
\tempurl}


\bibitem[Zhu et~al\mbox{.}(1998)]%
        {zhu1998frame}
\bibfield{author}{\bibinfo{person}{Song~Chun Zhu}, \bibinfo{person}{Yingnian
  Wu}, {and} \bibinfo{person}{David Mumford}.} \bibinfo{year}{1998}\natexlab{}.
\newblock \showarticletitle{Filters, Random Fields and Maximum Entropy
  ({FRAME}): Towards a Unified Theory for Texture Modeling}.
\newblock \bibinfo{journal}{\emph{Int. J. Comput. Vis.}} \bibinfo{volume}{27},
  \bibinfo{number}{2} (\bibinfo{year}{1998}), \bibinfo{pages}{107--126}.
\newblock
\urldef\tempurl%
\url{https://doi.org/10.1023/A:1007925832420}
\showDOI{\tempurl}


\bibitem[Zhu et~al\mbox{.}(2024)]%
        {zhu2024cooperative}
\bibfield{author}{\bibinfo{person}{Yaxuan Zhu}, \bibinfo{person}{Jianwen Xie},
  \bibinfo{person}{Ying~Nian Wu}, {and} \bibinfo{person}{Ruiqi Gao}.}
  \bibinfo{year}{2024}\natexlab{}.
\newblock \showarticletitle{Learning Energy-Based Models by Cooperative
  Diffusion Recovery Likelihood}. In \bibinfo{booktitle}{\emph{Proc. ICLR}}.
\newblock
\urldef\tempurl%
\url{https://openreview.net/forum?id=AyzkDpuqcl}
\showURL{%
\tempurl}


\end{thebibliography}



\begin{thebibliography}{231}


\ifx \showCODEN    \undefined \def \showCODEN     #1{\unskip}     \fi
\ifx \showDOI      \undefined \def \showDOI       #1{#1}\fi
\ifx \showISBNx    \undefined \def \showISBNx     #1{\unskip}     \fi
\ifx \showISBNxiii \undefined \def \showISBNxiii  #1{\unskip}     \fi
\ifx \showISSN     \undefined \def \showISSN      #1{\unskip}     \fi
\ifx \showLCCN     \undefined \def \showLCCN      #1{\unskip}     \fi
\ifx \shownote     \undefined \def \shownote      #1{#1}          \fi
\ifx \showarticletitle \undefined \def \showarticletitle #1{#1}   \fi
\ifx \showURL      \undefined \def \showURL       {\relax}        \fi
\providecommand\bibfield[2]{#2}
\providecommand\bibinfo[2]{#2}
\providecommand\natexlab[1]{#1}
\providecommand\showeprint[2][]{arXiv:#2}

\bibitem[Abdulsalam and Makin(2025)]%
        {abdulsalam2025revisiting}
\bibfield{author}{\bibinfo{person}{Azwar Abdulsalam} {and}
  \bibinfo{person}{Joseph~G. Makin}.} \bibinfo{year}{2025}\natexlab{}.
\newblock \showarticletitle{Revisiting Contrastive Divergence for Density
  Estimation and Sample Generation}.
\newblock \bibinfo{journal}{\emph{Trans. Mach. Learn. Res.}}
  (\bibinfo{year}{2025}).
\newblock
\urldef\tempurl%
\url{https://openreview.net/forum?id=i5K4SZeqtq}
\showURL{%
\tempurl}


\bibitem[Ackley et~al\mbox{.}(1985)]%
        {ackley1985}
\bibfield{author}{\bibinfo{person}{David~H. Ackley},
  \bibinfo{person}{Geoffrey~E. Hinton}, {and} \bibinfo{person}{Terrence~J.
  Sejnowski}.} \bibinfo{year}{1985}\natexlab{}.
\newblock \showarticletitle{A Learning Algorithm for {Boltzmann} Machines}.
\newblock \bibinfo{journal}{\emph{Cogn. Sci.}} \bibinfo{volume}{9},
  \bibinfo{number}{1} (\bibinfo{year}{1985}), \bibinfo{pages}{147--169}.
\newblock


\bibitem[Agapiou et~al\mbox{.}(2017)]%
        {agapiou2017importance}
\bibfield{author}{\bibinfo{person}{Sergios Agapiou}, \bibinfo{person}{Omiros
  Papaspiliopoulos}, \bibinfo{person}{Daniel Sanz-Alonso}, {and}
  \bibinfo{person}{Andrew~M. Stuart}.} \bibinfo{year}{2017}\natexlab{}.
\newblock \showarticletitle{Importance Sampling: Intrinsic Dimension and
  Computational Cost}.
\newblock \bibinfo{journal}{\emph{Statist. Sci.}} \bibinfo{volume}{32},
  \bibinfo{number}{3} (\bibinfo{year}{2017}), \bibinfo{pages}{405--431}.
\newblock
\urldef\tempurl%
\url{https://doi.org/10.1214/17-STS611}
\showDOI{\tempurl}


\bibitem[Aggarwal et~al\mbox{.}(2025)]%
        {aggarwal2025boltznce}
\bibfield{author}{\bibinfo{person}{Rishal Aggarwal}, \bibinfo{person}{Jacky
  Chen}, \bibinfo{person}{Nicholas~Matthew Boffi}, {and} \bibinfo{person}{David
  Koes}.} \bibinfo{year}{2025}\natexlab{}.
\newblock \showarticletitle{{BoltzNCE}: Learning likelihoods for {Boltzmann}
  Generation with Stochastic Interpolants and Noise Contrastive Estimation}. In
  \bibinfo{booktitle}{\emph{Proc. NeurIPS}}.
\newblock
\urldef\tempurl%
\url{https://openreview.net/forum?id=FXTg2P8OQz}
\showURL{%
\tempurl}


\bibitem[Agoritsas et~al\mbox{.}(2023)]%
        {agoritsas2023explaining}
\bibfield{author}{\bibinfo{person}{Elisabeth Agoritsas},
  \bibinfo{person}{Giovanni Catania}, \bibinfo{person}{Aur{\'e}lien Decelle},
  {and} \bibinfo{person}{Beatriz Seoane}.} \bibinfo{year}{2023}\natexlab{}.
\newblock \showarticletitle{Explaining the effects of non-convergent {MCMC} in
  the training of Energy-Based Models}. In \bibinfo{booktitle}{\emph{Proc.
  ICML}}, Vol.~\bibinfo{volume}{202}. \bibinfo{pages}{322--336}.
\newblock


\bibitem[Amari(1972)]%
        {amari1972learning}
\bibfield{author}{\bibinfo{person}{Shun-Ichi Amari}.}
  \bibinfo{year}{1972}\natexlab{}.
\newblock \showarticletitle{Learning patterns and pattern sequences by
  self-organizing nets of threshold elements}.
\newblock \bibinfo{journal}{\emph{IEEE Trans. Comput.}} \bibinfo{volume}{C-21},
  \bibinfo{number}{11} (\bibinfo{year}{1972}), \bibinfo{pages}{1197--1206}.
\newblock


\bibitem[Amit et~al\mbox{.}(1985)]%
        {amit1985storing}
\bibfield{author}{\bibinfo{person}{Daniel~J. Amit}, \bibinfo{person}{Hanoch
  Gutfreund}, {and} \bibinfo{person}{Haim Sompolinsky}.}
  \bibinfo{year}{1985}\natexlab{}.
\newblock \showarticletitle{Storing Infinite Numbers of Patterns in a
  Spin-Glass Model of Neural Networks}.
\newblock \bibinfo{journal}{\emph{Phys. Rev. Lett.}} \bibinfo{volume}{55},
  \bibinfo{number}{14} (\bibinfo{year}{1985}), \bibinfo{pages}{1530--1533}.
\newblock
\urldef\tempurl%
\url{https://doi.org/10.1103/PhysRevLett.55.1530}
\showDOI{\tempurl}


\bibitem[Amos et~al\mbox{.}(2017)]%
        {amos2017icnn}
\bibfield{author}{\bibinfo{person}{Brandon Amos}, \bibinfo{person}{Lei Xu},
  {and} \bibinfo{person}{J.~Zico Kolter}.} \bibinfo{year}{2017}\natexlab{}.
\newblock \showarticletitle{Input Convex Neural Networks}. In
  \bibinfo{booktitle}{\emph{Proc. ICML}}, Vol.~\bibinfo{volume}{70}.
  \bibinfo{pages}{146--155}.
\newblock


\bibitem[Arbel et~al\mbox{.}(2021)]%
        {arbel2021generalized}
\bibfield{author}{\bibinfo{person}{Michael Arbel}, \bibinfo{person}{Liang
  Zhou}, {and} \bibinfo{person}{Arthur Gretton}.}
  \bibinfo{year}{2021}\natexlab{}.
\newblock \showarticletitle{Generalized Energy Based Models}. In
  \bibinfo{booktitle}{\emph{Proc. ICLR}}.
\newblock
\urldef\tempurl%
\url{https://openreview.net/forum?id=0PtUPB9z6qK}
\showURL{%
\tempurl}


\bibitem[Arjovsky et~al\mbox{.}(2017)]%
        {arjovsky2017wasserstein}
\bibfield{author}{\bibinfo{person}{Martin Arjovsky}, \bibinfo{person}{Soumith
  Chintala}, {and} \bibinfo{person}{L{\'e}on Bottou}.}
  \bibinfo{year}{2017}\natexlab{}.
\newblock \showarticletitle{{Wasserstein} generative adversarial networks}. In
  \bibinfo{booktitle}{\emph{Proc. ICML}}, Vol.~\bibinfo{volume}{70}.
  \bibinfo{pages}{214--223}.
\newblock


\bibitem[Assran et~al\mbox{.}(2025)]%
        {assran2025vjepa2}
\bibfield{author}{\bibinfo{person}{Mido Assran}, \bibinfo{person}{Adrien
  Bardes}, \bibinfo{person}{David Fan}, \bibinfo{person}{Quentin Garrido},
  \bibinfo{person}{Russell Howes}, \bibinfo{person}{Mojtaba Komeili},
  \bibinfo{person}{Matthew Muckley}, \bibinfo{person}{Ammar Rizvi},
  \bibinfo{person}{Claire Roberts}, \bibinfo{person}{Koustuv Sinha},
  \bibinfo{person}{Artem Zholus}, {et~al\mbox{.}}}
  \bibinfo{year}{2025}\natexlab{}.
\newblock \showarticletitle{{V-JEPA 2}: Self-Supervised Video Models Enable
  Understanding, Prediction and Planning}.
\newblock \bibinfo{journal}{\emph{arXiv preprint arXiv:2506.09985}}
  (\bibinfo{year}{2025}).
\newblock


\bibitem[Assran et~al\mbox{.}(2023)]%
        {assran2023ijepa}
\bibfield{author}{\bibinfo{person}{Mahmoud Assran}, \bibinfo{person}{Quentin
  Duval}, \bibinfo{person}{Ishan Misra}, \bibinfo{person}{Piotr Bojanowski},
  \bibinfo{person}{Pascal Vincent}, \bibinfo{person}{Michael Rabbat},
  \bibinfo{person}{Yann LeCun}, {and} \bibinfo{person}{Nicolas Ballas}.}
  \bibinfo{year}{2023}\natexlab{}.
\newblock \showarticletitle{Self-Supervised Learning from Images with a
  Joint-Embedding Predictive Architecture}. In \bibinfo{booktitle}{\emph{Proc.
  CVPR}}. \bibinfo{pages}{15619--15629}.
\newblock
\urldef\tempurl%
\url{https://doi.org/10.1109/CVPR52729.2023.01499}
\showDOI{\tempurl}


\bibitem[Austin et~al\mbox{.}(2021)]%
        {austin2021structured}
\bibfield{author}{\bibinfo{person}{Jacob Austin}, \bibinfo{person}{Daniel~D.
  Johnson}, \bibinfo{person}{Jonathan Ho}, \bibinfo{person}{Daniel Tarlow},
  {and} \bibinfo{person}{Rianne van~den Berg}.}
  \bibinfo{year}{2021}\natexlab{}.
\newblock \showarticletitle{Structured denoising diffusion models in discrete
  state-spaces}. In \bibinfo{booktitle}{\emph{Proc. NeurIPS}}.
\newblock
\urldef\tempurl%
\url{https://openreview.net/forum?id=h7-XixPCAL}
\showURL{%
\tempurl}


\bibitem[Bakhtin et~al\mbox{.}(2021)]%
        {bakhtin2021residual}
\bibfield{author}{\bibinfo{person}{Anton Bakhtin}, \bibinfo{person}{Yuntian
  Deng}, \bibinfo{person}{Sam Gross}, \bibinfo{person}{Myle Ott},
  \bibinfo{person}{Marc'Aurelio Ranzato}, {and} \bibinfo{person}{Arthur
  Szlam}.} \bibinfo{year}{2021}\natexlab{}.
\newblock \showarticletitle{Residual energy-based models for text}.
\newblock \bibinfo{journal}{\emph{J. Mach. Learn. Res.}} \bibinfo{volume}{22},
  \bibinfo{number}{40} (\bibinfo{year}{2021}), \bibinfo{pages}{1--41}.
\newblock


\bibitem[Balcerak et~al\mbox{.}(2025)]%
        {balcerak2025energy}
\bibfield{author}{\bibinfo{person}{Michal Balcerak}, \bibinfo{person}{Tamaz
  Amiranashvili}, \bibinfo{person}{Antonio Terpin}, \bibinfo{person}{Suprosanna
  Shit}, \bibinfo{person}{Lea Bogensperger}, \bibinfo{person}{Sebastian
  Kaltenbach}, \bibinfo{person}{Petros Koumoutsakos}, {and}
  \bibinfo{person}{Bjoern Menze}.} \bibinfo{year}{2025}\natexlab{}.
\newblock \showarticletitle{Energy Matching: Unifying Flow Matching and
  Energy-Based Models for Generative Modeling}. In
  \bibinfo{booktitle}{\emph{Proc. NeurIPS}}.
\newblock
\urldef\tempurl%
\url{https://openreview.net/forum?id=WYSCCw7mCe}
\showURL{%
\tempurl}


\bibitem[Balestriero et~al\mbox{.}(2025)]%
        {balestriero2025gaussian}
\bibfield{author}{\bibinfo{person}{Randall Balestriero},
  \bibinfo{person}{Nicolas Ballas}, \bibinfo{person}{Mike Rabbat}, {and}
  \bibinfo{person}{Yann LeCun}.} \bibinfo{year}{2025}\natexlab{}.
\newblock \showarticletitle{{Gaussian} Embeddings: How {JEPAs} Secretly Learn
  Your Data Density}.
\newblock \bibinfo{journal}{\emph{arXiv preprint arXiv:2510.05949}}
  (\bibinfo{year}{2025}).
\newblock


\bibitem[Balestriero and LeCun(2025)]%
        {balestriero2025lejepa}
\bibfield{author}{\bibinfo{person}{Randall Balestriero} {and}
  \bibinfo{person}{Yann LeCun}.} \bibinfo{year}{2025}\natexlab{}.
\newblock \showarticletitle{{LeJEPA}: Provable and Scalable Self-Supervised
  Learning Without the Heuristics}.
\newblock \bibinfo{journal}{\emph{arXiv preprint arXiv:2511.08544}}
  (\bibinfo{year}{2025}).
\newblock


\bibitem[Bao et~al\mbox{.}(2022)]%
        {bao2022beit}
\bibfield{author}{\bibinfo{person}{Hangbo Bao}, \bibinfo{person}{Li Dong},
  \bibinfo{person}{Songhao Piao}, {and} \bibinfo{person}{Furu Wei}.}
  \bibinfo{year}{2022}\natexlab{}.
\newblock \showarticletitle{{BEiT}: {BERT} Pre-Training of Image Transformers}.
  In \bibinfo{booktitle}{\emph{Proc. ICLR}}.
\newblock
\urldef\tempurl%
\url{https://openreview.net/forum?id=p-BhZSz59o4}
\showURL{%
\tempurl}


\bibitem[Bardes et~al\mbox{.}(2024)]%
        {bardes2024vjepa}
\bibfield{author}{\bibinfo{person}{Adrien Bardes}, \bibinfo{person}{Quentin
  Garrido}, \bibinfo{person}{Jean Ponce}, \bibinfo{person}{Xinlei Chen},
  \bibinfo{person}{Michael Rabbat}, \bibinfo{person}{Yann LeCun},
  \bibinfo{person}{Mahmoud Assran}, {and} \bibinfo{person}{Nicolas Ballas}.}
  \bibinfo{year}{2024}\natexlab{}.
\newblock \showarticletitle{Revisiting Feature Prediction for Learning Visual
  Representations from Video}.
\newblock \bibinfo{journal}{\emph{Trans. Mach. Learn. Res.}}
  (\bibinfo{year}{2024}).
\newblock
\urldef\tempurl%
\url{https://openreview.net/forum?id=QaCCuDfBk2}
\showURL{%
\tempurl}


\bibitem[Bardes et~al\mbox{.}(2022)]%
        {bardes2022vicreg}
\bibfield{author}{\bibinfo{person}{Adrien Bardes}, \bibinfo{person}{Jean
  Ponce}, {and} \bibinfo{person}{Yann LeCun}.} \bibinfo{year}{2022}\natexlab{}.
\newblock \showarticletitle{{VICReg}: Variance-Invariance-Covariance
  Regularization for Self-Supervised Learning}. In
  \bibinfo{booktitle}{\emph{Proc. ICLR}}.
\newblock
\urldef\tempurl%
\url{https://openreview.net/forum?id=xm6YD62D1Ub}
\showURL{%
\tempurl}


\bibitem[Belanger and McCallum(2016)]%
        {belanger2016spen}
\bibfield{author}{\bibinfo{person}{David Belanger} {and}
  \bibinfo{person}{Andrew McCallum}.} \bibinfo{year}{2016}\natexlab{}.
\newblock \showarticletitle{Structured Prediction Energy Networks}. In
  \bibinfo{booktitle}{\emph{Proc. ICML}}, Vol.~\bibinfo{volume}{48}.
  \bibinfo{pages}{983--992}.
\newblock


\bibitem[Belanger et~al\mbox{.}(2017)]%
        {belanger2017end}
\bibfield{author}{\bibinfo{person}{David Belanger}, \bibinfo{person}{Bishan
  Yang}, {and} \bibinfo{person}{Andrew McCallum}.}
  \bibinfo{year}{2017}\natexlab{}.
\newblock \showarticletitle{End-to-end learning for structured prediction
  energy networks}. In \bibinfo{booktitle}{\emph{Proc. ICML}},
  Vol.~\bibinfo{volume}{70}. \bibinfo{pages}{429--439}.
\newblock


\bibitem[Bengio(2009)]%
        {bengio2009learning}
\bibfield{author}{\bibinfo{person}{Yoshua Bengio}.}
  \bibinfo{year}{2009}\natexlab{}.
\newblock \showarticletitle{Learning deep architectures for {AI}}.
\newblock \bibinfo{journal}{\emph{Found. Trends Mach. Learn.}}
  \bibinfo{volume}{2}, \bibinfo{number}{1} (\bibinfo{year}{2009}),
  \bibinfo{pages}{1--127}.
\newblock
\urldef\tempurl%
\url{https://doi.org/10.1561/2200000006}
\showDOI{\tempurl}


\bibitem[B{\'e}reux et~al\mbox{.}(2025)]%
        {bereux2025fast}
\bibfield{author}{\bibinfo{person}{Nicolas B{\'e}reux},
  \bibinfo{person}{Aur{\'e}lien Decelle}, \bibinfo{person}{Cyril Furtlehner},
  \bibinfo{person}{Lorenzo Rosset}, {and} \bibinfo{person}{Beatriz Seoane}.}
  \bibinfo{year}{2025}\natexlab{}.
\newblock \showarticletitle{Fast training and sampling of Restricted
  {Boltzmann} Machines}. In \bibinfo{booktitle}{\emph{Proc. ICLR}}.
\newblock
\urldef\tempurl%
\url{https://openreview.net/forum?id=3fGtV4Zfgq}
\showURL{%
\tempurl}


\bibitem[B{\'e}reux et~al\mbox{.}(2026)]%
        {bereux2026equilibrium}
\bibfield{author}{\bibinfo{person}{Nicolas B{\'e}reux},
  \bibinfo{person}{Aur{\'e}lien Decelle}, \bibinfo{person}{Cyril Furtlehner},
  {and} \bibinfo{person}{Beatriz Seoane}.} \bibinfo{year}{2026}\natexlab{}.
\newblock \showarticletitle{Equilibrium Training of Energy-Based Models with
  Parallel Trajectory Tempering}.
\newblock \bibinfo{journal}{\emph{arXiv preprint arXiv:2607.27077}}
  (\bibinfo{year}{2026}).
\newblock


\bibitem[Besag(1975)]%
        {besag1975}
\bibfield{author}{\bibinfo{person}{Julian Besag}.}
  \bibinfo{year}{1975}\natexlab{}.
\newblock \showarticletitle{Statistical Analysis of Non-Lattice Data}.
\newblock \bibinfo{journal}{\emph{J. Roy. Statist. Soc. D}}
  \bibinfo{volume}{24}, \bibinfo{number}{3} (\bibinfo{year}{1975}),
  \bibinfo{pages}{179--195}.
\newblock


\bibitem[Block and Shetty(2026)]%
        {block2026partition}
\bibfield{author}{\bibinfo{person}{Adam Block} {and} \bibinfo{person}{Abhishek
  Shetty}.} \bibinfo{year}{2026}\natexlab{}.
\newblock \showarticletitle{Partition Function Estimation under Bounded
  $f$-Divergence}. In \bibinfo{booktitle}{\emph{Proc. COLT}},
  Vol.~\bibinfo{volume}{336}. \bibinfo{pages}{760--790}.
\newblock


\bibitem[Blondel et~al\mbox{.}(2026)]%
        {blondel2026autoregressive}
\bibfield{author}{\bibinfo{person}{Mathieu Blondel},
  \bibinfo{person}{Michael~Eli Sander}, \bibinfo{person}{Germain
  Vivier-Ardisson}, \bibinfo{person}{Tianlin Liu}, {and}
  \bibinfo{person}{Vincent Roulet}.} \bibinfo{year}{2026}\natexlab{}.
\newblock \showarticletitle{Autoregressive Language Models are Secretly
  Energy-Based Models: Insights into the Lookahead Capabilities of Next-Token
  Prediction}. In \bibinfo{booktitle}{\emph{Proc. ICML}},
  Vol.~\bibinfo{volume}{306}. \bibinfo{pages}{8644--8675}.
\newblock


\bibitem[Bond-Taylor et~al\mbox{.}(2022)]%
        {bondtaylor2021deep}
\bibfield{author}{\bibinfo{person}{Sam Bond-Taylor}, \bibinfo{person}{Adam
  Leach}, \bibinfo{person}{Yang Long}, {and} \bibinfo{person}{Chris~G.
  Willcocks}.} \bibinfo{year}{2022}\natexlab{}.
\newblock \showarticletitle{Deep Generative Modelling: A Comparative Review of
  {VAE}s, {GAN}s, Normalizing Flows, Energy-Based and Autoregressive Models}.
\newblock \bibinfo{journal}{\emph{IEEE Trans. Pattern Anal. Mach. Intell.}}
  \bibinfo{volume}{44}, \bibinfo{number}{11} (\bibinfo{year}{2022}),
  \bibinfo{pages}{7327--7347}.
\newblock
\urldef\tempurl%
\url{https://doi.org/10.1109/TPAMI.2021.3116668}
\showDOI{\tempurl}


\bibitem[Burda et~al\mbox{.}(2015)]%
        {burda2015raise}
\bibfield{author}{\bibinfo{person}{Yuri Burda}, \bibinfo{person}{Roger Grosse},
  {and} \bibinfo{person}{Ruslan Salakhutdinov}.}
  \bibinfo{year}{2015}\natexlab{}.
\newblock \showarticletitle{Accurate and Conservative Estimates of {MRF}
  Log-Likelihood Using Reverse Annealing}. In \bibinfo{booktitle}{\emph{Proc.
  AISTATS}}, Vol.~\bibinfo{volume}{38}. \bibinfo{pages}{102--110}.
\newblock


\bibitem[Carbone(2025)]%
        {carbone2025hitchhiker}
\bibfield{author}{\bibinfo{person}{Davide Carbone}.}
  \bibinfo{year}{2025}\natexlab{}.
\newblock \showarticletitle{Hitchhiker's Guide on the Relation of Energy-Based
  Models with Other Generative Models, Sampling and Statistical Physics: A
  Comprehensive Review}.
\newblock \bibinfo{journal}{\emph{Trans. Mach. Learn. Res.}}
  (\bibinfo{year}{2025}).
\newblock
\urldef\tempurl%
\url{https://openreview.net/forum?id=VTgixSbrJI}
\showURL{%
\tempurl}


\bibitem[Carbone et~al\mbox{.}(2023)]%
        {carbone2023jarzynski}
\bibfield{author}{\bibinfo{person}{Davide Carbone}, \bibinfo{person}{Mengjian
  Hua}, \bibinfo{person}{Simon Coste}, {and} \bibinfo{person}{Eric
  Vanden-Eijnden}.} \bibinfo{year}{2023}\natexlab{}.
\newblock \showarticletitle{Efficient Training of Energy-Based Models Using
  {Jarzynski} Equality}. In \bibinfo{booktitle}{\emph{Proc. NeurIPS}},
  Vol.~\bibinfo{volume}{36}. \bibinfo{pages}{52583--52614}.
\newblock


\bibitem[Carreira-Perpi{\~n}{\'a}n and Hinton(2005)]%
        {carreira2005}
\bibfield{author}{\bibinfo{person}{Miguel~{\'A}. Carreira-Perpi{\~n}{\'a}n}
  {and} \bibinfo{person}{Geoffrey~E. Hinton}.} \bibinfo{year}{2005}\natexlab{}.
\newblock \showarticletitle{On Contrastive Divergence Learning}. In
  \bibinfo{booktitle}{\emph{Proc. AISTATS}}, Vol.~\bibinfo{volume}{R5}.
  \bibinfo{pages}{33--40}.
\newblock


\bibitem[Catania et~al\mbox{.}(2025)]%
        {catania2025theoretical}
\bibfield{author}{\bibinfo{person}{Giovanni Catania},
  \bibinfo{person}{Aur{\'e}lien Decelle}, \bibinfo{person}{Cyril Furtlehner},
  {and} \bibinfo{person}{Beatriz Seoane}.} \bibinfo{year}{2025}\natexlab{}.
\newblock \showarticletitle{A Theoretical Framework For Overfitting In
  Energy-based Modeling}. In \bibinfo{booktitle}{\emph{Proc. ICML}},
  Vol.~\bibinfo{volume}{267}. \bibinfo{pages}{6891--6919}.
\newblock


\bibitem[Ceylan and Gutmann(2018)]%
        {ceylan2018conditional}
\bibfield{author}{\bibinfo{person}{Ciwan Ceylan} {and}
  \bibinfo{person}{Michael~U. Gutmann}.} \bibinfo{year}{2018}\natexlab{}.
\newblock \showarticletitle{Conditional noise-contrastive estimation of
  unnormalised models}. In \bibinfo{booktitle}{\emph{Proc. ICML}},
  Vol.~\bibinfo{volume}{80}. \bibinfo{pages}{726--734}.
\newblock


\bibitem[Chao et~al\mbox{.}(2023)]%
        {chao2023investigating}
\bibfield{author}{\bibinfo{person}{Chen-Hao Chao}, \bibinfo{person}{Wei-Fang
  Sun}, \bibinfo{person}{Bo-Wun Cheng}, {and} \bibinfo{person}{Chun-Yi Lee}.}
  \bibinfo{year}{2023}\natexlab{}.
\newblock \showarticletitle{On Investigating the Conservative Property of
  Score-Based Generative Models}. In \bibinfo{booktitle}{\emph{Proc. ICML}},
  Vol.~\bibinfo{volume}{202}. \bibinfo{pages}{4076--4095}.
\newblock


\bibitem[Che et~al\mbox{.}(2020)]%
        {che2020residual}
\bibfield{author}{\bibinfo{person}{Tong Che}, \bibinfo{person}{Ruixiang Zhang},
  \bibinfo{person}{Jascha Sohl-Dickstein}, \bibinfo{person}{Hugo Larochelle},
  \bibinfo{person}{Liam Paull}, \bibinfo{person}{Yuan Cao}, {and}
  \bibinfo{person}{Yoshua Bengio}.} \bibinfo{year}{2020}\natexlab{}.
\newblock \showarticletitle{Your {GAN} is Secretly an Energy-Based Model and
  You Should Use Discriminator Driven Latent Sampling}. In
  \bibinfo{booktitle}{\emph{Proc. NeurIPS}}, Vol.~\bibinfo{volume}{33}.
  \bibinfo{pages}{12275--12287}.
\newblock


\bibitem[Chehab et~al\mbox{.}(2023)]%
        {chehab2023provable}
\bibfield{author}{\bibinfo{person}{Omar Chehab}, \bibinfo{person}{Aapo
  Hyv{\"a}rinen}, {and} \bibinfo{person}{Andrej Risteski}.}
  \bibinfo{year}{2023}\natexlab{}.
\newblock \showarticletitle{Provable benefits of annealing for estimating
  normalizing constants: Importance Sampling, Noise-Contrastive Estimation, and
  beyond}. In \bibinfo{booktitle}{\emph{Proc. NeurIPS}}.
\newblock
\urldef\tempurl%
\url{https://openreview.net/forum?id=iWGC0Nsq9i}
\showURL{%
\tempurl}


\bibitem[Chen et~al\mbox{.}(2018)]%
        {chen2018neural}
\bibfield{author}{\bibinfo{person}{Ricky T.~Q. Chen}, \bibinfo{person}{Yulia
  Rubanova}, \bibinfo{person}{Jesse Bettencourt}, {and} \bibinfo{person}{David
  Duvenaud}.} \bibinfo{year}{2018}\natexlab{}.
\newblock \showarticletitle{Neural ordinary differential equations}. In
  \bibinfo{booktitle}{\emph{Proc. NeurIPS}}, Vol.~\bibinfo{volume}{31}.
  \bibinfo{pages}{6571--6583}.
\newblock


\bibitem[Chen et~al\mbox{.}(2025)]%
        {chen2025learning}
\bibfield{author}{\bibinfo{person}{Sitan Chen}, \bibinfo{person}{Vasilis
  Kontonis}, {and} \bibinfo{person}{Kulin Shah}.}
  \bibinfo{year}{2025}\natexlab{}.
\newblock \showarticletitle{Learning General {G}aussian Mixtures with Efficient
  Score Matching}. In \bibinfo{booktitle}{\emph{Proc. COLT}},
  Vol.~\bibinfo{volume}{291}. \bibinfo{pages}{1029--1090}.
\newblock


\bibitem[Chen et~al\mbox{.}(2020)]%
        {chen2020simclr}
\bibfield{author}{\bibinfo{person}{Ting Chen}, \bibinfo{person}{Simon
  Kornblith}, \bibinfo{person}{Mohammad Norouzi}, {and}
  \bibinfo{person}{Geoffrey Hinton}.} \bibinfo{year}{2020}\natexlab{}.
\newblock \showarticletitle{A Simple Framework for Contrastive Learning of
  Visual Representations}. In \bibinfo{booktitle}{\emph{Proc. ICML}},
  Vol.~\bibinfo{volume}{119}. \bibinfo{pages}{1597--1607}.
\newblock


\bibitem[Chen and He(2021)]%
        {chen2021simsiam}
\bibfield{author}{\bibinfo{person}{Xinlei Chen} {and} \bibinfo{person}{Kaiming
  He}.} \bibinfo{year}{2021}\natexlab{}.
\newblock \showarticletitle{Exploring Simple Siamese Representation Learning}.
  In \bibinfo{booktitle}{\emph{Proc. CVPR}}. \bibinfo{pages}{15750--15758}.
\newblock
\urldef\tempurl%
\url{https://doi.org/10.1109/CVPR46437.2021.01549}
\showDOI{\tempurl}


\bibitem[Cohen and Grossberg(1983)]%
        {cohen1983absolute}
\bibfield{author}{\bibinfo{person}{Michael~A. Cohen} {and}
  \bibinfo{person}{Stephen Grossberg}.} \bibinfo{year}{1983}\natexlab{}.
\newblock \showarticletitle{Absolute stability of global pattern formation and
  parallel memory storage by competitive neural networks}.
\newblock \bibinfo{journal}{\emph{IEEE Trans. Syst., Man, Cybern.}}
  \bibinfo{volume}{SMC-13}, \bibinfo{number}{5} (\bibinfo{year}{1983}),
  \bibinfo{pages}{815--826}.
\newblock


\bibitem[Dai and Du(2026)]%
        {dai2026perspective}
\bibfield{author}{\bibinfo{person}{Bo Dai} {and} \bibinfo{person}{Yilun Du}.}
  \bibinfo{year}{2026}\natexlab{}.
\newblock \showarticletitle{An Energy-Based Perspective on Machine Learning}.
\newblock \bibinfo{journal}{\emph{arXiv preprint arXiv:2611.14383}}
  (\bibinfo{year}{2026}).
\newblock


\bibitem[Dai et~al\mbox{.}(2019)]%
        {dai2019exponential}
\bibfield{author}{\bibinfo{person}{Bo Dai}, \bibinfo{person}{Zhen Liu},
  \bibinfo{person}{Hanjun Dai}, \bibinfo{person}{Niao He},
  \bibinfo{person}{Arthur Gretton}, \bibinfo{person}{Le Song}, {and}
  \bibinfo{person}{Dale Schuurmans}.} \bibinfo{year}{2019}\natexlab{}.
\newblock \showarticletitle{Exponential Family Estimation via Adversarial
  Dynamics Embedding}. In \bibinfo{booktitle}{\emph{Proc. NeurIPS}},
  Vol.~\bibinfo{volume}{32}. \bibinfo{pages}{10979--10990}.
\newblock


\bibitem[Dawid and LeCun(2024)]%
        {dawid2023introduction}
\bibfield{author}{\bibinfo{person}{Anna Dawid} {and} \bibinfo{person}{Yann
  LeCun}.} \bibinfo{year}{2024}\natexlab{}.
\newblock \showarticletitle{Introduction to Latent Variable Energy-Based
  Models: A Path Toward Autonomous Machine Intelligence}.
\newblock \bibinfo{journal}{\emph{J. Stat. Mech.: Theory Exp.}}
  \bibinfo{volume}{2024}, \bibinfo{number}{10} (\bibinfo{year}{2024}),
  \bibinfo{pages}{104011}.
\newblock
\urldef\tempurl%
\url{https://doi.org/10.1088/1742-5468/ad292b}
\showDOI{\tempurl}


\bibitem[Dehmamy et~al\mbox{.}(2026)]%
        {dehmamy2026nrgpt}
\bibfield{author}{\bibinfo{person}{Nima Dehmamy}, \bibinfo{person}{Benjamin
  Hoover}, \bibinfo{person}{Bishwajit Saha}, \bibinfo{person}{Leo Kozachkov},
  \bibinfo{person}{Jean-Jacques Slotine}, {and} \bibinfo{person}{Dmitry
  Krotov}.} \bibinfo{year}{2026}\natexlab{}.
\newblock \showarticletitle{{NRGPT}: An Energy-based Alternative for {GPT}}. In
  \bibinfo{booktitle}{\emph{Proc. ICLR}}.
\newblock
\urldef\tempurl%
\url{https://openreview.net/forum?id=B3Muyi2zgo}
\showURL{%
\tempurl}


\bibitem[Demircigil et~al\mbox{.}(2017)]%
        {demircigil2017model}
\bibfield{author}{\bibinfo{person}{Mete Demircigil}, \bibinfo{person}{Judith
  Heusel}, \bibinfo{person}{Matthias L{\"o}we}, \bibinfo{person}{Sven Upgang},
  {and} \bibinfo{person}{Franck Vermet}.} \bibinfo{year}{2017}\natexlab{}.
\newblock \showarticletitle{On a model of associative memory with huge storage
  capacity}.
\newblock \bibinfo{journal}{\emph{J. Stat. Phys.}} \bibinfo{volume}{168},
  \bibinfo{number}{2} (\bibinfo{year}{2017}), \bibinfo{pages}{288--299}.
\newblock


\bibitem[Deng et~al\mbox{.}(2020)]%
        {deng2020residual}
\bibfield{author}{\bibinfo{person}{Yuntian Deng}, \bibinfo{person}{Anton
  Bakhtin}, \bibinfo{person}{Myle Ott}, \bibinfo{person}{Arthur Szlam}, {and}
  \bibinfo{person}{Marc'Aurelio Ranzato}.} \bibinfo{year}{2020}\natexlab{}.
\newblock \showarticletitle{Residual Energy-Based Models for Text Generation}.
  In \bibinfo{booktitle}{\emph{Proc. ICLR}}.
\newblock
\urldef\tempurl%
\url{https://openreview.net/forum?id=B1l4SgHKDH}
\showURL{%
\tempurl}


\bibitem[Desjardins et~al\mbox{.}(2010)]%
        {desjardins2010tempered}
\bibfield{author}{\bibinfo{person}{G. Desjardins}, \bibinfo{person}{A.
  Courville}, \bibinfo{person}{Y. Bengio}, \bibinfo{person}{P. Vincent}, {and}
  \bibinfo{person}{O. Delalleau}.} \bibinfo{year}{2010}\natexlab{}.
\newblock \showarticletitle{Tempered {M}arkov Chain {M}onte {C}arlo for
  Training of Restricted {B}oltzmann Machines}. In
  \bibinfo{booktitle}{\emph{Proc. AISTATS}}, Vol.~\bibinfo{volume}{9}.
  \bibinfo{pages}{145--152}.
\newblock


\bibitem[Dhariwal and Nichol(2021)]%
        {dhariwal2021diffusion}
\bibfield{author}{\bibinfo{person}{Prafulla Dhariwal} {and}
  \bibinfo{person}{Alexander~Quinn Nichol}.} \bibinfo{year}{2021}\natexlab{}.
\newblock \showarticletitle{Diffusion models beat {GANs} on image synthesis}.
  In \bibinfo{booktitle}{\emph{Proc. NeurIPS}}.
\newblock
\urldef\tempurl%
\url{https://papers.nips.cc/paper/2021/hash/49ad23d1ec9fa4bd8d77d02681df5cfa-Abstract.html}
\showURL{%
\tempurl}


\bibitem[Dinh et~al\mbox{.}(2017)]%
        {dinh2017density}
\bibfield{author}{\bibinfo{person}{Laurent Dinh}, \bibinfo{person}{Jascha
  Sohl-Dickstein}, {and} \bibinfo{person}{Samy Bengio}.}
  \bibinfo{year}{2017}\natexlab{}.
\newblock \showarticletitle{Density estimation using {Real NVP}}. In
  \bibinfo{booktitle}{\emph{Proc. ICLR}}.
\newblock
\urldef\tempurl%
\url{https://openreview.net/forum?id=HkpbnH9lx}
\showURL{%
\tempurl}


\bibitem[Diwan et~al\mbox{.}(2025)]%
        {diwan2025near}
\bibfield{author}{\bibinfo{person}{Anish~Abhijit Diwan}, \bibinfo{person}{Julen
  Urain}, \bibinfo{person}{Jens Kober}, {and} \bibinfo{person}{Jan Peters}.}
  \bibinfo{year}{2025}\natexlab{}.
\newblock \showarticletitle{Noise-conditioned Energy-based Annealed Rewards
  ({NEAR}): A Generative Framework for Imitation Learning from Observation}. In
  \bibinfo{booktitle}{\emph{Proc. ICLR}}.
\newblock
\urldef\tempurl%
\url{https://openreview.net/forum?id=DL9txImSzm}
\showURL{%
\tempurl}


\bibitem[Du et~al\mbox{.}(2023)]%
        {du2023reduce}
\bibfield{author}{\bibinfo{person}{Yilun Du}, \bibinfo{person}{Conor Durkan},
  \bibinfo{person}{Robin Strudel}, \bibinfo{person}{Joshua~B. Tenenbaum},
  \bibinfo{person}{Sander Dieleman}, \bibinfo{person}{Rob Fergus},
  \bibinfo{person}{Jascha Sohl-Dickstein}, \bibinfo{person}{Arnaud Doucet},
  {and} \bibinfo{person}{Will Grathwohl}.} \bibinfo{year}{2023}\natexlab{}.
\newblock \showarticletitle{Reduce, Reuse, Recycle: Compositional Generation
  with Energy-Based Diffusion Models and {MCMC}}. In
  \bibinfo{booktitle}{\emph{Proc. ICML}}, Vol.~\bibinfo{volume}{202}.
  \bibinfo{pages}{8489--8510}.
\newblock


\bibitem[Du et~al\mbox{.}(2021a)]%
        {du2021unsupervised}
\bibfield{author}{\bibinfo{person}{Yilun Du}, \bibinfo{person}{Shuang Li},
  \bibinfo{person}{Yash Sharma}, \bibinfo{person}{Joshua~B. Tenenbaum}, {and}
  \bibinfo{person}{Igor Mordatch}.} \bibinfo{year}{2021}\natexlab{a}.
\newblock \showarticletitle{Unsupervised learning of compositional energy
  concepts}. In \bibinfo{booktitle}{\emph{Proc. NeurIPS}}.
\newblock
\urldef\tempurl%
\url{https://openreview.net/forum?id=2RgFZHCrI0l}
\showURL{%
\tempurl}


\bibitem[Du et~al\mbox{.}(2021b)]%
        {du2021improved}
\bibfield{author}{\bibinfo{person}{Yilun Du}, \bibinfo{person}{Shuang Li},
  \bibinfo{person}{Joshua Tenenbaum}, {and} \bibinfo{person}{Igor Mordatch}.}
  \bibinfo{year}{2021}\natexlab{b}.
\newblock \showarticletitle{Improved Contrastive Divergence Training of
  Energy-Based Models}. In \bibinfo{booktitle}{\emph{Proc. ICML}},
  Vol.~\bibinfo{volume}{139}. \bibinfo{pages}{2837--2848}.
\newblock


\bibitem[Du et~al\mbox{.}(2022)]%
        {du2022reasoning}
\bibfield{author}{\bibinfo{person}{Yilun Du}, \bibinfo{person}{Shuang Li},
  \bibinfo{person}{Joshua~B. Tenenbaum}, {and} \bibinfo{person}{Igor
  Mordatch}.} \bibinfo{year}{2022}\natexlab{}.
\newblock \showarticletitle{Learning Iterative Reasoning through Energy
  Minimization}. In \bibinfo{booktitle}{\emph{Proc. ICML}},
  Vol.~\bibinfo{volume}{162}. \bibinfo{pages}{5570--5582}.
\newblock


\bibitem[Du et~al\mbox{.}(2024)]%
        {du2024iterative}
\bibfield{author}{\bibinfo{person}{Yilun Du}, \bibinfo{person}{Jiayuan Mao},
  {and} \bibinfo{person}{Joshua~B. Tenenbaum}.}
  \bibinfo{year}{2024}\natexlab{}.
\newblock \showarticletitle{Learning Iterative Reasoning through Energy
  Diffusion}. In \bibinfo{booktitle}{\emph{Proc. ICML}},
  Vol.~\bibinfo{volume}{235}. \bibinfo{pages}{11764--11776}.
\newblock


\bibitem[Du and Mordatch(2019)]%
        {du2019igebm}
\bibfield{author}{\bibinfo{person}{Yilun Du} {and} \bibinfo{person}{Igor
  Mordatch}.} \bibinfo{year}{2019}\natexlab{}.
\newblock \showarticletitle{Implicit Generation and Modeling with Energy-Based
  Models}. In \bibinfo{booktitle}{\emph{Proc. NeurIPS}},
  Vol.~\bibinfo{volume}{32}. \bibinfo{pages}{3608--3618}.
\newblock


\bibitem[Duane et~al\mbox{.}(1987)]%
        {duane1987hybrid}
\bibfield{author}{\bibinfo{person}{Simon Duane}, \bibinfo{person}{Anthony~D.
  Kennedy}, \bibinfo{person}{Brian~J. Pendleton}, {and} \bibinfo{person}{Duncan
  Roweth}.} \bibinfo{year}{1987}\natexlab{}.
\newblock \showarticletitle{Hybrid {Monte Carlo}}.
\newblock \bibinfo{journal}{\emph{Phys. Lett. B}} \bibinfo{volume}{195},
  \bibinfo{number}{2} (\bibinfo{year}{1987}), \bibinfo{pages}{216--222}.
\newblock
\urldef\tempurl%
\url{https://doi.org/10.1016/0370-2693(87)91197-X}
\showDOI{\tempurl}


\bibitem[Efron(2011)]%
        {efron2011tweedie}
\bibfield{author}{\bibinfo{person}{Bradley Efron}.}
  \bibinfo{year}{2011}\natexlab{}.
\newblock \showarticletitle{{Tweedie's} Formula and Selection Bias}.
\newblock \bibinfo{journal}{\emph{J. Amer. Statist. Assoc.}}
  \bibinfo{volume}{106}, \bibinfo{number}{496} (\bibinfo{year}{2011}),
  \bibinfo{pages}{1602--1614}.
\newblock
\urldef\tempurl%
\url{https://doi.org/10.1198/jasa.2011.tm11181}
\showDOI{\tempurl}


\bibitem[Eikema et~al\mbox{.}(2022)]%
        {eikema2022approximate}
\bibfield{author}{\bibinfo{person}{Bryan Eikema}, \bibinfo{person}{Germ{\'a}n
  Kruszewski}, \bibinfo{person}{Christopher~R. Dance}, \bibinfo{person}{Hady
  Elsahar}, {and} \bibinfo{person}{Marc Dymetman}.}
  \bibinfo{year}{2022}\natexlab{}.
\newblock \showarticletitle{An Approximate Sampler for Energy-Based Models with
  Divergence Diagnostics}.
\newblock \bibinfo{journal}{\emph{Trans. Mach. Learn. Res.}}
  (\bibinfo{year}{2022}).
\newblock
\urldef\tempurl%
\url{https://openreview.net/forum?id=VW4IrC0n0M}
\showURL{%
\tempurl}


\bibitem[Fields et~al\mbox{.}(2026)]%
        {fields2025temperature}
\bibfield{author}{\bibinfo{person}{Peter~W. Fields}, \bibinfo{person}{Vudtiwat
  Ngampruetikorn}, \bibinfo{person}{David~J. Schwab}, {and}
  \bibinfo{person}{Stephanie~E. Palmer}.} \bibinfo{year}{2026}\natexlab{}.
\newblock \showarticletitle{Understanding temperature tuning in energy-based
  models}.
\newblock \bibinfo{journal}{\emph{Phys. Rev. Res.}} \bibinfo{volume}{8},
  \bibinfo{number}{4} (\bibinfo{year}{2026}), \bibinfo{pages}{043137}.
\newblock
\urldef\tempurl%
\url{https://doi.org/10.1103/g8cm-7ps7}
\showDOI{\tempurl}


\bibitem[Freund and Haussler(1991)]%
        {freund1991unsupervised}
\bibfield{author}{\bibinfo{person}{Yoav Freund} {and} \bibinfo{person}{David
  Haussler}.} \bibinfo{year}{1991}\natexlab{}.
\newblock \showarticletitle{Unsupervised learning of distributions on binary
  vectors using two layer networks}. In \bibinfo{booktitle}{\emph{Proc.
  NeurIPS}}, Vol.~\bibinfo{volume}{4}. \bibinfo{pages}{912--919}.
\newblock


\bibitem[Fujii et~al\mbox{.}(2026)]%
        {fujii2026bregman}
\bibfield{author}{\bibinfo{person}{Yuto Fujii}, \bibinfo{person}{Hiroaki
  Sasaki}, {and} \bibinfo{person}{Takafumi Kanamori}.}
  \bibinfo{year}{2026}\natexlab{}.
\newblock \showarticletitle{{Bregman} contrastive estimation as a general
  framework for learning unnormalized models: Efficiency, robustness and
  optimal noise}. In \bibinfo{booktitle}{\emph{Proc. UAI}},
  Vol.~\bibinfo{volume}{337}. \bibinfo{pages}{1604--1627}.
\newblock


\bibitem[Gao et~al\mbox{.}(2018)]%
        {gao2018multigrid}
\bibfield{author}{\bibinfo{person}{Ruiqi Gao}, \bibinfo{person}{Yang Lu},
  \bibinfo{person}{Junpei Zhou}, \bibinfo{person}{Song-Chun Zhu}, {and}
  \bibinfo{person}{Ying~Nian Wu}.} \bibinfo{year}{2018}\natexlab{}.
\newblock \showarticletitle{Learning generative {ConvNets} via multi-grid
  modeling and sampling}. In \bibinfo{booktitle}{\emph{Proc. CVPR}}.
  \bibinfo{pages}{9155--9164}.
\newblock
\urldef\tempurl%
\url{https://doi.org/10.1109/CVPR.2018.00954}
\showDOI{\tempurl}


\bibitem[Gao et~al\mbox{.}(2020)]%
        {gao2020flowcontrastive}
\bibfield{author}{\bibinfo{person}{Ruiqi Gao}, \bibinfo{person}{Erik Nijkamp},
  \bibinfo{person}{Diederik~P. Kingma}, \bibinfo{person}{Zhen Xu},
  \bibinfo{person}{Andrew~M. Dai}, {and} \bibinfo{person}{Ying~Nian Wu}.}
  \bibinfo{year}{2020}\natexlab{}.
\newblock \showarticletitle{Flow contrastive estimation of energy-based
  models}. In \bibinfo{booktitle}{\emph{Proc. CVPR}}.
  \bibinfo{pages}{7518--7528}.
\newblock
\urldef\tempurl%
\url{https://doi.org/10.1109/CVPR42600.2020.00754}
\showDOI{\tempurl}


\bibitem[Gao et~al\mbox{.}(2021)]%
        {gao2021recovery}
\bibfield{author}{\bibinfo{person}{Ruiqi Gao}, \bibinfo{person}{Yang Song},
  \bibinfo{person}{Ben Poole}, \bibinfo{person}{Ying~Nian Wu}, {and}
  \bibinfo{person}{Diederik~P. Kingma}.} \bibinfo{year}{2021}\natexlab{}.
\newblock \showarticletitle{Learning Energy-Based Models by Diffusion Recovery
  Likelihood}. In \bibinfo{booktitle}{\emph{Proc. ICLR}}.
\newblock
\urldef\tempurl%
\url{https://openreview.net/forum?id=v_1Soh8QUNc}
\showURL{%
\tempurl}


\bibitem[Garrido et~al\mbox{.}(2023)]%
        {garrido2023rankme}
\bibfield{author}{\bibinfo{person}{Quentin Garrido}, \bibinfo{person}{Randall
  Balestriero}, \bibinfo{person}{Laurent Najman}, {and} \bibinfo{person}{Yann
  LeCun}.} \bibinfo{year}{2023}\natexlab{}.
\newblock \showarticletitle{{RankMe}: Assessing the downstream performance of
  pretrained self-supervised representations by their rank}. In
  \bibinfo{booktitle}{\emph{Proc. ICML}}, Vol.~\bibinfo{volume}{202}.
  \bibinfo{pages}{10929--10974}.
\newblock


\bibitem[Gebauer et~al\mbox{.}(2019)]%
        {gebauer2019symmetry}
\bibfield{author}{\bibinfo{person}{Niklas Gebauer}, \bibinfo{person}{Michael
  Gastegger}, {and} \bibinfo{person}{Kristof Sch{\"u}tt}.}
  \bibinfo{year}{2019}\natexlab{}.
\newblock \showarticletitle{Symmetry-adapted generation of {3D} point sets for
  the targeted discovery of molecules}. In \bibinfo{booktitle}{\emph{Proc.
  NeurIPS}}, Vol.~\bibinfo{volume}{32}. \bibinfo{pages}{7566--7578}.
\newblock


\bibitem[Geifman and El-Yaniv(2019)]%
        {geifman2019selectivenet}
\bibfield{author}{\bibinfo{person}{Yonatan Geifman} {and} \bibinfo{person}{Ran
  El-Yaniv}.} \bibinfo{year}{2019}\natexlab{}.
\newblock \showarticletitle{{SelectiveNet}: A Deep Neural Network with an
  Integrated Reject Option}. In \bibinfo{booktitle}{\emph{Proc. ICML}},
  Vol.~\bibinfo{volume}{97}. \bibinfo{pages}{2151--2159}.
\newblock


\bibitem[Geman and Geman(1984)]%
        {geman1984gibbs}
\bibfield{author}{\bibinfo{person}{S. Geman} {and} \bibinfo{person}{D. Geman}.}
  \bibinfo{year}{1984}\natexlab{}.
\newblock \showarticletitle{Stochastic Relaxation, {G}ibbs Distributions, and
  the {B}ayesian Restoration of Images}.
\newblock \bibinfo{journal}{\emph{IEEE Trans. Pattern Anal. Mach. Intell.}}
  \bibinfo{volume}{PAMI-6}, \bibinfo{number}{6} (\bibinfo{year}{1984}),
  \bibinfo{pages}{721--741}.
\newblock
\urldef\tempurl%
\url{https://doi.org/10.1109/TPAMI.1984.4767596}
\showDOI{\tempurl}


\bibitem[Geng et~al\mbox{.}(2026)]%
        {geng2026latent}
\bibfield{author}{\bibinfo{person}{Cong Geng}, \bibinfo{person}{Xue Han},
  \bibinfo{person}{Ye Yuan}, \bibinfo{person}{Qiang Hu}, \bibinfo{person}{Xin
  Huang}, \bibinfo{person}{Ruiqiao Bai}, {and} \bibinfo{person}{Junlan Feng}.}
  \bibinfo{year}{2026}\natexlab{}.
\newblock \showarticletitle{Latent-Guided Cooperative Energy-Based Models}. In
  \bibinfo{booktitle}{\emph{Proc. ICML}}, Vol.~\bibinfo{volume}{306}.
  \bibinfo{pages}{34544--34566}.
\newblock


\bibitem[Gladstone et~al\mbox{.}(2026)]%
        {gladstone2025ebt}
\bibfield{author}{\bibinfo{person}{Alexi Gladstone}, \bibinfo{person}{Ganesh
  Nanduru}, \bibinfo{person}{Md~Mofijul Islam}, \bibinfo{person}{Peixuan Han},
  \bibinfo{person}{Hyeonjeong Ha}, \bibinfo{person}{Aman Chadha},
  \bibinfo{person}{Yilun Du}, \bibinfo{person}{Heng Ji},
  \bibinfo{person}{Jundong Li}, {and} \bibinfo{person}{Tariq Iqbal}.}
  \bibinfo{year}{2026}\natexlab{}.
\newblock \showarticletitle{Energy-Based Transformers Are Scalable Learners and
  Thinkers}. In \bibinfo{booktitle}{\emph{Proc. ICLR}}.
\newblock
\urldef\tempurl%
\url{https://openreview.net/forum?id=ZBj3Qp1bYg}
\showURL{%
\tempurl}


\bibitem[Glaser et~al\mbox{.}(2024)]%
        {glaser2024near}
\bibfield{author}{\bibinfo{person}{Pierre Glaser}, \bibinfo{person}{Kevin~Han
  Huang}, {and} \bibinfo{person}{Arthur Gretton}.}
  \bibinfo{year}{2024}\natexlab{}.
\newblock \showarticletitle{Near-Optimality of Contrastive Divergence
  Algorithms}. In \bibinfo{booktitle}{\emph{Proc. NeurIPS}}.
\newblock
\urldef\tempurl%
\url{https://openreview.net/forum?id=Q74JVgKCP6}
\showURL{%
\tempurl}


\bibitem[G{\"o}gl and Yau(2026)]%
        {gogl2026varjepa}
\bibfield{author}{\bibinfo{person}{Moritz G{\"o}gl} {and}
  \bibinfo{person}{Christopher Yau}.} \bibinfo{year}{2026}\natexlab{}.
\newblock \showarticletitle{{Var-JEPA}: A Variational Formulation of the
  Joint-Embedding Predictive Architecture -- Bridging Predictive and Generative
  Self-Supervised Learning}. In \bibinfo{booktitle}{\emph{Proc. ICML}},
  Vol.~\bibinfo{volume}{306}. \bibinfo{pages}{35490--35513}.
\newblock


\bibitem[Goodfellow et~al\mbox{.}(2014)]%
        {goodfellow2014generative}
\bibfield{author}{\bibinfo{person}{Ian Goodfellow}, \bibinfo{person}{Jean
  Pouget-Abadie}, \bibinfo{person}{Mehdi Mirza}, \bibinfo{person}{Bing Xu},
  \bibinfo{person}{David Warde-Farley}, \bibinfo{person}{Sherjil Ozair},
  \bibinfo{person}{Aaron Courville}, {and} \bibinfo{person}{Yoshua Bengio}.}
  \bibinfo{year}{2014}\natexlab{}.
\newblock \showarticletitle{Generative adversarial nets}. In
  \bibinfo{booktitle}{\emph{Proc. NeurIPS}}, Vol.~\bibinfo{volume}{27}.
  \bibinfo{pages}{2672--2680}.
\newblock


\bibitem[Gorham and Mackey(2017)]%
        {gorham2017measuring}
\bibfield{author}{\bibinfo{person}{Jackson Gorham} {and}
  \bibinfo{person}{Lester Mackey}.} \bibinfo{year}{2017}\natexlab{}.
\newblock \showarticletitle{Measuring Sample Quality with Kernels}. In
  \bibinfo{booktitle}{\emph{Proc. ICML}}, Vol.~\bibinfo{volume}{70}.
  \bibinfo{pages}{1292--1301}.
\newblock


\bibitem[Grathwohl et~al\mbox{.}(2019)]%
        {grathwohl2019ffjord}
\bibfield{author}{\bibinfo{person}{Will Grathwohl}, \bibinfo{person}{Ricky
  T.~Q. Chen}, \bibinfo{person}{Jesse Bettencourt}, \bibinfo{person}{Ilya
  Sutskever}, {and} \bibinfo{person}{David Duvenaud}.}
  \bibinfo{year}{2019}\natexlab{}.
\newblock \showarticletitle{{FFJORD}: Free-Form Continuous Dynamics for
  Scalable Reversible Generative Models}. In \bibinfo{booktitle}{\emph{Proc.
  ICLR}}.
\newblock
\urldef\tempurl%
\url{https://openreview.net/forum?id=rJxgknCcK7}
\showURL{%
\tempurl}


\bibitem[Grathwohl et~al\mbox{.}(2021a)]%
        {grathwohl2021nomcmc}
\bibfield{author}{\bibinfo{person}{Will Grathwohl}, \bibinfo{person}{Jacob
  Kelly}, \bibinfo{person}{Milad Hashemi}, \bibinfo{person}{Mohammad Norouzi},
  \bibinfo{person}{Kevin Swersky}, {and} \bibinfo{person}{David Duvenaud}.}
  \bibinfo{year}{2021}\natexlab{a}.
\newblock \showarticletitle{No {MCMC} for me: Amortized sampling for fast and
  stable training of energy-based models}. In \bibinfo{booktitle}{\emph{Proc.
  ICLR}}.
\newblock
\urldef\tempurl%
\url{https://openreview.net/forum?id=ixpSxO9flk3}
\showURL{%
\tempurl}


\bibitem[Grathwohl et~al\mbox{.}(2021b)]%
        {grathwohl2021oops}
\bibfield{author}{\bibinfo{person}{Will Grathwohl}, \bibinfo{person}{Kevin
  Swersky}, \bibinfo{person}{Milad Hashemi}, \bibinfo{person}{David Duvenaud},
  {and} \bibinfo{person}{Chris~J. Maddison}.} \bibinfo{year}{2021}\natexlab{b}.
\newblock \showarticletitle{Oops {I} Took a Gradient: Scalable Sampling for
  Discrete Distributions}. In \bibinfo{booktitle}{\emph{Proc. ICML}},
  Vol.~\bibinfo{volume}{139}. \bibinfo{pages}{3831--3841}.
\newblock


\bibitem[Grathwohl et~al\mbox{.}(2020b)]%
        {grathwohl2020jem}
\bibfield{author}{\bibinfo{person}{Will Grathwohl}, \bibinfo{person}{Kuan-Chieh
  Wang}, \bibinfo{person}{J{\"o}rn-Henrik Jacobsen}, \bibinfo{person}{David
  Duvenaud}, \bibinfo{person}{Mohammad Norouzi}, {and} \bibinfo{person}{Kevin
  Swersky}.} \bibinfo{year}{2020}\natexlab{b}.
\newblock \showarticletitle{Your Classifier is Secretly an Energy Based Model
  and You Should Treat it Like One}. In \bibinfo{booktitle}{\emph{Proc. ICLR}}.
\newblock
\urldef\tempurl%
\url{https://openreview.net/forum?id=Hkxzx0NtDB}
\showURL{%
\tempurl}


\bibitem[Grathwohl et~al\mbox{.}(2020a)]%
        {grathwohl2020lsd}
\bibfield{author}{\bibinfo{person}{Will Grathwohl}, \bibinfo{person}{Kuan-Chieh
  Wang}, \bibinfo{person}{J{\"o}rn-Henrik Jacobsen}, \bibinfo{person}{David
  Duvenaud}, {and} \bibinfo{person}{Richard Zemel}.}
  \bibinfo{year}{2020}\natexlab{a}.
\newblock \showarticletitle{Learning the {Stein} Discrepancy for Training and
  Evaluating Energy-Based Models without Sampling}. In
  \bibinfo{booktitle}{\emph{Proc. ICML}}, Vol.~\bibinfo{volume}{119}.
  \bibinfo{pages}{3732--3747}.
\newblock


\bibitem[Grill et~al\mbox{.}(2020)]%
        {grill2020byol}
\bibfield{author}{\bibinfo{person}{Jean-Bastien Grill},
  \bibinfo{person}{Florian Strub}, \bibinfo{person}{Florent Altch{\'e}},
  \bibinfo{person}{Corentin Tallec}, \bibinfo{person}{Pierre~H. Richemond},
  \bibinfo{person}{Elena Buchatskaya}, \bibinfo{person}{Carl Doersch},
  \bibinfo{person}{Bernardo~Avila Pires}, \bibinfo{person}{Zhaohan~Daniel Guo},
  \bibinfo{person}{Mohammad~Gheshlaghi Azar}, {et~al\mbox{.}}}
  \bibinfo{year}{2020}\natexlab{}.
\newblock \showarticletitle{Bootstrap Your Own Latent: A New Approach to
  Self-Supervised Learning}. In \bibinfo{booktitle}{\emph{Proc. NeurIPS}},
  Vol.~\bibinfo{volume}{33}. \bibinfo{pages}{21271--21284}.
\newblock


\bibitem[Grosse et~al\mbox{.}(2015)]%
        {grosse2015sandwiching}
\bibfield{author}{\bibinfo{person}{Roger~B. Grosse}, \bibinfo{person}{Zoubin
  Ghahramani}, {and} \bibinfo{person}{Ryan~P. Adams}.}
  \bibinfo{year}{2015}\natexlab{}.
\newblock \showarticletitle{Sandwiching the marginal likelihood using
  bidirectional {Monte Carlo}}.
\newblock \bibinfo{journal}{\emph{arXiv preprint arXiv:1511.02543}}
  (\bibinfo{year}{2015}).
\newblock


\bibitem[Guth et~al\mbox{.}(2025)]%
        {guth2025learning}
\bibfield{author}{\bibinfo{person}{Florentin Guth}, \bibinfo{person}{Zahra
  Kadkhodaie}, {and} \bibinfo{person}{Eero~P. Simoncelli}.}
  \bibinfo{year}{2025}\natexlab{}.
\newblock \showarticletitle{Learning normalized image densities via dual score
  matching}. In \bibinfo{booktitle}{\emph{Proc. NeurIPS}}.
\newblock
\urldef\tempurl%
\url{https://openreview.net/forum?id=wtYcS4kxpF}
\showURL{%
\tempurl}


\bibitem[Gutmann and Hyv{\"a}rinen(2010)]%
        {gutmann2010nce}
\bibfield{author}{\bibinfo{person}{Michael Gutmann} {and} \bibinfo{person}{Aapo
  Hyv{\"a}rinen}.} \bibinfo{year}{2010}\natexlab{}.
\newblock \showarticletitle{Noise-Contrastive Estimation: A New Estimation
  Principle for Unnormalized Statistical Models}. In
  \bibinfo{booktitle}{\emph{Proc. AISTATS}}, Vol.~\bibinfo{volume}{9}.
  \bibinfo{pages}{297--304}.
\newblock


\bibitem[Gutmann and Hyv{\"a}rinen(2012)]%
        {gutmann2012nce}
\bibfield{author}{\bibinfo{person}{Michael~U. Gutmann} {and}
  \bibinfo{person}{Aapo Hyv{\"a}rinen}.} \bibinfo{year}{2012}\natexlab{}.
\newblock \showarticletitle{Noise-Contrastive Estimation of Unnormalized
  Statistical Models, with Applications to Natural Image Statistics}.
\newblock \bibinfo{journal}{\emph{J. Mach. Learn. Res.}} \bibinfo{volume}{13},
  \bibinfo{number}{11} (\bibinfo{year}{2012}), \bibinfo{pages}{307--361}.
\newblock


\bibitem[Haarnoja et~al\mbox{.}(2018)]%
        {haarnoja2018soft}
\bibfield{author}{\bibinfo{person}{Tuomas Haarnoja}, \bibinfo{person}{Aurick
  Zhou}, \bibinfo{person}{Pieter Abbeel}, {and} \bibinfo{person}{Sergey
  Levine}.} \bibinfo{year}{2018}\natexlab{}.
\newblock \showarticletitle{Soft actor-critic: Off-policy maximum entropy deep
  reinforcement learning with a stochastic actor}. In
  \bibinfo{booktitle}{\emph{Proc. ICML}}, Vol.~\bibinfo{volume}{80}.
  \bibinfo{pages}{1861--1870}.
\newblock


\bibitem[Hajek(1988)]%
        {hajek1988cooling}
\bibfield{author}{\bibinfo{person}{B. Hajek}.} \bibinfo{year}{1988}\natexlab{}.
\newblock \showarticletitle{Cooling Schedules for Optimal Annealing}.
\newblock \bibinfo{journal}{\emph{Math. Oper. Res.}} \bibinfo{volume}{13},
  \bibinfo{number}{2} (\bibinfo{year}{1988}), \bibinfo{pages}{311--329}.
\newblock


\bibitem[Han et~al\mbox{.}(2019)]%
        {han2019divergence}
\bibfield{author}{\bibinfo{person}{Tian Han}, \bibinfo{person}{Erik Nijkamp},
  \bibinfo{person}{Xiaolin Fang}, \bibinfo{person}{Mitch Hill},
  \bibinfo{person}{Song-Chun Zhu}, {and} \bibinfo{person}{Ying~Nian Wu}.}
  \bibinfo{year}{2019}\natexlab{}.
\newblock \showarticletitle{Divergence Triangle for Joint Training of Generator
  Model, Energy-Based Model, and Inferential Model}. In
  \bibinfo{booktitle}{\emph{Proc. CVPR}}. \bibinfo{pages}{8670--8679}.
\newblock
\urldef\tempurl%
\url{https://doi.org/10.1109/CVPR.2019.00887}
\showDOI{\tempurl}


\bibitem[Han et~al\mbox{.}(2020)]%
        {han2020joint}
\bibfield{author}{\bibinfo{person}{Tian Han}, \bibinfo{person}{Erik Nijkamp},
  \bibinfo{person}{Linqi Zhou}, \bibinfo{person}{Bo Pang},
  \bibinfo{person}{Song-Chun Zhu}, {and} \bibinfo{person}{Ying~Nian Wu}.}
  \bibinfo{year}{2020}\natexlab{}.
\newblock \showarticletitle{Joint training of variational auto-encoder and
  latent energy-based model}. In \bibinfo{booktitle}{\emph{Proc. CVPR}}.
  \bibinfo{pages}{7978--7987}.
\newblock
\urldef\tempurl%
\url{https://doi.org/10.1109/CVPR42600.2020.00800}
\showDOI{\tempurl}


\bibitem[HaoChen et~al\mbox{.}(2021)]%
        {haochen2021provable}
\bibfield{author}{\bibinfo{person}{Jeff~Z. HaoChen}, \bibinfo{person}{Colin
  Wei}, \bibinfo{person}{Adrien Gaidon}, {and} \bibinfo{person}{Tengyu Ma}.}
  \bibinfo{year}{2021}\natexlab{}.
\newblock \showarticletitle{Provable guarantees for self-supervised deep
  learning with spectral contrastive loss}. In \bibinfo{booktitle}{\emph{Proc.
  NeurIPS}}, Vol.~\bibinfo{volume}{34}. \bibinfo{pages}{5000--5011}.
\newblock


\bibitem[He et~al\mbox{.}(2026)]%
        {he2026rne}
\bibfield{author}{\bibinfo{person}{Jiajun He}, \bibinfo{person}{Jos{\'e}~Miguel
  Hern{\'a}ndez-Lobato}, \bibinfo{person}{Yuanqi Du}, {and}
  \bibinfo{person}{Francisco Vargas}.} \bibinfo{year}{2026}\natexlab{}.
\newblock \showarticletitle{{RNE}: Plug-and-Play Diffusion Inference-Time
  Control and Energy-Based Training}. In \bibinfo{booktitle}{\emph{Proc.
  ICLR}}.
\newblock
\urldef\tempurl%
\url{https://openreview.net/forum?id=fkf7tlkN8q}
\showURL{%
\tempurl}


\bibitem[He et~al\mbox{.}(2022)]%
        {he2022mae}
\bibfield{author}{\bibinfo{person}{Kaiming He}, \bibinfo{person}{Xinlei Chen},
  \bibinfo{person}{Saining Xie}, \bibinfo{person}{Yanghao Li},
  \bibinfo{person}{Piotr Doll{\'a}r}, {and} \bibinfo{person}{Ross Girshick}.}
  \bibinfo{year}{2022}\natexlab{}.
\newblock \showarticletitle{Masked Autoencoders Are Scalable Vision Learners}.
  In \bibinfo{booktitle}{\emph{Proc. CVPR}}. \bibinfo{pages}{16000--16009}.
\newblock
\urldef\tempurl%
\url{https://doi.org/10.1109/CVPR52688.2022.01553}
\showDOI{\tempurl}


\bibitem[He et~al\mbox{.}(2020)]%
        {he2020moco}
\bibfield{author}{\bibinfo{person}{Kaiming He}, \bibinfo{person}{Haoqi Fan},
  \bibinfo{person}{Yuxin Wu}, \bibinfo{person}{Saining Xie}, {and}
  \bibinfo{person}{Ross Girshick}.} \bibinfo{year}{2020}\natexlab{}.
\newblock \showarticletitle{Momentum Contrast for Unsupervised Visual
  Representation Learning}. In \bibinfo{booktitle}{\emph{Proc. CVPR}}.
  \bibinfo{pages}{9729--9738}.
\newblock
\urldef\tempurl%
\url{https://doi.org/10.1109/CVPR42600.2020.00975}
\showDOI{\tempurl}


\bibitem[Heusel et~al\mbox{.}(2017)]%
        {heusel2017gans}
\bibfield{author}{\bibinfo{person}{Martin Heusel}, \bibinfo{person}{Hubert
  Ramsauer}, \bibinfo{person}{Thomas Unterthiner}, \bibinfo{person}{Bernhard
  Nessler}, {and} \bibinfo{person}{Sepp Hochreiter}.}
  \bibinfo{year}{2017}\natexlab{}.
\newblock \showarticletitle{{GANs} trained by a two time-scale update rule
  converge to a local {Nash} equilibrium}. In \bibinfo{booktitle}{\emph{Proc.
  NeurIPS}}, Vol.~\bibinfo{volume}{30}. \bibinfo{pages}{6626--6637}.
\newblock


\bibitem[Hinton(2002)]%
        {hinton2002cd}
\bibfield{author}{\bibinfo{person}{Geoffrey~E. Hinton}.}
  \bibinfo{year}{2002}\natexlab{}.
\newblock \showarticletitle{Training Products of Experts by Minimizing
  Contrastive Divergence}.
\newblock \bibinfo{journal}{\emph{Neural Comput.}} \bibinfo{volume}{14},
  \bibinfo{number}{8} (\bibinfo{year}{2002}), \bibinfo{pages}{1771--1800}.
\newblock


\bibitem[Hinton(2012)]%
        {hinton2012practical}
\bibfield{author}{\bibinfo{person}{Geoffrey~E. Hinton}.}
  \bibinfo{year}{2012}\natexlab{}.
\newblock \showarticletitle{A practical guide to training restricted
  {Boltzmann} machines}.
\newblock In \bibinfo{booktitle}{\emph{Neural Networks: Tricks of the Trade}}.
  \bibinfo{publisher}{Springer}, \bibinfo{pages}{599--619}.
\newblock


\bibitem[Hinton et~al\mbox{.}(2006)]%
        {hinton2006dbn}
\bibfield{author}{\bibinfo{person}{Geoffrey~E. Hinton}, \bibinfo{person}{Simon
  Osindero}, {and} \bibinfo{person}{Yee-Whye Teh}.}
  \bibinfo{year}{2006}\natexlab{}.
\newblock \showarticletitle{A Fast Learning Algorithm for Deep Belief Nets}.
\newblock \bibinfo{journal}{\emph{Neural Comput.}} \bibinfo{volume}{18},
  \bibinfo{number}{7} (\bibinfo{year}{2006}), \bibinfo{pages}{1527--1554}.
\newblock
\urldef\tempurl%
\url{https://doi.org/10.1162/neco.2006.18.7.1527}
\showDOI{\tempurl}


\bibitem[Ho et~al\mbox{.}(2020)]%
        {ho2020ddpm}
\bibfield{author}{\bibinfo{person}{Jonathan Ho}, \bibinfo{person}{Ajay Jain},
  {and} \bibinfo{person}{Pieter Abbeel}.} \bibinfo{year}{2020}\natexlab{}.
\newblock \showarticletitle{Denoising Diffusion Probabilistic Models}. In
  \bibinfo{booktitle}{\emph{Proc. NeurIPS}}, Vol.~\bibinfo{volume}{33}.
  \bibinfo{pages}{6840--6851}.
\newblock


\bibitem[Ho and Salimans(2022)]%
        {ho2022classifier}
\bibfield{author}{\bibinfo{person}{Jonathan Ho} {and} \bibinfo{person}{Tim
  Salimans}.} \bibinfo{year}{2022}\natexlab{}.
\newblock \showarticletitle{Classifier-free diffusion guidance}.
\newblock \bibinfo{journal}{\emph{arXiv preprint arXiv:2207.12598}}
  (\bibinfo{year}{2022}).
\newblock
\newblock
\shownote{Short version in the NeurIPS 2021 Workshop on Deep Generative Models
  and Downstream Applications}.


\bibitem[Hoogeboom et~al\mbox{.}(2022)]%
        {hoogeboom2022equivariant}
\bibfield{author}{\bibinfo{person}{Emiel Hoogeboom},
  \bibinfo{person}{V{\'i}ctor~Garcia Satorras}, \bibinfo{person}{Cl{\'e}ment
  Vignac}, {and} \bibinfo{person}{Max Welling}.}
  \bibinfo{year}{2022}\natexlab{}.
\newblock \showarticletitle{Equivariant diffusion for molecule generation in
  {3D}}. In \bibinfo{booktitle}{\emph{Proc. ICML}}, Vol.~\bibinfo{volume}{162}.
  \bibinfo{pages}{8867--8887}.
\newblock


\bibitem[Hoover et~al\mbox{.}(2023)]%
        {hoover2023energy}
\bibfield{author}{\bibinfo{person}{Benjamin Hoover}, \bibinfo{person}{Yuchen
  Liang}, \bibinfo{person}{Bao Pham}, \bibinfo{person}{Rameswar Panda},
  \bibinfo{person}{Hendrik Strobelt}, \bibinfo{person}{Duen~Horng Chau},
  \bibinfo{person}{Mohammed~J. Zaki}, {and} \bibinfo{person}{Dmitry Krotov}.}
  \bibinfo{year}{2023}\natexlab{}.
\newblock \showarticletitle{Energy Transformer}. In
  \bibinfo{booktitle}{\emph{Proc. NeurIPS}}.
\newblock
\urldef\tempurl%
\url{https://openreview.net/forum?id=MbwVNEx9KS}
\showURL{%
\tempurl}


\bibitem[Hopfield(1982)]%
        {hopfield1982}
\bibfield{author}{\bibinfo{person}{John~J. Hopfield}.}
  \bibinfo{year}{1982}\natexlab{}.
\newblock \showarticletitle{Neural Networks and Physical Systems with Emergent
  Collective Computational Abilities}.
\newblock \bibinfo{journal}{\emph{Proc. Nat. Acad. Sci.}} \bibinfo{volume}{79},
  \bibinfo{number}{8} (\bibinfo{year}{1982}), \bibinfo{pages}{2554--2558}.
\newblock
\urldef\tempurl%
\url{https://doi.org/10.1073/pnas.79.8.2554}
\showDOI{\tempurl}


\bibitem[Horvat and Pfister(2024)]%
        {horvat2024gauge}
\bibfield{author}{\bibinfo{person}{Christian Horvat} {and}
  \bibinfo{person}{Jean-Pascal Pfister}.} \bibinfo{year}{2024}\natexlab{}.
\newblock \showarticletitle{On gauge freedom, conservativity and intrinsic
  dimensionality estimation in diffusion models}. In
  \bibinfo{booktitle}{\emph{Proc. ICLR}}.
\newblock
\urldef\tempurl%
\url{https://openreview.net/forum?id=92KV9xAMhF}
\showURL{%
\tempurl}


\bibitem[Huembeli et~al\mbox{.}(2022)]%
        {huembeli2022physics}
\bibfield{author}{\bibinfo{person}{Patrick Huembeli},
  \bibinfo{person}{Juan~Miguel Arrazola}, \bibinfo{person}{Nathan Killoran},
  \bibinfo{person}{Masoud Mohseni}, {and} \bibinfo{person}{Peter Wittek}.}
  \bibinfo{year}{2022}\natexlab{}.
\newblock \showarticletitle{The Physics of Energy-Based Models}.
\newblock \bibinfo{journal}{\emph{Quantum Mach. Intell.}} \bibinfo{volume}{4},
  \bibinfo{number}{1} (\bibinfo{year}{2022}), \bibinfo{pages}{1}.
\newblock
\urldef\tempurl%
\url{https://doi.org/10.1007/s42484-021-00057-7}
\showDOI{\tempurl}


\bibitem[Hukushima and Nemoto(1996)]%
        {hukushima1996exchange}
\bibfield{author}{\bibinfo{person}{Koji Hukushima} {and} \bibinfo{person}{Koji
  Nemoto}.} \bibinfo{year}{1996}\natexlab{}.
\newblock \showarticletitle{Exchange {M}onte {C}arlo Method and Application to
  Spin Glass Simulations}.
\newblock \bibinfo{journal}{\emph{J. Phys. Soc. Jpn.}} \bibinfo{volume}{65},
  \bibinfo{number}{6} (\bibinfo{year}{1996}), \bibinfo{pages}{1604--1608}.
\newblock
\urldef\tempurl%
\url{https://doi.org/10.1143/JPSJ.65.1604}
\showDOI{\tempurl}


\bibitem[Hyv{\"a}rinen(2005)]%
        {hyvarinen2005}
\bibfield{author}{\bibinfo{person}{Aapo Hyv{\"a}rinen}.}
  \bibinfo{year}{2005}\natexlab{}.
\newblock \showarticletitle{Estimation of Non-Normalized Statistical Models by
  Score Matching}.
\newblock \bibinfo{journal}{\emph{J. Mach. Learn. Res.}} \bibinfo{volume}{6},
  \bibinfo{number}{24} (\bibinfo{year}{2005}), \bibinfo{pages}{695--709}.
\newblock


\bibitem[Ingraham et~al\mbox{.}(2019)]%
        {ingraham2019protein}
\bibfield{author}{\bibinfo{person}{John Ingraham}, \bibinfo{person}{Vikas~K.
  Garg}, \bibinfo{person}{Regina Barzilay}, {and} \bibinfo{person}{Tommi
  Jaakkola}.} \bibinfo{year}{2019}\natexlab{}.
\newblock \showarticletitle{Generative Models for Graph-Based Protein Design}.
\newblock \bibinfo{journal}{\emph{Proc. NeurIPS}}  \bibinfo{volume}{32}
  (\bibinfo{year}{2019}), \bibinfo{pages}{15820--15831}.
\newblock


\bibitem[Jaini et~al\mbox{.}(2021)]%
        {jaini2021equivariant}
\bibfield{author}{\bibinfo{person}{Priyank Jaini}, \bibinfo{person}{Lars
  Holdijk}, {and} \bibinfo{person}{Max Welling}.}
  \bibinfo{year}{2021}\natexlab{}.
\newblock \showarticletitle{Learning Equivariant Energy Based Models with
  Equivariant {Stein} Variational Gradient Descent}. In
  \bibinfo{booktitle}{\emph{Proc. NeurIPS}}.
\newblock
\urldef\tempurl%
\url{https://openreview.net/forum?id=syu7m80S_CA}
\showURL{%
\tempurl}


\bibitem[Janner et~al\mbox{.}(2022)]%
        {janner2022planning}
\bibfield{author}{\bibinfo{person}{Michael Janner}, \bibinfo{person}{Yilun Du},
  \bibinfo{person}{Joshua~B. Tenenbaum}, {and} \bibinfo{person}{Sergey
  Levine}.} \bibinfo{year}{2022}\natexlab{}.
\newblock \showarticletitle{Planning with diffusion for flexible behavior
  synthesis}. In \bibinfo{booktitle}{\emph{Proc. ICML}},
  Vol.~\bibinfo{volume}{162}. \bibinfo{pages}{9902--9915}.
\newblock


\bibitem[Jerrum and Sinclair(1993)]%
        {jerrum1993}
\bibfield{author}{\bibinfo{person}{Mark Jerrum} {and} \bibinfo{person}{Alistair
  Sinclair}.} \bibinfo{year}{1993}\natexlab{}.
\newblock \showarticletitle{Polynomial-Time Approximation Algorithms for the
  {I}sing Model}.
\newblock \bibinfo{journal}{\emph{SIAM J. Comput.}} \bibinfo{volume}{22},
  \bibinfo{number}{5} (\bibinfo{year}{1993}), \bibinfo{pages}{1087--1116}.
\newblock
\urldef\tempurl%
\url{https://doi.org/10.1137/0222066}
\showDOI{\tempurl}


\bibitem[Ji et~al\mbox{.}(2026)]%
        {ji2026recovering}
\bibfield{author}{\bibinfo{person}{Yanbiao Ji}, \bibinfo{person}{Qiuchang Li},
  \bibinfo{person}{Yuting Hu}, \bibinfo{person}{Shaokai Wu},
  \bibinfo{person}{Wenyuan Xie}, \bibinfo{person}{Guodong Zhang},
  \bibinfo{person}{Qichen He}, \bibinfo{person}{Deyi Ji}, \bibinfo{person}{Yue
  Ding}, {and} \bibinfo{person}{Hongtao Lu}.} \bibinfo{year}{2026}\natexlab{}.
\newblock \showarticletitle{Recovering Hidden Reward in Diffusion-Based
  Policies}. In \bibinfo{booktitle}{\emph{Proc. ICML}},
  Vol.~\bibinfo{volume}{306}. \bibinfo{pages}{51445--51468}.
\newblock


\bibitem[Jing et~al\mbox{.}(2022)]%
        {jing2022dimensional}
\bibfield{author}{\bibinfo{person}{Li Jing}, \bibinfo{person}{Pascal Vincent},
  \bibinfo{person}{Yann LeCun}, {and} \bibinfo{person}{Yuandong Tian}.}
  \bibinfo{year}{2022}\natexlab{}.
\newblock \showarticletitle{Understanding Dimensional Collapse in Contrastive
  Self-Supervised Learning}. In \bibinfo{booktitle}{\emph{Proc. ICLR}}.
\newblock
\urldef\tempurl%
\url{https://openreview.net/forum?id=YevsQ05DEN7}
\showURL{%
\tempurl}


\bibitem[Jumper et~al\mbox{.}(2021)]%
        {jumper2021highly}
\bibfield{author}{\bibinfo{person}{John Jumper}, \bibinfo{person}{Richard
  Evans}, \bibinfo{person}{Alexander Pritzel}, {et~al\mbox{.}}}
  \bibinfo{year}{2021}\natexlab{}.
\newblock \showarticletitle{Highly accurate protein structure prediction with
  {AlphaFold}}.
\newblock \bibinfo{journal}{\emph{Nature}} \bibinfo{volume}{596},
  \bibinfo{number}{7873} (\bibinfo{year}{2021}), \bibinfo{pages}{583--589}.
\newblock


\bibitem[Karras et~al\mbox{.}(2022)]%
        {karras2022elucidating}
\bibfield{author}{\bibinfo{person}{Tero Karras}, \bibinfo{person}{Miika
  Aittala}, \bibinfo{person}{Timo Aila}, {and} \bibinfo{person}{Samuli Laine}.}
  \bibinfo{year}{2022}\natexlab{}.
\newblock \showarticletitle{Elucidating the design space of diffusion-based
  generative models}. In \bibinfo{booktitle}{\emph{Proc. NeurIPS}},
  Vol.~\bibinfo{volume}{35}.
\newblock
\urldef\tempurl%
\url{https://openreview.net/forum?id=k7FuTOWMOc7}
\showURL{%
\tempurl}


\bibitem[Kim and Bengio(2016)]%
        {kim2016deep}
\bibfield{author}{\bibinfo{person}{Taesup Kim} {and} \bibinfo{person}{Yoshua
  Bengio}.} \bibinfo{year}{2016}\natexlab{}.
\newblock \showarticletitle{Deep Directed Generative Models with Energy-Based
  Probability Estimation}. In \bibinfo{booktitle}{\emph{Proc. ICLR Workshop}}.
\newblock
\urldef\tempurl%
\url{https://arxiv.org/abs/1606.03439}
\showURL{%
\tempurl}


\bibitem[Kingma et~al\mbox{.}(2021)]%
        {kingma2021variational}
\bibfield{author}{\bibinfo{person}{Diederik~P. Kingma}, \bibinfo{person}{Tim
  Salimans}, \bibinfo{person}{Ben Poole}, {and} \bibinfo{person}{Jonathan Ho}.}
  \bibinfo{year}{2021}\natexlab{}.
\newblock \showarticletitle{Variational diffusion models}. In
  \bibinfo{booktitle}{\emph{Proc. NeurIPS}}, Vol.~\bibinfo{volume}{34}.
\newblock
\urldef\tempurl%
\url{https://openreview.net/forum?id=2LdBqxc1Yv}
\showURL{%
\tempurl}


\bibitem[Kingma and Welling(2014)]%
        {kingma2014auto}
\bibfield{author}{\bibinfo{person}{Diederik~P. Kingma} {and}
  \bibinfo{person}{Max Welling}.} \bibinfo{year}{2014}\natexlab{}.
\newblock \showarticletitle{Auto-encoding variational {Bayes}}. In
  \bibinfo{booktitle}{\emph{Proc. ICLR}}.
\newblock
\urldef\tempurl%
\url{https://openreview.net/forum?id=33X9fd2-9FyZd}
\showURL{%
\tempurl}


\bibitem[Kirkpatrick et~al\mbox{.}(1983)]%
        {kirkpatrick1983annealing}
\bibfield{author}{\bibinfo{person}{S. Kirkpatrick}, \bibinfo{person}{C.~D.
  Gelatt}, {and} \bibinfo{person}{M.~P. Vecchi}.}
  \bibinfo{year}{1983}\natexlab{}.
\newblock \showarticletitle{Optimization by Simulated Annealing}.
\newblock \bibinfo{journal}{\emph{Science}} \bibinfo{volume}{220},
  \bibinfo{number}{4598} (\bibinfo{year}{1983}), \bibinfo{pages}{671--680}.
\newblock


\bibitem[Klindt et~al\mbox{.}(2026)]%
        {klindt2026lejepa}
\bibfield{author}{\bibinfo{person}{David Klindt}, \bibinfo{person}{Yann LeCun},
  {and} \bibinfo{person}{Randall Balestriero}.}
  \bibinfo{year}{2026}\natexlab{}.
\newblock \showarticletitle{When Does {LeJEPA} Learn a World Model?}. In
  \bibinfo{booktitle}{\emph{Proc. NeurIPS}}.
\newblock
\urldef\tempurl%
\url{https://openreview.net/forum?id=UmYyYHEj9P}
\showURL{%
\tempurl}


\bibitem[Koehler et~al\mbox{.}(2023)]%
        {koehler2023statistical}
\bibfield{author}{\bibinfo{person}{Frederic Koehler},
  \bibinfo{person}{Alexander Heckett}, {and} \bibinfo{person}{Andrej
  Risteski}.} \bibinfo{year}{2023}\natexlab{}.
\newblock \showarticletitle{Statistical Efficiency of Score Matching: The View
  from Isoperimetry}. In \bibinfo{booktitle}{\emph{Proc. ICLR}}.
\newblock
\urldef\tempurl%
\url{https://openreview.net/forum?id=TD7AnQjNzR6}
\showURL{%
\tempurl}


\bibitem[Koehler et~al\mbox{.}(2025)]%
        {koehler2025efficiently}
\bibfield{author}{\bibinfo{person}{Frederic Koehler}, \bibinfo{person}{Holden
  Lee}, {and} \bibinfo{person}{Thuy-Duong Vuong}.}
  \bibinfo{year}{2025}\natexlab{}.
\newblock \showarticletitle{Efficiently learning and sampling multimodal
  distributions with data-based initialization}. In
  \bibinfo{booktitle}{\emph{Proc. COLT}}, Vol.~\bibinfo{volume}{291}.
  \bibinfo{pages}{3264--3326}.
\newblock


\bibitem[Krotov(2021)]%
        {krotov2021hierarchical}
\bibfield{author}{\bibinfo{person}{Dmitry Krotov}.}
  \bibinfo{year}{2021}\natexlab{}.
\newblock \showarticletitle{Hierarchical associative memory}.
\newblock \bibinfo{journal}{\emph{arXiv preprint arXiv:2107.06446}}
  (\bibinfo{year}{2021}).
\newblock


\bibitem[Krotov and Hopfield(2016)]%
        {krotov2016dense}
\bibfield{author}{\bibinfo{person}{Dmitry Krotov} {and}
  \bibinfo{person}{John~J. Hopfield}.} \bibinfo{year}{2016}\natexlab{}.
\newblock \showarticletitle{Dense Associative Memory for Pattern Recognition}.
  In \bibinfo{booktitle}{\emph{Proc. NeurIPS}}, Vol.~\bibinfo{volume}{29}.
  \bibinfo{pages}{1172--1180}.
\newblock


\bibitem[Krotov and Hopfield(2018)]%
        {krotov2018dense}
\bibfield{author}{\bibinfo{person}{Dmitry Krotov} {and}
  \bibinfo{person}{John~J. Hopfield}.} \bibinfo{year}{2018}\natexlab{}.
\newblock \showarticletitle{Dense associative memory is robust to adversarial
  inputs}.
\newblock \bibinfo{journal}{\emph{Neural Comput.}} \bibinfo{volume}{30},
  \bibinfo{number}{12} (\bibinfo{year}{2018}), \bibinfo{pages}{3151--3167}.
\newblock
\urldef\tempurl%
\url{https://doi.org/10.1162/neco_a_01143}
\showDOI{\tempurl}


\bibitem[Kubo and Goto(2026)]%
        {kubo2026training}
\bibfield{author}{\bibinfo{person}{Kentaro Kubo} {and} \bibinfo{person}{Hayato
  Goto}.} \bibinfo{year}{2026}\natexlab{}.
\newblock \showarticletitle{Training Energy-Based Models with Non-{MCMC}
  Samplers and Efficient Temperature Estimation}.
\newblock \bibinfo{journal}{\emph{PRX Intell.}}  \bibinfo{volume}{1}
  (\bibinfo{year}{2026}), \bibinfo{pages}{013021}.
\newblock
\urldef\tempurl%
\url{https://doi.org/10.1103/2vb5-2lt8}
\showDOI{\tempurl}


\bibitem[Lafferty et~al\mbox{.}(2001)]%
        {lafferty2001crf}
\bibfield{author}{\bibinfo{person}{John Lafferty}, \bibinfo{person}{Andrew
  McCallum}, {and} \bibinfo{person}{Fernando C.~N. Pereira}.}
  \bibinfo{year}{2001}\natexlab{}.
\newblock \showarticletitle{Conditional Random Fields: Probabilistic Models for
  Segmenting and Labeling Sequence Data}. In \bibinfo{booktitle}{\emph{Proc.
  ICML}}. \bibinfo{pages}{282--289}.
\newblock


\bibitem[Larochelle and Bengio(2008)]%
        {larochelle2008classification}
\bibfield{author}{\bibinfo{person}{Hugo Larochelle} {and}
  \bibinfo{person}{Yoshua Bengio}.} \bibinfo{year}{2008}\natexlab{}.
\newblock \showarticletitle{Classification using discriminative restricted
  {Boltzmann} machines}. In \bibinfo{booktitle}{\emph{Proc. ICML}}.
  \bibinfo{pages}{536--543}.
\newblock
\urldef\tempurl%
\url{https://doi.org/10.1145/1390156.1390224}
\showDOI{\tempurl}


\bibitem[LeCun(2022)]%
        {lecun2022path}
\bibfield{author}{\bibinfo{person}{Yann LeCun}.}
  \bibinfo{year}{2022}\natexlab{}.
\newblock \showarticletitle{A Path Towards Autonomous Machine Intelligence}.
\newblock \bibinfo{journal}{\emph{OpenReview (Version 0.9.2)}}
  (\bibinfo{year}{2022}).
\newblock


\bibitem[LeCun et~al\mbox{.}(2006)]%
        {lecun2006tutorial}
\bibfield{author}{\bibinfo{person}{Yann LeCun}, \bibinfo{person}{Sumit Chopra},
  \bibinfo{person}{Raia Hadsell}, \bibinfo{person}{Marc'Aurelio Ranzato}, {and}
  \bibinfo{person}{Fu~Jie Huang}.} \bibinfo{year}{2006}\natexlab{}.
\newblock \bibinfo{title}{A Tutorial on Energy-Based Learning}.
\newblock \bibinfo{howpublished}{Author manuscript, version 1.0, Courant
  Institute of Mathematical Sciences, New York University}.
\newblock
\urldef\tempurl%
\url{https://cs.nyu.edu/~sumit/research/assets/ebmtutorial.pdf}
\showURL{%
\tempurl}


\bibitem[LeCun et~al\mbox{.}(2007)]%
        {lecun2007tutorial}
\bibfield{author}{\bibinfo{person}{Yann LeCun}, \bibinfo{person}{Sumit Chopra},
  \bibinfo{person}{Raia Hadsell}, \bibinfo{person}{Marc'Aurelio Ranzato}, {and}
  \bibinfo{person}{Fu~Jie Huang}.} \bibinfo{year}{2007}\natexlab{}.
\newblock \showarticletitle{Energy-Based Models}.
\newblock In \bibinfo{booktitle}{\emph{Predicting Structured Data}},
  \bibfield{editor}{\bibinfo{person}{G.~Bakir}, \bibinfo{person}{T.~Hofmann},
  \bibinfo{person}{B.~Sch{\"o}lkopf}, \bibinfo{person}{A.~Smola},
  \bibinfo{person}{B.~Taskar}, {and} \bibinfo{person}{S.V.N. Vishwanathan}}
  (Eds.). \bibinfo{publisher}{MIT Press}, \bibinfo{address}{Cambridge, MA},
  \bibinfo{pages}{191--246}.
\newblock
\urldef\tempurl%
\url{https://doi.org/10.7551/mitpress/7443.003.0014}
\showDOI{\tempurl}


\bibitem[Lee et~al\mbox{.}(2009)]%
        {lee2009convolutional}
\bibfield{author}{\bibinfo{person}{Honglak Lee}, \bibinfo{person}{Roger
  Grosse}, \bibinfo{person}{Rajesh Ranganath}, {and} \bibinfo{person}{Andrew~Y.
  Ng}.} \bibinfo{year}{2009}\natexlab{}.
\newblock \showarticletitle{Convolutional deep belief networks for scalable
  unsupervised learning of hierarchical representations}. In
  \bibinfo{booktitle}{\emph{Proc. ICML}}. \bibinfo{pages}{609--616}.
\newblock
\urldef\tempurl%
\url{https://doi.org/10.1145/1553374.1553453}
\showDOI{\tempurl}


\bibitem[Lee et~al\mbox{.}(2023)]%
        {lee2023pitfalls}
\bibfield{author}{\bibinfo{person}{Holden Lee}, \bibinfo{person}{Chirag
  Pabbaraju}, \bibinfo{person}{Anish~Prasad Sevekari}, {and}
  \bibinfo{person}{Andrej Risteski}.} \bibinfo{year}{2023}\natexlab{}.
\newblock \showarticletitle{Pitfalls of {Gaussians} as a noise distribution in
  {NCE}}. In \bibinfo{booktitle}{\emph{Proc. ICLR}}.
\newblock
\urldef\tempurl%
\url{https://openreview.net/forum?id=ovZE0KsbM3S}
\showURL{%
\tempurl}


\bibitem[Lipman et~al\mbox{.}(2023)]%
        {lipman2023flow}
\bibfield{author}{\bibinfo{person}{Yaron Lipman}, \bibinfo{person}{Ricky T.~Q.
  Chen}, \bibinfo{person}{Heli Ben-Hamu}, \bibinfo{person}{Maximilian Nickel},
  {and} \bibinfo{person}{Matt Le}.} \bibinfo{year}{2023}\natexlab{}.
\newblock \showarticletitle{Flow Matching for Generative Modeling}. In
  \bibinfo{booktitle}{\emph{Proc. ICLR}}.
\newblock
\urldef\tempurl%
\url{https://openreview.net/forum?id=PqvMRDCJT9t}
\showURL{%
\tempurl}


\bibitem[Little(1974)]%
        {little1974existence}
\bibfield{author}{\bibinfo{person}{William~A. Little}.}
  \bibinfo{year}{1974}\natexlab{}.
\newblock \showarticletitle{The existence of persistent states in the brain}.
\newblock \bibinfo{journal}{\emph{Math. Biosci.}} \bibinfo{volume}{19},
  \bibinfo{number}{1--2} (\bibinfo{year}{1974}), \bibinfo{pages}{101--120}.
\newblock


\bibitem[Littwin et~al\mbox{.}(2024)]%
        {littwin2024jepa}
\bibfield{author}{\bibinfo{person}{Etai Littwin}, \bibinfo{person}{Omid
  Saremi}, \bibinfo{person}{Madhu Advani}, \bibinfo{person}{Vimal Thilak},
  \bibinfo{person}{Preetum Nakkiran}, \bibinfo{person}{Chen Huang}, {and}
  \bibinfo{person}{Joshua~M. Susskind}.} \bibinfo{year}{2024}\natexlab{}.
\newblock \showarticletitle{How {JEPA} Avoids Noisy Features: The Implicit Bias
  of Deep Linear Self Distillation Networks}. In
  \bibinfo{booktitle}{\emph{Proc. NeurIPS}}.
\newblock
\urldef\tempurl%
\url{https://openreview.net/forum?id=ez7w0Ss4g9}
\showURL{%
\tempurl}


\bibitem[Liu et~al\mbox{.}(2021)]%
        {liu2021graphebm}
\bibfield{author}{\bibinfo{person}{Meng Liu}, \bibinfo{person}{Keqiang Yan},
  \bibinfo{person}{Bora Oztekin}, {and} \bibinfo{person}{Shuiwang Ji}.}
  \bibinfo{year}{2021}\natexlab{}.
\newblock \showarticletitle{{GraphEBM}: Molecular Graph Generation with
  Energy-Based Models}. In \bibinfo{booktitle}{\emph{Proc. ICLR Workshop on
  Energy Based Models}}.
\newblock
\urldef\tempurl%
\url{https://arxiv.org/abs/2102.00546}
\showURL{%
\tempurl}


\bibitem[Liu et~al\mbox{.}(2020)]%
        {liu2020energy}
\bibfield{author}{\bibinfo{person}{Weitang Liu}, \bibinfo{person}{Xiaoyun
  Wang}, \bibinfo{person}{John Owens}, {and} \bibinfo{person}{Yixuan Li}.}
  \bibinfo{year}{2020}\natexlab{}.
\newblock \showarticletitle{Energy-based out-of-distribution detection}. In
  \bibinfo{booktitle}{\emph{Proc. NeurIPS}}, Vol.~\bibinfo{volume}{33}.
  \bibinfo{pages}{21464--21475}.
\newblock


\bibitem[Lou et~al\mbox{.}(2024)]%
        {lou2024discrete}
\bibfield{author}{\bibinfo{person}{Aaron Lou}, \bibinfo{person}{Chenlin Meng},
  {and} \bibinfo{person}{Stefano Ermon}.} \bibinfo{year}{2024}\natexlab{}.
\newblock \showarticletitle{Discrete diffusion modeling by estimating the
  ratios of the data distribution}. In \bibinfo{booktitle}{\emph{Proc. ICML}},
  Vol.~\bibinfo{volume}{235}. \bibinfo{pages}{32819--32848}.
\newblock


\bibitem[Lu et~al\mbox{.}(2022)]%
        {lu2022dpmsolver}
\bibfield{author}{\bibinfo{person}{Cheng Lu}, \bibinfo{person}{Yuhao Zhou},
  \bibinfo{person}{Fan Bao}, \bibinfo{person}{Jianfei Chen},
  \bibinfo{person}{Chongxuan Li}, {and} \bibinfo{person}{Jun Zhu}.}
  \bibinfo{year}{2022}\natexlab{}.
\newblock \showarticletitle{{DPM-Solver}: A fast {ODE} solver for diffusion
  probabilistic model sampling in around 10 steps}. In
  \bibinfo{booktitle}{\emph{Proc. NeurIPS}}.
\newblock
\urldef\tempurl%
\url{https://openreview.net/forum?id=2uAaGwlP_V}
\showURL{%
\tempurl}


\bibitem[Ma and Collins(2018)]%
        {ma2018noise}
\bibfield{author}{\bibinfo{person}{Zhuang Ma} {and} \bibinfo{person}{Michael
  Collins}.} \bibinfo{year}{2018}\natexlab{}.
\newblock \showarticletitle{Noise Contrastive Estimation and Negative Sampling
  for Conditional Models: Consistency and Statistical Efficiency}. In
  \bibinfo{booktitle}{\emph{Proc. EMNLP}}. \bibinfo{pages}{3698--3707}.
\newblock
\urldef\tempurl%
\url{https://doi.org/10.18653/v1/D18-1405}
\showDOI{\tempurl}


\bibitem[Marinari and Parisi(1992)]%
        {marinari1992tempering}
\bibfield{author}{\bibinfo{person}{E. Marinari} {and} \bibinfo{person}{G.
  Parisi}.} \bibinfo{year}{1992}\natexlab{}.
\newblock \showarticletitle{Simulated Tempering: A New {M}onte {C}arlo Scheme}.
\newblock \bibinfo{journal}{\emph{Europhys. Lett.}} \bibinfo{volume}{19},
  \bibinfo{number}{6} (\bibinfo{year}{1992}), \bibinfo{pages}{451--458}.
\newblock


\bibitem[Marks et~al\mbox{.}(2026)]%
        {marks2026learning}
\bibfield{author}{\bibinfo{person}{Joanna Marks}, \bibinfo{person}{Tim Y.~J.
  Wang}, {and} \bibinfo{person}{Omer~Deniz Akyildiz}.}
  \bibinfo{year}{2026}\natexlab{}.
\newblock \showarticletitle{Learning Latent Energy-Based Models via Interacting
  Particle {Langevin} Dynamics}. In \bibinfo{booktitle}{\emph{Proc. UAI}},
  Vol.~\bibinfo{volume}{337}. \bibinfo{pages}{4299--4322}.
\newblock


\bibitem[Millidge et~al\mbox{.}(2022)]%
        {millidge2022universal}
\bibfield{author}{\bibinfo{person}{Beren Millidge}, \bibinfo{person}{Tommaso
  Salvatori}, \bibinfo{person}{Yuhang Song}, \bibinfo{person}{Thomas
  Lukasiewicz}, {and} \bibinfo{person}{Rafal Bogacz}.}
  \bibinfo{year}{2022}\natexlab{}.
\newblock \showarticletitle{Universal {Hopfield} networks: A general framework
  for single-shot associative memory models}. In
  \bibinfo{booktitle}{\emph{Proc. ICML}}, Vol.~\bibinfo{volume}{162}.
  \bibinfo{pages}{15561--15583}.
\newblock


\bibitem[Minut et~al\mbox{.}(2026)]%
        {minut2026spilled}
\bibfield{author}{\bibinfo{person}{Adrian~Robert Minut}, \bibinfo{person}{Hazem
  Dewidar}, {and} \bibinfo{person}{Iacopo Masi}.}
  \bibinfo{year}{2026}\natexlab{}.
\newblock \showarticletitle{Spilled Energy in Large Language Models}. In
  \bibinfo{booktitle}{\emph{Proc. ICLR}}.
\newblock
\urldef\tempurl%
\url{https://openreview.net/forum?id=EXFKk4Y3yc}
\showURL{%
\tempurl}


\bibitem[Miyato et~al\mbox{.}(2018)]%
        {miyato2018spectral}
\bibfield{author}{\bibinfo{person}{Takeru Miyato}, \bibinfo{person}{Toshiki
  Kataoka}, \bibinfo{person}{Masanori Koyama}, {and} \bibinfo{person}{Yuichi
  Yoshida}.} \bibinfo{year}{2018}\natexlab{}.
\newblock \showarticletitle{Spectral normalization for generative adversarial
  networks}. In \bibinfo{booktitle}{\emph{Proc. ICLR}}.
\newblock
\urldef\tempurl%
\url{https://openreview.net/forum?id=B1QRgziT-}
\showURL{%
\tempurl}


\bibitem[Mnih and Teh(2012)]%
        {mnih2012fast}
\bibfield{author}{\bibinfo{person}{Andriy Mnih} {and} \bibinfo{person}{Yee~Whye
  Teh}.} \bibinfo{year}{2012}\natexlab{}.
\newblock \showarticletitle{A fast and simple algorithm for training neural
  probabilistic language models}. In \bibinfo{booktitle}{\emph{Proc. ICML}}.
  \bibinfo{pages}{1751--1758}.
\newblock


\bibitem[Mo and Tong(2024)]%
        {mo2024connecting}
\bibfield{author}{\bibinfo{person}{Shentong Mo} {and}
  \bibinfo{person}{Shengbang Tong}.} \bibinfo{year}{2024}\natexlab{}.
\newblock \showarticletitle{Connecting Joint-Embedding Predictive Architecture
  with Contrastive Self-supervised Learning}. In
  \bibinfo{booktitle}{\emph{Proc. NeurIPS}}.
\newblock
\urldef\tempurl%
\url{https://openreview.net/forum?id=JvQnJWIj6m}
\showURL{%
\tempurl}


\bibitem[Mur-Labadia et~al\mbox{.}(2026)]%
        {murlabadia2026vjepa21}
\bibfield{author}{\bibinfo{person}{Lorenzo Mur-Labadia},
  \bibinfo{person}{Matthew Muckley}, \bibinfo{person}{Amir Bar},
  \bibinfo{person}{Mido Assran}, \bibinfo{person}{Koustuv Sinha},
  \bibinfo{person}{Mike Rabbat}, \bibinfo{person}{Yann LeCun},
  \bibinfo{person}{Nicolas Ballas}, {and} \bibinfo{person}{Adrien Bardes}.}
  \bibinfo{year}{2026}\natexlab{}.
\newblock \showarticletitle{{V-JEPA} 2.1: Unlocking Dense Features in Video
  Self-Supervised Learning}.
\newblock \bibinfo{journal}{\emph{arXiv preprint arXiv:2603.14482}}
  (\bibinfo{year}{2026}).
\newblock


\bibitem[Nair and Hinton(2010)]%
        {nair2010rectified}
\bibfield{author}{\bibinfo{person}{Vinod Nair} {and}
  \bibinfo{person}{Geoffrey~E. Hinton}.} \bibinfo{year}{2010}\natexlab{}.
\newblock \showarticletitle{Rectified linear units improve restricted
  {Boltzmann} machines}. In \bibinfo{booktitle}{\emph{Proc. ICML}}.
  \bibinfo{pages}{807--814}.
\newblock


\bibitem[Nalisnick et~al\mbox{.}(2019)]%
        {nalisnick2019deep}
\bibfield{author}{\bibinfo{person}{Eric Nalisnick}, \bibinfo{person}{Akihiro
  Matsukawa}, \bibinfo{person}{Yee~Whye Teh}, \bibinfo{person}{Dilan Gorur},
  {and} \bibinfo{person}{Balaji Lakshminarayanan}.}
  \bibinfo{year}{2019}\natexlab{}.
\newblock \showarticletitle{Do deep generative models know what they don't
  know?}. In \bibinfo{booktitle}{\emph{Proc. ICLR}}.
\newblock
\urldef\tempurl%
\url{https://openreview.net/forum?id=H1xwNhCcYm}
\showURL{%
\tempurl}


\bibitem[Neal(2001)]%
        {neal2001ais}
\bibfield{author}{\bibinfo{person}{Radford~M. Neal}.}
  \bibinfo{year}{2001}\natexlab{}.
\newblock \showarticletitle{Annealed Importance Sampling}.
\newblock \bibinfo{journal}{\emph{Statist. Comput.}} \bibinfo{volume}{11},
  \bibinfo{number}{2} (\bibinfo{year}{2001}), \bibinfo{pages}{125--139}.
\newblock
\urldef\tempurl%
\url{https://doi.org/10.1023/A:1008923215028}
\showDOI{\tempurl}


\bibitem[Neal(2011)]%
        {neal2011mcmc}
\bibfield{author}{\bibinfo{person}{Radford~M. Neal}.}
  \bibinfo{year}{2011}\natexlab{}.
\newblock \showarticletitle{{MCMC} Using {Hamiltonian} Dynamics}.
\newblock In \bibinfo{booktitle}{\emph{Handbook of {Markov} Chain {Monte
  Carlo}}}, \bibfield{editor}{\bibinfo{person}{Steve Brooks},
  \bibinfo{person}{Andrew Gelman}, \bibinfo{person}{Galin~L. Jones}, {and}
  \bibinfo{person}{Xiao-Li Meng}} (Eds.). \bibinfo{publisher}{Chapman and
  Hall/CRC}, \bibinfo{address}{New York}, \bibinfo{pages}{113--162}.
\newblock
\urldef\tempurl%
\url{https://doi.org/10.1201/b10905-6}
\showDOI{\tempurl}


\bibitem[Neal and Hinton(1998)]%
        {neal1998em}
\bibfield{author}{\bibinfo{person}{Radford~M. Neal} {and}
  \bibinfo{person}{Geoffrey~E. Hinton}.} \bibinfo{year}{1998}\natexlab{}.
\newblock \showarticletitle{A View of the {EM} Algorithm that Justifies
  Incremental, Sparse, and Other Variants}.
\newblock In \bibinfo{booktitle}{\emph{Learning in Graphical Models}},
  \bibfield{editor}{\bibinfo{person}{Michael~I. Jordan}} (Ed.).
  Vol.~\bibinfo{volume}{89}. \bibinfo{publisher}{Springer},
  \bibinfo{address}{Dordrecht, Netherlands}, \bibinfo{pages}{355--368}.
\newblock
\urldef\tempurl%
\url{https://doi.org/10.1007/978-94-011-5014-9_12}
\showDOI{\tempurl}


\bibitem[Nichol and Dhariwal(2021)]%
        {nichol2021improved}
\bibfield{author}{\bibinfo{person}{Alexander~Quinn Nichol} {and}
  \bibinfo{person}{Prafulla Dhariwal}.} \bibinfo{year}{2021}\natexlab{}.
\newblock \showarticletitle{Improved denoising diffusion probabilistic models}.
  In \bibinfo{booktitle}{\emph{Proc. ICML}}, Vol.~\bibinfo{volume}{139}.
  \bibinfo{pages}{8162--8171}.
\newblock


\bibitem[Nijkamp et~al\mbox{.}(2022)]%
        {nijkamp2022mcmc}
\bibfield{author}{\bibinfo{person}{Erik Nijkamp}, \bibinfo{person}{Ruiqi Gao},
  \bibinfo{person}{Pavel Sountsov}, \bibinfo{person}{Srinivas Vasudevan},
  \bibinfo{person}{Bo Pang}, \bibinfo{person}{Song-Chun Zhu}, {and}
  \bibinfo{person}{Ying~Nian Wu}.} \bibinfo{year}{2022}\natexlab{}.
\newblock \showarticletitle{{MCMC} Should Mix: Learning Energy-Based Model with
  Neural Transport Latent Space {MCMC}}. In \bibinfo{booktitle}{\emph{Proc.
  ICLR}}.
\newblock
\urldef\tempurl%
\url{https://openreview.net/forum?id=4C93Qvn-tz}
\showURL{%
\tempurl}


\bibitem[Nijkamp et~al\mbox{.}(2020)]%
        {nijkamp2020anatomy}
\bibfield{author}{\bibinfo{person}{Erik Nijkamp}, \bibinfo{person}{Mitch Hill},
  \bibinfo{person}{Tian Han}, \bibinfo{person}{Song-Chun Zhu}, {and}
  \bibinfo{person}{Ying~Nian Wu}.} \bibinfo{year}{2020}\natexlab{}.
\newblock \showarticletitle{On the Anatomy of {MCMC}-Based Maximum Likelihood
  Learning of Energy-Based Models}. In \bibinfo{booktitle}{\emph{Proc. AAAI}},
  Vol.~\bibinfo{volume}{34}. \bibinfo{pages}{5272--5280}.
\newblock


\bibitem[Nijkamp et~al\mbox{.}(2019)]%
        {nijkamp2019learning}
\bibfield{author}{\bibinfo{person}{Erik Nijkamp}, \bibinfo{person}{Mitch Hill},
  \bibinfo{person}{Song-Chun Zhu}, {and} \bibinfo{person}{Ying~Nian Wu}.}
  \bibinfo{year}{2019}\natexlab{}.
\newblock \showarticletitle{Learning Non-Convergent Non-Persistent Short-Run
  {MCMC} Toward Energy-Based Model}. In \bibinfo{booktitle}{\emph{Proc.
  NeurIPS}}. \bibinfo{pages}{5232--5242}.
\newblock


\bibitem[No{\'e} et~al\mbox{.}(2019)]%
        {noe2019boltzmann}
\bibfield{author}{\bibinfo{person}{Frank No{\'e}}, \bibinfo{person}{Simon
  Olsson}, \bibinfo{person}{Jonas K{\"o}hler}, {and} \bibinfo{person}{Hao Wu}.}
  \bibinfo{year}{2019}\natexlab{}.
\newblock \showarticletitle{{Boltzmann} Generators: Sampling Equilibrium States
  of Many-Body Systems with Deep Learning}.
\newblock \bibinfo{journal}{\emph{Science}} \bibinfo{volume}{365},
  \bibinfo{number}{6457} (\bibinfo{year}{2019}), \bibinfo{pages}{eaaw1147}.
\newblock
\urldef\tempurl%
\url{https://doi.org/10.1126/science.aaw1147}
\showDOI{\tempurl}


\bibitem[Olmin et~al\mbox{.}(2024)]%
        {olmin2024connection}
\bibfield{author}{\bibinfo{person}{Amanda Olmin}, \bibinfo{person}{Jakob
  Lindqvist}, \bibinfo{person}{Lennart Svensson}, {and}
  \bibinfo{person}{Fredrik Lindsten}.} \bibinfo{year}{2024}\natexlab{}.
\newblock \showarticletitle{On the connection between Noise-Contrastive
  Estimation and Contrastive Divergence}. In \bibinfo{booktitle}{\emph{Proc.
  AISTATS}}, Vol.~\bibinfo{volume}{238}. \bibinfo{pages}{3016--3024}.
\newblock


\bibitem[Ou(2024)]%
        {ou2024energy}
\bibfield{author}{\bibinfo{person}{Zhijian Ou}.}
  \bibinfo{year}{2024}\natexlab{}.
\newblock \showarticletitle{Energy-Based Models with Applications to Speech and
  Language Processing}.
\newblock \bibinfo{journal}{\emph{Found. Trends Signal Process.}}
  \bibinfo{volume}{18}, \bibinfo{number}{1--2} (\bibinfo{year}{2024}),
  \bibinfo{pages}{1--199}.
\newblock
\urldef\tempurl%
\url{https://doi.org/10.1561/2000000117}
\showDOI{\tempurl}


\bibitem[Ouyang et~al\mbox{.}(2026)]%
        {ouyang2026diffclf}
\bibfield{author}{\bibinfo{person}{Ruikang Ouyang}, \bibinfo{person}{Louis
  Grenioux}, {and} \bibinfo{person}{Jos{\'e}~Miguel Hern{\'a}ndez-Lobato}.}
  \bibinfo{year}{2026}\natexlab{}.
\newblock \showarticletitle{A Diffusive Classification Loss for Learning
  Energy-based Generative Models}. In \bibinfo{booktitle}{\emph{Proc. ICML}},
  Vol.~\bibinfo{volume}{306}. \bibinfo{pages}{95197--95252}.
\newblock


\bibitem[Pang et~al\mbox{.}(2020)]%
        {pang2020latent}
\bibfield{author}{\bibinfo{person}{Bo Pang}, \bibinfo{person}{Tian Han},
  \bibinfo{person}{Erik Nijkamp}, \bibinfo{person}{Song-Chun Zhu}, {and}
  \bibinfo{person}{Ying~Nian Wu}.} \bibinfo{year}{2020}\natexlab{}.
\newblock \showarticletitle{Learning Latent Space Energy-Based Prior Model}. In
  \bibinfo{booktitle}{\emph{Proc. NeurIPS}}, Vol.~\bibinfo{volume}{33}.
  \bibinfo{pages}{21994--22008}.
\newblock


\bibitem[Papamakarios et~al\mbox{.}(2021)]%
        {papamakarios2021}
\bibfield{author}{\bibinfo{person}{George Papamakarios}, \bibinfo{person}{Eric
  Nalisnick}, \bibinfo{person}{Danilo~Jimenez Rezende}, \bibinfo{person}{Shakir
  Mohamed}, {and} \bibinfo{person}{Balaji Lakshminarayanan}.}
  \bibinfo{year}{2021}\natexlab{}.
\newblock \showarticletitle{Normalizing Flows for Probabilistic Modeling and
  Inference}.
\newblock \bibinfo{journal}{\emph{J. Mach. Learn. Res.}} \bibinfo{volume}{22},
  \bibinfo{number}{57} (\bibinfo{year}{2021}), \bibinfo{pages}{1--64}.
\newblock


\bibitem[Plainer et~al\mbox{.}(2025)]%
        {plainer2025consistent}
\bibfield{author}{\bibinfo{person}{Michael Plainer}, \bibinfo{person}{Hao Wu},
  \bibinfo{person}{Leon Klein}, \bibinfo{person}{Stephan G{\"u}nnemann}, {and}
  \bibinfo{person}{Frank No{\'e}}.} \bibinfo{year}{2025}\natexlab{}.
\newblock \showarticletitle{Consistent Sampling and Simulation: Molecular
  Dynamics with Energy-Based Diffusion Models}. In
  \bibinfo{booktitle}{\emph{Proc. NeurIPS}}, Vol.~\bibinfo{volume}{38}.
  \bibinfo{pages}{24460--24505}.
\newblock


\bibitem[Pope et~al\mbox{.}(2021)]%
        {pope2021intrinsic}
\bibfield{author}{\bibinfo{person}{Phillip Pope}, \bibinfo{person}{Chen Zhu},
  \bibinfo{person}{Ahmed Abdelkader}, \bibinfo{person}{Micah Goldblum}, {and}
  \bibinfo{person}{Tom Goldstein}.} \bibinfo{year}{2021}\natexlab{}.
\newblock \showarticletitle{The Intrinsic Dimension of Images and Its Impact on
  Learning}. In \bibinfo{booktitle}{\emph{Proc. ICLR}}.
\newblock
\urldef\tempurl%
\url{https://openreview.net/forum?id=XJk19XzGq2J}
\showURL{%
\tempurl}


\bibitem[Qin and Risteski(2024)]%
        {qin2024fit}
\bibfield{author}{\bibinfo{person}{Yilong Qin} {and} \bibinfo{person}{Andrej
  Risteski}.} \bibinfo{year}{2024}\natexlab{}.
\newblock \showarticletitle{Fit Like You Sample: Sample-Efficient Generalized
  Score Matching from Fast Mixing Diffusions}. In
  \bibinfo{booktitle}{\emph{Proc. COLT}}, Vol.~\bibinfo{volume}{247}.
  \bibinfo{pages}{4413--4457}.
\newblock


\bibitem[Ramsauer et~al\mbox{.}(2021)]%
        {ramsauer2021hopfield}
\bibfield{author}{\bibinfo{person}{Hubert Ramsauer}, \bibinfo{person}{Bernhard
  Sch{\"a}fl}, \bibinfo{person}{Johannes Lehner}, \bibinfo{person}{Philipp
  Seidl}, \bibinfo{person}{Michael Widrich}, \bibinfo{person}{Lukas Gruber},
  \bibinfo{person}{Markus Holzleitner}, \bibinfo{person}{Thomas Adler},
  \bibinfo{person}{David Kreil}, \bibinfo{person}{Michael Kopp},
  \bibinfo{person}{G{\"u}nter Klambauer}, \bibinfo{person}{Johannes
  Brandstetter}, {and} \bibinfo{person}{Sepp Hochreiter}.}
  \bibinfo{year}{2021}\natexlab{}.
\newblock \showarticletitle{{Hopfield} Networks is All You Need}. In
  \bibinfo{booktitle}{\emph{Proc. ICLR}}.
\newblock
\urldef\tempurl%
\url{https://openreview.net/forum?id=tL89RnzIiCd}
\showURL{%
\tempurl}


\bibitem[Raphan and Simoncelli(2011)]%
        {raphan2011least}
\bibfield{author}{\bibinfo{person}{Martin Raphan} {and}
  \bibinfo{person}{Eero~P. Simoncelli}.} \bibinfo{year}{2011}\natexlab{}.
\newblock \showarticletitle{Least squares estimation without priors or
  supervision}.
\newblock \bibinfo{journal}{\emph{Neural Comput.}} \bibinfo{volume}{23},
  \bibinfo{number}{2} (\bibinfo{year}{2011}), \bibinfo{pages}{374--420}.
\newblock


\bibitem[Rezende et~al\mbox{.}(2014)]%
        {rezende2014stochastic}
\bibfield{author}{\bibinfo{person}{Danilo~Jimenez Rezende},
  \bibinfo{person}{Shakir Mohamed}, {and} \bibinfo{person}{Daan Wierstra}.}
  \bibinfo{year}{2014}\natexlab{}.
\newblock \showarticletitle{Stochastic Backpropagation and Approximate
  Inference in Deep Generative Models}. In \bibinfo{booktitle}{\emph{Proc.
  ICML}}, Vol.~\bibinfo{volume}{32}. \bibinfo{pages}{1278--1286}.
\newblock


\bibitem[Rhodes et~al\mbox{.}(2020)]%
        {rhodes2020telescoping}
\bibfield{author}{\bibinfo{person}{Benjamin Rhodes}, \bibinfo{person}{Kai Xu},
  {and} \bibinfo{person}{Michael~U. Gutmann}.} \bibinfo{year}{2020}\natexlab{}.
\newblock \showarticletitle{Telescoping Density-Ratio Estimation}. In
  \bibinfo{booktitle}{\emph{Proc. NeurIPS}}, Vol.~\bibinfo{volume}{33}.
  \bibinfo{pages}{4905--4916}.
\newblock


\bibitem[Roberts and Tweedie(1996)]%
        {roberts1996langevin}
\bibfield{author}{\bibinfo{person}{Gareth~O. Roberts} {and}
  \bibinfo{person}{Richard~L. Tweedie}.} \bibinfo{year}{1996}\natexlab{}.
\newblock \showarticletitle{Exponential Convergence of {Langevin} Distributions
  and Their Discrete Approximations}.
\newblock \bibinfo{journal}{\emph{Bernoulli}} \bibinfo{volume}{2},
  \bibinfo{number}{4} (\bibinfo{year}{1996}), \bibinfo{pages}{341--363}.
\newblock
\urldef\tempurl%
\url{https://doi.org/10.2307/3318418}
\showDOI{\tempurl}


\bibitem[Rombach et~al\mbox{.}(2022)]%
        {rombach2022high}
\bibfield{author}{\bibinfo{person}{Robin Rombach}, \bibinfo{person}{Andreas
  Blattmann}, \bibinfo{person}{Dominik Lorenz}, \bibinfo{person}{Patrick
  Esser}, {and} \bibinfo{person}{Bj{\"o}rn Ommer}.}
  \bibinfo{year}{2022}\natexlab{}.
\newblock \showarticletitle{High-resolution image synthesis with latent
  diffusion models}. In \bibinfo{booktitle}{\emph{Proc. CVPR}}.
  \bibinfo{pages}{10684--10695}.
\newblock
\urldef\tempurl%
\url{https://doi.org/10.1109/CVPR52688.2022.01042}
\showDOI{\tempurl}


\bibitem[Ryu et~al\mbox{.}(2025)]%
        {ryu2025unified}
\bibfield{author}{\bibinfo{person}{Jongha~Jon Ryu}, \bibinfo{person}{Abhin
  Shah}, {and} \bibinfo{person}{Gregory~W. Wornell}.}
  \bibinfo{year}{2025}\natexlab{}.
\newblock \showarticletitle{A Unified View on Learning Unnormalized
  Distributions via Noise-Contrastive Estimation}. In
  \bibinfo{booktitle}{\emph{Proc. ICML}}, Vol.~\bibinfo{volume}{267}.
  \bibinfo{pages}{52444--52474}.
\newblock


\bibitem[Salakhutdinov and Hinton(2009)]%
        {salakhutdinov2009dbm}
\bibfield{author}{\bibinfo{person}{Ruslan Salakhutdinov} {and}
  \bibinfo{person}{Geoffrey Hinton}.} \bibinfo{year}{2009}\natexlab{}.
\newblock \showarticletitle{Deep {Boltzmann} Machines}. In
  \bibinfo{booktitle}{\emph{Proc. AISTATS}}, Vol.~\bibinfo{volume}{5}.
  \bibinfo{pages}{448--455}.
\newblock


\bibitem[Salimans et~al\mbox{.}(2016)]%
        {salimans2016improved}
\bibfield{author}{\bibinfo{person}{Tim Salimans}, \bibinfo{person}{Ian
  Goodfellow}, \bibinfo{person}{Wojciech Zaremba}, \bibinfo{person}{Vicki
  Cheung}, \bibinfo{person}{Alec Radford}, {and} \bibinfo{person}{Xi Chen}.}
  \bibinfo{year}{2016}\natexlab{}.
\newblock \showarticletitle{Improved techniques for training {GANs}}. In
  \bibinfo{booktitle}{\emph{Proc. NeurIPS}}, Vol.~\bibinfo{volume}{29}.
  \bibinfo{pages}{2234--2242}.
\newblock


\bibitem[Salimans and Ho(2021)]%
        {salimans2021should}
\bibfield{author}{\bibinfo{person}{Tim Salimans} {and}
  \bibinfo{person}{Jonathan Ho}.} \bibinfo{year}{2021}\natexlab{}.
\newblock \showarticletitle{Should {EBM}s Model the Energy or the Score?}. In
  \bibinfo{booktitle}{\emph{Proc. ICLR Workshop on Energy Based Models}}.
\newblock
\urldef\tempurl%
\url{https://openreview.net/forum?id=9AS-TF2jRNb}
\showURL{%
\tempurl}


\bibitem[Salimans and Ho(2022)]%
        {salimans2022progressive}
\bibfield{author}{\bibinfo{person}{Tim Salimans} {and}
  \bibinfo{person}{Jonathan Ho}.} \bibinfo{year}{2022}\natexlab{}.
\newblock \showarticletitle{Progressive distillation for fast sampling of
  diffusion models}. In \bibinfo{booktitle}{\emph{Proc. ICLR}}.
\newblock
\urldef\tempurl%
\url{https://openreview.net/forum?id=TIdIXIpzhoI}
\showURL{%
\tempurl}


\bibitem[Sander et~al\mbox{.}(2025)]%
        {sander2025joint}
\bibfield{author}{\bibinfo{person}{Michael~Eli Sander},
  \bibinfo{person}{Vincent Roulet}, \bibinfo{person}{Tianlin Liu}, {and}
  \bibinfo{person}{Mathieu Blondel}.} \bibinfo{year}{2025}\natexlab{}.
\newblock \showarticletitle{Joint Learning of Energy-based Models and their
  Partition Function}. In \bibinfo{booktitle}{\emph{Proc. ICML}},
  Vol.~\bibinfo{volume}{267}. \bibinfo{pages}{52778--52797}.
\newblock


\bibitem[Satorras et~al\mbox{.}(2021)]%
        {satorras2021en}
\bibfield{author}{\bibinfo{person}{V{\'i}ctor~Garcia Satorras},
  \bibinfo{person}{Emiel Hoogeboom}, {and} \bibinfo{person}{Max Welling}.}
  \bibinfo{year}{2021}\natexlab{}.
\newblock \showarticletitle{{E(n)} equivariant graph neural networks}. In
  \bibinfo{booktitle}{\emph{Proc. ICML}}, Vol.~\bibinfo{volume}{139}.
  \bibinfo{pages}{9323--9332}.
\newblock


\bibitem[Schr{\"o}der et~al\mbox{.}(2023)]%
        {schroder2023energy}
\bibfield{author}{\bibinfo{person}{Tobias Schr{\"o}der},
  \bibinfo{person}{Zijing Ou}, \bibinfo{person}{Jen~Ning Lim},
  \bibinfo{person}{Yingzhen Li}, \bibinfo{person}{Sebastian~J. Vollmer}, {and}
  \bibinfo{person}{Andrew~B. Duncan}.} \bibinfo{year}{2023}\natexlab{}.
\newblock \showarticletitle{Energy Discrepancies: A Score-Independent Loss for
  Energy-Based Models}. In \bibinfo{booktitle}{\emph{Proc. NeurIPS}},
  Vol.~\bibinfo{volume}{36}. \bibinfo{pages}{45300--45338}.
\newblock


\bibitem[Senetaire et~al\mbox{.}(2026)]%
        {senetaire2025learning}
\bibfield{author}{\bibinfo{person}{Hugo Henri~Joseph Senetaire},
  \bibinfo{person}{Paul Jeha}, \bibinfo{person}{Jes Frellsen}, {and}
  \bibinfo{person}{Pierre-Alexandre Mattei}.} \bibinfo{year}{2026}\natexlab{}.
\newblock \showarticletitle{Learning Energy-Based Models by Self-Normalising
  the Likelihood}.
\newblock \bibinfo{journal}{\emph{Trans. Mach. Learn. Res.}}
  (\bibinfo{year}{2026}).
\newblock
\urldef\tempurl%
\url{https://openreview.net/forum?id=GVaPBqI6ny}
\showURL{%
\tempurl}


\bibitem[Singh et~al\mbox{.}(2024)]%
        {singh2024revisiting}
\bibfield{author}{\bibinfo{person}{Sumeet Singh}, \bibinfo{person}{Stephen Tu},
  {and} \bibinfo{person}{Vikas Sindhwani}.} \bibinfo{year}{2024}\natexlab{}.
\newblock \showarticletitle{Revisiting Energy Based Models as Policies: Ranking
  Noise Contrastive Estimation and Interpolating Energy Models}.
\newblock \bibinfo{journal}{\emph{Trans. Mach. Learn. Res.}}
  (\bibinfo{year}{2024}).
\newblock
\urldef\tempurl%
\url{https://openreview.net/forum?id=JmKAYb7I00}
\showURL{%
\tempurl}


\bibitem[Smedira et~al\mbox{.}(2026)]%
        {smedira2026finite}
\bibfield{author}{\bibinfo{person}{Devin Smedira}, \bibinfo{person}{Abhijith
  Jayakumar}, \bibinfo{person}{Sidhant Misra}, \bibinfo{person}{Marc Vuffray},
  {and} \bibinfo{person}{Andrey~Y. Lokhov}.} \bibinfo{year}{2026}\natexlab{}.
\newblock \showarticletitle{Finite Sample Bounds for Learning with Score
  Matching}. In \bibinfo{booktitle}{\emph{Proc. COLT}},
  Vol.~\bibinfo{volume}{336}. \bibinfo{pages}{5928--5949}.
\newblock


\bibitem[Smolensky(1986)]%
        {smolensky1986}
\bibfield{author}{\bibinfo{person}{Paul Smolensky}.}
  \bibinfo{year}{1986}\natexlab{}.
\newblock \showarticletitle{Information Processing in Dynamical Systems:
  Foundations of Harmony Theory}.
\newblock In \bibinfo{booktitle}{\emph{Parallel Distributed Processing:
  Explorations in the Microstructure of Cognition}}. Vol.~\bibinfo{volume}{1}.
  \bibinfo{publisher}{MIT Press}, \bibinfo{pages}{194--281}.
\newblock


\bibitem[Song et~al\mbox{.}(2021a)]%
        {song2021denoising}
\bibfield{author}{\bibinfo{person}{Jiaming Song}, \bibinfo{person}{Chenlin
  Meng}, {and} \bibinfo{person}{Stefano Ermon}.}
  \bibinfo{year}{2021}\natexlab{a}.
\newblock \showarticletitle{Denoising diffusion implicit models}. In
  \bibinfo{booktitle}{\emph{Proc. ICLR}}.
\newblock
\urldef\tempurl%
\url{https://openreview.net/forum?id=St1giarCHLP}
\showURL{%
\tempurl}


\bibitem[Song and Ermon(2019)]%
        {song2019ncsn}
\bibfield{author}{\bibinfo{person}{Yang Song} {and} \bibinfo{person}{Stefano
  Ermon}.} \bibinfo{year}{2019}\natexlab{}.
\newblock \showarticletitle{Generative Modeling by Estimating Gradients of the
  Data Distribution}. In \bibinfo{booktitle}{\emph{Proc. NeurIPS}},
  Vol.~\bibinfo{volume}{32}. \bibinfo{pages}{11918--11930}.
\newblock


\bibitem[Song and Ermon(2020)]%
        {song2020improved}
\bibfield{author}{\bibinfo{person}{Yang Song} {and} \bibinfo{person}{Stefano
  Ermon}.} \bibinfo{year}{2020}\natexlab{}.
\newblock \showarticletitle{Improved techniques for training score-based
  generative models}. In \bibinfo{booktitle}{\emph{Proc. NeurIPS}},
  Vol.~\bibinfo{volume}{33}. \bibinfo{pages}{12438--12448}.
\newblock


\bibitem[Song et~al\mbox{.}(2020)]%
        {song2020sliced}
\bibfield{author}{\bibinfo{person}{Yang Song}, \bibinfo{person}{Sahaj Garg},
  \bibinfo{person}{Jiaxin Shi}, {and} \bibinfo{person}{Stefano Ermon}.}
  \bibinfo{year}{2020}\natexlab{}.
\newblock \showarticletitle{Sliced Score Matching: A Scalable Approach to
  Density and Score Estimation}. In \bibinfo{booktitle}{\emph{Proc. UAI}},
  Vol.~\bibinfo{volume}{115}. \bibinfo{pages}{574--584}.
\newblock


\bibitem[Song and Kingma(2021)]%
        {song2021how}
\bibfield{author}{\bibinfo{person}{Yang Song} {and}
  \bibinfo{person}{Diederik~P. Kingma}.} \bibinfo{year}{2021}\natexlab{}.
\newblock \showarticletitle{How to Train Your Energy-Based Models}.
\newblock \bibinfo{journal}{\emph{arXiv preprint arXiv:2101.03288}}
  (\bibinfo{year}{2021}).
\newblock


\bibitem[Song et~al\mbox{.}(2021b)]%
        {song2021sde}
\bibfield{author}{\bibinfo{person}{Yang Song}, \bibinfo{person}{Jascha
  Sohl-Dickstein}, \bibinfo{person}{Diederik~P. Kingma},
  \bibinfo{person}{Abhishek Kumar}, \bibinfo{person}{Stefano Ermon}, {and}
  \bibinfo{person}{Ben Poole}.} \bibinfo{year}{2021}\natexlab{b}.
\newblock \showarticletitle{Score-Based Generative Modeling through Stochastic
  Differential Equations}. In \bibinfo{booktitle}{\emph{Proc. ICLR}}.
\newblock
\urldef\tempurl%
\url{https://openreview.net/forum?id=PxTIG12RRHS}
\showURL{%
\tempurl}


\bibitem[Sun et~al\mbox{.}(2026)]%
        {sun2026energy}
\bibfield{author}{\bibinfo{person}{Tao Sun}, \bibinfo{person}{Utkarsh~Aashu
  Mishra}, \bibinfo{person}{Jiaxin Lu}, \bibinfo{person}{Danfei Xu}, {and}
  \bibinfo{person}{Iro Armeni}.} \bibinfo{year}{2026}\natexlab{}.
\newblock \showarticletitle{Energy-based Compositional Diffusion Planning}. In
  \bibinfo{booktitle}{\emph{Proc. ICML}}, Vol.~\bibinfo{volume}{306}.
  \bibinfo{pages}{117009--117031}.
\newblock


\bibitem[Sutskever and Tieleman(2010)]%
        {sutskever2010convergence}
\bibfield{author}{\bibinfo{person}{Ilya Sutskever} {and}
  \bibinfo{person}{Tijmen Tieleman}.} \bibinfo{year}{2010}\natexlab{}.
\newblock \showarticletitle{On the Convergence Properties of Contrastive
  Divergence}. In \bibinfo{booktitle}{\emph{Proc. AISTATS}},
  Vol.~\bibinfo{volume}{9}. \bibinfo{pages}{789--795}.
\newblock


\bibitem[Sutton and McCallum(2012)]%
        {sutton2012introduction}
\bibfield{author}{\bibinfo{person}{Charles Sutton} {and}
  \bibinfo{person}{Andrew McCallum}.} \bibinfo{year}{2012}\natexlab{}.
\newblock \showarticletitle{An Introduction to Conditional Random Fields}.
\newblock \bibinfo{journal}{\emph{Found. Trends Mach. Learn.}}
  \bibinfo{volume}{4}, \bibinfo{number}{4} (\bibinfo{year}{2012}),
  \bibinfo{pages}{267--373}.
\newblock
\urldef\tempurl%
\url{https://doi.org/10.1561/2200000013}
\showDOI{\tempurl}


\bibitem[Tang et~al\mbox{.}(2026)]%
        {tang2026particle}
\bibfield{author}{\bibinfo{person}{Shiqin Tang}, \bibinfo{person}{Shuxin
  Zhuang}, \bibinfo{person}{Runsheng Yu}, \bibinfo{person}{Rong Feng},
  \bibinfo{person}{Shujian Yu}, \bibinfo{person}{Hongzong Li},
  \bibinfo{person}{Mingyang Zhao}, {and} \bibinfo{person}{Gaofeng Meng}.}
  \bibinfo{year}{2026}\natexlab{}.
\newblock \showarticletitle{Particle Dynamics for Latent-Variable Energy-Based
  Models}. In \bibinfo{booktitle}{\emph{Proc. UAI}},
  Vol.~\bibinfo{volume}{337}. \bibinfo{pages}{6631--6644}.
\newblock


\bibitem[Taskar et~al\mbox{.}(2003)]%
        {taskar2003max}
\bibfield{author}{\bibinfo{person}{Ben Taskar}, \bibinfo{person}{Carlos
  Guestrin}, {and} \bibinfo{person}{Daphne Koller}.}
  \bibinfo{year}{2003}\natexlab{}.
\newblock \showarticletitle{Max-margin {Markov} networks}. In
  \bibinfo{booktitle}{\emph{Proc. NeurIPS}}, Vol.~\bibinfo{volume}{16}.
  \bibinfo{pages}{25--32}.
\newblock


\bibitem[Terver et~al\mbox{.}(2026)]%
        {terver2026ebjepa}
\bibfield{author}{\bibinfo{person}{Basile Terver}, \bibinfo{person}{Randall
  Balestriero}, \bibinfo{person}{Megi Dervishi}, \bibinfo{person}{David Fan},
  \bibinfo{person}{Quentin Garrido}, \bibinfo{person}{Tushar Nagarajan},
  \bibinfo{person}{Koustuv Sinha}, \bibinfo{person}{Wancong Zhang},
  \bibinfo{person}{Michael Rabbat}, \bibinfo{person}{Yann LeCun}, {and}
  \bibinfo{person}{Amir Bar}.} \bibinfo{year}{2026}\natexlab{}.
\newblock \showarticletitle{A Lightweight Library for Energy-Based
  Joint-Embedding Predictive Architectures}. In \bibinfo{booktitle}{\emph{Proc.
  ICLR Workshop on World Models}}.
\newblock
\urldef\tempurl%
\url{https://arxiv.org/abs/2602.03604}
\showURL{%
\tempurl}


\bibitem[Theis et~al\mbox{.}(2016)]%
        {theis2016note}
\bibfield{author}{\bibinfo{person}{Lucas Theis}, \bibinfo{person}{A{\"a}ron
  van~den Oord}, {and} \bibinfo{person}{Matthias Bethge}.}
  \bibinfo{year}{2016}\natexlab{}.
\newblock \showarticletitle{A note on the evaluation of generative models}. In
  \bibinfo{booktitle}{\emph{Proc. ICLR}}.
\newblock
\urldef\tempurl%
\url{https://arxiv.org/abs/1511.01844}
\showURL{%
\tempurl}


\bibitem[Thornton et~al\mbox{.}(2025)]%
        {thornton2025composition}
\bibfield{author}{\bibinfo{person}{James Thornton}, \bibinfo{person}{Louis
  B{\'e}thune}, \bibinfo{person}{Ruixiang Zhang}, \bibinfo{person}{Arwen
  Bradley}, \bibinfo{person}{Preetum Nakkiran}, {and}
  \bibinfo{person}{Shuangfei Zhai}.} \bibinfo{year}{2025}\natexlab{}.
\newblock \showarticletitle{Composition and Control with Distilled Energy
  Diffusion Models and Sequential {Monte Carlo}}. In
  \bibinfo{booktitle}{\emph{Proc. AISTATS}}, Vol.~\bibinfo{volume}{258}.
  \bibinfo{pages}{3259--3267}.
\newblock


\bibitem[Tian et~al\mbox{.}(2021)]%
        {tian2021understanding}
\bibfield{author}{\bibinfo{person}{Yuandong Tian}, \bibinfo{person}{Xinlei
  Chen}, {and} \bibinfo{person}{Surya Ganguli}.}
  \bibinfo{year}{2021}\natexlab{}.
\newblock \showarticletitle{Understanding self-supervised learning dynamics
  without contrastive pairs}. In \bibinfo{booktitle}{\emph{Proc. ICML}},
  Vol.~\bibinfo{volume}{139}. \bibinfo{pages}{10268--10278}.
\newblock


\bibitem[Tieleman(2008)]%
        {tieleman2008pcd}
\bibfield{author}{\bibinfo{person}{Tijmen Tieleman}.}
  \bibinfo{year}{2008}\natexlab{}.
\newblock \showarticletitle{Training Restricted {Boltzmann} Machines Using
  Approximations to the Likelihood Gradient}. In
  \bibinfo{booktitle}{\emph{Proc. ICML}}. \bibinfo{pages}{1064--1071}.
\newblock


\bibitem[Tieleman and Hinton(2009)]%
        {tieleman2009fpcd}
\bibfield{author}{\bibinfo{person}{Tijmen Tieleman} {and}
  \bibinfo{person}{Geoffrey Hinton}.} \bibinfo{year}{2009}\natexlab{}.
\newblock \showarticletitle{Using Fast Weights to Improve Persistent
  Contrastive Divergence}. In \bibinfo{booktitle}{\emph{Proc. ICML}}.
  \bibinfo{pages}{1033--1040}.
\newblock


\bibitem[Tsochantaridis et~al\mbox{.}(2005)]%
        {tsochantaridis2005}
\bibfield{author}{\bibinfo{person}{Ioannis Tsochantaridis},
  \bibinfo{person}{Thorsten Joachims}, \bibinfo{person}{Thomas Hofmann}, {and}
  \bibinfo{person}{Yasemin Altun}.} \bibinfo{year}{2005}\natexlab{}.
\newblock \showarticletitle{Large Margin Methods for Structured and
  Interdependent Output Variables}.
\newblock \bibinfo{journal}{\emph{J. Mach. Learn. Res.}} \bibinfo{volume}{6},
  \bibinfo{number}{50} (\bibinfo{year}{2005}), \bibinfo{pages}{1453--1484}.
\newblock


\bibitem[Uria et~al\mbox{.}(2016)]%
        {uria2016nade}
\bibfield{author}{\bibinfo{person}{Benigno Uria},
  \bibinfo{person}{Marc-Alexandre C{\^o}t{\'e}}, \bibinfo{person}{Karol
  Gregor}, \bibinfo{person}{Iain Murray}, {and} \bibinfo{person}{Hugo
  Larochelle}.} \bibinfo{year}{2016}\natexlab{}.
\newblock \showarticletitle{Neural Autoregressive Distribution Estimation}.
\newblock \bibinfo{journal}{\emph{J. Mach. Learn. Res.}} \bibinfo{volume}{17},
  \bibinfo{number}{205} (\bibinfo{year}{2016}), \bibinfo{pages}{1--37}.
\newblock


\bibitem[Valsecchi~Oliva et~al\mbox{.}(2025)]%
        {valsecchi2025uniform}
\bibfield{author}{\bibinfo{person}{Paul~Felix Valsecchi~Oliva},
  \bibinfo{person}{{\"O}.~Deniz Akyildiz}, {and} \bibinfo{person}{Andrew
  Duncan}.} \bibinfo{year}{2025}\natexlab{}.
\newblock \showarticletitle{Uniform-in-time convergence bounds for Persistent
  Contrastive Divergence Algorithms}.
\newblock \bibinfo{journal}{\emph{arXiv preprint arXiv:2510.01944}}
  (\bibinfo{year}{2025}).
\newblock


\bibitem[van~den Oord et~al\mbox{.}(2016)]%
        {oord2016pixelrnn}
\bibfield{author}{\bibinfo{person}{A{\"a}ron van~den Oord},
  \bibinfo{person}{Nal Kalchbrenner}, {and} \bibinfo{person}{Koray
  Kavukcuoglu}.} \bibinfo{year}{2016}\natexlab{}.
\newblock \showarticletitle{Pixel Recurrent Neural Networks}. In
  \bibinfo{booktitle}{\emph{Proc. ICML}}, Vol.~\bibinfo{volume}{48}.
  \bibinfo{pages}{1747--1756}.
\newblock


\bibitem[van~den Oord et~al\mbox{.}(2018)]%
        {oord2018cpc}
\bibfield{author}{\bibinfo{person}{Aaron van~den Oord}, \bibinfo{person}{Yazhe
  Li}, {and} \bibinfo{person}{Oriol Vinyals}.} \bibinfo{year}{2018}\natexlab{}.
\newblock \showarticletitle{Representation Learning with Contrastive Predictive
  Coding}.
\newblock \bibinfo{journal}{\emph{arXiv preprint arXiv:1807.03748}}
  (\bibinfo{year}{2018}).
\newblock


\bibitem[Vincent(2011)]%
        {vincent2011connection}
\bibfield{author}{\bibinfo{person}{Pascal Vincent}.}
  \bibinfo{year}{2011}\natexlab{}.
\newblock \showarticletitle{A Connection Between Score Matching and Denoising
  Autoencoders}.
\newblock \bibinfo{journal}{\emph{Neural Comput.}} \bibinfo{volume}{23},
  \bibinfo{number}{7} (\bibinfo{year}{2011}), \bibinfo{pages}{1661--1674}.
\newblock
\urldef\tempurl%
\url{https://doi.org/10.1162/neco_a_00142}
\showDOI{\tempurl}


\bibitem[Wang et~al\mbox{.}(2025)]%
        {wang2025discriminative}
\bibfield{author}{\bibinfo{person}{Bokun Wang}, \bibinfo{person}{Yunwen Lei},
  \bibinfo{person}{Yiming Ying}, {and} \bibinfo{person}{Tianbao Yang}.}
  \bibinfo{year}{2025}\natexlab{}.
\newblock \showarticletitle{On Discriminative Probabilistic Modeling for
  Self-Supervised Representation Learning}. In \bibinfo{booktitle}{\emph{Proc.
  ICLR}}.
\newblock
\urldef\tempurl%
\url{https://openreview.net/forum?id=s15HrqCqbr}
\showURL{%
\tempurl}


\bibitem[Watson et~al\mbox{.}(2023)]%
        {watson2023novo}
\bibfield{author}{\bibinfo{person}{Joseph~L. Watson}, \bibinfo{person}{David
  Juergens}, \bibinfo{person}{Nathaniel~R. Bennett}, {et~al\mbox{.}}}
  \bibinfo{year}{2023}\natexlab{}.
\newblock \showarticletitle{De novo design of protein structure and function
  with {RFdiffusion}}.
\newblock \bibinfo{journal}{\emph{Nature}} \bibinfo{volume}{620},
  \bibinfo{number}{7976} (\bibinfo{year}{2023}), \bibinfo{pages}{1089--1100}.
\newblock


\bibitem[Welling et~al\mbox{.}(2004)]%
        {welling2004exponential}
\bibfield{author}{\bibinfo{person}{Max Welling}, \bibinfo{person}{Michal
  Rosen-Zvi}, {and} \bibinfo{person}{Geoffrey~E. Hinton}.}
  \bibinfo{year}{2004}\natexlab{}.
\newblock \showarticletitle{Exponential family harmoniums with an application
  to information retrieval}. In \bibinfo{booktitle}{\emph{Proc. NeurIPS}},
  Vol.~\bibinfo{volume}{17}. \bibinfo{pages}{1481--1488}.
\newblock


\bibitem[Welling and Teh(2011)]%
        {welling2011langevin}
\bibfield{author}{\bibinfo{person}{Max Welling} {and} \bibinfo{person}{Yee~Whye
  Teh}.} \bibinfo{year}{2011}\natexlab{}.
\newblock \showarticletitle{{Bayesian} Learning via Stochastic Gradient
  {Langevin} Dynamics}. In \bibinfo{booktitle}{\emph{Proc. ICML}}.
  \bibinfo{pages}{681--688}.
\newblock


\bibitem[Wu et~al\mbox{.}(2017)]%
        {wu2017quantitative}
\bibfield{author}{\bibinfo{person}{Yuhuai Wu}, \bibinfo{person}{Yuri Burda},
  \bibinfo{person}{Ruslan Salakhutdinov}, {and} \bibinfo{person}{Roger
  Grosse}.} \bibinfo{year}{2017}\natexlab{}.
\newblock \showarticletitle{On the quantitative analysis of decoder-based
  generative models}. In \bibinfo{booktitle}{\emph{Proc. ICLR}}.
\newblock
\urldef\tempurl%
\url{https://openreview.net/forum?id=B1M8JF9xx}
\showURL{%
\tempurl}


\bibitem[Xiao et~al\mbox{.}(2021)]%
        {xiao2021vaebm}
\bibfield{author}{\bibinfo{person}{Zhisheng Xiao}, \bibinfo{person}{Karsten
  Kreis}, \bibinfo{person}{Jan Kautz}, {and} \bibinfo{person}{Arash Vahdat}.}
  \bibinfo{year}{2021}\natexlab{}.
\newblock \showarticletitle{{VAEBM}: A Symbiosis between Variational
  Autoencoders and Energy-Based Models}. In \bibinfo{booktitle}{\emph{Proc.
  ICLR}}.
\newblock
\urldef\tempurl%
\url{https://openreview.net/forum?id=5m3SEczOV8L}
\showURL{%
\tempurl}


\bibitem[Xie et~al\mbox{.}(2018)]%
        {xie2018cooperative}
\bibfield{author}{\bibinfo{person}{Jianwen Xie}, \bibinfo{person}{Yang Lu},
  \bibinfo{person}{Ruiqi Gao}, {and} \bibinfo{person}{Ying~Nian Wu}.}
  \bibinfo{year}{2018}\natexlab{}.
\newblock \showarticletitle{Cooperative Learning of Energy-Based Model and
  Latent Variable Model via {MCMC} Teaching}. In
  \bibinfo{booktitle}{\emph{Proc. AAAI}}, Vol.~\bibinfo{volume}{32}.
  \bibinfo{pages}{4292--4301}.
\newblock
\urldef\tempurl%
\url{https://doi.org/10.1609/aaai.v32i1.11834}
\showDOI{\tempurl}


\bibitem[Xie et~al\mbox{.}(2016)]%
        {xie2016generative}
\bibfield{author}{\bibinfo{person}{Jianwen Xie}, \bibinfo{person}{Yang Lu},
  \bibinfo{person}{Song-Chun Zhu}, {and} \bibinfo{person}{Ying~Nian Wu}.}
  \bibinfo{year}{2016}\natexlab{}.
\newblock \showarticletitle{A Theory of Generative {ConvNet}}. In
  \bibinfo{booktitle}{\emph{Proc. ICML}}, Vol.~\bibinfo{volume}{48}.
  \bibinfo{pages}{2635--2644}.
\newblock


\bibitem[Xie et~al\mbox{.}(2022)]%
        {xie2022simmim}
\bibfield{author}{\bibinfo{person}{Zhenda Xie}, \bibinfo{person}{Zheng Zhang},
  \bibinfo{person}{Yue Cao}, \bibinfo{person}{Yutong Lin},
  \bibinfo{person}{Jianmin Bao}, \bibinfo{person}{Zhuliang Yao},
  \bibinfo{person}{Qi Dai}, {and} \bibinfo{person}{Han Hu}.}
  \bibinfo{year}{2022}\natexlab{}.
\newblock \showarticletitle{{SimMIM}: A simple framework for masked image
  modeling}. In \bibinfo{booktitle}{\emph{Proc. CVPR}}.
  \bibinfo{pages}{9653--9663}.
\newblock
\urldef\tempurl%
\url{https://doi.org/10.1109/CVPR52688.2022.00943}
\showDOI{\tempurl}


\bibitem[Xu et~al\mbox{.}(2025)]%
        {xu2025edlm}
\bibfield{author}{\bibinfo{person}{Minkai Xu}, \bibinfo{person}{Tomas Geffner},
  \bibinfo{person}{Karsten Kreis}, \bibinfo{person}{Weili Nie},
  \bibinfo{person}{Yilun Xu}, \bibinfo{person}{Jure Leskovec},
  \bibinfo{person}{Stefano Ermon}, {and} \bibinfo{person}{Arash Vahdat}.}
  \bibinfo{year}{2025}\natexlab{}.
\newblock \showarticletitle{Energy-Based Diffusion Language Models for Text
  Generation}. In \bibinfo{booktitle}{\emph{Proc. ICLR}}.
\newblock
\urldef\tempurl%
\url{https://openreview.net/forum?id=sL2F9YCMXf}
\showURL{%
\tempurl}


\bibitem[Yang and Ji(2021)]%
        {yang2021jempp}
\bibfield{author}{\bibinfo{person}{Xiulong Yang} {and} \bibinfo{person}{Shihao
  Ji}.} \bibinfo{year}{2021}\natexlab{}.
\newblock \showarticletitle{{JEM++}: Improved techniques for training {JEM}}.
  In \bibinfo{booktitle}{\emph{Proc. ICCV}}. \bibinfo{pages}{6494--6503}.
\newblock


\bibitem[Yang et~al\mbox{.}(2023)]%
        {yang2023towards}
\bibfield{author}{\bibinfo{person}{Xiulong Yang}, \bibinfo{person}{Qing Su},
  {and} \bibinfo{person}{Shihao Ji}.} \bibinfo{year}{2023}\natexlab{}.
\newblock \showarticletitle{Towards Bridging the Performance Gaps of Joint
  Energy-Based Models}. In \bibinfo{booktitle}{\emph{Proc. CVPR}}.
  \bibinfo{pages}{15732--15741}.
\newblock


\bibitem[Yin et~al\mbox{.}(2026)]%
        {yin2026scalable}
\bibfield{author}{\bibinfo{person}{Xuwang Yin}, \bibinfo{person}{Claire Zhang},
  \bibinfo{person}{Julie Steele}, \bibinfo{person}{Nir~N. Shavit}, {and}
  \bibinfo{person}{Tony~T. Wang}.} \bibinfo{year}{2026}\natexlab{}.
\newblock \showarticletitle{Scalable Energy-Based Models via Adversarial
  Training: Unifying Discrimination and Generation}. In
  \bibinfo{booktitle}{\emph{Proc. ICLR}}.
\newblock
\urldef\tempurl%
\url{https://openreview.net/forum?id=I9iai932rK}
\showURL{%
\tempurl}


\bibitem[Yu et~al\mbox{.}(2025)]%
        {yu2025density}
\bibfield{author}{\bibinfo{person}{Hanlin Yu}, \bibinfo{person}{Arto Klami},
  \bibinfo{person}{Aapo Hyv{\"a}rinen}, \bibinfo{person}{Anna Korba}, {and}
  \bibinfo{person}{Omar Chehab}.} \bibinfo{year}{2025}\natexlab{}.
\newblock \showarticletitle{Density Ratio Estimation with Conditional
  Probability Paths}. In \bibinfo{booktitle}{\emph{Proc. ICML}},
  Vol.~\bibinfo{volume}{267}. \bibinfo{pages}{73146--73174}.
\newblock


\bibitem[Yu et~al\mbox{.}(2026)]%
        {yu2026noisier}
\bibfield{author}{\bibinfo{person}{Peiyu Yu}, \bibinfo{person}{Dinghuai Zhang},
  \bibinfo{person}{Hengzhi He}, \bibinfo{person}{Xiaojian Ma},
  \bibinfo{person}{Sirui Xie}, \bibinfo{person}{Ruiyao Miao},
  \bibinfo{person}{Yifan Lu}, \bibinfo{person}{Yasi Zhang},
  \bibinfo{person}{Deqian Kong}, \bibinfo{person}{Ruiqi Gao},
  \bibinfo{person}{Jianwen Xie}, \bibinfo{person}{Guang Cheng}, {and}
  \bibinfo{person}{Ying~Nian Wu}.} \bibinfo{year}{2026}\natexlab{}.
\newblock \showarticletitle{``{Noisier}'' Noise Contrastive Estimation is
  (Almost) Maximum Likelihood}. In \bibinfo{booktitle}{\emph{Proc. ICLR}}.
\newblock
\urldef\tempurl%
\url{https://openreview.net/forum?id=qR59RrG7Om}
\showURL{%
\tempurl}


\bibitem[Zbontar et~al\mbox{.}(2021)]%
        {zbontar2021barlow}
\bibfield{author}{\bibinfo{person}{Jure Zbontar}, \bibinfo{person}{Li Jing},
  \bibinfo{person}{Ishan Misra}, \bibinfo{person}{Yann LeCun}, {and}
  \bibinfo{person}{St{\'e}phane Deny}.} \bibinfo{year}{2021}\natexlab{}.
\newblock \showarticletitle{Barlow Twins: Self-Supervised Learning via
  Redundancy Reduction}. In \bibinfo{booktitle}{\emph{Proc. ICML}},
  Vol.~\bibinfo{volume}{139}. \bibinfo{pages}{12310--12320}.
\newblock


\bibitem[Zhang et~al\mbox{.}(2022)]%
        {zhang2022ebgfn}
\bibfield{author}{\bibinfo{person}{Dinghuai Zhang}, \bibinfo{person}{Nikolay
  Malkin}, \bibinfo{person}{Zhen Liu}, \bibinfo{person}{Alexandra Volokhova},
  \bibinfo{person}{Aaron Courville}, {and} \bibinfo{person}{Yoshua Bengio}.}
  \bibinfo{year}{2022}\natexlab{}.
\newblock \showarticletitle{Generative Flow Networks for Discrete Probabilistic
  Modeling}. In \bibinfo{booktitle}{\emph{Proc. ICML}},
  Vol.~\bibinfo{volume}{162}. \bibinfo{pages}{26412--26428}.
\newblock


\bibitem[Zhao et~al\mbox{.}(2017)]%
        {zhao2017ebgan}
\bibfield{author}{\bibinfo{person}{Junbo Zhao}, \bibinfo{person}{Michael
  Mathieu}, {and} \bibinfo{person}{Yann LeCun}.}
  \bibinfo{year}{2017}\natexlab{}.
\newblock \showarticletitle{Energy-Based Generative Adversarial Networks}. In
  \bibinfo{booktitle}{\emph{Proc. ICLR}}.
\newblock
\urldef\tempurl%
\url{https://openreview.net/forum?id=ryh9pmcee}
\showURL{%
\tempurl}


\bibitem[Zhu et~al\mbox{.}(1998)]%
        {zhu1998frame}
\bibfield{author}{\bibinfo{person}{Song~Chun Zhu}, \bibinfo{person}{Yingnian
  Wu}, {and} \bibinfo{person}{David Mumford}.} \bibinfo{year}{1998}\natexlab{}.
\newblock \showarticletitle{Filters, Random Fields and Maximum Entropy
  ({FRAME}): Towards a Unified Theory for Texture Modeling}.
\newblock \bibinfo{journal}{\emph{Int. J. Comput. Vis.}} \bibinfo{volume}{27},
  \bibinfo{number}{2} (\bibinfo{year}{1998}), \bibinfo{pages}{107--126}.
\newblock
\urldef\tempurl%
\url{https://doi.org/10.1023/A:1007925832420}
\showDOI{\tempurl}


\bibitem[Zhu et~al\mbox{.}(2024)]%
        {zhu2024cooperative}
\bibfield{author}{\bibinfo{person}{Yaxuan Zhu}, \bibinfo{person}{Jianwen Xie},
  \bibinfo{person}{Ying~Nian Wu}, {and} \bibinfo{person}{Ruiqi Gao}.}
  \bibinfo{year}{2024}\natexlab{}.
\newblock \showarticletitle{Learning Energy-Based Models by Cooperative
  Diffusion Recovery Likelihood}. In \bibinfo{booktitle}{\emph{Proc. ICLR}}.
\newblock
\urldef\tempurl%
\url{https://openreview.net/forum?id=AyzkDpuqcl}
\showURL{%
\tempurl}


\bibitem[Zilberstein et~al\mbox{.}(2026)]%
        {zilberstein2026normalized}
\bibfield{author}{\bibinfo{person}{Nicolas Zilberstein},
  \bibinfo{person}{Santiago Segarra}, \bibinfo{person}{Eero~P. Simoncelli},
  {and} \bibinfo{person}{Florentin Guth}.} \bibinfo{year}{2026}\natexlab{}.
\newblock \showarticletitle{Learning Normalized Energy Models for Linear
  Inverse Problems}. In \bibinfo{booktitle}{\emph{Proc. ICML}},
  Vol.~\bibinfo{volume}{306}. \bibinfo{pages}{168381--168415}.
\newblock


\end{thebibliography}

\end{document}


\title[Supplement: Energy-Based Models, from Hopfield Networks to JEPA]{Supplement to Energy-Based Models: A Tutorial from Hopfield Networks to
Joint-Embedding Predictive Architectures}
\author{Md Mehedi Hasan}
\email{md-mehedi.hasan3@louisiana.edu}
\orcid{0000-0002-2872-978X}
\affiliation{%
  \institution{University of Louisiana at Lafayette}
  \department{School of Computing and Informatics}
  \city{Lafayette}
  \state{Louisiana}
  \country{USA}}
\author{Mehmet Engin Tozal}
\email{metozal@louisiana.edu}
\orcid{0000-0003-2157-2780}
\affiliation{%
  \institution{University of Louisiana at Lafayette}
  \department{School of Computing and Informatics}
  \city{Lafayette}
  \state{Louisiana}
  \country{USA}}
\renewcommand{\shortauthors}{Hasan and Tozal}
\maketitle

\noindent References such as ``Section~1'', ``Table~1'', or ``Eq.~(1)'' point to the
main article. Labels beginning with S belong to this supplement.

\section*{Roadmap}
The main article states every assumption and conclusion it relies on. This supplement
holds proofs, provenance, reference tables, and inventories. The table below maps each
section to the part of the main article it supports.

\begin{center}\small
\begin{tabular}{L{0.8cm}L{3.2cm}L{6.6cm}L{1.6cm}}
\toprule
Sec. & Title & Contents & Supports \\
\midrule
\ref{sec:s-search} & Literature search log & pinned inputs, search expression, counts by venue, use of the language model, web queries, backward citation searching, coverage gaps, metadata audit & Sec.~10 \\
\ref{sec:s-ledger} & Claim-to-source ledger & sources, locators, assumptions, and kinds of evidence for the central claims & Secs.~1--9 \\
\ref{app:derivations} & Derivations & maximum-likelihood gradient, temperature of the negatives, local descent identity, variational bound, implicit and denoising score matching, flow-matching velocity, NCE optimum, RBM free energy, scalar JEPA loss & Secs.~2, 4, 5, 6 \\
\ref{sec:s-notation} & Notation, vocabulary, and scale & additions to the notation, glossary, quadrature cost, roadmap, KL directions, evidence for the comparison with prior reviews, full introduction and hardness passages & Secs.~1, 2 \\
\ref{sec:s-history} & Historical development & full account of Hopfield networks, Boltzmann machines, RBMs, and temperature, summary table & Sec.~3 \\
\ref{sec:s-training} & Samplers, recipes, and hybrids & sampler table, negative-phase figure and guarantees, deep EBM recipes, hybrids, training tables, full MCMC, NCE, and sampler passages & Sec.~4 \\
\ref{sec:s-families} & Generative families and diffusion engineering & family comparison, GAN connection, schedules, solvers, further explicit energies & Sec.~5 \\
\ref{sec:s-ssl} & SSL mechanisms & JEPA comparison, collapse states, objective families, full JEPA passages & Sec.~6 \\
\ref{sec:s-apps} & Applications & science, structured prediction, control, text, applications table & Sec.~7 \\
\ref{sec:s-practice} & Detection, evaluation, configuration & OOD histograms, evaluation toolbox, reporting templates, decision diagram, settings, configuration cards, evidence, troubleshooting, limitations & Sec.~8 \\
\ref{sec:s-open} & Open-problem map and recent results & dependencies among P1 to P8, aligned comparisons, results from 2025 and 2026 & Sec.~9 \\
\ref{sec:s-toy} & The two-dimensional experiment & setup, results at two training lengths, limits & Sec.~4.1, Fig.~6 \\
\ref{sec:s-exercises} & Exercises & ten exercises with answers & Secs.~2--6 \\
\bottomrule
\end{tabular}
\end{center}

\paragraph{Where to verify.} The main article states its definitions, caveats, and
conclusions in full. The items below rest on records kept here.

\begin{center}\small
\begin{tabular}{L{5.2cm}L{7.4cm}}
\toprule
Main-article item & Record in this supplement \\
\midrule
Table~1, prior-survey codes & Table~\ref{tab:coding}, version read and one locator per cell. Table~\ref{tab:differentiators}, the three claimed elements \\
Definition~1.1 and Figure~1, the object boundary & ledger rows C1 to C4 \\
Table~3, guarantees & ledger rows C6 to C13, derivations of Section~\ref{app:derivations} \\
Proposition~6.1, InfoNCE and ranking NCE & ledger rows C14 to C18 \\
Table~4, diffusion grades & ledger rows C11, C20 to C23, C38, and C39 \\
Table~6, temperature proxies & Table~\ref{tab:cards}, ledger rows C24 to C28, \texttt{audit/mathcheck.py} \\
Table~7, bases and conditions & Table~\ref{tab:evidence}, ledger rows C19 and C30 \\
Figure~6, the experiment & Section~\ref{sec:s-toy}, code and results in the ancillary folder \texttt{experiment} \\
Section~9, recent results & Table~\ref{tab:recent}, metadata audit (Section~\ref{sec:s1-meta}), coverage gaps (Section~\ref{sec:s-gaps}) \\
Table~8, nearest results & ledger rows P1 to P8, aligned comparisons of Section~\ref{sec:s-aligned} \\
Section~10, search counts & Section~\ref{sec:s-search} \\
\bottomrule
\end{tabular}
\end{center}
\clearpage

\section{Literature Search Log}
\label{sec:s-search}
This section records the literature search of Section~10: the pinned
inputs and the search expression, the counts by venue, the use of the language model,
the spot searches, the coverage gaps, and an audit of the bibliographic metadata. The
search is reproducible but not recall-complete, since papers whose titles and abstracts
avoid the search vocabulary are missed. The records and the model's flags form an
exploratory log, not a systematic evidence base, and the tutorial reports no count from
the log as a finding about the field. The \texttt{search} folder of the ancillary files
holds the scripts, the frozen model outputs, and the logs, and
\texttt{search/README.txt} describes the folder.

\subsection{Procedure and Pinned Inputs}
\label{sec:s1-proc}
\paragraph{Sources.} Titles and abstracts come from three public metadata indexes.
PMLR publishes one metadata file per paper in the repository
\texttt{github.com/mlresearch/v}$N$, folder \texttt{\_posts}, and supplies ICML,
AISTATS, COLT, and UAI for 2025 and 2026 (volumes 258, 267, 286, 291, 300, 306, 336, and
337), each volume pinned to a commit recorded in \texttt{sweep.py}. Paper Copilot
publishes accepted-paper lists drawn from OpenReview, the conference sites, and the CVF
and AAAI pages in \url{github.com/papercopilot/paperlists}, read at commit
\texttt{9fcfd12} of 30 June 2026. The ML Anthology publishes JMLR and TMLR records with
abstracts in \url{github.com/rbnyng/mlanthology}, read at commit \texttt{c6249b5} of
19 May 2026, so TMLR 2026 covers papers published by then. Each venue-year is read from
one index (Table~\ref{tab:s1-venues}). The ICLR 2025 and 2026 lists are Git LFS objects,
fetched at the pinned commit and checked against their SHA-256 digests,
\texttt{d288d034\ldots} and \texttt{fc6f5e5b\ldots}. \texttt{counts.csv} records the
SHA-256 digest of every list and anthology file read. Records whose status names a
rejection, a withdrawal, or a workshop track are dropped, so the search covers accepted
main-track papers. A record with an empty or repeated index identifier takes its row
number as identifier. \PRNoAbstract{} indexed papers have no abstract and are matched on
their titles.

\paragraph{Patterns.} Each title and abstract is matched, case-insensitively, against a
core pattern and a broad pattern. The broad pattern contains the core pattern, and every
broad match is a record.
\begin{quote}\footnotesize\ttfamily\raggedright
CORE = energy[- ]based|\allowbreak {\char92}bEBMs?{\char92}b|\allowbreak contrastive divergence|\allowbreak noise[- ]contrastive|\allowbreak boltzmann machine|\allowbreak hopfield|\allowbreak energy discrepanc|\allowbreak joint[- ]embedding predictive|\allowbreak {\char92}bJEPA|\allowbreak partition function|\allowbreak score matching\\[2pt]
BROAD = CORE|\allowbreak langevin|\allowbreak associative memor|\allowbreak unnormali[sz]ed|\allowbreak energy function|\allowbreak energy landscape|\allowbreak free energy
\end{quote}
Records with the same normalized title (lower case, letters and digits only) are
duplicate records. The first occurrence in the source order of \texttt{sweep.py} stays,
and the \PRDup{} later ones, all journal versions of conference papers, are removed.

\paragraph{Commands.} From the \texttt{search} folder:
\begin{quote}\small
\begin{verbatim}
python3 sweep.py fetch --data data     # inputs at the pinned commits
python3 sweep.py scan  --data data     # counts, candidates, data/abstracts.jsonl
cd screening_v2; python3 make_batches_v2.py; cd ..  # validates the 25 batches
python3 screening_v2/assemble_v2.py    # checks and joins the model outputs
python3 tests/test_checks.py           # checkers fail on a misaligned row
python3 screening_v2/restore_batches.py data/abstracts.jsonl restored
\end{verbatim}
\end{quote}
The archive holds no abstracts, because they belong to their authors and publishers. Each
record gives the link, and the length and SHA-256 digest of its abstract. The first two commands
fetch the text again from the pinned indexes, and the last one rebuilds every batch file
and checks the result against the digest of the file that the model read. The 25 batch files are
frozen. \texttt{make\_batches\_v2.py}
checks their SHA-256 digests against \texttt{batches.sha256} and checks that their
identifiers, titles, and abstract digests equal those of the non-duplicate records in
\texttt{candidates.csv}, in the seeded order. \texttt{assemble\_v2.py} stops unless
exactly 25 batches and 25 outputs are present, every identifier occurs once across them,
and the identifiers equal the candidate set.
\texttt{candidates.csv} has one row per record with its venue, year, title, authors,
URL, matched terms, duplicate flag, and the length and digest of the abstract.
\texttt{screening\_v2/llm\_v2\_decisions.csv} holds the model's reading of every record.
The SHA-256 digests begin \texttt{\PRshaCounts} (\texttt{counts.csv}),
\texttt{\PRshaCandidates} (\texttt{candidates.csv}), and \texttt{\PRshaModelDecisions}
(\texttt{llm\_v2\_decisions.csv}).

\begin{table}[!htbp]
\centering\small
\caption{Sources and matches by venue. Papers are accepted main-track papers. Core
counts matches of the core pattern, Records the broad matches, and Dup.\ the duplicates
removed. \texttt{counts.csv} gives the same counts for each of the \PRSources{}
venue-years.}
\label{tab:s1-venues}
\setlength{\tabcolsep}{4pt}
\begin{tabular}{llrlrrrr}
\toprule
Venue & Years & V-y & Index & Papers & Core & Records & Dup. \\
\midrule
NeurIPS & 1987--2025 & 39 & Paper Copilot & 30{,}963 & 366 & 664 & 0 \\
ICML & 2013--2026 & 14 & PMLR, Paper Copilot & 20{,}878 & 234 & 451 & 0 \\
ICLR & 2013--2026 & 12 & Paper Copilot & 16{,}670 & 176 & 311 & 0 \\
AISTATS & 1995--2026 & 25 & PMLR, Paper Copilot & 5{,}662 & 105 & 180 & 0 \\
COLT & 2011--2026 & 16 & PMLR, Paper Copilot & 1{,}795 & 15 & 61 & 0 \\
UAI & 2019--2026 & 8 & PMLR, Paper Copilot & 1{,}698 & 23 & 42 & 0 \\
CVPR & 2013--2025 & 13 & Paper Copilot & 18{,}464 & 59 & 114 & 0 \\
ICCV & 2013--2025 & 7 & Paper Copilot & 9{,}227 & 31 & 58 & 0 \\
ECCV & 2018--2024 & 4 & Paper Copilot & 6{,}166 & 27 & 47 & 0 \\
AAAI & 2021--2025 & 5 & Paper Copilot & 11{,}347 & 40 & 60 & 0 \\
JMLR & 2000--2025 & 26 & ML Anthology & 3{,}980 & 46 & 99 & 8 \\
TMLR & 2022--2026 & 5 & ML Anthology & 3{,}885 & 32 & 66 & 0 \\
\midrule
Total & 1987--2026 & 174 &  & 130{,}735 & 1{,}154 & 2{,}153 & 8 \\
\bottomrule
\end{tabular}
\end{table}

\subsection{Use of the Language Model}
\label{sec:s1-ai}
A language model read the title and abstract of every record against a written
codebook, \texttt{search/\allowbreak screening\_v2/\allowbreak CODEBOOK\_v2.md}. The
codebook asks whether an energy-based model, an estimator for unnormalized models, an
explicit energy link to a neighboring family, or an application built on a learned
energy is a real object of the work, and gives three codes for records without one: N
for a matched term with no energy-based meaning, S for an adjacent topic without an
energy-based object, and F for a sampler or normalizer estimator for a fixed target. The
model included \PRModelInc{} records, excluded \PRModelExN{} under N, \PRModelExS{}
under S, and \PRModelExF{} under F, and marked \PRModelUnc{} records uncertain. A record
counts as flagged when the model included the record or marked the record uncertain, so
the \PRModelUncX{} uncertain exclusions bring the flagged records to \PRModelPass{} of
\PRScreenedDB{}. The tutorial uses the flags for discovery only. The main article cites \PRFlagCited{} of the \PRModelPass{} flagged records, and this supplement cites \PRFlagSupp{} more. No reason
was recorded for each of the remaining \PRFlagNowhere{}. The file
\texttt{search/\allowbreak flagged\_not\_cited.csv} lists the \PRFlagUncited{} records the article leaves out, by venue and year,
and marks those this supplement cites. A spot check shows the limits of flags from titles and abstracts. GFlowNet
Foundations (JMLR 2023) counts as flagged because the model marked the record uncertain,
yet the abstract describes sampling in proportion to a given reward, which the codebook
puts under F unless an energy is learned from data. Of the 32 other records naming
GFlowNets in the title or abstract, the model put 29 under F or S.

A second reading tests how stable the flags are. On 23 December 2026 a later model of the
same family, \texttt{claude-opus-5-6}, read a random sample of 150 records, 75 flagged and
75 not, in one of the interactive sessions described below. The reader saw the title, the venue,
and the first 600 characters of each abstract, answered yes, no, or unsure to the question of the codebook, and did
not see the flags. The reader knew that half of the sample was flagged and which works the
tutorial cites. All answers were fixed before the flags were opened. The second model confirmed 56
of the 75 flagged records, rejected 12, and left 7 undecided, and it found no
energy-based object in any of the 75 unflagged records (95\% Wilson upper bound $4.9\%$, or 55 of the 1{,}131
unflagged records). The first model had marked 9 of the 12 rejected records uncertain.
Over the 143 decided records, weighted to all \PRScreenedDB{}, agreement is $0.92$ and
Cohen's $\kappa$ is $0.83$ (95\% bootstrap interval $0.75$ to $0.92$). Counting every undecided record as
a disagreement gives $0.88$ and $0.76$. The two models come from one family, so they can share
errors, and the numbers describe the stability of the reading and not its
correctness. The flags err toward inclusion, which suits a tool for finding reading.
\texttt{search/\allowbreak second\_reading} holds the task text, every answer with the words it rests on,
and the script that recomputes these numbers.

\texttt{search/ai\_use/AI\_USE.md} records the runs of the language model in the
literature search, and Table~\ref{tab:s1-ai} summarizes them. Every model message in every run carries the
model identifier \texttt{claude-opus-5-5} (Claude, Anthropic). The main session of one
Claude Code workspace on claude.ai started each run as a subagent of the built-in
\texttt{general-purpose} type with an empty context. The run saw the harness system
prompt for this agent type, the verbatim prompt in \texttt{ai\_use/prompts}, and the
local files the prompt named. The Agent tool exposes no temperature, top-p, or length
setting, and the authors set none, so the runs used defaults the session does not
report. A repeated run need not reproduce its output, which is why the outputs are
frozen.

Each instance printed its batch ten records at a time, decided each record from its
title and abstract, and appended its rows through a helper script taking the identifier
and the first title words from the input, so the model wrote only the decision, reason,
uncertainty flag, and note. The instance then ran the checker and fixed rows until no
error or warning remained. \texttt{ai\_use/logs} holds a log of every tool call and reply
of the 40 current runs, and \texttt{ai\_use/runs.csv} the times, tools, and
system-prompt hash of all 70 runs. No run that read or flagged records called a web
tool.

An earlier run of 14 October 2026 had a defect this design removes. In rows 26 to 50 of
one batch, the model wrote the decisions and notes of other records, and the format
check of that run compared identifiers only, so the shift went unnoticed. The model
reading was rerun on every record with a check of each output row against the first
five words of the record's title, and the rerun replaced every decision of the earlier
run. The check guards the alignment of rows, not the correctness of a decision. The folder \texttt{search/screening} keeps the superseded outputs.

Outside the search, Claude helped the authors in interactive sessions, as
the acknowledgments of the main article state (models \texttt{claude-opus-5-5},
\texttt{claude-opus-5-6}, \texttt{claude-fable-5-1}, and \texttt{claude-fable-5-2}). In
these sessions Claude compared bibliographic entries with publisher records
(Section~\ref{sec:s1-meta}), read sources and recorded the locators of
Tables~\ref{tab:ledger}, \ref{tab:coding}, \ref{tab:differentiators}, and~\ref{tab:evidence},
recomputed the numbers in the worked examples, wrote the scripts and the figure code, wrote
and ran the experiment of Section~\ref{sec:s-toy}, and drafted and edited the text of both documents.
The authors take responsibility for all content.

\begin{table}[!htbp]
\centering\small
\caption{Runs of the language model by purpose (\texttt{search/ai\_use/runs.csv}).}
\label{tab:s1-ai}
\begin{tabular}{L{6.6cm}rL{2.6cm}L{2.0cm}}
\toprule
Purpose & Runs & Dates (UTC) & Web tools \\
\midrule
title/abstract flags (current, frozen) & 28 & 28 Oct 2026 & none \\
charting pre-fill (frozen, not used by the tutorial) & 12 & 28 Oct 2026 & none \\
earlier title/abstract run, primary pass (superseded) & 18 & 14 Oct 2026 & none \\
earlier title/abstract run, second pass (superseded) & 6 & 14 Oct 2026 & none \\
earlier title/abstract run, adjudication (superseded) & 2 & 14 Oct 2026 & none \\
bibliography metadata check & 4 & 7 Oct 2026 & in 4 runs \\
\bottomrule
\end{tabular}
\end{table}

\subsection{Targeted Web Spot Searches and Backward Citation Searching}
Sources without a pinned index received targeted web spot searches. These searches
sample a source and give no venue-level coverage. The query strings, run dates, and
targets are in \texttt{web/queries.csv} (Table~\ref{tab:s1-queries}), and
\texttt{web/ledger.csv} gives one row per work the queries surfaced. Of the
\PRWebRows{} works the queries surfaced, \PROMWeb{} are neither indexed records nor
works the tutorial already cited, and \PRWebP{} of these are preprints. These rows are
leads for reading, not verified publications. Some lack a title, authors, or venue, and
the ledger does not confirm that a lead exists in the form the search result described. The query strings
W8 to W15 were exact-title lookups for eight specific works and were not recorded
verbatim.

No citation index was reachable from the session, so forward citation searching was not
possible. Backward citation searching took its place: the reference lists of four ICML
2026 papers with full text in hand
\citep{ouyang2026diffclf,geng2026latent,zilberstein2026normalized,blondel2026autoregressive}
were scanned for 2025 and 2026 work on energies, scores, normalization, Boltzmann
sampling, and contrastive estimation. This step found
\citet{guth2025learning}, \citet{plainer2025consistent}, \citet{thornton2025composition},
\citet{yu2025density}, and \citet{balcerak2025energy}, all of which the pinned search
also returns.

\paragraph{Update of December 2026.} The records above were frozen in October 2026. On
23 December 2026 we made one further check, outside the counts of this section, for
tutorials and surveys posted after the freeze (web query \texttt{energy-based models
tutorial survey arXiv November December 2026}). The check found \citet{dai2026perspective},
posted on 10 November 2026 and read in version~2 of 1 December 2026. The same day Claude
returned to the flagged records of 2023 and 2024 and to the monograph of
\citet{ou2024energy}, and the tutorial gained fourteen works from the flagged records:
\citet{agoritsas2023explaining}, \citet{chao2023investigating},
\citet{chehab2023provable}, \citet{koehler2023statistical}, \citet{lee2023pitfalls},
\citet{yang2023towards}, \citet{du2024iterative}, \citet{glaser2024near},
\citet{horvat2024gauge}, \citet{littwin2024jepa}, \citet{mo2024connecting},
\citet{olmin2024connection}, \citet{singh2024revisiting}, and
\citet{zhu2024cooperative}. \citet{lipman2023flow} matches no term of the search expression,
and \citet{zhu1998frame} and \citet{noe2019boltzmann} appeared in journals outside the indexes. These
three entered by name.

{\small
\begin{longtable}{L{1.5cm}L{2.3cm}L{9.0cm}}
\caption{Targeted web spot searches and metadata queries, run on 6, 7, and 14 October
2026 (UTC). None of them is a venue sweep. Queries M1 to M9 served the metadata
audit.}\label{tab:s1-queries}\\
\toprule
ID & Target & Query string \\
\midrule
\endfirsthead
\caption[]{(continued)}\\
\toprule
ID & Target & Query string \\
\midrule
\endhead
W1 & arXiv 2026 & \texttt{arXiv 2026 energy-based model training maximum likelihood MCMC new method} \\
W2 & APS 2026 & \texttt{2026 "energy-based models" Physical Review E OR "Physical Review Letters" OR "PRX" Boltzmann machine training sampling} \\
W3 & arXiv 2026 & \texttt{arXiv 2026 "contrastive divergence" OR "persistent contrastive divergence" energy-based model analysis} \\
W4 & arXiv 2026 & \texttt{arXiv 2026 energy-parameterized diffusion model normalized density estimation energy function learned} \\
W5 & arXiv 2026 & \texttt{arXiv 2026 JEPA energy-based model collapse theory density world model} \\
W6 & arXiv 2026 & \texttt{"energy-based model" 2026 survey OR review arXiv training sampling evaluation} \\
W7 & arXiv 2026 & \texttt{"Spherical Boltzmann machines" solvable theory learning generation energy-based models} \\
W8--W15 & named works & exact-title lookups for eight specific works \\
W16 & CVPR 2026 (spot) & \texttt{CVPR 2026 energy-based model EBM paper} \\
W17 & CVPR 2026 (spot) & \texttt{CVPR 2026 joint-embedding predictive architecture JEPA paper} \\
W18 & TMLR 2026 (spot) & \texttt{Transactions on Machine Learning Research 2026 "energy-based model" openreview} \\
W19 & JMLR 2026 (spot) & \texttt{Journal of Machine Learning Research 2026 energy-based models OR "score matching" OR "noise-contrastive estimation"} \\
W20--W22 & follow-up & follow-up lookups (strings in \texttt{queries.csv}) \\
M1--M7 & metadata & status of Kubo and Goto, Fields et al., Salimans and Ho, and Dawid and LeCun (strings in \texttt{queries.csv}) \\
M8--M9 & metadata & two reporting-guideline statements consulted while drafting (strings in \texttt{queries.csv}) \\
\bottomrule
\end{longtable}}

\subsection{Coverage Gaps}
\label{sec:s-gaps}
The indexes do not cover ICML before 2013, ICLR 2015 and 2016, AISTATS before 1995, UAI
before 2019, AAAI before 2021, COLT before 2011, CVPR and ICCV before 2013, ECCV before
2018, journals other than JMLR and TMLR, workshops, or preprints, and they stop at 2025
for NeurIPS, CVPR, ICCV, and AAAI and at 2024 for ECCV. AAAI 2026 lies outside the pinned
search. Work from those sources entered only through prior reading, reference
lists, and spot searches. Three further gaps concern 2026, and the tutorial makes no
venue-level coverage claim for any of them. First, CVPR 2026 has no list at the pinned
Paper Copilot commit, and the CVF open-access pages refused automated access, so CVPR
2026 received only the spot searches W16 and W17, which bound nothing about the papers
they missed. Second, TMLR papers after 19 May 2026 and JMLR 2026 papers are not in the
pinned ML Anthology data and received only the spot searches W18 and W19. Third,
NeurIPS 2026 proceedings were not published at the cutoff. The one NeurIPS 2026 paper the
tutorial cites, \citet{klindt2026lejepa}, entered as a preprint and took its venue from
the conference program in December 2026.

\subsection{Metadata Audit}
\label{sec:s1-meta}
The bibliography audit is in the \texttt{audit} folder. \texttt{metaaudit.py} matches
each entry by normalized title against PMLR metadata for 80 volumes, the Paper Copilot
lists for ICLR, NeurIPS, CVPR, ICCV, ECCV, and AAAI, and the ML Anthology records, all
at pinned revisions (\texttt{fetch\_sources.py}). On a match the script compares year,
venue, first author, author count, and for PMLR and journal records the volume and pages.
The language model of the authoring session, using web tools
(Section~\ref{sec:s1-ai}), checked the entries no index covers against the source page
named in \texttt{manual\_verification.csv}. The output \texttt{metadata\_audit.csv} has
one row per entry. For 186 entries the automated match shows no discrepancy, and for 3
the discrepancy has a recorded explanation. For 50 entries no index covers the venue, and
the model compared the fields with a named source page (status
\texttt{MODEL\_SOURCE\_CHECK}). For the last 6 the
model compared the fields with the Crossref record of the DOI (status
\texttt{CROSSREF\_RECORD}): \citet{kubo2026training}, \citet{fields2025temperature}, and
\citet{lecun2007tutorial}, whose publisher pages refused the session's tools (the last
record gives pages 191--246 and no chapter number), \citet{neal2011mcmc}, \citet{zhu1998frame}, and
\citet{noe2019boltzmann}. A status records a check of
bibliographic fields. It does not check the claims the tutorial attributes to a work,
which Table~\ref{tab:ledger} traces to their sources. The script exits with an error if
any entry falls outside these states, and the audit covers all \PRBib{} entries of the
bibliography file both documents cite from. NeurIPS entries carry the conference year
throughout, which is also the year of the Paper Copilot and ML Anthology records. The
audit settled the venue of \citet{salimans2021should} (ICLR 2021 workshop), the years of
two NIPS entries \citep{freund1991unsupervised,welling2004exponential} (conference year),
the volume and article number of \citet{kubo2026training}, the journal version of
\citet{fields2025temperature}, and the source identity of \citet{lecun2007tutorial}.
The entry cites the archival 2007 chapter, ``Energy-Based Models'', pp.~191--246, DOI
10.7551/mitpress/7443.003.0014, and the tutorial's table and text use 2007. The authors'
2006 manuscript, ``A Tutorial on Energy-Based Learning'' \citep{lecun2006tutorial}, is
cited separately as the version read for the section locators of
Table~\ref{tab:coding} and row C4 of Table~\ref{tab:ledger}. In December 2026 the model
also compared every entry with its venue page, arXiv, or Crossref. The author order of
\citet{ramsauer2021hopfield} follows the ICLR 2021 listing.

\clearpage

\section{Claim-to-Source Ledger}
\label{sec:s-ledger}
Table~\ref{tab:ledger} traces the consequential claims of the main article to their
sources. The file \texttt{audit/\allowbreak decisive\_\allowbreak claims\_\allowbreak audit.csv}
records a targeted check of 29 decisive claims, with the source
version read, the locator, the assumptions or data regime, the kind of claim, the basis
of the check, and the result. Claude read the sources and recorded the locators, as
Section~\ref{sec:s1-ai} states. Each row of the ledger gives the claim, the primary source
with a locator, the assumptions the claim needs, and its kind: T a theorem or proof in
the source, E an empirical result reported by the source, M a method or setting defined
by the source, D a derivation in this tutorial, and I the authors' inference or reading.
The ledger covers
the model map, the tables that grade or recommend, the configuration analysis, and the
nearest results of P1 to P8. Row C29 supports a result listed in Table~\ref{tab:recent} only. The ledger does not cover every background sentence.

{\footnotesize
\setlength{\tabcolsep}{3.5pt}
\begin{longtable}{@{}L{0.55cm}L{2.9cm}L{4.6cm}L{3.8cm}L{0.65cm}@{}}
\caption{Claim-to-source ledger. Kinds: T theorem or proof in the source, E empirical
result, M method or setting defined by the source, D derivation in this tutorial, I the
authors' inference.}
\label{tab:ledger}\\
\toprule
\# & Claim & Source and locator & Assumptions & Kind \\
\midrule
\endfirsthead
\toprule
\# & Claim & Source and locator & Assumptions & Kind \\
\midrule
\endhead
\bottomrule
\endlastfoot
\multicolumn{5}{@{}l}{\textit{Model objects and the principle-by-object matrix (Figure~1, Table~\ref{tab:matrix})}} \\*
C1 & MCMC maximum likelihood estimates $\gradtheta\log Z$, not $Z$ & this tutorial, Section~\ref{app:mlgrad} & $Z<\infty$, differentiation under the integral & D \\
C2 & a CRF normalizes over outputs, exactly on a chain & \citet{lafferty2001crf}, Sec.~3 ($Z(\x)$ as an entry of a matrix product) and Sec.~4 (forward-backward recurrences) & chain or tree label graph, small label set & T \\
C3 & a score field is conservative when built as $-\gradx E$, and normalizability is a separate question & this tutorial, Sections~1.1 and~5 & simply connected domain, continuously differentiable field & D \\
C4 & a loss that only lowers the energy of observed pairs admits collapse & \citet{lecun2006tutorial}, Secs.~2.2.1 and~5.5.1 (energy loss). Transfer to embeddings: Section~6 & an architecture able to make the energy flat & T, I \\
\multicolumn{5}{@{}l}{\textit{Comparison with prior reviews (Table~1)}} \\*
C5 & the code of each cell & Table~\ref{tab:coding}, one locator per cell & the coding rule of the caption & I \\
\multicolumn{5}{@{}l}{\textit{Training toolbox (Table~3)}} \\*
C6 & CD updates need not be the gradient of any objective & \citet{sutskever2010convergence}, Sec.~4, two proofs on an RBM with one visible and one hidden unit under CD-1 & a smooth update field & T \\
C7 & score matching without the data score, and its consistency, which recovers the density with its mode masses in the limit & \citet{hyvarinen2005}, Thm.~1 (Sec.~2, App.~A), Thm.~2 and Cor.~3 (Sec.~2, App.~B) & differentiable data density, finite score moments, vanishing boundary term, a realizable and identifiable model with density positive everywhere, a global minimum found. Weak finite-sample sensitivity to mode masses is the tutorial's reading & T, I \\
C8 & denoising score matching fits the score of the corrupted density & \citet{vincent2011connection}, Sec.~4.2, Eqs.~4.3 and~4.5, proof in the appendix & a corruption density differentiable in $\tilde{\x}$ & T \\
C9 & NCE optimum, the $-\log\nu$ convention, and consistency & \citet{gutmann2012nce}, Thm.~1 (Sec.~2.3, App.~A.2), Thm.~2 (Sec.~2.3, App.~A.3) & noise density positive wherever the data density is, a realizable model, fixed $\nu$, uniform convergence, full-rank $I_\nu$. Noise far from the data makes classification too easy and raises the asymptotic variance (Thm.~3, Sec.~2.4) without breaking consistency & T \\
C10 & energy discrepancy has $-\log\pdata$ as unique minimizer up to a constant & \citet{schroder2023energy}, Thm.~1 (Sec.~3.1), proof in App.~A.1 & positive data density, a normalizable admissible class with $\min U=0$ that contains the minimizer, and a perturbation linking any two inputs through shared outputs (Assumption~1, App.~A.1) & T \\
C11 & recovery likelihood: a conditional EBM with a quadratic tether, close to unimodal at small noise & \citet{gao2021recovery}, Sec.~3.1, Eq.~5 (App.~A.1), Sec.~3.3, Eq.~11, App.~A.2 & small noise for the normal approximation. The quadratic term is exact for Gaussian corruption by Bayes' rule & T, E \\
C12 & short-run training yields a finite-step generator, and long-run samples of the learned energy differ greatly from the data & \citet{nijkamp2020anatomy}, arXiv v4, Secs.~4.2--4.3, Figs.~2, 7, and~8 & ConvNet potentials on the reported image data and budgets & E \\
C13 & a buffer with noise gives maximum likelihood only in the long-chain limit, and only for a kernel that targets the stated density and mixes & this tutorial, Section~4.1 and Table~\ref{tab:negphase} & the kernel actually used, including clipping and augmentation & D \\
C31 & at a zero gradient of training with a fixed nonconvergent chain, the same chain reproduces the matched statistics of the data, and the equilibrium density does not & \citet{agoritsas2023explaining}, Thm.~3.1 (Sec.~3, Eq.~(11)). Solvable Gaussian and Boltzmann models: Sec.~4. ConvNet on CIFAR-10: Fig.~3 & an irreducible, reversible chain with fixed initialization, update rule, and number of steps & T, E \\
C32 & exact values of the two-dimensional experiment & this tutorial, Section~\ref{sec:s-toy}, \texttt{experiment/results\_4000.json} & one architecture, one data set, five seeds & E \\
C33 & negatives drawn at temperature $T$ fit the density of $E/T$ & this tutorial, Section~\ref{app:temperature} & samples at equilibrium, no further loss term & D \\
C34 & with Gaussian noise that matches the mean and covariance of the data, the NCE loss can be exponentially flat in the dimension around its optimum, with a mean squared error of $\exp(\Omega(d))/n$ & \citet{lee2023pitfalls}, arXiv v2, Thm.~3 (Sec.~2, proof in Sec.~3) and Thm.~4 (proof in Sec.~4) & one product distribution with marginals proportional to $\exp(-x^4/\sigma^4)$, standard Gaussian noise, $d$ large, $n\to\infty$ in Thm.~4 & T \\
C35 & ranking and conditional NCE are special cases of contrastive divergence & \citet{olmin2024connection}, Prop.~3.1 (maximum likelihood with conditional importance sampling), Prop.~4.1 (ranking NCE as CD-1), and Prop.~4.2 (conditional NCE as CD-1), proofs in Apps.~A.3, A.5, and~A.8 & one step of a specific kernel, noise that does not depend on $\btheta$, the choice among candidates averaged out exactly & T \\
C40 & FRAME is the maximum-entropy image density with prescribed filter histograms, fitted by maximum likelihood with a Gibbs sampler & \citet{zhu1998frame}, Sec.~3.2, Eqs.~(14)--(20), Algs.~1--2 & quantized filter responses, stationary textures & T, M \\
\multicolumn{5}{@{}l}{\textit{Self-supervised correspondences (Table~5)}} \\*
C14 & InfoNCE is the negative log-likelihood of a candidate-set model, and its optimal logit is a log density ratio & \citet{oord2018cpc}, Sec.~2.3, Eqs.~(4)--(5), bound in App.~A.1 & negatives drawn from the proposal & T \\
C15 & ranking NCE: softmax over $s-\log p_N$ with independent negatives, consistent for the conditional at every fixed number of negatives over finite input and label sets. Under further conditions the asymptotic efficiency gap to maximum likelihood is bounded by $C/\sqrt{K}$ for $K$ at least some $K_0$, with no monotone gain guaranteed at finite budgets & \citet{ma2018noise}, Sec.~3, Fig.~1, Eq.~(5), Thm.~3.1 (informal), Thms.~4.1--4.2 (Sec.~4.1). Efficiency: Thm.~4.6 and Remark~4.2 (Sec.~4.4) & finite $\mathcal{X}$ and $\mathcal{Y}$, positive marginals, independent pairs, Assumptions~2.1 (realizable conditional), 4.1 (identifiable), 4.2 (continuous in $\theta$), and 4.3 (the maximizers lie in the interior of a compact set), $p_N(y)>0$, independent negatives. Thm.~4.6 adds Assumptions 4.6 and 4.7 & T \\
C16 & the S$^{r}$ label records the algebraic correspondence only & this tutorial, Proposition~6.1(a), from C14 and C15 & $\log q$ absorbed into the score, or constant on the candidates & D \\
C17 & SimCLR draws its $2(N-1)$ negatives from the other views of the batch, partners included & \citet{chen2020simclr}, Sec.~2.1, Eq.~(1), Alg.~1. The dependence reading is this tutorial's & none & M, I \\
C18 & MoCo keys come from earlier mini-batches and older encoders, and with the stored key as the candidate one score function covers all candidates & \citet{he2020moco}, Sec.~1 and Sec.~3.2 (queue, momentum update, Eqs.~(1)--(2), Alg.~1). The choice of the key as the candidate is this tutorial's & the inner product of query and key as the score & M, I \\
C36 & masked modeling with fixed targets is conditional maximum likelihood with a known normalizer & this tutorial, Section~6. Losses: \citet{he2022mae} (squared error on masked patches), \citet{xie2022simmim} (absolute error), \citet{bao2022beit} (softmax over visual tokens) & a Gaussian, Laplace, or categorical model of fixed scale for the hidden part & D, M \\
C41 & LeJEPA trains without a teacher or a stop-gradient, so its link is A$^{n}$ & \citet{balestriero2025lejepa}, abstract and Eqs.~(5)--(7). The grade is this tutorial's & the base method, without the optional weight averaging & M, I \\
C37 & the loss of implicit behavioral cloning is biased at the population level for non-uniform negatives, and ranking NCE is not & \citet{singh2024revisiting}, Prop.~4.7 (Sec.~4.1.1), Thm.~4.4 & a realizable energy class & T \\
\multicolumn{5}{@{}l}{\textit{Diffusion correspondences (Table~4)}} \\*
C38 & the flow-matching velocity of the linear Gaussian path is a function of the score & this tutorial, Section~\ref{sec:s-flow}. Objective: \citet{lipman2023flow}, Eq.~(9), Thm.~2 & Gaussian $\x_0$ independent of $\x_1$, $0<t<1$ & D \\
C39 & conservativity is neither necessary nor sufficient for exact sampling & \citet{horvat2024gauge}, Thm.~1 and Cor.~1(b) (exact if and only if the conservative part equals the true score), Sec.~4 with the Gaussian example of Eqs.~(15)--(16) & a field in $L^2(p)$, positive density, noise scale independent of $\x$ & T \\
C20 & an optimal noise predictor is a rescaled marginal score & \citet{vincent2011connection}, Sec.~4.2. Tweedie's formula \citep{efron2011tweedie} & Gaussian corruption, exact conditional mean & T, D \\
C21 & the probability-flow ODE shares the SDE marginals with the exact score, and its likelihood is that of the induced flow & \citet{song2021sde}, Sec.~4.3, Eqs.~(13) and~(17), App.~D.1--D.2, Eqs.~(38)--(40). The induced-flow reading of App.~D.2 is this tutorial's & exact score for shared marginals, numerical integration and trace estimation for the likelihood & T, I \\
C22 & sums of noised scores are not the score of the noised product & \citet{du2023reduce}, Sec.~4, Eqs.~(11)--(12), App.~D. Corrections: Secs.~4.1--4.2, Alg.~1 & noise level above zero & T, E \\
C23 & an energy built from a U-Net and an unconstrained U-Net score perform alike on CIFAR-10, and a feedforward energy network does worse & \citet{salimans2021should}, Sec.~4.1, Table~1, Eq.~(5) & unconditional CIFAR-10, one training length & E \\
\multicolumn{5}{@{}l}{\textit{Configuration analysis (Table~6, Table~\ref{tab:cards})}} \\*
C24 & IGEBM: drift 10 with element clipping at $\pm0.01$, noise 0.005, 60 steps & \citet{du2019igebm}, App.~A.11 (``step size of 10''). Eq.~(1) of the paper writes the drift as $\lambda/2$. The code multiplies the gradient by 10, and the tutorial follows the code. Code, openai/ebm\_code\_release at 051850e: \texttt{README.md} line~55 (CIFAR-10 command, \texttt{--num\_steps=60 --step\_lr=10.0 --proj\_norm=0.01}), \texttt{train.py} lines~732--777 (noise at line~737, gradient clipping at lines~755--760, update at line~774, clipping of samples to $[0,1]$ at line~777) & CIFAR-10 recipe & M \\
C25 & JEM: drift 1, noise 0.01, 20 steps & \citet{grathwohl2020jem}, Table~4 and App.~A. Code, wgrathwohl/JEM at 3d01161: \texttt{train\_wrn\_ebm.py}, \texttt{sample\_q} at lines~218--231 (update at line~231) with defaults at lines~430, 440, and~441, run by the CIFAR-10 command at \texttt{README.md} line~20 & CIFAR-10 recipe & M \\
C26 & improved CD: paper drift 500, code drift 100, noise 0.001, 40 steps, code clamps samples to $[0,1]$ & \citet{du2021improved}, Supp.~B.2 (step size 500, noise 0.001, 40 steps). Code, yilundu/improved\_\allowbreak contrastive\_\allowbreak divergence at 7d3d4ee: \texttt{README.md} line~16 (CIFAR-10 command, \texttt{--step\_lr=100.0 --num\_steps=40}), \texttt{train.py} flags at lines~93--94, \texttt{gen\_image} at lines~241--301 (noise at line~252, update at line~294, clamp at line~301) & CIFAR-10 training script & M \\
C27 & drift-noise temperature proxy $b^2/(2a)$, and the finite-step bias of the Gaussian example & this tutorial, the example and the pitfall of Section~4.1 & small-step diffusion limit for $T$, exact arithmetic for the example & D \\
C28 & the recipes do not implement unit-temperature Langevin sampling for the energies as written & this tutorial, from C24--C27 & ignores clipping, augmentation, initialization, and finite steps & I \\
C29 & a low sampling temperature can help when data are sparse and the energy gap is large & \citet{fields2025temperature}, arXiv 2512.09152: Sec.~II~B and App.~A (two-level model, analytic), Sec.~II~C and Fig.~3 (4$\times$4 Ising model, numerical) & a two-level model and a small Ising model with exact enumeration & T, E \\
\multicolumn{5}{@{}l}{\textit{Recommendations (Table~7)}} \\*
C30 & the comparisons behind the E codes & Table~\ref{tab:evidence}, rows E1--E16, each with a locator & as stated per row & E \\
C19 & the conditions under which each starting point applies & the works cited in the row, as read by this tutorial. Masked modeling and fine-tuning: \citet{he2022mae}, Sec.~4.3, Fig.~9. Energies and Metropolis tests: \citet{du2023reduce}, Sec.~4.2 & as stated per row & I \\
\multicolumn{5}{@{}l}{\textit{Open problems (Section~9). In every row the gap and the success criterion are the authors' inference}} \\*
P1 & nearest results on sampling fidelity & C12. \citet{bereux2026equilibrium}, Sec.~II (Eq.~8), Figs.~4(f), 6(b), and~7, no theorem. \citet{bereux2025fast}, Sec.~5.2.1, Eq.~(5), Figs.~4--5. \citet{koehler2025efficiently}, Thm.~1 (Thm.~9) and Thm.~2 (Thms.~26 and~30), Sec.~1.1, in the COLT numbering, and Thms.~8, 25, 29, and~39 of arXiv 2411.09117. \citet{carbone2023jarzynski}, Prop.~1 (Sec.~3.1, Eq.~(7)), exact in expectation, with weights that degrade at a finite number of walkers. \citet{zhang2022ebgfn}, Sec.~3.3, Alg.~2, Eqs.~(10)--(11) & RBMs on discrete data. A reversible chain with a higher-order spectral gap and a warm-start bound, and for Langevin a mixture of smooth components with an $L^2$ score error & E, T, M \\
P2 & observed detection and selective-prediction error, and the specified objective & E1 of Table~\ref{tab:evidence}. \citet{geifman2019selectivenet}, Sec.~2 (selective risk, coverage, risk-coverage curve), Tables~2--5. The shift, event, and guarantee type of the objective are the authors' illustration & the training distribution of each benchmark & E, I \\
P3 & non-gradient CD updates and the available convergence bounds & C6. \citet{glaser2024near}, arXiv 2510.13438, Thm.~3.2 (online CD, rate $n^{-1/2}$), Thm.~3.3 (averaged iterates, asymptotic variance within a factor of $4$ of the Cram\'er--Rao bound), and Thm.~4.2 (repeated passes over the data, an extra factor $\sqrt{\log n}$), under Assumptions~A1--A3: an exponential family on a compact parameter set, a chi-squared bound, a restricted spectral gap, and enough sampler steps per update. \citet{valsecchi2025uniform}, Sec.~3 (informal result, Assumptions~3.1--3.10), Thm.~6.2 (Sec.~6), Thm.~7.7 (Sec.~7). \citet{marks2026learning}, Thm.~1 (Sec.~4.2) and Thm.~2 (Sec.~4.3). \citet{tang2026particle}, Thms.~1--2 with Assumptions~1--2 (Sec.~3) & smoothness, dissipativity, ergodicity, derivative decay, and a step-size condition, with strong convexity only as a sufficient criterion. Joint strong convexity and smoothness (A1--A2) and bounded bias and variance of the estimated prior gradient (A3). Coercivity and log-Sobolev inequalities at fixed parameters & T \\
P4 & characterized evaluation failures & \citet{theis2016note}, Sec.~3.2 (Eqs.~10--12), Secs.~3.4--3.5 (Figs.~2--3, Table~1). \citet{gorham2017measuring}, Thm.~6 and Thm.~8 (Sec.~3.2). \citet{block2026partition}, Thms.~1--2 (Sec.~1), formal Thms.~6, 7, 9, and~11. \citet{eikema2022approximate}, Sec.~2.2 (Eqs.~3--7), Thms.~2.1--2.2 (Sec.~2.3), App.~I & distantly dissipative targets with Lipschitz scores for Thm.~8. Sample access to a proposal and an evaluable unnormalized ratio for partition-function estimation. A proposal that covers the target for quasi-rejection sampling, whose divergence diagnostics are importance-sampling estimates rather than confidence guarantees & T, E \\
P5 & density information in JEPA objectives & \citet{balestriero2025gaussian}, arXiv 2510.05949: Lemma~2 (Sec.~2.2, App.~A.2), Thm.~1 (Sec.~2.3, App.~A.3), Eq.~(5), with Fig.~2 for a Gaussian-mixture check. \citet{gogl2026varjepa}, Sec.~3.3, Eqs.~(8)--(9) & embeddings isotropic Gaussian in high dimension, data as transformations of a latent generator (Eq.~3), the JEPA loss at its optimum. For Var-JEPA a coupled latent-variable model with decoders, where unequal loss weights turn the bound into a weighted surrogate & T, E \\
P6 & planning with learned representations & \citet{assran2025vjepa2}, Sec.~3.1, Eqs.~(2)--(4), Sec.~3.2, Eq.~(5) ($\ell_1$ energy, cross-entropy method), Sec.~4.2, Tables~2--3. \citet{ji2026recovering}, Assumption~3.1, Thm.~3.3, Cor.~3.4, and Thm.~3.11 (Sec.~3) & about 62 hours of robot video for V-JEPA~2-AC. Maximum-entropy optimality of the expert for the score-reward identity & E, T \\
P7 & composition with corrections & C22. \citet{thornton2025composition}, Sec.~4.3, Eq.~(15), App.~D, Eq.~(28). The paper states no convergence theorem, so correctness rests on standard sequential Monte Carlo limits in the number of particles (the authors' reading). \citet{sun2026energy}, Prop.~3.1 (Sec.~3.2, proof in App.~A) and Sec.~3.1 & a stitched mean that depends on a chunk boundary condition, for Prop.~3.1 & M, T, I \\
P8 & finite-sample behavior of the surrogates & \citet{qin2024fit}, Thm.~14 with Thms.~12--13 (Sec.~4), Remark~8 for the isoperimetry result it recalls. \citet{chen2025learning}, Thm.~2 (Sec.~1) and Thm.~11, and Thms.~1.2 and~3.2 of arXiv 2404.18893. \citet{smedira2026finite}, Thms.~1, 4, and~10 (Secs.~2 and~5, App.~D). \citet{ryu2025unified}, Thms.~4.1--4.3 (Sec.~4). \citet{catania2025theoretical}, Secs.~2--5 (Gaussian model) and Sec.~6 (Boltzmann machines, numerical). C29 & Assumptions~1--2 of Qin and Risteski: shared known covariance, means in a ball, known weights, only means learned, realizability. Well-conditioned components and minimum weight at least $1/\mathrm{poly}(k)$. Monomial statistics with $\ell_1$-bounded parameters and an exact or approximate minimizer. Well-specified exponential families with bounded statistics and parameters and a regularized estimator & T, E \\
\end{longtable}
}

\section{Derivations}
\label{app:derivations}
The main article states results and intuitions. This section supplies the ten derivations
behind them. Standing assumptions: $\x$ ranges over $\R^d$ with Lebesgue measure or
over a discrete set with counting measure, $\Etheta$ is measurable in $\x$ and
differentiable in $\btheta$, and $\Ztheta<\infty$. Each derivation states any further
condition it needs. $\ptheta$ denotes the current model density, $q$ a fixed
distribution of negatives, $p_n$ a noise density, and $q_\sigma$ a noised data
density.

\subsection{The Maximum Likelihood Gradient}
\label{app:mlgrad}
Applying a logarithm to (1) splits the average log-likelihood into
$\mathcal{L}(\btheta) = -\E_{\pdata}[\Etheta(\x)] - \log\Ztheta$. The first term
differentiates directly. For the second,
\begin{align}
\gradtheta\log\Ztheta
&= \frac{1}{\Ztheta}\,\gradtheta\!\int e^{-\Etheta(\x)}\dd\x \nonumber\\[2pt]
&= \frac{1}{\Ztheta}\int \gradtheta\, e^{-\Etheta(\x)}\dd\x \nonumber\\[2pt]
&= -\int \frac{e^{-\Etheta(\x)}}{\Ztheta}\,\gradtheta\Etheta(\x)\dd\x \nonumber\\[2pt]
&= -\,\E_{\ptheta}\big[\gradtheta\Etheta(\x)\big].
\end{align}
The first line applies the derivative of a logarithm. The second moves $\gradtheta$
inside the integral, which the Leibniz rule permits under dominated convergence:
$\Ztheta$ finite near $\btheta$, differentiability of $\Etheta$ in $\btheta$ for
almost every $\x$, and an integrable dominating function for
$\|\gradtheta e^{-\Etheta(\x)}\|$. These conditions need a bound on the parameter
derivative near $\btheta$. Normalizability alone does not supply one. The third differentiates the Boltzmann factor, and
the fourth recognizes the model density. Combining with the first term gives
(3). The identity concerns the population objective with exact
expectations. It says nothing about the accuracy of finite-chain estimates or about
convergence of training.

\subsection{The Temperature of the Negatives}
\label{app:temperature}
Write $p_T(\x)=e^{-\Etheta(\x)/T}/Z_T$ for $T>0$. The function $\Etheta/T$ is itself an
energy, so the last derivation applies with $\Etheta/T$ in place of $\Etheta$:
\begin{equation}
\gradtheta\,\E_{\pdata}\big[\log p_T(\x)\big]
=\frac1T\Big(\E_{p_T}\big[\gradtheta\Etheta(\x)\big]-\E_{\pdata}\big[\gradtheta\Etheta(\x)\big]\Big).
\label{eq:tempgrad}
\end{equation}
The usual update (3), computed with negatives from $p_T$, is therefore $T$
times the likelihood gradient of $\Etheta/T$. Training with equilibrium samples at any
$T>0$ is maximum likelihood for the density $p_T$, with a rescaled step. The learned
function is an energy for $\pdata$ at temperature $T$, and $e^{-\Etheta}$ alone describes
the flatter or sharper density $\propto p_T^{T}$. The argument uses
equilibrium samples and a loss with no other term. A second term with a scale of its own,
such as a cross-entropy on logits at $T=1$ or an $L_2$ penalty on energies, is not
invariant when $\Etheta$ is divided by $T$, and the reading as pure likelihood ascent ends.

\paragraph{Fixed chains.} Let $q_{\btheta,K}$ be the law of a chain after $K$ steps from a
fixed start, and treat the negatives as constants. Training stops where
$\E_{q_{\btheta,K}}[\gradtheta\Etheta]=\E_{\pdata}[\gradtheta\Etheta]$. For an energy linear
in its parameters, $\Etheta=-\btheta^\top\bm{\varphi}(\x)$, the condition reads
$\E_{q_{\btheta,K}}[\bm{\varphi}]=\E_{\pdata}[\bm{\varphi}]$: the chain, not the density,
reproduces the average of $\bm{\varphi}$. \citet{agoritsas2023explaining} prove the general
statement for irreducible and reversible chains. Exercise~5 of
Section~\ref{sec:s-exercises} works out a case in closed form.

\subsection{A Local Descent Identity for Fixed Negatives}
\label{app:gap}
Let $q_t$ be a distribution of negative samples held fixed during update $t$, and
define the surrogate gap
$G_t(\btheta)=\E_{\pdata}[\Etheta(\x)]-\E_{q_t}[\Etheta(\x)]$. A gradient step
$\btheta^{+}=\btheta-\eta\gradtheta G_t(\btheta)$ on this surrogate satisfies
\begin{equation}
G_t(\btheta^{+})-G_t(\btheta)=-\eta\,\|\gradtheta G_t(\btheta)\|^2+O(\eta^2),
\label{eq:gapshrink}
\end{equation}
and if $\gradtheta G_t$ is $L$-Lipschitz on the update region,
$G_t(\btheta^{+})-G_t(\btheta)\le-\eta(1-L\eta/2)\|\gradtheta G_t(\btheta)\|^2$, a strict decrease for $0<\eta<2/L$ when the gradient is
nonzero. This is a statement about a frozen surrogate. It does not show that the absolute energy
difference approaches zero, and it does not carry over to the moving gap
$G(\btheta)=\E_{\pdata}[\Etheta]-\E_{\ptheta}[\Etheta]$, whose gradient under the usual
regularity conditions is
$\bm{g}_{\text{data}}-\bm{g}_{\text{model}}
+\mathrm{Cov}_{\ptheta}\big(\Etheta,\gradtheta\Etheta\big)$, with
$\bm{g}_{\text{data}}=\E_{\pdata}[\gradtheta\Etheta]$ and
$\bm{g}_{\text{model}}=\E_{\ptheta}[\gradtheta\Etheta]$.

A Gaussian example shows the difference. Take $\Etheta(x)=\theta x^2/2$ with
$\theta>0$ and $\pdata=\mathcal{N}(0,1/4)$, so $\ptheta=\mathcal{N}(0,1/\theta)$ and
$G(\theta)=\theta/8-1/2$. At $\theta=1$ the exact maximum-likelihood ascent step is
$\Delta\theta=\eta(1/2-1/8)=3\eta/8$, and the moving gap changes by
$G(1+3\eta/8)-G(1)=3\eta/64>0$, while a frozen-negative calculation predicts
$-9\eta/64$. A shrinking gap is therefore not a training certificate. Matching
expected energy gradients is a stationarity condition, not a general proof that the
density is correct.

\subsection{The Variational Bound on Free Energy}
\label{app:elbo}
With latent variables the marginal is
$\ptheta(\x) = \Ztheta^{-1}\!\int e^{-\Etheta(\x,\z)}\dd\z = e^{-F_{\btheta}(\x)}/\Ztheta$,
which defines the free energy $F_{\btheta}(\x) = -\log\int e^{-\Etheta(\x,\z)}\dd\z$.
Marginalizing latents therefore leaves the model inside the EBM family, with the same
$\Ztheta$. Minimizing over $\z$ instead of integrating gives a different quantity,
$\min_{\z}\Etheta(\x,\z)$, and a different model. For any distribution $q(\z)$ that is
positive wherever $e^{-\Etheta(\x,\z)}>0$,
\begin{align}
-F_{\btheta}(\x) &= \log \E_{q}\!\left[\frac{e^{-\Etheta(\x,\z)}}{q(\z)}\right]
\;\ge\; \E_{q}\!\left[\log\frac{e^{-\Etheta(\x,\z)}}{q(\z)}\right] \nonumber\\
&= -\E_{q}[\Etheta(\x,\z)] + H(q),
\end{align}
by Jensen's inequality applied to the concave logarithm. The gap is exactly
$\KL(q\,\|\,\ptheta(\cdot\,|\,\x))$ and vanishes at the true posterior
\cite{neal1998em}. Neal and Hinton read this bound as a negative variational free energy and EM as coordinate ascent on the bound, which justifies partial, incremental and sparse E steps \cite{neal1998em}.

\subsection{Implicit Score Matching}
\label{app:sm}
Expanding the squared difference between model and data scores gives
$\E_{\pdata}[\tfrac12\|\stheta\|^2] - \E_{\pdata}[\stheta^\top s_p]
+ \E_{\pdata}[\tfrac12\|s_p\|^2]$, where $s_p = \gradx\log\pdata$. The third term
carries no $\btheta$ and drops. For the cross term, use $\pdata s_p = \gradx \pdata$
and integrate by parts in each coordinate,
\begin{align}
-\int \pdata\,\stheta^\top s_p \dd\x
&= -\int \stheta^\top \gradx\pdata \dd\x \nonumber\\
&= \int \pdata\,\nabla\!\cdot\!\stheta \dd\x ,
\end{align}
where the boundary integrals vanish, for instance when $\pdata(\x)\stheta(\x) \to \bm{0}$ as
$\|\x\|\to\infty$ along each coordinate and the expectations involved are finite, the
regularity conditions of \cite{hyvarinen2005}. Tail decay of $\pdata$ alone does not
ensure this. On bounded or constrained domains the boundary terms must be handled
explicitly, and the full-space formula does not apply unchanged. The result is the
implicit objective
\begin{equation}
J_{\mathrm{ISM}}(\btheta) = \E_{\pdata}\Big[ \tfrac{1}{2}\|\stheta(\x)\|^2
+ \operatorname{tr}\!\big(\gradx \stheta(\x)\big)\Big] + \text{const},
\label{eq:ism}
\end{equation}
which depends on the data only through samples \cite{hyvarinen2005}. The essential
move is that the unknown $s_p$ has been traded for a derivative of the \emph{model},
which is computable for any differentiable model. The price is the Jacobian trace, whose $d$ backward passes
motivated sliced variants \cite{song2020sliced}.

\subsection{Denoising Score Matching}
\label{app:dsm}
Let the corruption be $q_\sigma(\tilde{\x}|\x)=\mathcal{N}(\tilde{\x};\x,\sigma^2\Ident)$.
Writing $q_\sigma(\tilde{\x})=\int q_\sigma(\tilde{\x}|\x)\pdata(\x)\dd\x$,
differentiating under the integral, and multiplying and dividing by
$q_\sigma(\tilde{\x}|\x)$ gives
\begin{equation}
\nabla_{\tilde{\x}}\log q_\sigma(\tilde{\x})
= \E_{q_\sigma(\x|\tilde{\x})}\big[\nabla_{\tilde{\x}}\log q_\sigma(\tilde{\x}\,|\,\x)\big].
\end{equation}
A squared-error regression has the conditional expectation as its minimizer, so
regressing $\stheta(\tilde{\x})$ onto the per-example target
$\nabla_{\tilde{\x}}\log q_\sigma(\tilde{\x}|\x)$ recovers exactly that conditional
expectation, which is the marginal score \cite{vincent2011connection}. For Gaussian
noise the target is $(\x - \tilde{\x})/\sigma^2$, giving (8). Rearranging
gives the Tweedie-Miyasawa identity
$\E[\x\,|\,\tilde{\x}]=\tilde{\x}+\sigma^2\nabla_{\tilde{\x}}\log q_\sigma(\tilde{\x})$
\cite{raphan2011least,efron2011tweedie}. At the population optimum the denoiser's
scaled residual, $(\E[\x|\tilde{\x}]-\tilde{\x})/\sigma^2$, equals the score of the
corrupted density. The optimal Gaussian denoiser is itself conservative, the gradient
of $\tfrac12\|\tilde{\x}\|^2+\sigma^2\log q_\sigma(\tilde{\x})$, but it is not the
score. A finite unconstrained network need not satisfy these identities exactly.

\subsection{The Flow-Matching Velocity}
\label{sec:s-flow}
Let $\x_0\sim\mathcal{N}(\bm{0},\Ident)$ be independent of a data point $\x_1$, and let
$\x_t=(1-t)\x_0+t\,\x_1$ with $0<t<1$. The minimizer of the squared error
$\E\|\bm{u}(\x_t)-(\x_1-\x_0)\|^2$ is $\bm{u}_t(\x)=\E[\x_1-\x_0\,|\,\x_t=\x]$. Given
$\x_1$, the variable $\x_t$ is Gaussian with mean $t\x_1$ and variance $(1-t)^2\Ident$, so the
denoising identity above, with $\sigma=1-t$, gives
\begin{equation*}
\nabla\log p_t(\x)=-\frac{\E[\x_0\,|\,\x_t=\x]}{1-t}.
\end{equation*}
Solving $\x=(1-t)\E[\x_0|\x]+t\,\E[\x_1|\x]$ for the second average and substituting
$\E[\x_0|\x]=-(1-t)\nabla\log p_t(\x)$ gives
\begin{equation*}
\bm{u}_t(\x)=\frac{\x+(1-t)^2\nabla\log p_t(\x)}{t}+(1-t)\nabla\log p_t(\x)
=\frac{\x+(1-t)\nabla\log p_t(\x)}{t},
\end{equation*}
which is (10). The map between the velocity and the score is one-to-one at every
$t$ in the open interval. The identity concerns the population optimum. A trained velocity
network corresponds to a learned field $\mathbf{s}=(t\,\bm{u}-\x)/(1-t)$, which need not be a
gradient.

\subsection{The NCE Optimum}
\label{app:nce}
With $\nu$ noise samples per data sample, the normalized class priors are $1/(1+\nu)$
and $\nu/(1+\nu)$, and the objective to maximize is
$\E_{\pdata}[\log\sigma(G(\x))]+\nu\,\E_{p_n}[\log\sigma(-G(\x))]$. Treating the logit
$G$ as an unconstrained function, the Bayes-optimal posterior is
$\pdata(\x)/(\pdata(\x)+\nu p_n(\x))$, so $G^{*}(\x) = \log\pdata(\x) - \log(\nu
p_n(\x))$. With the parameterization
$G(\x) = -\Etheta(\x)-c-\log\nu-\log p_n(\x)$ of Section~4.3, a realizable
population optimum with $p_n>0$ wherever $\pdata>0$ gives
$e^{-E_{\btheta^*}(\x)-c^*} = \pdata(\x)$ and $c^*=\log Z_{\btheta^*}$
\cite{gutmann2010nce,gutmann2012nce}. If the $-\log\nu$ term is omitted from the
logit, the same argument gives $e^{-E_{\btheta^*}-c^*}=\pdata/\nu$ and
$c^*=\log Z_{\btheta^*}+\log\nu$. These are different conventions, not
interchangeable conclusions. Consistency also requires the estimator's identifiability
assumptions and says nothing about whether a finite training run returns a calibrated
density.

\subsection{The RBM Free Energy}
\label{app:rbm}
For binary hidden units $\h\in\{0,1\}^m$ and any visible domain on which the model is
normalizable, the bipartite energy
$E(\vvec,\h) = -\vvec^\top \Wmat\h - \aaa^\top\vvec - \bm{b}^\top\h$ contains no
$h_j h_k$ term, so the sum over $\h$ factorizes across $j$,
\begin{align}
\sum_{\h} e^{-E(\vvec,\h)}
&= e^{\aaa^\top\vvec}\prod_{j=1}^{m}\sum_{h_j\in\{0,1\}} e^{h_j(\Wmat_{:j}^\top\vvec+b_j)} \nonumber\\
&= e^{\aaa^\top\vvec}\prod_{j=1}^{m}\big(1+e^{\Wmat_{:j}^\top\vvec+b_j}\big).
\end{align}
Taking the negative logarithm gives
$F(\vvec) = -\aaa^\top\vvec - \sum_j \log(1+e^{\Wmat_{:j}^\top\vvec + b_j})$. An exponential
sum over $2^m$ hidden configurations has collapsed into $m$ independent two-term sums,
which is the payoff of deleting the within-layer edges. The visible partition
function sums $e^{-F(\vvec)}$ over discrete visibles, or integrates it over continuous
ones, and stays intractable for models of
realistic size, though small or specially structured cases remain computable.

\subsection{The Scalar JEPA Loss}
\label{app:jepa}
In Example~8, $x$ and $y$ have variance $1$ and $\E[xy]=0.8$, so
$\E[(awx-wy)^2]=w^2(a^2-1.6a+1)$. The derivative in $a$ vanishes at $a=0.8$, where the
bracket equals $1-0.8^2=0.36$, the variance of $y$ given $x$. With $v=w^2$ the penalized loss
is $0.36v+(1-v)^2$, whose derivative $0.36-2(1-v)$ vanishes at $v=0.82$. The second derivative
is $2$, so the point is the minimum. The loss at the optimum is $0.36\cdot0.82+0.18^2=0.3276$.

\clearpage

\section{Notation, Vocabulary, and Scale}
\label{sec:s-notation}
\begin{table}[!htbp]
\caption{The two gradients, for a normalizable energy smooth in $\x$ and $\btheta$.
They have different shapes and different jobs. Their
costs depend on implementation, batching, and whether input gradients must themselves
be differentiated, so the table implies no fixed cost ratio.}
\label{tab:gradients}
\centering
\small
\begin{tabular}{L{3.2cm}L{4.6cm}L{4.6cm}}
\toprule
& $\gradx \Etheta(\x)$ & $\gradtheta \Etheta(\x)$ \\
\midrule
Differentiate w.r.t. & the input configuration & the network weights \\
Shape & same as the data & same as the parameters \\
Used for & sampling, inference, refinement & learning \\
Appears in & score (4), Langevin (5) & ML gradient (3) \\
Normalizer & $\gradx\log\ptheta$ loses $\log\Ztheta$ & $\gradtheta\log\ptheta$ keeps $\gradtheta\log\Ztheta$ \\
\bottomrule
\end{tabular}
\end{table}

\begin{figure}[!htbp]
\centering
\includegraphics[max width=\linewidth]{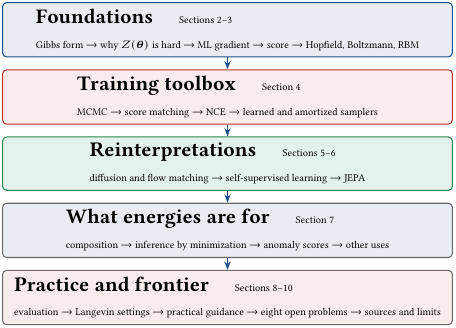}
\caption{The route through the article. Section~10 describes the
literature search. The foundations span Sections~2
and~3, the training toolbox Section~4, the
reinterpretations Sections~5 and~6, the uses
Section~7, and practice and frontier Sections~8,
9, and~10. Each block answers a question the previous
block raises. The foundations end with an intractable expectation, the toolbox gives the
main families of answers to it, the reinterpretations show two areas that
change the question, the uses put the resulting models to work, and
the last block says what remains open.}
\Description{Five stacked boxes linked by arrows: foundations, training toolbox, reinterpretations, what energies are for, and practice and frontier, each with its section numbers and topics.}
\label{fig:roadmap}
\end{figure}

\begin{figure}[!htbp]
\centering
\includegraphics[max width=\linewidth]{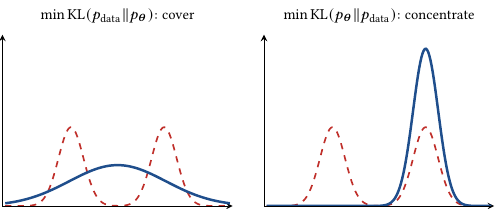}
\caption{The two directions of KL, with the data density dashed in red and the Gaussian which
minimizes each divergence solid in blue. Every curve is normalized, and the right panel shows
one of two equally good minima. Left: penalizing the model wherever data has
mass makes the single bump stretch across both modes and put weight in the empty middle.
Right: penalizing the model only where it places mass lets the bump settle on one mode and
ignore the other. A model class rich enough to hold both modes matches the data under either
direction. Maximum
likelihood corresponds to the left. Reverse-KL-like objectives, including some
adversarial ones, correspond to the right.}
\Description{Two plots of a two-peaked data density. Left: one wide model bump covers both peaks. Right: one narrow model bump sits on the right peak.}
\label{fig:kl}
\end{figure}

This section collects reference material for Sections~1
and~2: the vocabulary
(Table~\ref{tab:glossary}), the input and parameter gradients (Table~\ref{tab:gradients}),
the cost of naive quadrature (Table~\ref{tab:curse}), the
route through the tutorial (Figure~\ref{fig:roadmap}), and the two directions of the KL
divergence (Figure~\ref{fig:kl}). The notation is that of Table~2, with
a few additions: $\z$ and $\h$ are latent variables, with $\h$ for hidden units,
$\mathbf{s}(\x)$ is a learned vector field that need not be a gradient, $p_n$ and $\nu$ are the
noise density and the noise-to-data ratio of NCE, $\beta=1/T$ is the inverse temperature, and
$\sigma_t$ is a noise schedule.

\begin{intuition}
Picture an energy function as terrain over the space of configurations. A well-trained
energy has valleys at data-like configurations and higher ground elsewhere. Learning lowers
the energy at the observed data and raises it where the model places mass without data.
Sampling lets a particle drift downhill under random kicks, so that over a long run it
visits a valley in proportion to the probability mass the valley holds. That mass
depends on the width of the basin as well as its depth, which is why a broad shallow
valley can outweigh a narrow deep one.
\end{intuition}

\begin{intuition}
Equation (3) lowers the energy at real data and raises it at the model's own
samples. At the well-specified maximum-likelihood optimum the model's samples have the same
distribution as the data. In finite or misspecified training, a stationary
gradient need not certify that match. Many difficulties in MCMC-based EBM training trace to
one fact: the negative phase requires sampling from the model, and sampling from an
unnormalized high-dimensional density is hard.
\end{intuition}

\begin{pitfall}
Newcomers frequently read $\Ztheta$ as a normalization detail to be ignored, in the
way a softmax denominator is ignored. The comparison misleads. A softmax denominator
sums a thousand terms and is computed exactly on every forward pass. The partition
function sums over the entire configuration space. Most differences between
energy-based modeling and ordinary supervised learning follow from this one gap.
\end{pitfall}

\subsection{Extended Text for Sections~1 and~2}
The main article condenses the next two passages. The comparison with other generative
families reads in full:

The appeal lies in what the energy view does not demand. Normalizing flows require an
invertible map, and the ones used in practice restrict the architecture so the
Jacobian determinant stays cheap \cite{dinh2017density,papamakarios2021}, with
continuous-time variants trading that restriction for a stochastic trace estimate
\cite{grathwohl2019ffjord}. Autoregressive models factor the density along a chosen
variable ordering \cite{oord2016pixelrnn,uria2016nade}. Variational autoencoders
require an amortized approximate posterior and settle for a bound on the likelihood
\cite{kingma2014auto,rezende2014stochastic}. An energy function requires none of
this. Any neural network mapping a configuration to a real number defines an energy, and a probabilistic reading needs only $\exp(-\Etheta)$ to be integrable, so convolutional networks,
transformers, and equivariant networks all serve
\cite{lecun2007tutorial,du2019igebm,hoover2023energy,gladstone2025ebt,jaini2021equivariant}. The choice is not free once
training begins, since the outcome of maximum likelihood learning turns on how the
Markov chain is implemented rather than on the architecture alone
\cite{nijkamp2020anatomy}, but it is unconstrained by the form of the density.

Table~\ref{tab:coding} gives the evidence behind each cell of the comparison with prior
reviews (Table~1). The columns cover these topics. Foundations: the
Gibbs form, the normalizer, or the energy-based view of learning and inference. Training
methods: any principle for fitting an energy, from margin losses and maximum likelihood to
score matching and NCE. Diffusion bridge: score-based or diffusion models related to
energies. SSL and JEPA: joint-embedding self-supervised learning or JEPA read as energy
shaping. Applications: uses of energy-based models. Open problems: stated open questions.
Practical guidance: when to choose a method, or how to configure it. Full derivations:
the main training identities derived step by step. The coding rule is the one in the
caption of Table~1. Each code rests on the version named in the row, and
the locator names the passage behind the code. A blank records an absence in the version read. A code records coverage of a topic.
The code does not grade depth, and the code does not grade the quality of the synthesis.
A dedicated section in another work therefore does not make the work equivalent to this
tutorial.

{\footnotesize
\setlength{\tabcolsep}{4pt}
\begin{longtable}{@{}L{2.2cm}L{0.65cm}L{10.4cm}@{}}
\caption{Version read, code, and locator for every cell of
Table~1. Codes: $\bullet$ a dedicated section meeting the rule,
$\circ$ paragraph-level treatment or a mention, and blank none in the version read.}
\label{tab:coding}\\
\toprule
Topic & Code & Locator and rationale \\
\midrule
\endfirsthead
\toprule
Topic & Code & Locator and rationale \\
\midrule
\endhead
\bottomrule
\endlastfoot
\multicolumn{3}{@{}p{\linewidth}@{}}{\citet{lecun2007tutorial}. Cited: the archival chapter (MIT Press, 2007,
pp.~191--246). Assessed: the authors' manuscript, version 1.0 of 2006
\citep{lecun2006tutorial}, Sections~1 to~8 in full, at
\url{https://cs.nyu.edu/~yann/2011f-G22-2565-001/diglib/lecun-06.pdf}, because the
publisher's chapter pages refused the session's tools.} \\*
Foundations & $\bullet$ & Secs.~1--2: energy-based inference, the questions a model answers, and the loss functional. \\*
Training methods & $\bullet$ & Sec.~2.2: energy, perceptron, margin, and negative log-likelihood losses. Secs.~5.2--5.4: sufficient conditions on the energy and on the loss functional. \\*
Diffusion bridge &  & none. The work predates diffusion models. \\*
SSL / JEPA & $\circ$ & Sec.~3.4 builds a siamese energy, the distance between two learned mappings, trained on similar and dissimilar pairs. No joint-embedding self-supervised section. \\*
Applications & $\bullet$ & Sec.~7: sequence labeling and structured outputs, with CRFs, max-margin Markov networks, and graph transformer networks. \\*
Open problems & $\bullet$ & Sec.~8, Discussion: open questions on variational methods (8.1), cheaper contrastive losses and a figure of merit (8.2), learning with approximate inference (8.3), and the missing guarantee for contrastive divergence (8.4). \\*
Practical guidance & $\bullet$ & Sec.~5.5: which loss functions are good or bad, judged against the stated conditions. \\*
Full derivations & $\bullet$ & Secs.~2 and~5: each loss is written out and checked against the conditions (5.5.1--5.5.4). \\\addlinespace[4pt]
\multicolumn{3}{@{}p{\linewidth}@{}}{\citet{bengio2009learning}. Cited: Found.\ Trends Mach.\ Learn.\ 2(1), 2009. Assessed:
the preprint marked ``To appear in FTML'', Chapters~1 to~10 in full, at
\url{https://www.cse.unr.edu/~sushil/class/790S/papers/YoshuaBengioLearningDeepArchitectuers.pdf}.} \\*
Foundations & $\bullet$ & Ch.~5: energy-based models and products of experts (5.1), Boltzmann machines (5.2), and RBMs (5.3). \\*
Training methods & $\bullet$ & Secs.~5.1--5.2: the log-likelihood gradient with its positive and negative phases, which Sec.~5.4 approximates by contrastive divergence. Ch.~6 applies the procedure layer by layer. \\*
Diffusion bridge &  & none. The work predates diffusion models. \\*
SSL / JEPA & $\circ$ & Sec.~4.2 describes training on pairs of examples whose representations are pushed toward or away from each other. \\*
Applications & $\circ$ & Sec.~1.1 lists application areas of deep networks, and Sec.~4.5 names character and object recognition. No applications section among the headings. \\*
Open problems & $\bullet$ & Sec.~9.3, Open Questions: a numbered list of open research questions. \\*
Practical guidance & $\bullet$ & Ch.~6, Algorithm~2: the greedy layer-wise procedure, and Sec.~6.2 on stacked autoencoders against deep belief networks. Sec.~5.4: CD-$k$, persistent chains, and monitoring by reconstruction error. \\*
Full derivations & $\bullet$ & Sec.~5.1.1, Eqs.~(19)--(20): the free-energy form of the log-likelihood gradient. Sec.~5.2, Eq.~(26): its positive and negative phases. \\\addlinespace[4pt]
\multicolumn{3}{@{}p{\linewidth}@{}}{\citet{song2021how}. Assessed: arXiv 2101.03288v2 (17 February 2021).} \\*
Foundations & $\bullet$ & Sec.~2: the Gibbs density and its normalizer, with the maximum-likelihood gradient in Sec.~3. \\*
Training methods & $\bullet$ & Secs.~3--6: MCMC maximum likelihood, score matching with denoising and sliced variants, NCE, and other methods including Stein discrepancies and adversarial training. \\*
Diffusion bridge & $\bullet$ & Sec.~4.4: score-based generative models, sampled by annealed Langevin dynamics or reverse diffusion. \\*
SSL / JEPA &  & none. \\*
Applications & $\circ$ & Sec.~1 lists application areas, and Sec.~4.4 names generation results. \\*
Open problems & $\circ$ & no dedicated section. The abstract calls the alternative methods an area of active research. \\*
Practical guidance & $\circ$ & remarks within Sec.~3 (persistent chains, replay buffers), Sec.~4.1 (variance at small noise), and Sec.~5 (choice of the noise distribution). \\*
Full derivations & $\bullet$ & Sec.~3: the gradient of the log-normalizer derived step by step (Eq.~3). Secs.~4--5 state the score-matching and NCE objectives and cite their derivations. \\\addlinespace[4pt]
\multicolumn{3}{@{}p{\linewidth}@{}}{\citet{bondtaylor2021deep}. Cited: IEEE TPAMI 44(11), 2022. Assessed: arXiv
2103.04922v3, because the publisher's version refused the session's tools.} \\*
Foundations & $\bullet$ & Sec.~2 with Sec.~2.1: the energy-based density, Boltzmann machines, and RBMs. \\*
Training methods & $\bullet$ & Sec.~2.2: contrastive divergence (Eq.~2). Sec.~2.3: score matching (Eqs.~6--7). Sec.~2.4.2: NCE (Eq.~10). Sec.~2.5: alternative objectives. \\*
Diffusion bridge & $\bullet$ & Sec.~2.3: score matching and denoising diffusion, with DDPM (2.3.1) and faster sampling (2.3.2). \\*
SSL / JEPA & $\circ$ & Sec.~1 mentions self-supervised learning and contrastive losses that learn an embedding space where similar points lie close. \\*
Applications & $\circ$ & Sec.~2.4 on correcting implicit generative models with an energy. Sec.~8 covers applications by task and names no energy-based model. \\*
Open problems & $\circ$ & limitations within Sec.~2 (slow mixing, slow training, high variance) and Sec.~9's comparison of remaining gaps. No open-problems section. \\*
Practical guidance & $\circ$ & Sec.~2.2 notes replay buffers reset to noise, short-run chains of about 100 steps, and step size and noise tuned independently. No recommended values. \\*
Full derivations & $\circ$ & objectives stated (Eqs.~2, 6, 7, and~10) without intermediate steps. \\\addlinespace[4pt]
\multicolumn{3}{@{}p{\linewidth}@{}}{\citet{huembeli2022physics}. Cited: Quantum Mach.\ Intell.\ 4(1), 2022, whose full
text the session could not open. Assessed: the web version at
\url{https://physicsofebm.github.io}, which names no authors and has unnumbered
sections, so the locators are section titles. The journal abstract states the article
was first written as this interactive online lecture note and recommends the web
version. The two texts were not compared line by line.} \\*
Foundations & $\bullet$ & ``Energy-based models'' and ``The Boltzmann distribution''. \\*
Training methods & $\bullet$ & ``Training'': Hopfield networks (Hebbian learning with unlearning) and Boltzmann machines (contrastive divergence), with positive- and negative-phase update equations. \\*
Diffusion bridge &  & none. \\*
SSL / JEPA &  & none. \\*
Applications & $\circ$ & examples inside other sections: image retrieval with an RBM, quantum wavefunctions, and collaborative filtering. \\*
Open problems & $\bullet$ & ``Outlook: Future Research in Physics and Machine Learning'': computing or sampling the partition function, MCMC methods that break down on frustrated spin glasses, and quantum models. \\*
Practical guidance & $\circ$ & ``Training Boltzmann machines'' advises a small learning rate, and ``Training Hopfield networks'' says when Hebbian learning works best. No settings or method choice. \\*
Full derivations & $\circ$ & update rules given as equations. The log-likelihood gradient is not derived. \\\addlinespace[4pt]
\multicolumn{3}{@{}p{\linewidth}@{}}{\citet{lecun2022path}. Assessed: OpenReview version 0.9.2
(\url{https://openreview.net/pdf?id=BZ5a1r-kVsf}), Secs.~1--8 and the three appendices
in full.} \\*
Foundations & $\bullet$ & Secs.~4.1--4.2: the energy-based framework and latent-variable energies. Sec.~3.1.4: reasoning as energy minimization. \\*
Training methods & $\bullet$ & Sec.~4.3: training energy-based models, contrastive against regularized methods. \\*
Diffusion bridge &  & none. No diffusion, score, or Langevin content. \\*
SSL / JEPA & $\bullet$ & Secs.~4.1 and~4.4--4.6: self-supervised learning, JEPA, training a JEPA with VICReg, and H-JEPA. \\*
Applications & $\circ$ & illustrative examples in Sec.~4.6 (driving, commuting), and Sec.~7.1 on learned world models for control and robotics at paragraph level. No applications section. \\*
Open problems & $\bullet$ & Sec.~8.1, ``What is missing from the Proposed Model?'', with Sec.~8.3.3 on reasoning over discrete actions. \\*
Practical guidance & $\circ$ & Sec.~8.3.3 matches the search method to the action space. The loss appendix notes which losses apply when probability estimates are needed. No settings. \\*
Full derivations & $\circ$ & Sec.~4.3, Eqs.~(6)--(9), and the appendix table of contrastive losses, stated without intermediate steps. \\\addlinespace[4pt]
\multicolumn{3}{@{}p{\linewidth}@{}}{\citet{dawid2023introduction}. Cited: J.\ Stat.\ Mech.\ 2024, 104011.
Assessed: arXiv 2306.02572v1.} \\*
Foundations & $\bullet$ & Sec.~3: energy-based against probabilistic models (3.1) and latent-variable energies (3.2). App.~A: turning energies into probabilities. \\*
Training methods & $\bullet$ & Sec.~4: contrastive methods (4.1), with maximum likelihood as a contrastive special case, and architectural and regularized methods (4.2). \\*
Diffusion bridge &  & none. Score matching appears once, in Sec.~4.2, as a regularizer. \\*
SSL / JEPA & $\bullet$ & Sec.~2.4: self-supervised learning and uncertainty. Sec.~6: JEPA (6.1) and H-JEPA (6.2). \\*
Applications & $\circ$ & Sec.~2.1 surveys applications of machine learning in general. Sec.~5 gives model examples rather than applications. \\*
Open problems & $\circ$ & Sec.~3.1 names uncalibrated energies and uncertainty as challenges, and Sec.~3.2 the capacity of the latent. Sec.~2.2 lists limitations of current machine learning in general. \\*
Practical guidance & $\circ$ & Sec.~4.1 notes that contrastive methods scale badly with dimension, and Sec.~6.1 describes VICReg without settings. \\*
Full derivations & $\circ$ & App.~A. \\\addlinespace[4pt]
\multicolumn{3}{@{}p{\linewidth}@{}}{\citet{ou2024energy}. Cited: Found.\ Trends Signal Process.\ 18(1--2),
2024. Assessed: arXiv 2403.10961v1.} \\*
Foundations & $\bullet$ & Secs.~2.1--2.2: probabilistic graphical models, the Ising model, restricted Boltzmann machines, and neural energies. \\*
Training methods & $\bullet$ & Sec.~2.3: maximum likelihood (Eq.~2.19) with Monte Carlo sampling (2.3.1). Sec.~2.4: NCE. \\*
Diffusion bridge &  & none. Sec.~2.3.5 covers score matching as a training method in one paragraph, without diffusion models. \\*
SSL / JEPA & $\circ$ & Sec.~3.4: energy-based cloze models for masked prediction in text. No joint-embedding methods. \\*
Applications & $\bullet$ & Secs.~3.2--3.3 and Chs.~4--5: language modeling, speech recognition, sequence labeling, controlled text generation, and calibrated language understanding. \\*
Open problems & $\bullet$ & Sec.~6.2: future directions. \\*
Practical guidance & $\circ$ & Sec.~2.4 gives four suggestions for the noise distribution, Table~2.1 lists samplers, and App.~C names toolkits. \\*
Full derivations & $\bullet$ & Sec.~2.3: the maximum-likelihood gradient. Sec.~2.4: the NCE objective and its optimum. \\\addlinespace[4pt]
\multicolumn{3}{@{}p{\linewidth}@{}}{\citet{carbone2025hitchhiker}. Cited: TMLR 2025. Assessed: arXiv 2406.13661v2,
Secs.~1--7 and Apps.~A--B in full.} \\*
Foundations & $\bullet$ & Sec.~2: definition and cross-entropy minimization (2.1). Sec.~5: the Boltzmann-Gibbs ensemble from maximum entropy (Proposition~5.1). \\*
Training methods & $\bullet$ & Sec.~2.1: cross-entropy minimization with the maximum-likelihood gradient. Sec.~4: sampling methods. Sec.~6: sampling-based and sampling-free training methods. \\*
Diffusion bridge & $\bullet$ & Sec.~3.3: diffusion models and score-based diffusion. Sec.~3.5, ``Comparison with EBMs'': the link to energies. \\*
SSL / JEPA &  & none in the text or the appendices. \\*
Applications & $\circ$ & Sec.~3.6 names anomaly detection, molecular graph generation, and protein modeling as suitable uses. No applications section among the headings. \\*
Open problems & $\bullet$ & Sec.~7, ``Conclusion and Open Perspectives'': physics-inspired Monte Carlo, physically informed energies, and energy-based models as physical models of computation. \\*
Practical guidance & $\bullet$ & Sec.~3.6, ``Why (and why not) EBMs in practice'': suitable uses, the training assumption of a computable partition function, and the MCMC cost that favors GANs, diffusion, or flows when fast sampling matters. \\*
Full derivations & $\bullet$ & Sec.~6.1, Eq.~99: the contrastive-divergence gradient rewritten step by step as a Fisher-divergence gradient. Sec.~5: proof of Proposition~5.1. Sec.~2.1 states the maximum-likelihood gradient (Eq.~12). \\\addlinespace[4pt]
\multicolumn{3}{@{}p{\linewidth}@{}}{\citet{dai2026perspective}. Assessed: arXiv 2611.14383v2 (1 December 2026).} \\*
Foundations & $\bullet$ & Secs.~2.1--2.4: energy-based models including Hopfield networks and Boltzmann machines, maximum entropy, composition, and inference. \\*
Training methods & $\bullet$ & Sec.~2.5: maximum likelihood (Eqs.~38--40), score matching (Eqs.~52--55), and NCE. Sec.~2.6: a unified contrastive view, with short chains and persistent CD. \\*
Diffusion bridge & $\bullet$ & Sec.~4.3: diffusion and flow matching, the identity between score and energy (Eqs.~84--85), conservativeness, and the bias of guidance (Eqs.~86--88). \\*
SSL / JEPA & $\bullet$ & Sec.~5: contrastive learning (5.1), word embeddings (5.2), and masked language models (5.3). No JEPA. \\*
Applications & $\bullet$ & Sec.~6: reinforcement learning, planning, and world models. Sec.~7: computation at inference time. \\*
Open problems & $\circ$ & Sec.~8 lists limitations. No list of open problems. \\*
Practical guidance & $\bullet$ & Sec.~8 states when to use maximum likelihood, score matching, and NCE. No sampler settings. \\*
Full derivations & $\bullet$ & Sec.~2.5 derives the maximum-likelihood gradient and the score-matching and NCE objectives. \\\addlinespace[4pt]
\end{longtable}
}

Table~\ref{tab:differentiators} codes the three elements the main article claims in
Section~1.2, for the same ten works and the same versions. The codes
lean toward the rival work whenever the evidence admits two readings. Element (i):
$\bullet$ several model objects, including score fields or representation energies,
kept apart from the training methods and compared on shared axes, $\circ$ an energy
kept apart from its loss or estimator for fewer objects or in prose only. Element (ii):
$\bullet$ each link between energies and diffusion or self-supervised learning labeled
by strength, $\circ$ such links stated or signaled without a grading scheme. Element
(iii): $\bullet$ a passage of recommendations with the conditions under which each one
holds, $\circ$ conditions given for some recommendations only. No work in the versions
read separates a paper's stated settings from its released code. For seven works the version
read differs from the cited version, as Table~\ref{tab:coding} records, so every code
describes the version read. Element (iii) follows a different rule from the column Practical guidance of
Table~1, which records coverage of the topic by a section. \citet{lecun2022path}
therefore has an open circle there and a filled one here, for one passage that states its conditions,
and \citet{bengio2009learning} has the reverse.

{\footnotesize
\setlength{\tabcolsep}{3.5pt}
\begin{longtable}{@{}L{2.3cm}L{3.6cm}L{3.6cm}L{3.6cm}@{}}
\caption{The three claimed elements, coded with a locator for each work in the version
read. (i) model objects kept apart from estimators, (ii) graded links to diffusion and
self-supervised learning, (iii) recommendations with conditions.}
\label{tab:differentiators}\\
\toprule
Work & (i) Objects and estimators & (ii) Graded links & (iii) Conditioned guidance \\
\midrule
\endfirsthead
\toprule
Work & (i) Objects and estimators & (ii) Graded links & (iii) Conditioned guidance \\
\midrule
\endhead
\bottomrule
\endlastfoot
\citet{lecun2007tutorial}, 2006 manuscript & $\circ$ Secs.~1--2 and~5: the energy kept apart from the loss functional, for one conditional energy & $\circ$ Sec.~3.4: a siamese pair energy, with no grade. No diffusion & $\bullet$ Sec.~5.5: each loss judged good or bad against stated conditions \\\addlinespace[2pt]
\citet{bengio2009learning}, preprint & $\circ$ Ch.~5: the RBM energy kept apart from its training by contrastive divergence & $\circ$ Sec.~4.2: pairs pushed together or apart, with no grade. No diffusion & $\circ$ Ch.~6 and Sec.~5.4: procedures, without a condition for each recommendation \\\addlinespace[2pt]
\citet{song2021how} & $\circ$ one object, the unnormalized density, with sections by training method (Secs.~3--6) & $\circ$ Sec.~4.4: score-based models as a consequence of score matching, with no grade. No SSL & $\circ$ conditions in passing, for example NCE works best with noise close to the data (Sec.~5) \\\addlinespace[2pt]
\citet{bondtaylor2021deep}, preprint & $\circ$ Sec.~2: one density object, with training by estimator & $\circ$ Sec.~2.3.1: diffusion ``closely related'', with no grade. Contrastive SSL not linked to EBMs (Sec.~1) & $\circ$ trade-offs with few conditional rules (Sec.~2.4.1) \\\addlinespace[2pt]
\citet{huembeli2022physics}, web edition & $\circ$ Hopfield energies and Boltzmann densities, each with its own training rule & none: no diffusion or SSL link & $\circ$ ``Training Hopfield networks'' says when Hebbian learning works best \\\addlinespace[2pt]
\citet{lecun2022path} & $\circ$ Sec.~4.3: contrastive against regularized training for one latent-variable energy & $\circ$ Secs.~4.1 and~4.4: SSL and JEPA read as energy-based, with no grade. No diffusion & $\bullet$ Sec.~8.3.3: the search method chosen by the structure of the action space \\\addlinespace[2pt]
\citet{dawid2023introduction}, preprint & $\circ$ Secs.~3, 4, and~6 separate probabilistic, energy, latent-variable, and JEPA objects from contrastive and regularized methods, in prose, with no score field & $\circ$ Sec.~6.1: JEPA as an EBM, with no grade. Sec.~3.1 grades probabilistic models a special case of EBMs, inside the EBM family. No diffusion & $\circ$ Secs.~4.2 and~6: regularized methods for high-dimensional data \\\addlinespace[2pt]
\citet{ou2024energy}, preprint & $\circ$ Secs.~2.2--2.4: model examples kept apart from learning principles, for normalized densities only & $\circ$ Sec.~3.4: masked prediction read as energy-based, with no grade. No diffusion & $\circ$ Sec.~2.4: suggestions for the noise distribution of NCE \\\addlinespace[2pt]
\citet{carbone2025hitchhiker}, preprint & $\circ$ Sec.~2: one density object, with sampling-based and sampling-free training (Sec.~6) & $\circ$ the closest rival: Sec.~3.5 signals the strength of each link through conditions, ``by construction'' or ``no direct analogy'', with no grading scheme. No SSL & $\bullet$ Sec.~3.6: when EBMs suit a task, with conditions \\\addlinespace[2pt]
\citet{dai2026perspective} & $\bullet$ App.~A, Table~3: thirty-five methods listed by energy, inference, learning, and treatment of the partition function & $\circ$ Secs.~2.6, 4.3, and~5: links stated with hedges such as ``only in form'', with no grading scheme. No JEPA & $\bullet$ Sec.~8: conditions under which each training principle suits a task \\\addlinespace[2pt]
This tutorial & $\bullet$ Fig.~1, Table~3 & $\bullet$ Tables~4 and~5, Proposition~6.1 & $\bullet$ Tables~7 and~6 \\
\end{longtable}
}

The argument for the hardness of the partition function reads in full:

For discrete $\x\in\{0,1\}^d$ the sum has $2^d$ terms. The count alone proves
nothing, but exact computation of $Z$ for Ising-type pairwise energies is \#P-hard in
the worst case \cite{jerrum1993}. Structure sometimes buys approximate tractability:
for ferromagnetic Ising models a fully polynomial randomized approximation scheme
exists, while for antiferromagnetic models no such scheme exists unless
$\mathrm{RP}=\mathrm{NP}$ \cite{jerrum1993}. These are worst-case statements about
classes of pairwise energies. They do not show that every neural energy is
intractable, and structured exceptions, such as tree-structured models and the
conditionals of restricted Boltzmann machines, remain tractable.

For continuous $\x$ the integral runs over $\R^d$ with $d$ in the thousands or
millions. Grid quadrature at $100$ points per axis costs $100^d$ evaluations, a count
tabulated in Table~\ref{tab:curse}, and for a $28\times 28$ grayscale image the result
is a number with $1568$ zeros. The count of atoms in the observable universe has
roughly $80$. Naive importance sampling becomes impractical too, because the integrand is concentrated on a tiny part of the space. In simple product examples the second moment of the weights, which controls the estimator error, grows exponentially in $d$ unless the proposal matches the target \cite{agapiou2017importance}. The estimators that do work, annealed
importance sampling \cite{neal2001ais} and its reverse \cite{burda2015raise}, succeed
by building a bridge of intermediate distributions between an easy proposal and the
target, a structure related to the noise levels of diffusion models.

One empirical observation eases the problem. For natural images, most of that
volume carries negligible data mass. Image datasets concentrate near a thin, curved
sheet inside pixel space, whose estimated intrinsic dimension is far below the pixel
count \cite{pope2021intrinsic}. \citet{guth2025learning} qualify this picture: with a normalized
energy model of ImageNet-$64$, both log-probability and the dimensionality of local
neighborhoods vary strongly with image content, contrary to a single concentration or
manifold assumption. Methods that explore locally,
starting from data and moving a short distance, spend their budget where the mass
lies. Methods requiring global information about the space, and evaluation of
$\Ztheta$ is exactly such a method, receive no such discount.

\begin{table}[!htbp]
\caption{The field's vocabulary, in operational terms.}
\label{tab:glossary}
\centering
\small
\begin{tabular}{L{3.0cm}L{9.8cm}}
\toprule
Term & Operational meaning \\
\midrule
Energy & the scalar the network outputs, before any normalization \\
Partition function & the sum or integral over all configurations, intractable for most models of interest and exact only for small or structured ones \\
Positive phase & average $\gradtheta\Etheta$ over a minibatch of real data \\
Negative phase & average $\gradtheta\Etheta$ over generated configurations \\
Score & $-\gradx\Etheta$ for an explicit energy. A learned diffusion score need not be such a gradient \\
Free energy & energy after summing out latents, still an energy \\
Langevin step & gradient descent on the input plus Gaussian noise \\
Equilibrium sample & a draw from $\ptheta$ itself \\
Short-run sample & output of a fixed-length chain, distributed as $q_{\btheta,K}$ \\
Finite-step generator & the chain's initialization composed with its $K$ steps \\
Contrastive & any loss with a term pushing some energies up \\
Collapse & the embedding loses variability: one vector for all inputs (complete) or a low-rank subspace (dimensional) \\
MCMC & Markov chain Monte Carlo: sampling by many small random moves \\
Mixing & how fast a Markov chain forgets its starting point \\
Mode & a separate region of high probability \\
Temperature & a divisor of the energy. A low value sharpens the distribution, a high value flattens the distribution \\
Consistent estimator & an estimator which recovers the true parameters as the amount of data grows \\
Conservative field & a vector field equal to the gradient of a scalar function \\
Stochastic differential equation (SDE) & a motion in continuous time in which each short interval adds a small drift and fresh Gaussian noise \\
Ordinary differential equation (ODE) & a motion with a drift and no noise, so the starting point fixes the whole path \\
Probability flow ODE & the ODE which, with the exact score, produces at every time the same distribution as the noising SDE \\
Normalizing flow & an invertible map from simple noise to data with a computable change of volume, which gives an exact likelihood \\
Isoperimetric constant & a number that grows when little probability lies between large parts of a distribution, as between distant modes \\
Annealing & solving a sequence of easier problems ending at the hard one \\
Stop-gradient & treating the output of a network as a constant during backpropagation, so no gradient flows back through it \\
Off-manifold & inputs far from the low-dimensional set the training data concentrate near \\
\bottomrule
\end{tabular}
\end{table}
\begin{table}[!htbp]
\caption{Grid integration with $100$ points per axis. The last column is the number
of energy evaluations required. The table illustrates naive quadrature. It is not a
proof that every normalizer is intractable.}
\label{tab:curse}
\centering
\small
\begin{tabular}{lll}
\toprule
Object & Dimension $d$ & Evaluations $100^d$ \\
\midrule
A single scalar & 1 & $10^{2}$ \\
A point on a map & 2 & $10^{4}$ \\
An RGB pixel & 3 & $10^{6}$ \\
A tiny $8\times8$ patch & 64 & $10^{128}$ \\
An MNIST digit & 784 & $10^{1568}$ \\
A $256^2$ RGB image & 196608 & $10^{393216}$ \\
\bottomrule
\end{tabular}
\end{table}
\clearpage

\section{Historical Development}
\label{sec:s-history}
This section gives the full account condensed in Section~3.

Energy-based modeling in machine learning began as a theory of how networks of simple units could compute
at all, and the old models remain a clean setting for the concepts above.
Figure~4 of the article lays the four decades out as four streams that exchange
ideas.

\textbf{Associative memory.} The 1982 contribution of \citet{hopfield1982} was to
notice that with symmetric weights and no self-connections, asynchronous updates of binary units
never increase the quadratic energy $E(\x) = -\tfrac{1}{2}\x^\top \Wmat \x$, with thresholds at zero (a bias term $-\bm{b}^\top\x$ leaves the argument unchanged), and the network therefore
settles in a local minimum. Memories are stored at minima and recalled by rolling downhill.
Computation \emph{is} energy minimization. Earlier recurrent threshold networks
\cite{amari1972learning,little1974existence} and the general Lyapunov theorem of \citet{cohen1983absolute} bracket the result.

\begin{figure}[!htbp]
\centering
\includegraphics[max width=\linewidth]{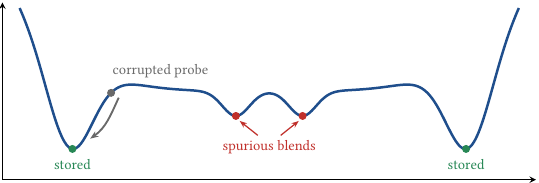}
\caption{Stored and spurious minima of an associative memory. With few stored patterns each
memory receives a wide basin, so a corrupted probe rolls into the right one. Beyond a
threshold the stored minima give way to spurious ones, blends of stored patterns among
them (red), which were never memories and which swallow probes regardless. The
classical capacity for random patterns under Hebbian storage is roughly $0.14d$
\cite{amit1985storing}, close to the
$0.15d$ Hopfield found in simulation \cite{hopfield1982}, and sharpening the
energy raises it
\cite{krotov2016dense,demircigil2017model}.}
\Description{An energy curve with two deep valleys labeled stored at the sides and two shallower valleys labeled spurious blends in the middle. An arrow moves a probe into a stored valley.}
\label{fig:basins}
\end{figure}

With Hebbian storage of random unbiased patterns and the standard retrieval
criterion, the classical network stores about $0.14\,d$ patterns
\cite{amit1985storing} before the minima aligned with the stored patterns disappear.
The figure is specific to those assumptions, not a bound for every associative memory.
Modern work raised capacity, under its own storage and retrieval assumptions, by
sharpening the
energy. Dense associative memories replace the quadratic interaction with
higher-order polynomials \cite{krotov2016dense,krotov2018dense}, exponential
interactions push capacity further \cite{demircigil2017model}, and \citet{ramsauer2021hopfield} showed that one update step of a continuous-state version, with learned projections of its states and stored patterns, matches transformer attention. Hierarchical extensions
\cite{krotov2021hierarchical}, unifying frameworks \cite{millidge2022universal}, and
the Energy Transformer \cite{hoover2023energy}, a transformer-like architecture whose
attention layers are designed to minimize one engineered energy, continue this line.
Figure~\ref{fig:basins} illustrates the capacity limit.
Energy minimization in representation space, which returns as the planning procedure of
JEPA world models (Section~6), is one of the oldest ideas in the field in a new setting.

\textbf{Boltzmann machines.} Hopfield dynamics only descend, so they stop in a nearby
minimum. \citet{ackley1985} added temperature, realizing Gibbs sampling of $p(\x)\propto e^{-E(\x)/T}$, with the closely related harmony theory of \citet{smolensky1986} appearing in the same period. Applying
(3) to the quadratic energy gives the learning rule
$\Delta W_{ij} \propto \langle x_i x_j\rangle_{\mathrm{data}} - \langle x_i
x_j\rangle_{\mathrm{model}}$, Hebbian learning in the positive phase and anti-Hebbian
unlearning in the negative phase. Its practical obstacle, that negative-phase chains
mix far too slowly, shaped the methods that followed.

\begin{figure}[!htbp]
\centering
\includegraphics[max width=\linewidth]{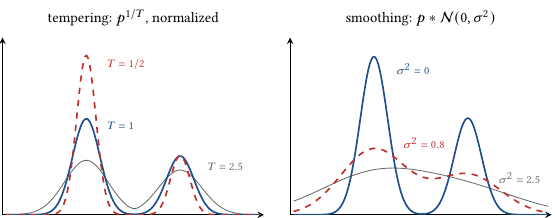}
\caption{Two ways to flatten a target, often confused. Solid blue is the original
density in both panels. Every curve is normalized, and each panel has its own vertical scale. Left: raising the density to a power $1/T$ keeps the mode
locations, changes their sharpness, and in general changes their relative weights.
Right: convolving with Gaussian noise moves mass, can shift and merge the modes, and
eventually leaves a single broad bump. Diffusion models
anneal the right-hand dial \cite{song2019ncsn}. Annealed importance sampling anneals
the left-hand one \cite{neal2001ais}.}
\Description{Two plots of a two-peaked density. Left: tempered versions keep the peak positions and change their heights. Right: smoothed versions shift and merge the peaks.}
\label{fig:temperature}
\end{figure}

A temperature parameter generalizes (1) to
$\ptheta^{(T)}(\x)\propto\exp(-\Etheta(\x)/T)$, and raising the inverse temperature
during sampling recurs throughout this tutorial under three names, with a fourth that
looks the same and is not. Simulated annealing
drives $T\to 0$ to locate minima \cite{kirkpatrick1983annealing}, with convergence
guaranteed only under a logarithmic cooling schedule too slow to run
\cite{geman1984gibbs,hajek1988cooling}. Annealed importance sampling moves an
interpolation parameter from $0$ to $1$ to estimate $Z$ \cite{neal2001ais}.
Tempering couples a ladder of temperatures, either by letting one chain wander along
it \cite{marinari1992tempering} or by swapping states between parallel chains
\cite{hukushima1996exchange,desjardins2010tempered}. Annealed Langevin dynamics for
score models \cite{song2019ncsn} anneals a related but distinct quantity, the width of
added Gaussian noise, and Figure~\ref{fig:temperature} shows that the two dials do
different things. Tempering keeps the stationary points of the density in place but
generally changes how much mass each mode holds, since a mode's weight depends on its
width as well as its height. Smoothing can shift modes and eventually merges them.

\textbf{Restricted Boltzmann machines.} Deleting within-layer connections
\cite{smolensky1986,freund1991unsupervised} has two consequences. The conditionals
factorize, so a whole layer resamples in one matrix multiply, and the free energy
has a closed form, which makes the positive phase exact. Only the negative phase still
needs sampling. Contrastive divergence \cite{hinton2002cd} supplied the famous
shortcut: start the Gibbs chain at the data, run one full step ($k=1$, with $k$ steps in later practice), use the result as the
negative sample. The estimate is biased, and \citet{carreira2005} showed the bias is typically small. Persistent chains \cite{tieleman2008pcd} and parallel tempering \cite{desjardins2010tempered} reduced it, and fast auxiliary weights sped the mixing of persistent chains \cite{tieleman2009fpcd}. The pseudolikelihood of \citet{besag1975} sidesteps sampling entirely by replacing the joint density with a
product of one-dimensional conditionals.

\begin{figure}[!htbp]
\centering
\includegraphics[max width=\linewidth]{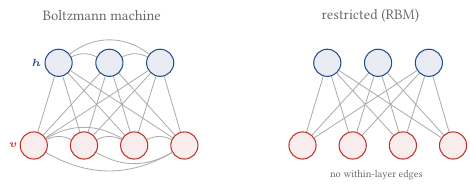}
\caption{Deleting edges makes layers conditionally independent. In a general Boltzmann
machine every unit couples to every other, so the conditional of a layer does not factorize
and Gibbs sampling updates one unit at a time. Removing within-layer edges makes $p(\h\,|\,\vvec)$ a product of
independent Bernoullis, so a whole layer resamples in one matrix multiply, and the free
energy closes in a formula. The partition function stays intractable in both.}
\Description{Two network graphs with a hidden and a visible layer. The Boltzmann machine has edges within and between layers. The restricted machine has edges between layers only.}
\label{fig:rbm}
\end{figure}

Figure~\ref{fig:rbm} shows what the deleted edges buy. The RBM ecosystem grew
accordingly, with exponential-family harmoniums extending the model beyond binary data
\cite{welling2004exponential}, discriminative variants training $p(y\,|\,\vvec)$
directly \cite{larochelle2008classification}, rectified linear hidden units improving
feature quality \cite{nair2010rectified}, and the practical guide of \citet{hinton2012practical} recording the accumulated folklore. That guide was an early
admission that EBM training is as much practice as theory, a theme
Section~8 continues.

Greedy stacking of RBMs produced the deep belief network \cite{hinton2006dbn}, an early
success of deep learning \cite{bengio2009learning}, with convolutional
\cite{lee2009convolutional} and fully undirected \cite{salakhutdinov2009dbm} variants
following. The era's lesson is double-edged. Layerwise energy models demonstrated
that unsupervised objectives find useful hierarchical features, a promise taken up
again by later self-supervised learning. But inference in deep energy models was costly, and
much research moved to directed models.

\textbf{FRAME and image energies.} Computer vision reached maximum-likelihood learning of an energy
by its own route. The FRAME model of \citet{zhu1998frame} (filters, random fields, and maximum entropy) is
the maximum-entropy density over images whose filter responses have prescribed histograms. The
solution has the Gibbs form, with one potential function per filter as its parameters. The likelihood
gradient compares the histograms of the data with those of the model, and a Gibbs sampler, updated
along with the parameters, supplies the model's side. This is (3) for an energy linear
in its parameters. Interest in EBMs returned when convolutional networks replaced the fixed filters. The
generative ConvNet of \citet{xie2016generative} is a hierarchical version of FRAME, and
backpropagation to the input computes the score (4) of any such differentiable energy.

\begin{table}[!htbp]
\caption{Four decades of limitations and responses. Each row lists what a model
added and the limitation it left, under the assumptions stated in the text. Later rows
respond to some of these limitations without removing them in general.}
\label{tab:history}
\centering
\small
\begin{tabular}{L{4.0cm}L{4.1cm}L{4.5cm}}
\toprule
Model & What it added & Residual limitation \\
\midrule
Hopfield \cite{hopfield1982} & energy descent as computation & capacity about $0.14d$ for random patterns, Hebbian storage \cite{amit1985storing}, spurious minima \\
Boltzmann machine \cite{ackley1985} & temperature, the two-phase rule & Gibbs chains mixed too slowly in the reported experiments \\
RBM \cite{smolensky1986,freund1991unsupervised} & bipartite structure, exact free energy & negative phase stays intractable and needs sampling or approximation \\
CD-$k$ \cite{hinton2002cd} & start the chain at the data & biased fixed point \cite{carreira2005} \\
PCD \cite{tieleman2008pcd} & persistent chains across updates & chains lag a moving model \\
DBN \cite{hinton2006dbn} & depth by greedy stacking & joint tuning only by contrastive wake-sleep \\
DBM \cite{salakhutdinov2009dbm} & undirected depth & mean field plus chains, costly and fragile \\
Modern Hopfield \cite{ramsauer2021hopfield} & capacity, link to attention & memory, not density estimation \\
\bottomrule
\end{tabular}
\end{table}
\clearpage

\section{Training: Samplers, Recipes, and Hybrids}
\label{sec:s-training}
\begin{figure}[!htbp]
\centering
\includegraphics[max width=\linewidth]{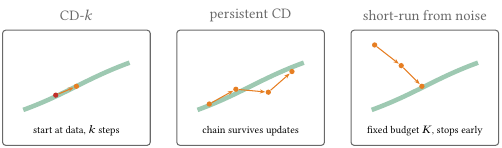}
\caption{Three ways to populate the negative phase on the same energy (green ridge is
the data manifold). Red dots are data, orange dots negatives. Starting at the data
keeps negatives cheap but biases the fixed point \cite{carreira2005}. Keeping chains
alive across updates reduces that bias at the cost of chains that lag a moving model
\cite{tieleman2008pcd}. Starting from noise with a fixed budget gives the
short-run regime of Table~\ref{tab:negphase} \cite{nijkamp2020anatomy}.}
\Description{Three panels with chains near a data ridge: CD-k starts at a data point, persistent CD continues across updates, and a short-run chain starts from noise and stops early.}
\label{fig:negphase}
\end{figure}

These tables and figures extend Section~4: the samplers used inside
training loops (Table~\ref{tab:samplers}), the three ways to populate a negative phase
(Figure~\ref{fig:negphase}) and what each delivers (Table~\ref{tab:negphase}), representative MCMC-trained deep EBMs
(Table~\ref{tab:deepebms}), hybrid designs (Figure~\ref{fig:hybrids}), and the
continuation of the training-toolbox table (Table~\ref{tab:training2}), its
non-probabilistic companion (Table~\ref{tab:compat}), and the matrix of estimation
principles against model objects (Table~\ref{tab:matrix}).

\begin{intuition}
Denoising score matching turns density estimation into the most ordinary of tasks,
cleaning up a corrupted input. The surprise is the identity underneath. The best
possible denoiser equals the noisy input plus $\sigma^2$ times the gradient of the
smoothed log-density, so a network trained only to remove noise has learned which
directions in pixel space lead toward the data.
\end{intuition}

\begin{table}[!htbp]
\caption{What each negative-phase strategy guarantees (middle) and what the cited
image experiments observed (right).}
\label{tab:negphase}
\centering
\small
\begin{tabularx}{\textwidth}{L{2.2cm}YY}
\toprule
Strategy & Guarantee & Reported observation \\
\midrule
CD-$k$ \cite{hinton2002cd} & biased fixed point in general \cite{carreira2005} & bias often small in small RBMs with exact expectations \\
PCD \cite{tieleman2008pcd} & tracks the ML gradient only while chains stay near the current equilibrium, which small updates help but do not ensure. A continuous-time two-scale version has uniform-in-time error bounds to the MLE under dissipativity, smoothness, and ergodicity conditions \cite{valsecchi2025uniform} & chains lag a fast-moving model \cite{tieleman2009fpcd} \\
Short-run \cite{nijkamp2019learning} & a finite-step generator, no equilibrium guarantee & realistic samples, long-run drift \cite{nijkamp2020anatomy} \\
Buffer + noise \cite{du2019igebm} & none in general. ML in the long-chain limit only if the kernel targets the stated density and mixes. More steps leave fixed-step ULA bias and any temperature mismatch in place & results reported stable across the tested step sizes, $L_2$ weights, and buffers above about 10{,}000 samples (App.~A.4), though the authors call training most sensitive to the step size (App.~A.12) \\
Recovery likelihood \cite{gao2021recovery} & conditional ML per noise level, consistent under realizability, identifiability, and accurate conditional sampling & long-run conditional samples stay realistic, needs a noise schedule \\
\bottomrule
\end{tabularx}
\end{table}

\subsection{Extended Text for Section~4}
The main article condenses the following passages on MCMC, deep EBMs, NCE, and amortized
samplers.

Hamiltonian variants
take longer coherent trajectories at higher cost per step \cite{duane1987hybrid}, and
stochastic gradient Langevin dynamics \cite{welling2011langevin} made noisy-gradient
sampling native to minibatch training. Table~\ref{tab:samplers} compares the samplers that appear inside training loops.
The pattern worth noting is that exactness and cost trade against each other, and the
deep-EBM recipes covered here mostly buy speed with bias, for example by skipping the
Metropolis correction.

\citet{xie2016generative} set an early template for deep image EBMs,
with multigrid variants initializing fine scales from coarse ones
\cite{gao2018multigrid}. The IGEBM of \citet{du2019igebm} scaled the recipe
with three stabilizers: a persistent replay buffer of negative samples
occasionally reinitialized from noise, spectral normalization
\cite{miyato2018spectral}, and an $L_2$ penalty on energy magnitudes.

Two recent NCE variants attack the overlap problem of Section~4.3. \citet{yu2025density} integrate an estimated time
score along a conditional probability path between the two densities, and ``noisier'' NCE virtually scales up the noise magnitude so
that the NCE gradient approximately follows the maximum-likelihood gradient
\cite{yu2026noisier}.

The family has also been unified. \citet{ryu2025unified} cast several estimators for unnormalized
models as NCE variants and give finite-sample rates for exponential families under
stated regularity assumptions. Bregman contrastive estimation generalizes the logistic loss of NCE to a Bregman divergence, recovers existing methods as special cases, and derives outlier-robust variants and an optimal noise under robustness constraints \cite{fujii2026bregman}. Learning the normalizer as a free quantity, as NCE does with
$c$, also works outside the classification frame. A self-normalized likelihood bound
with one extra parameter is concave in the parameters of exponential families and is
optimized with samples from a crude proposal \cite{senetaire2025learning}, and a
min-min formulation learns a log-partition network jointly with the energy in
combinatorially large discrete spaces without MCMC \cite{sander2025joint}.

\citet{kim2016deep} train a generator to minimize
$\KL(p_g\|\ptheta)$ with an entropy term fighting collapse, adversarial dynamics
embedding formalizes the coupling as a saddle point \cite{dai2019exponential}, and
later work made the recipe faster and more stable \cite{grathwohl2021nomcmc}. Amortization
helps twice, since training avoids long chains and the trained generator afterward samples
without one. Stein discrepancy methods form a close relative, comparing model
and data through the model's score against a learned critic
\cite{grathwohl2020lsd}.

\begin{figure}[!htbp]
\centering
\includegraphics[max width=\linewidth]{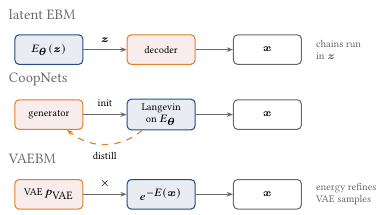}
\caption{Three hybrid designs. An easy-to-sample component
supplies global proposals and a learned energy supplies correction, refinement, or
scoring, as in the latent-space EBM prior \cite{pang2020latent}, CoopNets
\cite{xie2018cooperative}, and VAEBM \cite{xiao2021vaebm}. The energy need not
model the whole distribution from scratch, which reduces the sampling burden that
pure pixel-space EBMs face \cite{xiao2021vaebm}.}
\Description{Three block diagrams: a latent energy feeding a decoder, a generator refined by Langevin steps with a feedback arrow, and a VAE multiplied by an energy term.}
\label{fig:hybrids}
\end{figure}

One pattern recurs across this family: an easy base distribution
multiplied by a learned energy tilt. It appears for text
\cite{deng2020residual,bakhtin2021residual}, including each denoising step of discrete
diffusion language models \cite{xu2025edlm}, for energy corrections of implicit generators
\cite{arbel2021generalized}, for VAE correction \cite{xiao2021vaebm}, and for
latent-space priors \cite{pang2020latent}, where interacting-particle Langevin schemes
now train latent-variable EBMs with convergence guarantees
\cite{marks2026learning,tang2026particle}. In the cited image experiments, placing
the energy in a low-dimensional latent space eased sampling, consistent with mixing
times that grow with the ruggedness and dimension of the target. The gain rests on a
latent geometry in which the target is smoother, which these works report for their
data rather than guarantee. CoopNets alternate the two models, with a generator proposing samples,
the energy refining them by a few Langevin steps, and the generator distilling the
refinement back \cite{xie2018cooperative}. Latent-guided cooperative EBMs add
informative target latents to the joint energy and a cooperative generator for MCMC
initialization, with MCMC run only in data space \cite{geng2026latent}. VAEBM composes a pretrained VAE density with
an energy correction, so the energy only has to model the mismatch between the VAE and
the data \cite{xiao2021vaebm}. Joint training of a VAE with a latent EBM adds amortized
inference \cite{han2020joint}, and the divergence triangle unifies generator, energy,
and inference networks as a symmetric three-way divergence minimization
\cite{han2019divergence}. Figure~\ref{fig:hybrids} lays out the three arrangements.
In these designs the generator supplies fast global structure,
the energy local refinement and scoring, and the latent space easier mixing.

\begin{table}[!htbp]
\caption{Samplers used inside EBM training loops. Cost is per step, counting energy or
score evaluations including proposal evaluations and acceptance tests, with $L$
leapfrog steps for HMC and $M$ replicas for tempering.
Exactness means the chain leaves $\ptheta$ invariant without discretization bias, given
the correction it requires: a Metropolis-Hastings step for MALA, HMC, and
Gibbs-with-gradients, and target-invariant kernels within each replica plus a correct
swap rule for parallel tempering. Exactness concerns the stationary distribution, not
finite-run accuracy, and an exact chain can still mix slowly between separated modes.}
\label{tab:samplers}
\centering
\small
\begin{tabular}{L{3.7cm}L{1.5cm}L{1.4cm}L{5.5cm}}
\toprule
Sampler & Cost & Exact? & Notes \\
\midrule
Gibbs \cite{geman1984gibbs} & 1 per value & yes & exact single-site conditionals for any finite-alphabet energy, one evaluation per candidate value. RBMs add block updates. Says nothing about mixing between distant modes \\
ULA, Eq.~(5) & 1 & no & the default, bias set by $\epsilon$ \\
MALA \cite{roberts1996langevin} & 1{+} & yes & accept-reject fixes bias, convergence need not be geometric \\
HMC \cite{duane1987hybrid,neal2011mcmc} & $L{+}$ & yes & long coherent moves, sensitive to step size and $L$ \\
Parallel tempering \cite{hukushima1996exchange,desjardins2010tempered} & $M$ & yes & chains at different $T$ swap, helps across modes \\
Neural transport \cite{nijkamp2022mcmc} & 1{+} & depends & run the chain where mixing is easy. The transport adds no bias, and exactness depends on the latent-space kernel \\
Gibbs-with-gradients \cite{grathwohl2021oops} & 1{+} & yes & discrete analogue, gradient picks the flip \\
\bottomrule
\end{tabular}
\end{table}
\begin{table*}[!htbp]
\caption{Representative MCMC-trained deep EBMs and their design choices. Buffer means
a persistent replay buffer of negative samples. Steps is the MCMC budget per
parameter update at training time, from the paper unless marked as taken from the
official training command.}
\label{tab:deepebms}
\centering
\footnotesize
\setlength{\tabcolsep}{3pt}
\begin{tabularx}{\textwidth}{L{2.7cm}lL{2.2cm}L{2.2cm}lY}
\toprule
Model & Year & Energy architecture & Negative chain init & Steps & Distinguishing idea \\
\midrule
Generative ConvNet \cite{xie2016generative} & 2016 & ConvNet & persistent, from zero images (data for the CD variant) & 10 (1 for CD) & synthesis by Langevin on a ConvNet score \\
Multigrid EBM \cite{gao2018multigrid} & 2018 & multi-scale ConvNets & coarser-scale sample & 30 per grid (40 on CIFAR-10) & coarse-to-fine chain initialization \\
IGEBM \cite{du2019igebm} & 2019 & ResNet + spectral norm & replay buffer + noise & 60 & buffer, energy regularization, composition \\
Short-run EBM \cite{nijkamp2019learning} & 2019 & ConvNet & uniform noise & 100 & non-convergent MCMC treated as a generator \\
JEM \cite{grathwohl2020jem} & 2020 & WideResNet logits & buffer + noise & 20 & classifier logits read as a joint energy \\
Improved CD \cite{du2021improved} & 2021 & ResNet, multiscale & buffer + augmentation & 40 & missing CD gradient term restored \\
JEM++ \cite{yang2021jempp} & 2021 & WideResNet & informative init & 5--20 & proximal updates, stable hybrid training \\
Neural transport \cite{nijkamp2022mcmc} & 2022 & ConvNet + flow & persistent latent-space chains & 20 (HMC) & mix in the latent space of a flow \\
\bottomrule
\end{tabularx}
\end{table*}
\begin{table*}[!htbp]
\caption{Continuation of Table~3, with the same axes and conventions: objectives that learn the normalizer or a critic, and learned samplers.}
\label{tab:training2}
\centering
\scriptsize
\setlength{\tabcolsep}{2.5pt}
\begin{tabularx}{\textwidth}{L{1.55cm}L{1.55cm}YL{1.6cm}YL{1.45cm}Y}
\toprule
Method & Model object & Objective & Negatives, proposals, or corruption & Guarantee (stated assumptions) & Dominant cost & Typical failure and responses \\
\midrule
Diffusive classification \cite{ouyang2026diffclf}
 & time-indexed density EBMs with learned per-level offsets & cross-entropy for the noise level of a sample, combined with DSM & samples at the other noise levels & the true marginals are a minimizer, unique jointly with DSM (source Props.~1--2, arXiv v2) & $N$ energy evaluations per sample for $N$ levels
 & cost grows with $N$ \\
Learned normalizer \cite{senetaire2025learning,sander2025joint}
 & density EBM plus $\log Z$ as a parameter or network & self-normalized likelihood bound, or min-min objective & samples from a fixed proposal & optimum gives the MLE and $\log Z$ (SNL), concave for exponential families. Min-min recovers the MLE over continuous functions & proposal samples per update
 & depends on proposal quality \\
Pseudo\-likelihood \cite{besag1975} & density EBM, discrete or continuous & product of full conditionals & none & needs exact conditionals & one conditional per variable
 & poor fit of joint structure when conditionals are local \\
Learned Stein \cite{grathwohl2020lsd}
 & density EBM & Stein discrepancy with a learned critic & none (critic) & depends on the critic class & score plus critic updates
 & critic capacity and regularization \\
Learned samplers \cite{kim2016deep,grathwohl2021nomcmc}
 & density EBM plus generator (a mechanism usable with several objectives) & ML with generator negatives, min-max & learned generator & not guaranteed by the procedure, depends on generator fit & generator plus energy updates
 & sampler collapse and min-max instability. Entropy terms mitigate \\
\bottomrule
\end{tabularx}
\end{table*}
\begin{table*}[!htbp]
\caption{Companion to Table~3: non-probabilistic objects on the same
axes, without likelihood language.}
\label{tab:compat}
\centering
\scriptsize
\setlength{\tabcolsep}{2.5pt}
\begin{tabularx}{\textwidth}{L{1.55cm}L{1.6cm}YL{1.6cm}YL{1.45cm}Y}
\toprule
Method & Model object & Objective & Negatives, proposals, or corruption & Guarantee (stated assumptions) & Dominant cost & Typical failure \\
\midrule
Margin / SSVM \cite{taskar2003max,tsochantaridis2005}
 & conditional compatibility & loss-scaled margin between the true output and competing outputs & loss-augmented inference proposes violators \cite{tsochantaridis2005}, or a factored dual covers all outputs \cite{taskar2003max} & no density guarantee. With an exact separation oracle, all margin constraints hold within $\epsilon$ & one inference per update & with approximate inference, outputs never proposed stay unconstrained \\
SPEN / ICNN \cite{belanger2016spen,amos2017icnn}
 & conditional compatibility & structured hinge loss with loss-augmented inference, or task loss through (unrolled) energy minimization & loss-augmented minimizers under the hinge loss, none under the task loss. Inference by minimization & ICNN only: convex inference over a continuous output, not training or rounded discrete outputs & inner minimization per update
 & inference error, nonconvex energies \\
InfoNCE \cite{oord2018cpc,ma2018noise}
 & representation energy, read as a conditional compatibility & candidate-set cross-entropy (12) & sampled or in-batch candidates & equals ranking NCE under a uniform proposal or with $-\log q$ absorbed. Ratio reading needs independent negatives \cite{ma2018noise} & one score per candidate
 & dependent or stale negatives (queues) leave those assumptions \\
JEPA \cite{assran2023ijepa,balestriero2025lejepa}
 & representation objective & representation prediction error, with an anti-collapse mechanism (an EMA target encoder in I-JEPA, an isotropy term in LeJEPA) & masking, augmented views, or actions, no negatives & no density guarantee. LeJEPA's result names the isotropic Gaussian as the best embedding law for the probes the paper studies, which is not a training guarantee & encoder passes on context and target views, plus a predictor where used & collapse without the anti-collapse mechanism \\
\bottomrule
\end{tabularx}
\end{table*}

Table~\ref{tab:matrix} crosses the estimation principles with the four model objects
of Figure~1. The main article gives the compact comparison in
Table~3.

\begin{table*}[!htbp]
\caption{Estimation principle against model object. A cell lists representative methods
and, in brackets, the mechanism supplying negatives, corruptions, or candidates:
M Markov chains, L a learned sampler or generator, N a fixed noise or proposal
distribution, C a corruption of the data, K a candidate set (in-batch, queued, or
enumerated outputs), X exact summation over outputs, I inference by energy minimization,
R a regularizer or architectural device against collapse, and D the data alone. A dash
marks a combination outside the reviewed methods. Notes a to g state what stays
approximate. AIS, RAISE, and bidirectional Monte Carlo estimate $Z$ or a likelihood for
evaluation only (Section~8), so they occupy no row.}
\label{tab:matrix}
\centering
\footnotesize
\setlength{\tabcolsep}{3pt}
\begin{tabular}{L{1.8cm}L{1.7cm}L{2.9cm}L{2.3cm}L{1.7cm}L{2.2cm}}
\toprule
Principle & Role of $Z$ & Density energy & Conditional energy & Score field & Representation energy \\
\midrule
Maximum likelihood$^{a}$ & gradient of $\log Z$ from negative samples & CD, PCD, IGEBM, JEM, Jarzynski-weighted walkers [M], EB-GFN, CoopNets, VAEBM [L], recovery likelihood [C, M] & CRF, softmax classifier, JEM's $p(y|\x)$ term, token prediction in BEiT [X], pixel regression in MAE with a known normalizer & -- & -- \\\addlinespace[3pt]
Fisher divergence$^{b}$ & none & score matching, sliced score matching [D], energy-parameterized diffusion [C] & -- & DSM, NCSN, DDPM, SDE models, flow matching with Gaussian noise [C] & -- \\\addlinespace[3pt]
Classification against noise or candidates$^{c}$ & $\log Z$ learned as a parameter, or none in ranking forms & NCE, telescoping NCE [N], flow-contrastive NCE [L], diffusive classification [C] & ranking NCE, implicit policies [K], residual text EBMs [N] & -- & InfoNCE in CPC, SimCLR, MoCo [K] \\\addlinespace[3pt]
Discrepancies$^{d}$ & none & learned Stein discrepancy [D], energy discrepancy [C] & -- & -- & -- \\\addlinespace[3pt]
Margin and task losses through inference$^{e}$ & none & -- & max-margin Markov networks, SSVM [K, I], SPEN, ICNN, unrolled SPEN, EBT [I] & -- & -- \\\addlinespace[3pt]
Prediction with anti-collapse terms$^{f}$ & none & -- & -- & -- & BYOL, SimSiam, DINO, Barlow Twins, VICReg, I-JEPA, V-JEPA, LeJEPA [R] \\\addlinespace[3pt]
Variational bound$^{g}$ & a lower bound on a log-likelihood & -- & -- & the DDPM bound before reweighting [C] & Var-JEPA [D] \\
\bottomrule
\end{tabular}
\begin{flushleft}
\footnotesize
$^{a}$Finite chains bias the gradient, and short chains train a finite-step generator
(Section~4.1). The sum over outputs is exact for CRFs on chains and trees.
$^{b}$Weak signal for mode weights. Denoising estimates the score of the corrupted
density, not of the data. $^{c}$The noise or candidate distribution decides where the
ratio is learned. Ranking NCE is consistent at every fixed number of negatives under
the stated model, proposal, independence, and regularity assumptions, and the number of
negatives affects statistical efficiency. Its objective differs from full-softmax
maximum likelihood. $^{d}$The
energy-discrepancy loss with finitely many negatives is biased, and finite-sample results
for neural energies are absent. $^{e}$No probability, and loss-augmented inference is
approximate on loopy graphs and continuous outputs. $^{f}$No density, and a noncollapsed
encoder is guaranteed only for specific regularizers under stated assumptions. $^{g}$The
training loss ignores the bound's gap.
\end{flushleft}
\end{table*}
\clearpage

\section{Generative Families, Adversarial Links, and Diffusion Engineering}
\label{sec:s-families}
This section gives the full comparison condensed at the end of
Section~5 (Table~\ref{tab:families}), the adversarial connection of
Section~4.4, and the diffusion engineering omitted from
Section~5.

\begin{intuition}
Section~5 replaces one hard sampling problem with a sequence of easier
ones. Two classical difficulties, ill-posed scores away from the data and slow mixing
between modes, concern one sharp energy surface. The same move appears in annealed importance sampling
\cite{neal2001ais}, in parallel tempering \cite{hukushima1996exchange,desjardins2010tempered}, in
telescoping NCE \cite{rhodes2020telescoping}, in multigrid ConvNets
\cite{gao2018multigrid}, and in diffusion.
\end{intuition}

Flows, VAEs, autoregressive models, and diffusion
models represent $-\log p$, or a bound on it, in a form chosen for tractability, and in
that limited sense each defines an energy. This does not mean every family learns or
minimizes an explicit scalar energy. A GAN need not expose a density: its generator's
distribution can be singular with respect to Lebesgue measure, and a diffusion model
learns a vector field. Flows engineer an energy whose $Z$ is known, paying with
invertibility and dimension preservation, which is one reason they also serve as noise
distributions and transport maps for EBMs \cite{gao2020flowcontrastive,nijkamp2022mcmc}.
VAEs pay with an inference network and a variational gap, and VAE samples are often
blurry in image experiments \cite{xiao2021vaebm}. GANs replace likelihood with a game,
gaining one-pass sampling, giving up an explicit density, and often showing mode
dropping \cite{arjovsky2017wasserstein}. Autoregressive models
factor the energy additively over prefixes. In function space this costs no
expressivity. \citet{blondel2026autoregressive} show that next-token logits and sequence-level energies
are in bijection through a soft Bellman recursion, so every sequence-level energy has
an autoregressive counterpart whose logits carry the lookahead, and maximum-likelihood
fitting over the two function classes reaches the same minima. What remains is learning those logits with a finite
network, which motivates residual sequence energies (Section~7).
Table~\ref{tab:families} states the comparison in structural terms. The families differ in
where the cost of normalization falls: on the architecture for flows, on an inference
network and a bound for VAEs, on an adversarial game without a density for GANs, on $d$
sequential sampling steps for autoregressive models, on many noise levels for diffusion, and
on MCMC or a surrogate objective for EBMs.

\begin{table*}[!htbp]
\caption{Generative families compared by structural capability. Each row names a
standard subclass. Entries are not quality rankings: sample quality and mode coverage
depend on architecture, budget, and data. Costs are representative and use different
units: a forward pass, a forward plus input-backward pass, an ODE solve, or a score
evaluation.}
\label{tab:families}
\centering
\footnotesize
\setlength{\tabcolsep}{4pt}
\begin{tabular}{L{1.80cm}L{2.09cm}L{2.16cm}L{2.09cm}L{0.94cm}L{2.60cm}}
\toprule
Family & Likelihood & Architecture restriction & Sampling cost & Latent space & Energy view \\
\midrule
EBM, MCMC-trained \cite{du2019igebm} & unnormalized, $Z$ estimated & no invertibility or ordering constraint. $e^{-E}$ integrable and, for Langevin, $E$ differentiable in $\x$ & $K$ forward plus input-backward passes & optional & the energy is the model \\
Finite-depth (discrete-time) flow \cite{dinh2017density} & exact & invertible, dimension-preserving, tractable Jacobian & 1 inverse pass & bijective & engineered tractable $Z$ \\
Continuous-time flow \cite{chen2018neural,grathwohl2019ffjord} & exact up to ODE-solver and trace-estimation error & invertible ODE flow & one ODE solve, many network evaluations & bijective & engineered tractable $Z$ \\
VAE \cite{kingma2014auto} & lower bound & encoder plus decoder & 1 decoder pass & yes & free-energy bound \\
GAN \cite{goodfellow2014generative} & none, the distribution can be singular & none & 1 generator pass & yes & critic, with the generator density, can be read as an energy \cite{zhao2017ebgan,che2020residual} \\
Autoregressive \cite{oord2016pixelrnn} & exact & variable ordering & $d$ sequential passes & no & prefix-additive energy, in bijection with sequence-level EBMs in function space \cite{blondel2026autoregressive} \\
Diffusion \cite{ho2020ddpm,song2021sde} & variational bound (DDPM) or likelihood of the induced probability-flow ODE, computed numerically & none & many score evaluations for ancestral sampling, as few as 4 after distillation \cite{salimans2022progressive} & optional \cite{rombach2022high} & vector score. Conservative if parameterized as $-\gradx E$, a probabilistic energy only if also normalizable \\
\bottomrule
\end{tabular}
\end{table*}

GANs connect to energies in three ways. Energy-based GANs read the
discriminator as an energy \cite{zhao2017ebgan}, Wasserstein critics are energy-like
potentials with Lipschitz control \cite{arjovsky2017wasserstein}, and \citet{che2020residual} showed that a trained GAN implicitly defines an EBM in latent space whose Langevin
sampling improves generation, which they summarize in the claim that a GAN is
secretly an EBM.

Diffusion training also benefited from schedule and weighting refinements. Improved schedule design followed
\cite{song2020improved,karras2022elucidating}. Refinements include cosine schedules and learned reverse variances
\cite{nichol2021improved} and a principled treatment of the weighting
\cite{kingma2021variational}.

Fast solvers for the probability-flow ODE of Section~5
\cite{lu2022dpmsolver,karras2022elucidating}, non-Markovian samplers
\cite{song2021denoising}, and distillation into few-step generators
\cite{salimans2022progressive} all cut the number of sampling steps. Guidance is energy composition in practice:
classifier guidance adds
$\gamma\gradx\log p(y|\x_t)$ to the score \cite{dhariwal2021diffusion} and
classifier-free guidance extrapolates from an unconditional score through a conditional one
\cite{ho2022classifier}. Latent diffusion moves the apparatus into an autoencoder's
latent space \cite{rombach2022high}.

Several works keep an explicit energy inside this apparatus. \citet{thornton2025composition} find
energy-parameterized diffusion harder to train and distill an energy from a pretrained model.
Energy matching learns one time-independent scalar field that transports samples along
optimal-transport paths far from the data and defines a Boltzmann distribution near the data, with
an FID of $3.34$ on CIFAR-10 \cite{balcerak2025energy}. Diffusive classification learns energies
across noise levels with a classification loss and reduces the mode-weight weakness of score
matching \cite{ouyang2026diffclf}.
\clearpage

\section{Self-Supervised Learning: Mechanisms}
\label{sec:s-ssl}
\begin{figure}[!htbp]
\centering
\includegraphics[max width=\linewidth]{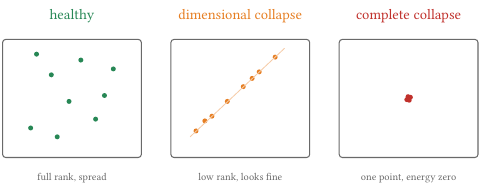}
\caption{Three states of an embedding: healthy, dimensional collapse
\cite{jing2022dimensional}, and complete collapse. The diagnostics are in the text.
The mechanisms in Table~5 aim to keep the encoder in the
left panel.}
\Description{Three square panels of points: healthy spread, points on a line, and all points at one spot.}
\label{fig:collapse}
\end{figure}

\begin{figure*}[!htbp]
\centering
\includegraphics[max width=\linewidth]{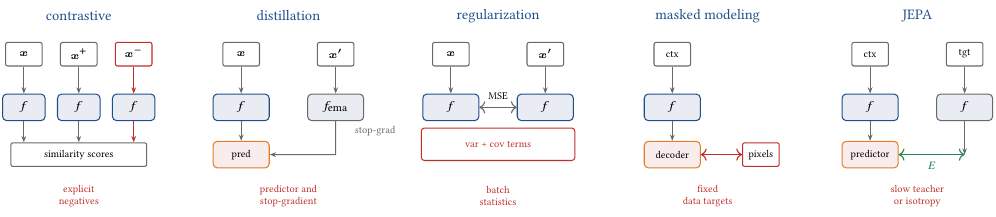}
\caption{Five families of self-supervised objectives. Each family lowers an energy on
compatible pairs, which plays the role of the positive
phase of (3). The red labels name the mechanism against collapse
(Table~5 grades each
correspondence): explicit negatives, which benefit from large batches
\cite{chen2020simclr}, architectural asymmetry with a stop-gradient
\cite{grill2020byol,chen2021simsiam}, a statistical penalty computed on the batch
\cite{bardes2022vicreg,zbontar2021barlow}, fixed data targets in masked modeling
\cite{he2022mae}, and, for joint-embedding prediction, a slowly updated teacher
\cite{assran2023ijepa} or an isotropy term \cite{balestriero2025lejepa}.}
\Description{Five block diagrams for contrastive, distillation, regularization, masked modeling, and JEPA methods, each with its encoders and, in red, its mechanism against collapse.}
\label{fig:sslarch}
\end{figure*}

These floats extend Section~6: the JEPA constructions compared by
mechanism (Table~\ref{tab:jepa}), the three states of an embedding
(Figure~\ref{fig:collapse}), and the five families of joint-embedding objectives
(Figure~\ref{fig:sslarch}).

\begin{intuition}
Section~4 was about the negative phase in probability
space, which needs the model's own samples. The methods of Section~6 need no
such samples. A batch of other images, a variance floor, or an isotropy prior keeps the
energy from going flat, because the goal is a useful geometry and not a calibrated
density.
\end{intuition}

Among contrastive losses, the spectral contrastive loss comes with provable guarantees
\cite{haochen2021provable}.

\subsection{Extended Text for Section~6}
The main article condenses the JEPA instances and the mechanism comparison. They read in
full:

I-JEPA instantiates the program for images \cite{assran2023ijepa}, with an
exponential-moving-average target encoder and a predictor standing in for the
regularizer, and V-JEPA extends it to video \cite{bardes2024vjepa}. V-JEPA~2 pretrains
on over a million hours of internet video, then post-trains an action-conditioned
predictor on a small amount of robot interaction data and uses it to plan toward image
goals zero-shot \cite{assran2025vjepa2}. The planning result therefore rests on robot
data as well as on video pretraining. V-JEPA~2.1 adds a dense predictive loss over
visible and masked tokens and deep self-supervision across encoder layers, improving
dense features and robot grasping over the action-conditioned V-JEPA~2 model
\cite{murlabadia2026vjepa21}. LeJEPA derives an objective without the usual heuristics
from a characterization of the optimal embedding distribution
\cite{balestriero2025lejepa}. \citet{klindt2026lejepa} give conditions under which a LeJEPA
latent recovers the generative factors up to an orthogonal transform. The result assumes a stationary latent
process with additive noise and a Gaussian latent law, and it does not by itself cover
arbitrary video or long-horizon control. The authors report a Lean~4 formalization of
their theorems from stated axioms. A companion analysis argues
that, under assumptions on the data and augmentation structure and with a
Jacobian-based estimator, the anti-collapse term of a JEPA estimates the data density
\cite{balestriero2025gaussian}. The assumptions matter: an encoder that discards a
nuisance variable produces the same Gaussian embedding for many input densities, so the
embedding alone cannot identify the full input density.

Table~\ref{tab:jepa} compares the cited JEPA constructions at the level of mechanism.
In the I-JEPA \cite{assran2023ijepa}, V-JEPA \cite{bardes2024vjepa}, and V-JEPA~2 \cite{assran2025vjepa2} implementations the predictor is deterministic given positional mask tokens or actions. LeJEPA \cite{balestriero2025lejepa} needs no predictor. None of the four introduces the optional latent $\z$ of (13). Var-JEPA is the
exception among the works cited here. The constructions still learn different objects. I-JEPA and
V-JEPA regress target-encoder features of masked regions, V-JEPA~2-AC learns
action-conditioned dynamics on a frozen encoder and plans by minimizing a distance to a
goal embedding, and LeJEPA replaces the EMA teacher with a distributional constraint.
Their conclusions also differ in kind: the planning results are empirical, LeJEPA's
optimality of the isotropic Gaussian and the identifiability result are special-case
theory under stated assumptions, and the energy reading of all of them is
interpretive.

\begin{table*}[!htbp]
\caption{JEPA-family constructions compared by mechanism. Entries come from the cited
papers. Data scale and evaluation differ across rows, so the table supports no
performance ranking.}
\label{tab:jepa}
\centering
\footnotesize
\setlength{\tabcolsep}{4pt}
\begin{tabular}{L{1.69cm}L{1.69cm}L{2.50cm}L{1.25cm}L{2.64cm}L{1.91cm}}
\toprule
Method & Data & Target & Loss & Anti-collapse & Conditioning \\
\midrule
I-JEPA \cite{assran2023ijepa} & images & target-encoder features of masked target blocks & $L_2$ & EMA target encoder, stop-gradient & positional mask tokens \\
V-JEPA \cite{bardes2024vjepa} & about 2M videos & target-encoder features of masked spatiotemporal regions & $L_1$ & EMA target encoder, stop-gradient & positional mask tokens \\
V-JEPA~2 \cite{assran2025vjepa2} & over 1M hours of video & as V-JEPA, at larger scale & $L_1$ & EMA target encoder, stop-gradient & positional mask tokens \\
V-JEPA~2-AC \cite{assran2025vjepa2} & robot interaction video, frozen V-JEPA~2 encoder & next-state representation & $L_1$ & frozen target encoder & actions, and planning minimizes the $L_1$ distance to a goal embedding over action sequences \\
LeJEPA \cite{balestriero2025lejepa} & images & predictive loss between views & predictive plus SIGReg & SIGReg: random one-dimensional projections matched to a standard Gaussian by a characteristic-function test, which constrains whole marginals, not only covariance. No stop-gradient or teacher & views \\
\bottomrule
\end{tabular}
\end{table*}
\clearpage

\section{Applications}
\label{sec:s-apps}
This section gives the full structured-prediction, text, and scientific-applications
paragraphs condensed in Section~7, and the applications table (Table~\ref{tab:applications}).

\textbf{Science.} Molecules, proteins, and crystals are governed by actual physical
energies and constrained by exact symmetries, and an energy network can be made exactly invariant to rotations,
translations, and permutations, and its gradient, the force-like score, then
transforms equivariantly. Translation invariance on absolute coordinates leaves $Z$
infinite unless the center of mass or another gauge is fixed, and a learned statistical
energy is not a physical potential with calibrated units.
E($n$)-equivariant graph networks supply the ingredient \cite{satorras2021en},
equivariant diffusion generates molecules directly in 3D \cite{hoogeboom2022equivariant}, and
GraphEBM composes property constraints by energy addition \cite{liu2021graphebm}.
Protein design gives the clearest examples, although most are adjacent systems rather
than explicit EBMs. Structure-conditioned sequence models supply
compatibility \cite{ingraham2019protein}, AlphaFold supplies learned geometric compatibility
without an explicit energy \cite{jumper2021highly}, and RFdiffusion designs de novo backbones
and functional binders that succeed experimentally \cite{watson2023novo}.

\textbf{Structured prediction and reasoning.} Conditional random fields buy an
exactly computable normalizer when the graph is a chain or a tree, or has bounded
treewidth, and the local state spaces are finite and small enough for exact
sum-product messages. They fall back on approximate inference, such as Gibbs sampling or belief propagation, on loopy graphs \cite{sutton2012introduction}. Margin methods train the energy to separate truth from
competitors when even approximate normalization is unattractive
\cite{taskar2003max,tsochantaridis2005}. Structured prediction energy networks
replace the factorized energy with a neural network and perform inference by gradient
descent \cite{belanger2016spen,belanger2017end}, while input-convex networks make
inference over a continuous output a convex program with global optimality for that
inference problem \cite{amos2017icnn}. The guarantee covers neither training of the
network nor discrete outputs recovered by rounding a relaxation. \citet{du2022reasoning} reframe the unrolled minimization itself as reasoning, with harder instances receiving
more descent steps. Energy-Based Transformers extend this to language modeling: each prediction is an energy minimization, so the amount of inference-time
compute becomes adjustable \cite{gladstone2025ebt}. NRGPT recasts
the inference step of a GPT as exploration of an energy landscape over tokens and
proves that the exploration becomes gradient descent under stated conditions
\cite{dehmamy2026nrgpt}. The learned
energy acts as a compatibility score for ranking and refinement. It is not a calibrated
probability of correctness, and further descent on the learned energy can worsen the
task output, so a claim that an energy verifies a prediction needs task-level
evaluation of the kind being claimed: ranking, error prediction, selective prediction,
or formal certification.

\textbf{Control and composition.} Soft actor-critic made maximum-entropy reinforcement learning
practical with a restricted policy family \cite{haarnoja2018soft}. Diffusion planners denoise whole
trajectories with rewards acting as guidance energies \cite{janner2022planning}. The components of a
composition can also be learned without supervision \cite{du2021unsupervised}.

\textbf{Discrete data and text.} Native discrete configurations have no input
gradient to descend. Three constructions work around this: energy differences between
neighboring configurations, gradients through a continuous extension used only to
propose moves, and continuous relaxations, the last of which biases the target. Residual energies tilt a strong
autoregressive language model globally, $\ptheta(\x) \propto p_{\mathrm{LM}}(\x)
e^{-\Etheta(\x)}$, letting the energy express whole-sequence coherence that
locally normalized prefix models capture poorly
\cite{deng2020residual,bakhtin2021residual}. The residual energy is a modeling and
computational choice over a strong base model, not a remedy for a representational
impossibility, and the bijection of \citet{blondel2026autoregressive} makes that point exact in function space. Training by NCE with the language model itself as noise keeps the noise
close to the data. Energy-based diffusion language models apply the same residual tilt
at each step of a discrete diffusion sampler, with the energy taken from a pretrained
autoregressive model or fitted by NCE \cite{xu2025edlm}. For discrete EBMs proper,
Gibbs-with-gradients recovers gradient guidance by Taylor-expanding the energy
difference for single-bit flips \cite{grathwohl2021oops}, and discrete diffusion
completes the bridge with structured corruption over categorical states
\cite{austin2021structured,lou2024discrete}.

\begin{intuition}
A feedforward network computes a fixed number of operations regardless of how hard the
question is. An energy model can spend longer on a harder question when it is paired
with an adaptive stopping rule, because inference is minimization. This structural
difference is one reason associative memory, structured prediction, planning, and
inference-time reasoning end up in the same mathematical frame.
\end{intuition}

\begin{table}[!htbp]
\caption{Selected scientific and structured-domain applications. GraphEBM and the
normalized imaging model are explicit EBMs. The others are adjacent systems that use
an ingredient discussed in this tutorial.}
\label{tab:applications}
\centering
\small
\begin{tabular}{L{2.9cm}L{4.4cm}L{3.5cm}L{1.3cm}}
\toprule
Domain & Method & Ingredient used & Relation \\
\midrule
Molecular graphs & GraphEBM \cite{liu2021graphebm} & invariant energy, composition & direct \\
3D molecules & Symmetry-adapted \cite{gebauer2019symmetry} & rotational symmetry, autoregressive & adjacent \\
3D molecules & EDM \cite{hoogeboom2022equivariant} & equivariant score & adjacent \\
Geometry backbone & EGNN \cite{satorras2021en} & equivariant network backbone & adjacent \\
Protein sequences & Graph design \cite{ingraham2019protein} & structure-conditioned sequence model & adjacent \\
Protein structure & AlphaFold \cite{jumper2021highly} & learned geometric compatibility & adjacent \\
Protein design & RFdiffusion \cite{watson2023novo} & diffusion over backbones & adjacent \\
Imaging inverse problems & Normalized EBM \cite{zilberstein2026normalized} & normalized prior and posterior energies & direct \\
\bottomrule
\end{tabular}
\end{table}
\clearpage

\section{Practice: Detection, Evaluation, and Configuration}
\label{sec:s-practice}
\begin{figure}[!htbp]
\centering
\includegraphics[max width=\linewidth]{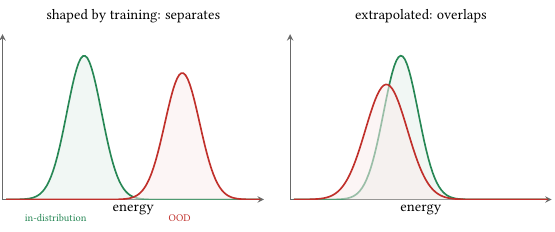}
\caption{Two schematic outcomes for energies of in-distribution (green) and
out-of-distribution (red) inputs, not measured data. Left: training raised the energy where
the anomalies lie, so the histograms separate and a threshold works. Right: the anomalies lie
far from every region the training signal reached, their energies are whatever the network
extrapolates, and the histograms overlap. Deep likelihood models show a related failure, with
higher likelihood for some out-of-distribution datasets than for their own training data
\cite{nalisnick2019deep}.}
\Description{Two pairs of schematic histograms. Left: in-distribution and out-of-distribution energies are separated. Right: they overlap.}
\label{fig:ood}
\end{figure}

\begin{figure}[!htbp]
\centering
\includegraphics[max width=\linewidth]{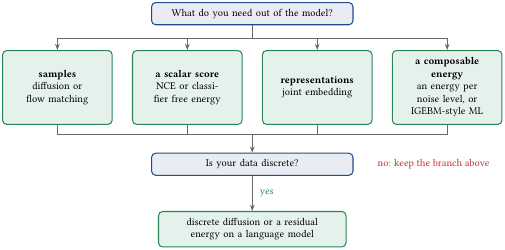}
\caption{The objective follows from the deliverable. Branches correspond to diffusion or flow matching
\cite{ho2020ddpm,lipman2023flow}, NCE or a classifier free energy
\cite{gutmann2010nce,liu2020energy}, joint-embedding objectives
\cite{chen2020simclr,assran2023ijepa}, energies learned per noise level
\cite{gao2021recovery,du2023reduce} or by IGEBM-style maximum likelihood
\cite{du2019igebm}, and discrete diffusion or residual energies
\cite{lou2024discrete,deng2020residual}. The branches follow Table~7.}
\Description{Decision tree. The first question asks what the model must provide: samples, a scalar score, representations, or a composable surface. The second asks whether the data are discrete.}
\label{fig:decision}
\end{figure}

This section holds the reference material for Section~8: OOD
histograms (Figure~\ref{fig:ood}), population constraints against effective coverage
(Table~\ref{tab:support}), the evaluation toolbox (Table~\ref{tab:evaluation}),
reporting templates (Table~\ref{tab:protocols}), the decision diagram
(Figure~\ref{fig:decision}), starting settings (Table~\ref{tab:hyperparams}), the
configuration cards (Table~\ref{tab:cards}), the evidence table
(Table~\ref{tab:evidence}), troubleshooting (Table~\ref{tab:trouble}), and the
limitations table (Table~\ref{tab:flaws}).

\begin{pitfall}
Reporting an AUROC on one near-distribution pair, say CIFAR-10 against CIFAR-100, and
presenting it as evidence the energy is globally calibrated. The first claim does not
support the second. A model can separate those datasets perfectly while assigning very low
energy to uniform noise, to adversarially constructed inputs, and to samples from an
unrelated modality. Each shift family warrants explicit testing, reported as in
Table~\ref{tab:protocols}.
\end{pitfall}

For Langevin training, five settings shape outcomes: step size, chain budget, noise
magnitude, buffer reinitialization rate, and energy regularization.
Table~\ref{tab:hyperparams} gives starting points with sources. They are a place to
begin rather than a recipe. The settings interact, since drift and noise together set
the effective temperature and chain length sets how far samples move, so they are
better varied jointly than one at a time. Table~\ref{tab:cards} gives three
source-specific configurations, reconstructed from the cited sources with a locator
for each field and with values marked where the text we read does not state them.
Each card separates paper values from those of the official code, since the two differ
for all three recipes. For score-based
training, the noise schedule endpoints and the loss weighting are among the settings that
matter most \cite{song2020improved,kingma2021variational,karras2022elucidating}. For
self-supervised learning, the anti-collapse hyperparameters, such as the temperature, the batch size, and the loss coefficients, strongly affect results \cite{chen2020simclr,grill2020byol,bardes2022vicreg}.

\begin{table}[!htbp]
\caption{Population constraints versus effective finite-sample coverage. The right
column marks where energy values are weakly supported in practice, which matters for
anomaly scoring, composition, and verification.}
\label{tab:support}
\centering
\small
\begin{tabular}{L{3.4cm}L{4.5cm}L{4.7cm}}
\toprule
Objective & Population constraint & Effective coverage in practice \\
\midrule
MCMC ML \cite{du2019igebm} & all of space, since model mass anywhere is penalized & near data and wherever chains actually go \\
Score matching \cite{hyvarinen2005} & gradients wherever $\pdata>0$ & near observed data points \\
Denoising SM \cite{vincent2011connection} & all of $\R^d$ for $\sigma>0$ & within a few $\sigma$ of data, weak beyond the largest scale \\
NCE \cite{gutmann2010nce} & where data or noise has mass, including noise-only regions & where noise samples land, ratio best where both overlap \\
Margin \cite{tsochantaridis2005} & ordering of true outputs against all outputs, enforced through found violators & outputs the oracle proposed, and all others within $\epsilon$ on training inputs only when the oracle is exact \\
SSL energies \cite{bardes2022vicreg} & pairs of augmented views and batch statistics & inputs resembling the training views \\
\bottomrule
\end{tabular}
\end{table}
\begin{table*}[!htbp]
\caption{Evaluation methods for energy-based and related models, grouped by target:
likelihood, score-based fit, sample fidelity and coverage, and representation quality.
Each row measures something narrower than overall model quality.}
\label{tab:evaluation}
\centering
\footnotesize
\setlength{\tabcolsep}{5pt}
\begin{tabular}{L{2.38cm}L{3.04cm}L{2.96cm}L{3.94cm}}
\toprule
Method & Measures & Strengths & Limitations \\
\midrule
AIS \cite{neal2001ais} & $Z$ without bias, so $\log Z$ from below in expectation and log-likelihood overestimated in expectation & principled, asymptotically exact & needs invariant transitions and a valid initial draw, many chains, schedule-sensitive \\
RAISE \cite{burda2015raise} & log-likelihood of a finite-chain annealing model, stochastic lower bound & conservative for that model & not a bound on the equilibrium MRF likelihood, nor on $\log Z$ for arbitrary EBMs \\
BDMC \cite{grosse2015sandwiching} & marginal-likelihood sandwich & brackets the value & needs an exact posterior draw (simulated data are one way) and valid forward and reverse runs \\
Held-out SM / learned Stein \cite{hyvarinen2005,grathwohl2020lsd} & Fisher or Stein discrepancy to data, no $Z$ needed & compares unnormalized models & regularity assumptions, weak on mode weights, critic dependence \\
Decoder-based AIS \cite{wu2017quantitative} & likelihood of decoder models & tests existing estimators and bounds & specific to latent-variable decoders \\
Inception Score \cite{salimans2016improved} & sample quality and diversity proxy & cheap, one number & gameable, ignores coverage of $\pdata$ \\
FID \cite{heusel2017gans} & feature-distribution distance & sensitive to image distortions and to contamination with other data & Gaussian assumption, feature-extractor bias \\
Linear probe / rank \cite{garrido2023rankme} & representation quality and collapse & directly relevant for SSL & depends on the downstream task \\
\bottomrule
\end{tabular}
\end{table*}
\begin{table*}[!htbp]
\caption{Reporting templates for four common claims. A template fixes what two
readers must hold constant to measure the same quantities on the same splits, and
names the controlled failure each reported metric can miss.}
\label{tab:protocols}
\centering
\footnotesize
\setlength{\tabcolsep}{4pt}
\begin{tabular}{L{1.72cm}L{3.43cm}L{4.05cm}L{3.12cm}}
\toprule
Claim & Hold fixed & Report & What it can miss \\
\midrule
Generation or density & data split, preprocessing and dequantization, model capacity, training and evaluation chain budgets, drift, noise, and the temperature proxy & a likelihood estimate with its method (AIS schedule, number of chains, seeds) or a held-out score or Stein loss under a common corruption convention. FID or IS with sample count and feature extractor. A target-fidelity test on a tractable target whenever equilibrium sampling is claimed. Spread across seeds & FID cannot certify density. AIS overestimates log-likelihood in expectation. Score losses respond weakly to mode weights \\
OOD detection & in-distribution classifier and data, auxiliary outlier set (or none), data used to set thresholds & in-distribution accuracy. AUROC, AUPR, and false-positive rate at a stated recall, per shift family (semantic, covariate). Spread across seeds & one shift pair does not establish detection under other shifts. Classification loss does not identify the level of the classifier energy \\
Selective prediction & classifier, abstention score, held-out data used to choose the threshold & risk-coverage curve, error at stated coverages, the threshold-selection data, and uncertainty across seeds or resamples \cite{geifman2019selectivenet}. Calibration of the stated correctness event whenever a probability is claimed & AUROC and AUPR do not describe the errors kept after abstention. A threshold chosen on test data overstates performance \\
Representation learning & pretraining data, architecture, augmentations, probe protocol & linear or attentive probe accuracy, effective rank, per-dimension variance, spread across seeds & noncollapse is not semantic usefulness, and the probe protocol changes conclusions \\
\bottomrule
\end{tabular}
\end{table*}
\begin{table}[!htbp]
\caption{Starting settings reported in the cited sources. Drift, noise, and chain
length interact and should be varied jointly. Failure descriptions are common
observations, not certainties. The two regularization rows follow the IGEBM recipe,
and ConvNet potentials can also train without regularization
\cite{nijkamp2020anatomy}. Gradient clipping and augmentation inside chains change the
transition kernel (pitfall in Section~4.1).}
\label{tab:hyperparams}
\centering
\small
\begin{tabular}{L{2.4cm}L{5.4cm}L{4.8cm}}
\toprule
Setting & Starting point & Symptom when wrong \\
\midrule
Langevin steps $K$ & 20--60 \cite{du2019igebm,grathwohl2020jem} & too few: may yield only a finite-step generator. Too many: slow training \\
Step size and noise & set together. Drift $a$ and noise std $b$ give the diffusion-limit temperature proxy $T=b^2/(2a)$ of an unclipped update, and $a=\epsilon/2$, $b=\sqrt{\epsilon}$ give proxy $T=1$. Finite steps still bias the stationary law, so check a Gaussian test. Report both & step too large: samples become noise. Noise far below $\sqrt{\epsilon}$: a low-temperature chain, which does not sample $\ptheta$ at $T=1$ \\
Buffer reinit $\rho$ & 0.05 \cite{du2019igebm} & too low: chains can stagnate in one mode \\
Energy $L_2$ penalty & on both phases \cite{du2019igebm} & absent: energy scale can diverge in IGEBM-style training \\
Spectral norm & on the energy net, as in IGEBM \cite{du2019igebm,miyato2018spectral} & absent: smoothness is not enforced. Improved CD trains without it (Table~\ref{tab:cards}) \\
Chain augmentation & inside chains \cite{du2021improved} & absent: worse FID reported \\
Schedule endpoints & from data scale \cite{song2020improved,karras2022elucidating} & wrong ends: much of the schedule is wasted \\
SSL temperature $\tau$ & 0.1--0.5 \cite{chen2020simclr} & wrong: weak or degenerate uniformity \\
Variance floor & per-dimension \cite{bardes2022vicreg} & absent: collapse to a constant vector \\
\bottomrule
\end{tabular}
\end{table}
\begin{table*}[!htbp]
\caption{Three configuration cards for CIFAR-10. P marks a value from the paper text,
with its locator. C marks a value from the official repository's CIFAR-10 training
command or script defaults at the stated commit: IGEBM, openai/ebm\_code\_release at
051850e, JEM, wgrathwohl/JEM at 3d01161, and improved CD,
yilundu/improved\_contrastive\_divergence at 7d3d4ee. Where paper and code differ, the
card reports both. No value comes from a later reproduction. ``Not recovered'' marks
a value found in neither. The temperature proxy uses $T=b^2/(2a)$ from the formal
small-step diffusion comparison under the ideal Langevin model. These drift and noise
ratios give proxies well below one. They do not establish
the implemented kernel's stationary law or the fidelity of its finite-step output, which
clipping, clamping, augmentation, buffer initialization, and discretization all affect.
The resulting generators need evaluation separately from the stated unit-temperature
Gibbs models. Rows C24 to C26 of Table~\ref{tab:ledger} give the code locators.}
\label{tab:cards}
\centering
\footnotesize
\setlength{\tabcolsep}{4pt}
\begin{tabular}{L{1.63cm}L{3.64cm}L{3.64cm}L{3.41cm}}
\toprule
Item & IGEBM \cite{du2019igebm} & JEM \cite{grathwohl2020jem} & Improved CD \cite{du2021improved} \\
\midrule
Architecture & P: ResNet energy, spectral normalization (App.~A.10) & P: Wide-ResNet-28-10 without batch normalization (App.~A). C: same & P: residual network with self-attention and layer normalization (Sec.~3.1) \\
Input domain & P: images in $[0,1]$ (App.~A.11). C: samples clipped to $[0,1]$ & P: $[-1,1]$, reinitialization from $\mathcal{U}(-1,1)$ (Alg.~1) & P: not recovered. C: samples clamped to $[0,1]$ after every step \\
Drift & P and C: step size 10, each input-gradient element clipped to $\pm0.01$ (App.~A.11) & P and C: step size 1 on $-\gradx E$ (Table~4). App.~H.1 writes it as $\alpha=2$ under an $\alpha/2$ convention & P: step size 500 (Supp.~B.2). C: step size 100, no clipping \\
Noise std & P and C: 0.005 (App.~A.11) & P and C: 0.01 (Table~4) & P and C: 0.001 (Supp.~B.2) \\
Temperature proxy & $1.25\times10^{-6}$. Clipping changes the kernel & $5\times10^{-5}$ & P: $10^{-9}$. C: $5\times10^{-9}$. Clamping and buffer augmentation change the kernel \\
Chain initialization & P and C: replay buffer of 10,000 (App.~A.11), reinitialization from noise with probability 0.05 (Sec.~3.2, Alg.~1) & P and C: buffer of 10,000, reinitialization probability 0.05 (App.~A, Table~4) & P and C: buffer of 10,000, 0.1\% resampling, augmentation of buffer samples (Secs.~2.5, 3.1) \\
Training steps & P and C: 60 (App.~A.11) & P and C: 20 (App.~A, Table~4) & P: 40 (Supp.~B.2), and 60 in a cost remark (Sec.~3). C: 40 \\
Evaluation chain & P: replay buffer, noise slightly above training (App.~A.2). Step count not recovered & not recovered & P: alternating augmentation and Langevin steps (Sec.~2.3) \\
Weight averaging & not recovered & not recovered & P: EMA weight 0.9999 at evaluation (Sec.~3.1). C: EMA update with rate 0.99 during training \\
Regularizers & P and C: $L_2$ energy coefficient 1, spectral normalization (App.~A.11) & not recovered & P: Langevin gradient clipping and spectral normalization removed (Sec.~3.1) \\
Optimizer & P: Adam, $\beta=(0,0.999)$, learning rate $10^{-4}$, 128 positive and 128 negative samples (App.~A.11). C: same $\beta$, batch 128, learning rate $3\times10^{-4}$ (script default, not overridden) & P: Adam, learning rate $10^{-4}$, 150 epochs, decay by 0.3 at epochs 50 and 100, data noise $\sigma=0.03$ (App.~A, Table~4). C: learning rate $10^{-4}$, batch 64, 200 epochs with decay by 0.3 at epochs 160 and 180, 1000 warm-up iterations, data noise $\sigma=0.03$ & P: Adam (Sec.~3.1). C: learning rate $2\times10^{-4}$, batch 128 \\
\bottomrule
\end{tabular}
\end{table*}
\FloatBarrier
{\footnotesize
\setlength{\tabcolsep}{3.5pt}
\begin{longtable}{@{}L{0.55cm}L{2.5cm}L{2.4cm}L{4.3cm}L{1.35cm}L{1.55cm}@{}}
\caption{Comparisons behind the evidence-labelled recommendations. Controlled: the
source holds the relevant factors fixed and changes one, checked in its experiment
section. Within-source: compared in the same paper, with possible confounders.
Reported qualitative: the source reports a direction without a controlled numeric
comparison. Collected: the source sets its own result beside numbers from other
papers, so training and evaluation can differ. Quoted figures keep the source's metric wording.
E10 to E16 support the rows of Table~7 on samples, representations, discrete data,
and refinement. No row compares discrete diffusion with Gibbs-trained energies, or
Energy-Based Transformers with energy networks trained end to end.}
\label{tab:evidence}\\
\toprule
\# & Comparison & Setting & Reported result & Evidence & Locator \\
\midrule
\endfirsthead
\toprule
\# & Comparison & Setting & Reported result & Evidence & Locator \\
\midrule
\endhead
\bottomrule
\endlastfoot
E1 & energy score vs.\ softmax confidence \cite{liu2020energy} & one pretrained WideResNet on CIFAR-10, only the score changes & ``reduces the average FPR (at TPR 95\%) by 18.03\%,'' averaged over six OOD test sets & controlled & abstract, Sec.~1, Table~1 \\
E2 & latent Langevin sampling (DDLS) vs.\ plain sampling of a pretrained SN-GAN \cite{che2020residual} & unconditional CIFAR-10, same pretrained generator & Inception Score $8.22\pm0.05$ to $9.09\pm0.10$ with calibrated DDLS ($9.05\pm0.11$ uncalibrated). The source does not state the spread convention & within-source & abstract; Sec.~5.2, Table~3 \\
E3 & NCE vs.\ maximum-likelihood training of neural language models \cite{mnih2012fast} & Penn Treebank corpus & NCE with 25 noise samples trained in 1.5 hours against 21 for maximum likelihood, test perplexity 163.1 against 163.5 & within-source & Sec.~4, Table~1 \\
E4 & JEM++ vs.\ JEM \cite{yang2021jempp} & CIFAR-10, Wide-ResNet & official JEM ($K=20$) ``regularly diverges before 60 epochs'', while JEM++ with $M=10$ ``can achieve high stability''  & within-source & Sec.~4.2, Fig.~5 \\
E5 & improved CD vs.\ IGEBM \cite{du2021improved} & IGEBM framework extended, CIFAR-10 & ``significantly more stable than IGEBM'', without spectral normalization or Langevin gradient clipping & reported qualitative & Sec.~3.1 \\
E6 & energy discrepancy vs.\ explicit score matching and CD \cite{schroder2023energy} & two-dimensional densities, 25-Gaussians mixture & lower log-density error and faster convergence per iteration than both, and mixture weights that score matching misses & within-source & Sec.~5.1, Figs.~3--4 \\
E7 & energy-parameterized vs.\ unconstrained score models \cite{salimans2021should} & unconditional CIFAR-10, 300{,}000 training steps & FID 6.5 for an unconstrained U-Net, 6.8 for an energy built from a U-Net, and 21 for a feedforward energy ResNet. Inception Score 9.2, 9.3, and 7.8 & within-source & Sec.~4.1, Table~1 \\
E8 & short-run vs.\ convergent ML on ConvNet potentials \cite{nijkamp2020anatomy} & same potential class & realistic short-run samples without a valid steady state, and realistic long-run samples once the Langevin noise is tuned, with persistent chains cutting the chain length needed & within-source & Secs.~4.2--4.3, Figs.~2, 7, and~8 \\
E9 & V-JEPA~2.1 vs.\ V-JEPA~2-AC \cite{murlabadia2026vjepa21} & robot arm, grasping, average over 10 tasks & success $70\%$ against $60\%$ with the same planner settings, and $80\%$ with a longer planning horizon reported for V-JEPA~2.1 only. The abstract quotes the 20-point gap & within-source & Sec.~3.3, Table~6 \\
E10 & guided diffusion (ADM-G) vs.\ BigGAN-deep \cite{dhariwal2021diffusion} & class-conditional ImageNet, metrics recomputed with one codebase & FID 2.97 against 6.02 at $128^2$ pixels, 4.59 against 6.95 at $256^2$, and 7.72 against 8.43 at $512^2$, with higher recall and lower precision. Diffusion uses 250 sampling steps, a second network for guidance, and more training compute & within-source & Sec.~2.2, Table~5 \\
E11 & cooperative recovery likelihood vs.\ diffusion models \cite{zhu2024cooperative} & unconditional CIFAR-10 & FID 4.31, and 3.68 for a larger model, with 90 Langevin steps. The source lists 3.17 for DDPM and 2.20 for NCSN++ & collected & Tables~1 and~11 \\
E12 & joint embedding (I-JEPA) vs.\ masked modeling (MAE) \cite{assran2023ijepa} & ImageNet-1K accuracy, 300 to 600 pretraining epochs for I-JEPA and 1600 for MAE & linear evaluation $77.5\%$ against $76.0\%$ (ViT-L/16) and $79.3\%$ against $77.2\%$ (ViT-H/14). The order reverses after full fine-tuning at 448 pixels, $87.1\%$ (ViT-H/16) against $87.8\%$ (ViT-H/14) & within-source & Table~1. App.~D, Table~15 \\
E13 & masked modeling (MAE) vs.\ contrastive learning (MoCo~v3) \cite{he2022mae} & ImageNet-1K accuracy, ViT-L & linear probing $73.5\%$ against $77.6\%$, four tuned blocks $84.2\%$ against $81.6\%$, full fine-tuning $84.9\%$ against $84.1\%$ & within-source & Sec.~4.3, Fig.~9 \\
E14 & discrete diffusion (SEDD) vs.\ autoregressive GPT-2 \cite{lou2024discrete} & text, models of matched size & the upper bound on zero-shot perplexity is below GPT-2 on three of five data sets and above it on two, for the small and the medium model. Filling in the middle of a text scores 0.942 in MAUVE, against 0.955 for GPT-2 continuing a prompt with nucleus sampling & within-source & Secs.~5.2.3 and~5.3.2, Tables~1 and~5 \\
E15 & gradient-informed Gibbs sampling vs.\ Gibbs sampling as the training chain \cite{grathwohl2021oops} & ResNet energies on binary images, persistent chains, equal training time & log-likelihood $-80.0$ against $-117.2$ on static MNIST and $-94.7$ against $-142.1$ on Omniglot, estimated by AIS, which overestimates in expectation & within-source & Sec.~8, Table~2 \\
E16 & Energy-Based Transformers vs.\ a feed-forward and a diffusion transformer \cite{gladstone2025ebt} & language modeling on four shifted data sets, denoising of COCO images & more forward passes per token improve perplexity by up to $29\%$, and the feed-forward model cannot use extra passes. Denoising gives 27.25 against 26.58~dB for the diffusion transformer at the training noise, and 23.29 against 19.56~dB at twice that noise. Pretraining perplexity is worse, 33.43 against 31.36 & within-source & arXiv 2507.02092 v1, Secs.~4.1.2, 4.1.3, and~4.3, Fig.~6, Table~4 \\
\end{longtable}
}
\begin{table*}[!htbp]
\caption{Troubleshooting energy-based training. A symptom rarely has one cause, so each
row lists a check to run before choosing an intervention.}
\label{tab:trouble}
\centering
\footnotesize
\setlength{\tabcolsep}{4pt}
\begin{tabular}{L{2.05cm}L{2.84cm}L{3.47cm}L{3.95cm}}
\toprule
Symptom & Possible causes & Check first & Interventions to compare \\
\midrule
Energy magnitudes diverge & no scale constraint, non-confining energy, step too large & histograms of positive and negative energies over training & $L_2$ penalty, spectral norm \cite{du2019igebm,miyato2018spectral}, a confining term \\
Samples become noise & step too large, noise too large for the drift & proxy $T=b^2/(2a)$, finite-step variance on a Gaussian test, movement per step & lower drift and noise together. Clipping changes the kernel \\
Samples collapse to one mode & noise too small, poor mixing, misspecified energy & compare with a longer or tempered chain, check mode occupancy on a toy target & restore noise, anneal \cite{song2019ncsn}, temper \\
Good samples, bad likelihood & non-convergent chains & run long chains from the trained model, estimate the likelihood with AIS & persistent chains, recovery likelihood \cite{gao2021recovery} \\
NCE loss saturates near zero & noise too easy & classifier accuracy on held-out noise & conditional or learned noise \cite{ceylan2018conditional,gao2020flowcontrastive} \\
SSL features collapse & weak anti-collapse term & per-dimension embedding standard deviation & variance and covariance terms \cite{bardes2022vicreg} \\
SSL probe plateaus early & dimensional collapse, augmentation mismatch & effective rank \cite{garrido2023rankme} & anti-collapse weight, augmentation choices \\
OOD scores unreliable & extrapolation, unidentified logit level & evaluate per shift family & energy fine-tuning on auxiliary data \cite{liu2020energy} \\
\bottomrule
\end{tabular}
\end{table*}

\FloatBarrier
\subsection{Limitations, Responses, and Residual Tradeoffs}
Much of the field reads as a sequence of specific limitations and responses to them.
A response rarely removes a limitation in general. A diagnostic paper can expose a
failure without fixing it, and a new objective often trades one bias for another.
Table~\ref{tab:flaws} collects these pairs, roughly in historical order, and marks the kind
of response. Each open problem in Section~9
states a limitation in the same spirit.

{\footnotesize
\begin{longtable}{L{2.59cm}L{4.46cm}L{4.70cm}L{0.57cm}}
\caption{Twenty-five limitations and responses. Each row names a limitation of a
published method and work that responded to it. The last column gives the kind of
response: D diagnostic study, M empirical mitigation, O alternative objective or
model, G theoretical guarantee under stated assumptions. Each limitation is stated for
the setting of the cited work. A response reduces the limitation in the settings
studied and leaves tradeoffs of its own.}\label{tab:flaws}\\
\toprule
Method & Limitation & Response & Kind \\
\midrule
\endfirsthead
\caption[]{(continued)}\\
\toprule
Method & Limitation & Response & Kind \\
\midrule
\endhead
Hopfield network \cite{hopfield1982} & capacity near $0.14d$ for random patterns under Hebbian storage, spurious minima & higher-order and exponential interactions \cite{krotov2016dense,demircigil2017model} & O \\
Hopfield network \cite{hopfield1982} & deterministic descent stops at a local minimum & add temperature, sample instead of descend \cite{ackley1985} & O \\
Boltzmann machine \cite{ackley1985} & Gibbs chains mixed too slowly in the reported learning experiments & a bipartite structure, developed in parallel, whose conditionals factorize and whose positive phase is exact \cite{smolensky1986,freund1991unsupervised} & O \\
RBM \cite{freund1991unsupervised} & negative phase still intractable, needing equilibrium samples or an approximation & start the chain at the data, run one step (later $k$) \cite{hinton2002cd} & M \\
CD-$k$ \cite{hinton2002cd} & biased fixed point, and for binary RBMs CD-1 is not the gradient of any objective \cite{sutskever2010convergence} & analysis of the bias \cite{carreira2005}, persistent chains \cite{tieleman2008pcd} & D, M \\
PCD \cite{tieleman2008pcd} & chains lag a model that keeps moving & fast auxiliary weights \cite{tieleman2009fpcd}, parallel tempering \cite{desjardins2010tempered}, tempering along the training trajectory \cite{bereux2026equilibrium}, uniform-in-time bounds for a continuous-time version \cite{valsecchi2025uniform} & M, G \\
Any MCMC trainer & sampling the joint can be intractable & abandon the joint for conditionals \cite{besag1975} & O \\
DBN \cite{hinton2006dbn} & joint tuning only by contrastive wake-sleep & undirected depth with mean field \cite{salakhutdinov2009dbm} & O \\
DBM \cite{salakhutdinov2009dbm} & mean field plus persistent chains, costly and fragile & backprop through the input, energies as ConvNets \cite{xie2016generative} & O \\
Generative ConvNet \cite{xie2016generative} & integrable only through its Gaussian reference term, with a small Langevin step size assumed & spectral norm and energy $L_2$ \cite{du2019igebm,miyato2018spectral} & M \\
IGEBM \cite{du2019igebm} & no gradient through the sampling chain, which leaves out a term of the CD gradient & restore it, augment inside chains \cite{du2021improved} & M \\
Short-run training \cite{nijkamp2019learning} & on reported image benchmarks, can yield a finite-step generator whose energy model's long-run samples drift & diagnose the dichotomy \cite{nijkamp2020anatomy} & D \\
Short-run training \cite{nijkamp2019learning} & pixel-space chains mix too slowly & run chains in a flow's latent space \cite{nijkamp2022mcmc} & M \\
MCMC ML at scale & one sharp target mixes slowly at practical budgets & replace it with a ladder of easy ones \cite{gao2021recovery} & O \\
JEM \cite{grathwohl2020jem} & hybrid training diverges frequently & proximal updates, informative init \cite{yang2021jempp}, sharpness-aware training and a likelihood term without data augmentation \cite{yang2023towards}, adversarial negatives in place of SGLD \cite{yin2026scalable} & M, O \\
Score matching \cite{hyvarinen2005} & Jacobian trace costs $d$ backward passes & random projections \cite{song2020sliced} & O \\
Score matching \cite{hyvarinen2005}
& ill-posed on sharp low-dimensional manifolds & smooth the data with noise \cite{vincent2011connection,song2019ncsn} & O \\
Denoising SM \cite{vincent2011connection} & the learned score belongs to blurred data & learn every scale at once and anneal \cite{song2019ncsn} & O \\
Fisher divergence & mode weights invisible for disjoint supports, poorly conditioned for overlapping modes & noise scales connect the modes \cite{song2019ncsn}, classification across noise levels \cite{ouyang2026diffclf} & M, O \\
NCE \cite{gutmann2010nce} & noise far from the data makes the classification too easy & perturb data \cite{ceylan2018conditional}, learn the noise \cite{gao2020flowcontrastive}, scale the noise \cite{yu2026noisier} & O \\
Adversarial EBMs \cite{kim2016deep} & the learned sampler drifts toward a few modes, and the entropy term is only a batch-normalization proxy & entropy regularization at scale \cite{grathwohl2021nomcmc} & M \\
Autoregressive LM & next-token logits must carry lookahead through a causal network, although the two classes match in function space \cite{blondel2026autoregressive} & tilt it with a whole-sequence energy \cite{deng2020residual} & O \\
BYOL \cite{grill2020byol} & collapse avoidance had only a heuristic explanation when introduced, later analyzed \cite{tian2021understanding} & explicit statistical regularizers \cite{bardes2022vicreg,zbontar2021barlow} & O \\
JEPA family \cite{assran2023ijepa} & anti-collapse by EMA and stop-gradient, without a guarantee & isotropy objective plus identifiability proof \cite{balestriero2025lejepa,klindt2026lejepa} & O, G \\
Likelihood-based OOD \cite{nalisnick2019deep} & higher likelihood for some out-of-distribution datasets & use the classifier free energy \cite{liu2020energy} & M \\
\bottomrule
\end{longtable}}
\clearpage

\section{Open-Problem Map and Recent Results}
\label{sec:s-open}
\begin{figure}[!htbp]
\centering
\includegraphics[max width=\linewidth]{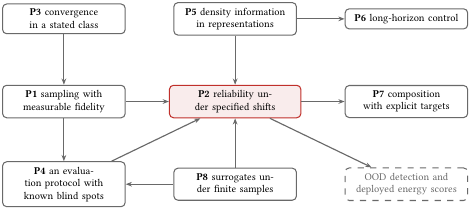}
\caption{The open problems and the dependencies we see among them. Reliability under
specified shifts (P2) sits in the middle because, in our reading, progress on it would
help composition (P7), anomaly detection, and the interpretation of deployed energy
scores. The arrows show our prioritization, not proven reductions.}
\Description{Graph of the eight open problems P1 to P8, with arrows for dependencies. P2, reliability under specified shifts, sits in the center.}
\label{fig:openmap}
\end{figure}

Figure~\ref{fig:openmap} shows the dependencies we see among the open problems of
Section~9.

\subsection{Aligned Comparisons Behind P1 and P8}
\label{sec:s-aligned}
Tables~\ref{tab:alignP1} and~\ref{tab:alignP8} align the studies behind two open
problems on the same dimensions: the object and the method, the assumptions, the data or
task, the evaluation target, and the limitation the source reports or the tutorial reads.
Kinds follow Table~\ref{tab:ledger}: T theorem, E empirical result, I the tutorial's
reading. The comparisons rank no study, because no two of them share data, model, and
budget. The gap left after each comparison is the ``Missing'' entry of the open problem
in Table~8.

{\footnotesize
\setlength{\tabcolsep}{3pt}
\begin{longtable}{@{}L{1.95cm}L{2.45cm}L{2.55cm}L{1.8cm}L{1.95cm}L{2.0cm}@{}}
\caption{Sampling fidelity (P1). Locators are in row P1 of Table~\ref{tab:ledger}.}
\label{tab:alignP1}\\
\toprule
Study & Object and method & Assumptions & Data or task & Evaluation target & Limitation \\
\midrule
\endfirsthead
\toprule
Study & Object and method & Assumptions & Data or task & Evaluation target & Limitation \\
\midrule
\endhead
\bottomrule
\endlastfoot
\citet{nijkamp2020anatomy} (E) & ConvNet density energy, maximum likelihood with short-run or long-run Langevin chains & the reported architectures and budgets & natural images & realism of short-run and long-run samples & long-run samples of short-run-trained energies differ greatly from the data, and convergent training is harder \\\addlinespace[2pt]
\citet{bereux2026equilibrium} (E) & RBM energy, training with parallel trajectory tempering & no theorem & discrete data & equilibrium of the samples, log-likelihood estimates & RBMs on discrete data only \\\addlinespace[2pt]
\citet{koehler2025efficiently} (T) & a Markov chain started from data samples, and Langevin dynamics & a reversible chain with a higher-order spectral gap and a warm start, or a mixture of smooth components with an $L^2$ score error & theory: mixtures and low-complexity Ising measures & distance to the stationary law & no neural EBM is shown to meet the spectral-gap condition (I) \\
\end{longtable}

\begin{longtable}{@{}L{1.95cm}L{2.45cm}L{2.55cm}L{1.8cm}L{1.95cm}L{2.0cm}@{}}
\caption{Finite-sample behavior of the surrogates (P8). Locators are in row P8 of
Table~\ref{tab:ledger}.}
\label{tab:alignP8}\\
\toprule
Study & Object and method & Assumptions & Data or task & Evaluation target & Limitation \\
\midrule
\endfirsthead
\toprule
Study & Object and method & Assumptions & Data or task & Evaluation target & Limitation \\
\midrule
\endhead
\bottomrule
\endlastfoot
\citet{qin2024fit} (T) & density energy, annealed score matching & shared known covariance, means in a ball, known weights, only means learned, realizability & Gaussian mixtures & asymptotic variance against the MLE (Thm.~14) & polynomial in the dimension, the diameter of the means, and the covariance eigenvalues, for this family only \\\addlinespace[2pt]
\citet{chen2025learning} (T) & density energy, score matching & well-conditioned components, means and covariances in a ball of bounded radius, minimum weight at least $1/\mathrm{poly}(k)$, no separation & general Gaussian mixtures & samples and time for a sampler $\varepsilon$-close in total variation & $d^{\mathrm{poly}(k\tau/\varepsilon)}$, with $\tau$ set by the conditioning and the radius, so polynomial in $d$ only for fixed $k$, $\varepsilon$, and $\tau$ \\\addlinespace[2pt] \citet{smedira2026finite} (T) & exponential family, score matching & monomial statistics, $\ell_1$-bounded parameters, a tail condition, an exact or $\eta$-approximate minimizer (Thm.~10) & structure learning & squared parameter error, recovered structure & sample size growing as the dimension to the power $r+1$ (Thm.~1) or $2r+1$ (Thm.~4) for monomials of degree up to $r$, no neural energy \\\addlinespace[2pt]
\citet{ryu2025unified} (T) & exponential family, regularized NCE-type estimators & a well-specified model with bounded statistics and parameters (Assumptions 4.1--4.2), eigenvalue conditions & exponential families & parameter error at rate $n^{-1/2}$ (Thms.~4.1--4.3) & no neural energy, and $n^{-1/4}$ without regularization \\
\end{longtable}
}

\subsection{Results From 2025 and 2026}
\label{sec:s-recent}
Table~\ref{tab:recent} lists the results behind Section~9, grouped by question.

\begin{table}[!htbp]
\caption{Results from 2025 and 2026, grouped by question. Each entry reports the claim
of the cited source, and the tutorial has reproduced none of them. Status gives, per work
in the order printed, the kind of evidence (T theorem or closed-form analytical result, E empirical result, M method) and
the venue (C conference, J journal, W workshop, P preprint), as recorded by the metadata
audit (Section~\ref{sec:s1-meta}). A T code records a claim of the source, not a proof
check.}
\label{tab:recent}
\centering
\footnotesize
\setlength{\tabcolsep}{4pt}
\begin{tabularx}{\textwidth}{L{5.1cm}YL{1.45cm}}
\toprule
Work & Result & Status \\
\midrule
\multicolumn{3}{l}{\textit{Sampling and training with chains}} \\
\citet{abdulsalam2025revisiting} & CD plus a likelihood-like loss gives chains converging in 500 Langevin steps & E\,J \\
\citet{kubo2026training}, \citet{fields2025temperature} & temperature estimated during training, and an analysis of when a lower one corrects a bias from sparse data & M\,J / E\,J \\
\citet{koehler2025efficiently} & chains started at data provably sample some multimodal targets & T\,C \\
\citet{valsecchi2025uniform} & error bounds, uniform in time, for a continuous-time form of persistent contrastive divergence & T\,P \\
\citet{marks2026learning}, \citet{tang2026particle} & interacting-particle training of latent-variable EBMs with convergence bounds & T\,C / T\,C \\
\addlinespace[2pt]
\multicolumn{3}{l}{\textit{Objectives without the normalizer}} \\
\citet{yu2025density}, \citet{yu2026noisier} & alternatives to standard NCE for distributions far apart: time scores along probability paths, virtually scaled noise & M\,C / M\,C \\
\citet{ryu2025unified}, \citet{fujii2026bregman} & unified views of NCE-type estimators, with finite-sample bounds, and asymptotic efficiency and robustness results & T\,C / T\,C \\
\citet{senetaire2025learning}, \citet{sander2025joint} & objectives which learn the normalizer jointly with the energy & M\,J / M\,C \\
\citet{aggarwal2025boltznce} & NCE added to score matching improves mode weights on two-dimensional systems & E\,C \\
\citet{chen2025learning}, \citet{smedira2026finite} & sample-complexity bounds for score matching on mixtures and exponential families & T\,C / T\,C \\
\citet{catania2025theoretical} & an analytical theory of overfitting and early stopping for a Gaussian energy model & T\,C \\
\citet{block2026partition} & proposal samples needed to estimate $Z$, with matching lower bounds & T\,C \\
\addlinespace[2pt]
\multicolumn{3}{l}{\textit{Diffusion, energies, and control}} \\
\citet{zilberstein2026normalized} & normalized posteriors for linear inverse problems by dual score matching & M\,C \\
\citet{plainer2025consistent} & a Fokker--Planck regularizer brings energy and samples closer at small noise & M\,C \\
\citet{he2026rne} & marginal densities along a diffusion from ratios of path distributions & M\,C \\
\citet{sun2026energy} & stitched diffusion plans replaced by the minimizer of summed local potentials & M\,C \\
\citet{ji2026recovering}, \citet{diwan2025near} & energies learned by denoising serve as reward signals for imitation & M\,C / M\,C \\
\addlinespace[2pt]
\multicolumn{3}{l}{\textit{Representations and language models}} \\
\citet{balestriero2025gaussian}, \citet{klindt2026lejepa} & theory linking JEPA embeddings to the data density and to latent variables & T\,P / T\,C \\
\citet{murlabadia2026vjepa21}, \citet{terver2026ebjepa} & dense losses for video JEPA, and an open library for energy-based JEPA & M\,P / M\,W \\
\citet{wang2025discriminative} & InfoNCE as a special case of multiple importance sampling of a partition function per anchor & M\,C \\
\citet{minut2026spilled} & logit energies at consecutive decoding steps flag errors of language models & E\,C \\
\bottomrule
\end{tabularx}
\end{table}
\clearpage
\section{The Two-Dimensional Experiment}
\label{sec:s-toy}
This section documents Figure~6. The script
\texttt{experiment/\allowbreak ebm2d.py} needs NumPy and SciPy, has about 150 lines, and
writes every number of Table~\ref{tab:toy}. Two dimensions are few enough to replace all sampling in the
evaluation by sums over a grid.

\paragraph{Data and model.} The domain is the square $[-3,3]^2$ with reflecting walls, so
every continuous energy has a finite normalizer. The data come from three Gaussian bumps with
standard deviation $0.45$ at distance $1.6$ from the origin and weights $0.5$, $0.3$, and
$0.2$. The energy is a network with two hidden layers of $64$ $\tanh$ units and a linear
output.

\paragraph{Training.} Each run follows Algorithm~1 with $K=20$, $n=256$, and
$b=0.2$. \emph{Short-run} training uses $T=1$, hence $a=0.02$, and starts every chain from
uniform noise. \emph{Persistent} training uses the same $a$ and $b$ and continues $256$
chains without restarts. \emph{Low noise} is persistent training at $T=0.1$, hence $a=0.2$ at
the same $b$. This choice raises the drift at a fixed noise, which gives the same temperature
as lowering the noise at a fixed drift. The parameters follow Adam with learning rate
$0.003\sqrt{T}$, constant over the first half of the $4{,}000$ updates and then decaying
linearly. We chose the domain, the step, and the number of updates on seed $0$. Every reported
number comes from five other seeds, $1$ to $5$.

\paragraph{Evaluation.} An $80\times80$ grid gives $\Ztheta$, the density, and the
divergence $\KL(\pdata\|\cdot)$ by summation. One chain step, walls included, becomes a sparse
matrix between grid cells, and repeated multiplication gives the distribution of the chain
after any number of steps from uniform noise. The remaining errors are the width of a cell
($0.075$) and the finite Langevin step, which shifts the equilibrium of the chain slightly
away from the density of the energy.

As a check, we simulated $400{,}000$ chains of $20$ steps for one short-run model (seed $1$).
The simulated bump weights agree with the grid to within $0.001$, and the histogram of the
simulation differs from the grid distribution by a total variation of $0.030$, the same value
$400{,}000$ exact draws from the data density give. The script
\texttt{experiment/\allowbreak checks.py} repeats this check and the comparison with the
density below.

\begin{table}[!htbp]
\caption{Median (range) over five seeds of $\KL(\pdata\|\cdot)$ in nats. The chain starts from
uniform noise, at a divergence of $1.32$. For $T=1$ the two readings of the energy coincide.}
\label{tab:toy}
\centering
\small
\begin{tabular}{lllll}
\toprule
Setting & Chain, 20 steps & Chain, 2,000 steps & Density $e^{-E/T}$ & Density $e^{-E}$ \\
\midrule
\multicolumn{5}{@{}l}{\textit{4,000 updates (Figure~6)}} \\
Short-run & 0.002 (0.002--0.008) & 4.1 (3.5--4.2) & 6.5 (5.7--12.5) & the same \\
Persistent & 0.149 (0.132--0.160) & 0.003 (0.002--0.006) & 0.007 (0.005--0.012) & the same \\
Low noise & 0.091 (0.077--0.103) & 0.004 (0.003--0.005) & 0.006 (0.006--0.008) & 0.93 (0.92--0.94) \\
\addlinespace[2pt]
\multicolumn{5}{@{}l}{\textit{12,000 updates}} \\
Short-run & 0.001 (0.001--0.001) & 3.8 (3.5--4.1) & 8.7 (7.1--11.0) & the same \\
Persistent & 0.128 (0.115--0.133) & 0.002 (0.001--0.005) & 0.010 (0.005--0.013) & the same \\
Low noise & 0.074 (0.069--0.081) & 0.002 (0.001--0.004) & 0.004 (0.004--0.006) & 0.92 (0.91--0.92) \\
\bottomrule
\end{tabular}
\end{table}

\paragraph{Reading.} After short-run training the chain at step $20$ gives the three bumps
weights within $0.01$ of the data in every seed, while the density of the energy puts more
than $0.999$ of its mass on one bump. The median divergence of the chain has its minimum at the
length used in training and rises afterwards. After $2{,}000$ steps the chain is within a total variation of $0.03$ of the
density of its energy in all five seeds. Their divergences in the table still differ, because the
divergence from the data depends on the tiny masses near the other two bumps. Persistent training shows the opposite profile: a mediocre generator at step
$20$ and an accurate density. The low-noise runs learn the density equally well at their own
temperature and miss when read at $T=1$.

\paragraph{Limits.} Three times more training changes no conclusion. In all five
short-run seeds the chain improves to a divergence near $0.001$ and the density of the energy
stays above $7$. The persistent and the low-noise runs stay accurate. Short-run training is not always
stable, though. On seed $0$, which served to choose the settings and is left out of the table, the
energy grows during the longer training until its density misses the data entirely (a divergence of
$345$), and the chain loses the match as well ($0.46$ at step $20$). The file
\texttt{experiment/\allowbreak results\_seed0.json} holds the runs of that seed. The experiment shows one mechanism in a setting with a known
answer. Nothing here measures image models, whose chains start from a buffer with occasional
restarts, sometimes use clipped gradients, and face modes much harder to cross.

\section{Exercises}
\label{sec:s-exercises}
Ten short exercises follow the order of the article. Each needs a pencil and at most a pocket
calculator. \texttt{audit/mathcheck.py} recomputes every number in the answers.

\begin{enumerate}
\item \emph{Energies and temperature (Section~2.1).} A model has two states
with $E(a)=0$ and $E(b)=2$. Compute $p(b)$. At which temperature does $p(b)$ equal $0.25$?
\item \emph{The likelihood gradient (Section~2.3).} Set $E(a)=0$ and
$E(b)=\theta$, and let $b$ make up $40\%$ of the data. Compute
$\partial\mathcal{L}/\partial\theta$ at $\theta=1$ and find the maximizer.
\item \emph{A finite step (Section~4.1).} For $E(x)=x^2/2$ and $\epsilon=0.4$,
compute the stationary variance of the Langevin chain and of the chain with drift $\epsilon$
and noise $\sqrt{\epsilon}$. Compare the second value with the proxy $T=b^2/(2a)$.
\item \emph{Reading an energy at the wrong temperature (Pitfall~1).} The data
follow $\mathcal{N}(0,1)$. An energy $\theta x^2/2$ is trained with equilibrium samples at
$T=0.1$. Find the learned $\theta$, the density read at $T=1$, and the divergence
$\KL(\pdata\|\cdot)$ of this reading.
\item \emph{A chain of one step (Section~4.1).} The data follow $\mathcal{N}(0,1)$
and the energy is $\theta x^2/2$. Each negative starts from $\mathcal{N}(0,4)$ and takes one
step $x'=x-a\theta x+b\eta$ with $a=0.25$ and $b^2=0.5$, so $T=1$. Find the $\theta$ below $4$ at which
training stops. Which distribution does the chain produce, and which density does the energy
define?
\item \emph{Denoising (Section~4.2).} The data have mean $0$ and variance $4$.
Denoising score matching with $\sigma=2$ fits $\theta x^2/2$. Find $\theta$. How does one
recover the variance of the clean data?
\item \emph{NCE with two noise samples (Section~4.3).} Two states have data
frequencies $0.8$ and $0.2$. The noise is uniform and $\nu=2$. Compute the probability of
``data'' the best classifier reports in each state, and recover the frequencies.
\item \emph{A non-uniform proposal (Proposition~6.1).} For one anchor,
$p(\y|\x)=(0.6,0.4)$ over two labels, and negatives come from $q=(0.9,0.1)$. Which label does
the optimal InfoNCE logit prefer? What does the correction change?
\item \emph{Velocity and score (Section~5).} The data follow
$\mathcal{N}(0,1)$ in one dimension. Compute the flow-matching velocity at $t=0.5$ and
$t=0.8$ from (10), and check both values by a direct regression of $x_1-x_0$
on $x_t$.
\item \emph{Grading (Section~1.2).} Grade three links as I, S, or A and name the
condition, the choice, or the equality which fails: (a) a softmax classifier and an energy
over labels, (b) squared-error regression and a conditional density energy, (c) a teacher
updated by a moving average and the negative phase of maximum likelihood.
\end{enumerate}

\subsection*{Answers}
\begin{enumerate}
\item $p(b)=e^{-2}/(1+e^{-2})=0.119$. The ratio $p(a)/p(b)=e^{2/T}$ must equal $3$, so
$T=2/\log3=1.820$.
\item At $\theta=1$, $\ptheta(b)=e^{-1}/(1+e^{-1})=0.269$ and the gradient is
$0.269-0.4=-0.131$. The maximizer has $\ptheta(b)=0.4$, so $\theta=\log(0.6/0.4)=0.405$.
\item The Langevin chain has $v=1/(1-\epsilon/4)=1.111$. With $a=0.4$ and $b^2=0.4$,
$v=b^2/(2a-a^2)=0.4/0.64=0.625$. The proxy gives $T=0.5$. The proxy holds in the small-step
limit, and at this step size the true variance is a quarter larger.
\item Training fits $\Etheta/T$ to the data, so $\theta/T=1$ and $\theta=0.1$. Read at $T=1$,
the energy $0.05x^2$ defines $\mathcal{N}(0,10)$. The divergence is
$\tfrac12(\log10+\tfrac1{10}-1)=0.701$.
\item The gradient compares $\E[x^2/2]$ under the chain and under the data, so training stops
when the chain has variance $1$: $4(1-0.25\theta)^2+0.5=1$. The root below $4$ is
$\theta=4-\sqrt2=2.586$. Below this root the chain variance exceeds $1$ and $\theta$ grows, and
above the root $\theta$ shrinks, so the point attracts. The chain then produces
$\mathcal{N}(0,1)$, the data distribution exactly. The energy defines a Gaussian of
variance $1/\theta=0.387$, at a divergence of
$\tfrac12(\log0.387+2.586-1)=0.318$ from the data. A perfect generator and a wrong density
share one parameter.
\item The noised data have variance $4+4=8$, so $\theta=1/8$. Subtracting the known noise gives
$1/\theta-\sigma^2=4$.
\item The odds of data against noise are $0.8/(2\cdot0.5)=0.8$ and $0.2/(2\cdot0.5)=0.2$, so the
probabilities are $0.444$ and $0.167$. Multiplying the odds by $\nu p_n=1$ returns the
frequencies.
\item The optimal logit is $\log(p/q)$, with ratios $0.6/0.9=0.667$ and $0.4/0.1=4$, so
InfoNCE prefers the second label although the first is more probable. Ranking NCE scores
$\ell+\log q$ and recovers $p$, whose ratio is $0.6/0.4=1.5$ in favor of the first.
\item The variance of $x_t$ is $t^2+(1-t)^2$, so $\nabla\log p_t(x)=-x/(t^2+(1-t)^2)$. At
$t=0.5$ the velocity is $(x-0.5x/0.5)/0.5=0$. At $t=0.8$ the velocity is
$(x-0.2x/0.68)/0.8=0.882x$. The regression slope is
$\mathrm{Cov}(x_1-x_0,x_t)/\mathrm{Var}(x_t)=(2t-1)/(t^2+(1-t)^2)$, which gives $0$ and
$0.6/0.68=0.882$.
\item (a) I. With $E(\x,y)=-f(\x)[y]$ both sides are the same distribution over labels. (b) S.
The choice is a Gaussian density with fixed variance around the prediction, whose normalizer is
known. (c) A. Maximum likelihood averages the energy gradient under the model, and the update
with a teacher contains no such average.
\end{enumerate}

\bibliographystyle{ACM-Reference-Format}
\bibliography{references}